\documentclass[10pt]{article}
\usepackage[preprint]{tmlr}

\usepackage{amsmath,amssymb}
\usepackage{booktabs}
\usepackage{graphicx}
\usepackage{xcolor}
\usepackage{hyperref}
\usepackage{url}
\usepackage{multirow}
\usepackage{tikz}
\usetikzlibrary{positioning,arrows.meta,fit,calc}
\usepackage[font=small,labelfont=bf]{caption}

\hypersetup{colorlinks=true,linkcolor=blue!60!black,citecolor=blue!60!black,urlcolor=blue!60!black}

\newcommand{\R}[1]{\ifcsname r@#1\endcsname\csname r@#1\endcsname\else\textbf{??#1}\fi}
\expandafter\def\csname r@amp5:dense_small_4x\endcsname{6.4}
\expandafter\def\csname r@amp5:dense_small_8x\endcsname{6.6}
\expandafter\def\csname r@amp5:kd_4x\endcsname{9.2}
\expandafter\def\csname r@amp5:kd_8x\endcsname{6.5}
\expandafter\def\csname r@amp8:dense_small_4x\endcsname{6.1}
\expandafter\def\csname r@amp8:dense_small_8x\endcsname{6.0}
\expandafter\def\csname r@amp8:kd_4x\endcsname{7.8}
\expandafter\def\csname r@amp8:kd_8x\endcsname{6.0}
\expandafter\def\csname r@b:cert5def:dense_small_2x-baseline_resnet18\endcsname{$-$3.8}
\expandafter\def\csname r@b:cert5def:dense_small_2x-baseline_resnet18:hi\endcsname{$-$2.4}
\expandafter\def\csname r@b:cert5def:dense_small_2x-baseline_resnet18:lo\endcsname{$-$5.3}
\expandafter\def\csname r@b:cert5def:dense_small_4x-baseline_resnet18\endcsname{$-$6.4}
\expandafter\def\csname r@b:cert5def:dense_small_4x-baseline_resnet18:hi\endcsname{$-$4.9}
\expandafter\def\csname r@b:cert5def:dense_small_4x-baseline_resnet18:lo\endcsname{$-$7.9}
\expandafter\def\csname r@b:cert5def:dense_small_8x-baseline_resnet18\endcsname{$-$10.4}
\expandafter\def\csname r@b:cert5def:dense_small_8x-baseline_resnet18:hi\endcsname{$-$8.6}
\expandafter\def\csname r@b:cert5def:dense_small_8x-baseline_resnet18:lo\endcsname{$-$12.3}
\expandafter\def\csname r@b:cert5def:kd_2x-baseline_resnet18\endcsname{$-$0.9}
\expandafter\def\csname r@b:cert5def:kd_2x-baseline_resnet18:hi\endcsname{+0.4}
\expandafter\def\csname r@b:cert5def:kd_2x-baseline_resnet18:lo\endcsname{$-$2.3}
\expandafter\def\csname r@b:cert5def:kd_2x-dense_small_2x\endcsname{+2.9}
\expandafter\def\csname r@b:cert5def:kd_2x-dense_small_2x:hi\endcsname{+4.3}
\expandafter\def\csname r@b:cert5def:kd_2x-dense_small_2x:lo\endcsname{+1.6}
\expandafter\def\csname r@b:cert5def:kd_4x-baseline_resnet18\endcsname{$-$3.8}
\expandafter\def\csname r@b:cert5def:kd_4x-baseline_resnet18:hi\endcsname{$-$2.4}
\expandafter\def\csname r@b:cert5def:kd_4x-baseline_resnet18:lo\endcsname{$-$5.2}
\expandafter\def\csname r@b:cert5def:kd_4x-dense_small_4x\endcsname{+2.6}
\expandafter\def\csname r@b:cert5def:kd_4x-dense_small_4x:hi\endcsname{+4.0}
\expandafter\def\csname r@b:cert5def:kd_4x-dense_small_4x:lo\endcsname{+1.2}
\expandafter\def\csname r@b:cert5def:kd_8x-baseline_resnet18\endcsname{$-$7.7}
\expandafter\def\csname r@b:cert5def:kd_8x-baseline_resnet18:hi\endcsname{$-$6.1}
\expandafter\def\csname r@b:cert5def:kd_8x-baseline_resnet18:lo\endcsname{$-$9.2}
\expandafter\def\csname r@b:cert5def:kd_8x-dense_small_8x\endcsname{+2.8}
\expandafter\def\csname r@b:cert5def:kd_8x-dense_small_8x:hi\endcsname{+4.3}
\expandafter\def\csname r@b:cert5def:kd_8x-dense_small_8x:lo\endcsname{+1.2}
\expandafter\def\csname r@b:cert5def:prune_2x-baseline_resnet18\endcsname{$-$0.2}
\expandafter\def\csname r@b:cert5def:prune_2x-baseline_resnet18:hi\endcsname{+1.0}
\expandafter\def\csname r@b:cert5def:prune_2x-baseline_resnet18:lo\endcsname{$-$1.5}
\expandafter\def\csname r@b:cert5def:prune_2x-dense_small_2x\endcsname{+3.6}
\expandafter\def\csname r@b:cert5def:prune_2x-dense_small_2x:hi\endcsname{+5.0}
\expandafter\def\csname r@b:cert5def:prune_2x-dense_small_2x:lo\endcsname{+2.3}
\expandafter\def\csname r@b:cert5def:prune_4x-baseline_resnet18\endcsname{$-$0.3}
\expandafter\def\csname r@b:cert5def:prune_4x-baseline_resnet18:hi\endcsname{+0.9}
\expandafter\def\csname r@b:cert5def:prune_4x-baseline_resnet18:lo\endcsname{$-$1.5}
\expandafter\def\csname r@b:cert5def:prune_4x-dense_small_4x\endcsname{+6.1}
\expandafter\def\csname r@b:cert5def:prune_4x-dense_small_4x:hi\endcsname{+7.5}
\expandafter\def\csname r@b:cert5def:prune_4x-dense_small_4x:lo\endcsname{+4.6}
\expandafter\def\csname r@b:cert5def:prune_8x-baseline_resnet18\endcsname{$-$1.5}
\expandafter\def\csname r@b:cert5def:prune_8x-baseline_resnet18:hi\endcsname{$-$0.3}
\expandafter\def\csname r@b:cert5def:prune_8x-baseline_resnet18:lo\endcsname{$-$2.6}
\expandafter\def\csname r@b:cert5def:prune_8x-dense_small_8x\endcsname{+9.0}
\expandafter\def\csname r@b:cert5def:prune_8x-dense_small_8x:hi\endcsname{+10.7}
\expandafter\def\csname r@b:cert5def:prune_8x-dense_small_8x:lo\endcsname{+7.2}
\expandafter\def\csname r@b:cert5def:quant_2x_fp16-baseline_resnet18\endcsname{+0.0}
\expandafter\def\csname r@b:cert5def:quant_2x_fp16-baseline_resnet18:hi\endcsname{+0.0}
\expandafter\def\csname r@b:cert5def:quant_2x_fp16-baseline_resnet18:lo\endcsname{+0.0}
\expandafter\def\csname r@b:cert5def:quant_4x_int8-baseline_resnet18\endcsname{+0.2}
\expandafter\def\csname r@b:cert5def:quant_4x_int8-baseline_resnet18:hi\endcsname{+0.6}
\expandafter\def\csname r@b:cert5def:quant_4x_int8-baseline_resnet18:lo\endcsname{$-$0.2}
\expandafter\def\csname r@b:cert5def:quant_8x_int4-baseline_resnet18\endcsname{$-$0.5}
\expandafter\def\csname r@b:cert5def:quant_8x_int4-baseline_resnet18:hi\endcsname{+0.6}
\expandafter\def\csname r@b:cert5def:quant_8x_int4-baseline_resnet18:lo\endcsname{$-$1.6}
\expandafter\def\csname r@b:cert5vanilla:dense_small_2x-baseline_resnet18\endcsname{$-$0.8}
\expandafter\def\csname r@b:cert5vanilla:dense_small_2x-baseline_resnet18:hi\endcsname{+0.2}
\expandafter\def\csname r@b:cert5vanilla:dense_small_2x-baseline_resnet18:lo\endcsname{$-$1.7}
\expandafter\def\csname r@b:cert5vanilla:dense_small_4x-baseline_resnet18\endcsname{$-$0.4}
\expandafter\def\csname r@b:cert5vanilla:dense_small_4x-baseline_resnet18:hi\endcsname{+0.5}
\expandafter\def\csname r@b:cert5vanilla:dense_small_4x-baseline_resnet18:lo\endcsname{$-$1.4}
\expandafter\def\csname r@b:cert5vanilla:dense_small_8x-baseline_resnet18\endcsname{$-$2.1}
\expandafter\def\csname r@b:cert5vanilla:dense_small_8x-baseline_resnet18:hi\endcsname{$-$1.1}
\expandafter\def\csname r@b:cert5vanilla:dense_small_8x-baseline_resnet18:lo\endcsname{$-$3.1}
\expandafter\def\csname r@b:cert5vanilla:kd_2x-baseline_resnet18\endcsname{+0.1}
\expandafter\def\csname r@b:cert5vanilla:kd_2x-baseline_resnet18:hi\endcsname{+1.0}
\expandafter\def\csname r@b:cert5vanilla:kd_2x-baseline_resnet18:lo\endcsname{$-$0.8}
\expandafter\def\csname r@b:cert5vanilla:kd_2x-dense_small_2x\endcsname{+0.8}
\expandafter\def\csname r@b:cert5vanilla:kd_2x-dense_small_2x:hi\endcsname{+1.8}
\expandafter\def\csname r@b:cert5vanilla:kd_2x-dense_small_2x:lo\endcsname{$-$0.1}
\expandafter\def\csname r@b:cert5vanilla:kd_4x-baseline_resnet18\endcsname{$-$0.7}
\expandafter\def\csname r@b:cert5vanilla:kd_4x-baseline_resnet18:hi\endcsname{+0.4}
\expandafter\def\csname r@b:cert5vanilla:kd_4x-baseline_resnet18:lo\endcsname{$-$1.7}
\expandafter\def\csname r@b:cert5vanilla:kd_4x-dense_small_4x\endcsname{$-$0.2}
\expandafter\def\csname r@b:cert5vanilla:kd_4x-dense_small_4x:hi\endcsname{+0.7}
\expandafter\def\csname r@b:cert5vanilla:kd_4x-dense_small_4x:lo\endcsname{$-$1.2}
\expandafter\def\csname r@b:cert5vanilla:kd_8x-baseline_resnet18\endcsname{$-$2.9}
\expandafter\def\csname r@b:cert5vanilla:kd_8x-baseline_resnet18:hi\endcsname{$-$1.8}
\expandafter\def\csname r@b:cert5vanilla:kd_8x-baseline_resnet18:lo\endcsname{$-$3.9}
\expandafter\def\csname r@b:cert5vanilla:kd_8x-dense_small_8x\endcsname{$-$0.8}
\expandafter\def\csname r@b:cert5vanilla:kd_8x-dense_small_8x:hi\endcsname{+0.2}
\expandafter\def\csname r@b:cert5vanilla:kd_8x-dense_small_8x:lo\endcsname{$-$1.7}
\expandafter\def\csname r@b:cert5vanilla:prune_2x-baseline_resnet18\endcsname{$-$0.1}
\expandafter\def\csname r@b:cert5vanilla:prune_2x-baseline_resnet18:hi\endcsname{+0.8}
\expandafter\def\csname r@b:cert5vanilla:prune_2x-baseline_resnet18:lo\endcsname{$-$0.9}
\expandafter\def\csname r@b:cert5vanilla:prune_2x-dense_small_2x\endcsname{+0.7}
\expandafter\def\csname r@b:cert5vanilla:prune_2x-dense_small_2x:hi\endcsname{+1.7}
\expandafter\def\csname r@b:cert5vanilla:prune_2x-dense_small_2x:lo\endcsname{$-$0.2}
\expandafter\def\csname r@b:cert5vanilla:prune_4x-baseline_resnet18\endcsname{+0.3}
\expandafter\def\csname r@b:cert5vanilla:prune_4x-baseline_resnet18:hi\endcsname{+1.1}
\expandafter\def\csname r@b:cert5vanilla:prune_4x-baseline_resnet18:lo\endcsname{$-$0.6}
\expandafter\def\csname r@b:cert5vanilla:prune_4x-dense_small_4x\endcsname{+0.7}
\expandafter\def\csname r@b:cert5vanilla:prune_4x-dense_small_4x:hi\endcsname{+1.7}
\expandafter\def\csname r@b:cert5vanilla:prune_4x-dense_small_4x:lo\endcsname{$-$0.2}
\expandafter\def\csname r@b:cert5vanilla:prune_8x-baseline_resnet18\endcsname{$-$0.1}
\expandafter\def\csname r@b:cert5vanilla:prune_8x-baseline_resnet18:hi\endcsname{+0.8}
\expandafter\def\csname r@b:cert5vanilla:prune_8x-baseline_resnet18:lo\endcsname{$-$1.0}
\expandafter\def\csname r@b:cert5vanilla:prune_8x-dense_small_8x\endcsname{+2.0}
\expandafter\def\csname r@b:cert5vanilla:prune_8x-dense_small_8x:hi\endcsname{+3.1}
\expandafter\def\csname r@b:cert5vanilla:prune_8x-dense_small_8x:lo\endcsname{+1.0}
\expandafter\def\csname r@b:cert5vanilla:quant_2x_fp16-baseline_resnet18\endcsname{$-$0.0}
\expandafter\def\csname r@b:cert5vanilla:quant_2x_fp16-baseline_resnet18:hi\endcsname{+0.0}
\expandafter\def\csname r@b:cert5vanilla:quant_2x_fp16-baseline_resnet18:lo\endcsname{$-$0.1}
\expandafter\def\csname r@b:cert5vanilla:quant_4x_int8-baseline_resnet18\endcsname{+0.0}
\expandafter\def\csname r@b:cert5vanilla:quant_4x_int8-baseline_resnet18:hi\endcsname{+0.2}
\expandafter\def\csname r@b:cert5vanilla:quant_4x_int8-baseline_resnet18:lo\endcsname{$-$0.2}
\expandafter\def\csname r@b:cert5vanilla:quant_8x_int4-baseline_resnet18\endcsname{$-$0.1}
\expandafter\def\csname r@b:cert5vanilla:quant_8x_int4-baseline_resnet18:hi\endcsname{+0.5}
\expandafter\def\csname r@b:cert5vanilla:quant_8x_int4-baseline_resnet18:lo\endcsname{$-$0.7}
\expandafter\def\csname r@b:cert8def:dense_small_2x-baseline_resnet18\endcsname{$-$3.0}
\expandafter\def\csname r@b:cert8def:dense_small_2x-baseline_resnet18:hi\endcsname{$-$1.5}
\expandafter\def\csname r@b:cert8def:dense_small_2x-baseline_resnet18:lo\endcsname{$-$4.5}
\expandafter\def\csname r@b:cert8def:dense_small_4x-baseline_resnet18\endcsname{$-$6.1}
\expandafter\def\csname r@b:cert8def:dense_small_4x-baseline_resnet18:hi\endcsname{$-$4.5}
\expandafter\def\csname r@b:cert8def:dense_small_4x-baseline_resnet18:lo\endcsname{$-$7.7}
\expandafter\def\csname r@b:cert8def:dense_small_8x-baseline_resnet18\endcsname{$-$9.5}
\expandafter\def\csname r@b:cert8def:dense_small_8x-baseline_resnet18:hi\endcsname{$-$7.8}
\expandafter\def\csname r@b:cert8def:dense_small_8x-baseline_resnet18:lo\endcsname{$-$11.3}
\expandafter\def\csname r@b:cert8def:kd_2x-baseline_resnet18\endcsname{+0.1}
\expandafter\def\csname r@b:cert8def:kd_2x-baseline_resnet18:hi\endcsname{+1.6}
\expandafter\def\csname r@b:cert8def:kd_2x-baseline_resnet18:lo\endcsname{$-$1.3}
\expandafter\def\csname r@b:cert8def:kd_2x-dense_small_2x\endcsname{+3.1}
\expandafter\def\csname r@b:cert8def:kd_2x-dense_small_2x:hi\endcsname{+4.6}
\expandafter\def\csname r@b:cert8def:kd_2x-dense_small_2x:lo\endcsname{+1.7}
\expandafter\def\csname r@b:cert8def:kd_4x-baseline_resnet18\endcsname{$-$3.2}
\expandafter\def\csname r@b:cert8def:kd_4x-baseline_resnet18:hi\endcsname{$-$1.6}
\expandafter\def\csname r@b:cert8def:kd_4x-baseline_resnet18:lo\endcsname{$-$4.8}
\expandafter\def\csname r@b:cert8def:kd_4x-dense_small_4x\endcsname{+2.9}
\expandafter\def\csname r@b:cert8def:kd_4x-dense_small_4x:hi\endcsname{+4.4}
\expandafter\def\csname r@b:cert8def:kd_4x-dense_small_4x:lo\endcsname{+1.4}
\expandafter\def\csname r@b:cert8def:kd_8x-baseline_resnet18\endcsname{$-$7.1}
\expandafter\def\csname r@b:cert8def:kd_8x-baseline_resnet18:hi\endcsname{$-$5.5}
\expandafter\def\csname r@b:cert8def:kd_8x-baseline_resnet18:lo\endcsname{$-$8.7}
\expandafter\def\csname r@b:cert8def:kd_8x-dense_small_8x\endcsname{+2.5}
\expandafter\def\csname r@b:cert8def:kd_8x-dense_small_8x:hi\endcsname{+4.0}
\expandafter\def\csname r@b:cert8def:kd_8x-dense_small_8x:lo\endcsname{+0.9}
\expandafter\def\csname r@b:cert8def:prune_2x-baseline_resnet18\endcsname{+1.4}
\expandafter\def\csname r@b:cert8def:prune_2x-baseline_resnet18:hi\endcsname{+2.7}
\expandafter\def\csname r@b:cert8def:prune_2x-baseline_resnet18:lo\endcsname{+0.1}
\expandafter\def\csname r@b:cert8def:prune_2x-dense_small_2x\endcsname{+4.4}
\expandafter\def\csname r@b:cert8def:prune_2x-dense_small_2x:hi\endcsname{+6.0}
\expandafter\def\csname r@b:cert8def:prune_2x-dense_small_2x:lo\endcsname{+2.8}
\expandafter\def\csname r@b:cert8def:prune_4x-baseline_resnet18\endcsname{+0.6}
\expandafter\def\csname r@b:cert8def:prune_4x-baseline_resnet18:hi\endcsname{+1.9}
\expandafter\def\csname r@b:cert8def:prune_4x-baseline_resnet18:lo\endcsname{$-$0.7}
\expandafter\def\csname r@b:cert8def:prune_4x-dense_small_4x\endcsname{+6.7}
\expandafter\def\csname r@b:cert8def:prune_4x-dense_small_4x:hi\endcsname{+8.3}
\expandafter\def\csname r@b:cert8def:prune_4x-dense_small_4x:lo\endcsname{+5.1}
\expandafter\def\csname r@b:cert8def:prune_8x-baseline_resnet18\endcsname{+0.3}
\expandafter\def\csname r@b:cert8def:prune_8x-baseline_resnet18:hi\endcsname{+1.6}
\expandafter\def\csname r@b:cert8def:prune_8x-baseline_resnet18:lo\endcsname{$-$1.0}
\expandafter\def\csname r@b:cert8def:prune_8x-dense_small_8x\endcsname{+9.8}
\expandafter\def\csname r@b:cert8def:prune_8x-dense_small_8x:hi\endcsname{+11.7}
\expandafter\def\csname r@b:cert8def:prune_8x-dense_small_8x:lo\endcsname{+7.9}
\expandafter\def\csname r@b:cert8def:quant_2x_fp16-baseline_resnet18\endcsname{+0.0}
\expandafter\def\csname r@b:cert8def:quant_2x_fp16-baseline_resnet18:hi\endcsname{+0.0}
\expandafter\def\csname r@b:cert8def:quant_2x_fp16-baseline_resnet18:lo\endcsname{+0.0}
\expandafter\def\csname r@b:cert8def:quant_4x_int8-baseline_resnet18\endcsname{+0.2}
\expandafter\def\csname r@b:cert8def:quant_4x_int8-baseline_resnet18:hi\endcsname{+0.7}
\expandafter\def\csname r@b:cert8def:quant_4x_int8-baseline_resnet18:lo\endcsname{$-$0.2}
\expandafter\def\csname r@b:cert8def:quant_8x_int4-baseline_resnet18\endcsname{+0.1}
\expandafter\def\csname r@b:cert8def:quant_8x_int4-baseline_resnet18:hi\endcsname{+1.3}
\expandafter\def\csname r@b:cert8def:quant_8x_int4-baseline_resnet18:lo\endcsname{$-$1.0}
\expandafter\def\csname r@b:cert8vanilla:dense_small_2x-baseline_resnet18\endcsname{$-$0.2}
\expandafter\def\csname r@b:cert8vanilla:dense_small_2x-baseline_resnet18:hi\endcsname{+0.2}
\expandafter\def\csname r@b:cert8vanilla:dense_small_2x-baseline_resnet18:lo\endcsname{$-$0.7}
\expandafter\def\csname r@b:cert8vanilla:dense_small_4x-baseline_resnet18\endcsname{$-$0.6}
\expandafter\def\csname r@b:cert8vanilla:dense_small_4x-baseline_resnet18:hi\endcsname{$-$0.0}
\expandafter\def\csname r@b:cert8vanilla:dense_small_4x-baseline_resnet18:lo\endcsname{$-$1.2}
\expandafter\def\csname r@b:cert8vanilla:dense_small_8x-baseline_resnet18\endcsname{$-$0.8}
\expandafter\def\csname r@b:cert8vanilla:dense_small_8x-baseline_resnet18:hi\endcsname{$-$0.3}
\expandafter\def\csname r@b:cert8vanilla:dense_small_8x-baseline_resnet18:lo\endcsname{$-$1.4}
\expandafter\def\csname r@b:cert8vanilla:kd_2x-baseline_resnet18\endcsname{+0.1}
\expandafter\def\csname r@b:cert8vanilla:kd_2x-baseline_resnet18:hi\endcsname{+0.7}
\expandafter\def\csname r@b:cert8vanilla:kd_2x-baseline_resnet18:lo\endcsname{$-$0.4}
\expandafter\def\csname r@b:cert8vanilla:kd_2x-dense_small_2x\endcsname{+0.3}
\expandafter\def\csname r@b:cert8vanilla:kd_2x-dense_small_2x:hi\endcsname{+1.0}
\expandafter\def\csname r@b:cert8vanilla:kd_2x-dense_small_2x:lo\endcsname{$-$0.3}
\expandafter\def\csname r@b:cert8vanilla:kd_4x-baseline_resnet18\endcsname{$-$0.3}
\expandafter\def\csname r@b:cert8vanilla:kd_4x-baseline_resnet18:hi\endcsname{+0.2}
\expandafter\def\csname r@b:cert8vanilla:kd_4x-baseline_resnet18:lo\endcsname{$-$0.7}
\expandafter\def\csname r@b:cert8vanilla:kd_4x-dense_small_4x\endcsname{+0.3}
\expandafter\def\csname r@b:cert8vanilla:kd_4x-dense_small_4x:hi\endcsname{+0.9}
\expandafter\def\csname r@b:cert8vanilla:kd_4x-dense_small_4x:lo\endcsname{$-$0.2}
\expandafter\def\csname r@b:cert8vanilla:kd_8x-baseline_resnet18\endcsname{$-$0.9}
\expandafter\def\csname r@b:cert8vanilla:kd_8x-baseline_resnet18:hi\endcsname{$-$0.4}
\expandafter\def\csname r@b:cert8vanilla:kd_8x-baseline_resnet18:lo\endcsname{$-$1.4}
\expandafter\def\csname r@b:cert8vanilla:kd_8x-dense_small_8x\endcsname{$-$0.1}
\expandafter\def\csname r@b:cert8vanilla:kd_8x-dense_small_8x:hi\endcsname{+0.3}
\expandafter\def\csname r@b:cert8vanilla:kd_8x-dense_small_8x:lo\endcsname{$-$0.5}
\expandafter\def\csname r@b:cert8vanilla:prune_2x-baseline_resnet18\endcsname{+0.1}
\expandafter\def\csname r@b:cert8vanilla:prune_2x-baseline_resnet18:hi\endcsname{+0.5}
\expandafter\def\csname r@b:cert8vanilla:prune_2x-baseline_resnet18:lo\endcsname{$-$0.3}
\expandafter\def\csname r@b:cert8vanilla:prune_2x-dense_small_2x\endcsname{+0.3}
\expandafter\def\csname r@b:cert8vanilla:prune_2x-dense_small_2x:hi\endcsname{+0.8}
\expandafter\def\csname r@b:cert8vanilla:prune_2x-dense_small_2x:lo\endcsname{$-$0.2}
\expandafter\def\csname r@b:cert8vanilla:prune_4x-baseline_resnet18\endcsname{+0.0}
\expandafter\def\csname r@b:cert8vanilla:prune_4x-baseline_resnet18:hi\endcsname{+0.5}
\expandafter\def\csname r@b:cert8vanilla:prune_4x-baseline_resnet18:lo\endcsname{$-$0.4}
\expandafter\def\csname r@b:cert8vanilla:prune_4x-dense_small_4x\endcsname{+0.6}
\expandafter\def\csname r@b:cert8vanilla:prune_4x-dense_small_4x:hi\endcsname{+1.2}
\expandafter\def\csname r@b:cert8vanilla:prune_4x-dense_small_4x:lo\endcsname{+0.1}
\expandafter\def\csname r@b:cert8vanilla:prune_8x-baseline_resnet18\endcsname{$-$0.1}
\expandafter\def\csname r@b:cert8vanilla:prune_8x-baseline_resnet18:hi\endcsname{+0.4}
\expandafter\def\csname r@b:cert8vanilla:prune_8x-baseline_resnet18:lo\endcsname{$-$0.5}
\expandafter\def\csname r@b:cert8vanilla:prune_8x-dense_small_8x\endcsname{+0.8}
\expandafter\def\csname r@b:cert8vanilla:prune_8x-dense_small_8x:hi\endcsname{+1.3}
\expandafter\def\csname r@b:cert8vanilla:prune_8x-dense_small_8x:lo\endcsname{+0.2}
\expandafter\def\csname r@b:cert8vanilla:quant_2x_fp16-baseline_resnet18\endcsname{+0.0}
\expandafter\def\csname r@b:cert8vanilla:quant_2x_fp16-baseline_resnet18:hi\endcsname{+0.0}
\expandafter\def\csname r@b:cert8vanilla:quant_2x_fp16-baseline_resnet18:lo\endcsname{+0.0}
\expandafter\def\csname r@b:cert8vanilla:quant_4x_int8-baseline_resnet18\endcsname{$-$0.1}
\expandafter\def\csname r@b:cert8vanilla:quant_4x_int8-baseline_resnet18:hi\endcsname{+0.0}
\expandafter\def\csname r@b:cert8vanilla:quant_4x_int8-baseline_resnet18:lo\endcsname{$-$0.2}
\expandafter\def\csname r@b:cert8vanilla:quant_8x_int4-baseline_resnet18\endcsname{$-$0.3}
\expandafter\def\csname r@b:cert8vanilla:quant_8x_int4-baseline_resnet18:hi\endcsname{+0.1}
\expandafter\def\csname r@b:cert8vanilla:quant_8x_int4-baseline_resnet18:lo\endcsname{$-$0.6}
\expandafter\def\csname r@cert5def:baseline_resnet18\endcsname{71.6}
\expandafter\def\csname r@cert5def:baseline_resnet18:sd\endcsname{1.5}
\expandafter\def\csname r@cert5def:dense_small_2x\endcsname{67.7}
\expandafter\def\csname r@cert5def:dense_small_2x:sd\endcsname{0.6}
\expandafter\def\csname r@cert5def:dense_small_4x\endcsname{65.2}
\expandafter\def\csname r@cert5def:dense_small_4x:sd\endcsname{0.6}
\expandafter\def\csname r@cert5def:dense_small_8x\endcsname{61.1}
\expandafter\def\csname r@cert5def:dense_small_8x:sd\endcsname{0.9}
\expandafter\def\csname r@cert5def:kd_2x\endcsname{70.6}
\expandafter\def\csname r@cert5def:kd_2x:sd\endcsname{1.2}
\expandafter\def\csname r@cert5def:kd_4x\endcsname{67.8}
\expandafter\def\csname r@cert5def:kd_4x:sd\endcsname{0.8}
\expandafter\def\csname r@cert5def:kd_8x\endcsname{63.9}
\expandafter\def\csname r@cert5def:kd_8x:sd\endcsname{1.3}
\expandafter\def\csname r@cert5def:prune_2x\endcsname{71.4}
\expandafter\def\csname r@cert5def:prune_2x:sd\endcsname{1.5}
\expandafter\def\csname r@cert5def:prune_4x\endcsname{71.2}
\expandafter\def\csname r@cert5def:prune_4x:sd\endcsname{0.7}
\expandafter\def\csname r@cert5def:prune_8x\endcsname{70.1}
\expandafter\def\csname r@cert5def:prune_8x:sd\endcsname{0.7}
\expandafter\def\csname r@cert5def:quant_2x_fp16\endcsname{71.6}
\expandafter\def\csname r@cert5def:quant_2x_fp16:sd\endcsname{1.5}
\expandafter\def\csname r@cert5def:quant_4x_int8\endcsname{71.8}
\expandafter\def\csname r@cert5def:quant_4x_int8:sd\endcsname{1.6}
\expandafter\def\csname r@cert5def:quant_8x_int4\endcsname{71.1}
\expandafter\def\csname r@cert5def:quant_8x_int4:sd\endcsname{0.4}
\expandafter\def\csname r@cert5vanilla:baseline_resnet18\endcsname{11.0}
\expandafter\def\csname r@cert5vanilla:baseline_resnet18:sd\endcsname{0.3}
\expandafter\def\csname r@cert5vanilla:dense_small_2x\endcsname{10.2}
\expandafter\def\csname r@cert5vanilla:dense_small_2x:sd\endcsname{0.8}
\expandafter\def\csname r@cert5vanilla:dense_small_4x\endcsname{10.6}
\expandafter\def\csname r@cert5vanilla:dense_small_4x:sd\endcsname{0.3}
\expandafter\def\csname r@cert5vanilla:dense_small_8x\endcsname{8.9}
\expandafter\def\csname r@cert5vanilla:dense_small_8x:sd\endcsname{1.0}
\expandafter\def\csname r@cert5vanilla:kd_2x\endcsname{11.1}
\expandafter\def\csname r@cert5vanilla:kd_2x:sd\endcsname{1.0}
\expandafter\def\csname r@cert5vanilla:kd_4x\endcsname{10.3}
\expandafter\def\csname r@cert5vanilla:kd_4x:sd\endcsname{0.4}
\expandafter\def\csname r@cert5vanilla:kd_8x\endcsname{8.1}
\expandafter\def\csname r@cert5vanilla:kd_8x:sd\endcsname{0.7}
\expandafter\def\csname r@cert5vanilla:prune_2x\endcsname{10.9}
\expandafter\def\csname r@cert5vanilla:prune_2x:sd\endcsname{0.7}
\expandafter\def\csname r@cert5vanilla:prune_4x\endcsname{11.3}
\expandafter\def\csname r@cert5vanilla:prune_4x:sd\endcsname{0.8}
\expandafter\def\csname r@cert5vanilla:prune_8x\endcsname{10.9}
\expandafter\def\csname r@cert5vanilla:prune_8x:sd\endcsname{0.8}
\expandafter\def\csname r@cert5vanilla:quant_2x_fp16\endcsname{11.0}
\expandafter\def\csname r@cert5vanilla:quant_2x_fp16:sd\endcsname{0.3}
\expandafter\def\csname r@cert5vanilla:quant_4x_int8\endcsname{11.0}
\expandafter\def\csname r@cert5vanilla:quant_4x_int8:sd\endcsname{0.3}
\expandafter\def\csname r@cert5vanilla:quant_8x_int4\endcsname{10.9}
\expandafter\def\csname r@cert5vanilla:quant_8x_int4:sd\endcsname{0.4}
\expandafter\def\csname r@cert8def:baseline_resnet18\endcsname{53.6}
\expandafter\def\csname r@cert8def:baseline_resnet18:sd\endcsname{0.7}
\expandafter\def\csname r@cert8def:dense_small_2x\endcsname{50.5}
\expandafter\def\csname r@cert8def:dense_small_2x:sd\endcsname{1.0}
\expandafter\def\csname r@cert8def:dense_small_4x\endcsname{47.5}
\expandafter\def\csname r@cert8def:dense_small_4x:sd\endcsname{0.9}
\expandafter\def\csname r@cert8def:dense_small_8x\endcsname{44.0}
\expandafter\def\csname r@cert8def:dense_small_8x:sd\endcsname{0.5}
\expandafter\def\csname r@cert8def:kd_2x\endcsname{53.7}
\expandafter\def\csname r@cert8def:kd_2x:sd\endcsname{0.4}
\expandafter\def\csname r@cert8def:kd_4x\endcsname{50.4}
\expandafter\def\csname r@cert8def:kd_4x:sd\endcsname{0.5}
\expandafter\def\csname r@cert8def:kd_8x\endcsname{46.5}
\expandafter\def\csname r@cert8def:kd_8x:sd\endcsname{1.2}
\expandafter\def\csname r@cert8def:prune_2x\endcsname{54.9}
\expandafter\def\csname r@cert8def:prune_2x:sd\endcsname{0.8}
\expandafter\def\csname r@cert8def:prune_4x\endcsname{54.2}
\expandafter\def\csname r@cert8def:prune_4x:sd\endcsname{0.9}
\expandafter\def\csname r@cert8def:prune_8x\endcsname{53.8}
\expandafter\def\csname r@cert8def:prune_8x:sd\endcsname{1.0}
\expandafter\def\csname r@cert8def:quant_2x_fp16\endcsname{53.6}
\expandafter\def\csname r@cert8def:quant_2x_fp16:sd\endcsname{0.7}
\expandafter\def\csname r@cert8def:quant_4x_int8\endcsname{53.8}
\expandafter\def\csname r@cert8def:quant_4x_int8:sd\endcsname{0.6}
\expandafter\def\csname r@cert8def:quant_8x_int4\endcsname{53.7}
\expandafter\def\csname r@cert8def:quant_8x_int4:sd\endcsname{1.2}
\expandafter\def\csname r@cert8vanilla:baseline_resnet18\endcsname{1.9}
\expandafter\def\csname r@cert8vanilla:baseline_resnet18:sd\endcsname{0.2}
\expandafter\def\csname r@cert8vanilla:dense_small_2x\endcsname{1.7}
\expandafter\def\csname r@cert8vanilla:dense_small_2x:sd\endcsname{0.2}
\expandafter\def\csname r@cert8vanilla:dense_small_4x\endcsname{1.3}
\expandafter\def\csname r@cert8vanilla:dense_small_4x:sd\endcsname{0.4}
\expandafter\def\csname r@cert8vanilla:dense_small_8x\endcsname{1.1}
\expandafter\def\csname r@cert8vanilla:dense_small_8x:sd\endcsname{0.3}
\expandafter\def\csname r@cert8vanilla:kd_2x\endcsname{2.0}
\expandafter\def\csname r@cert8vanilla:kd_2x:sd\endcsname{0.2}
\expandafter\def\csname r@cert8vanilla:kd_4x\endcsname{1.7}
\expandafter\def\csname r@cert8vanilla:kd_4x:sd\endcsname{0.1}
\expandafter\def\csname r@cert8vanilla:kd_8x\endcsname{1.0}
\expandafter\def\csname r@cert8vanilla:kd_8x:sd\endcsname{0.2}
\expandafter\def\csname r@cert8vanilla:prune_2x\endcsname{2.0}
\expandafter\def\csname r@cert8vanilla:prune_2x:sd\endcsname{0.4}
\expandafter\def\csname r@cert8vanilla:prune_4x\endcsname{2.0}
\expandafter\def\csname r@cert8vanilla:prune_4x:sd\endcsname{0.3}
\expandafter\def\csname r@cert8vanilla:prune_8x\endcsname{1.9}
\expandafter\def\csname r@cert8vanilla:prune_8x:sd\endcsname{0.6}
\expandafter\def\csname r@cert8vanilla:quant_2x_fp16\endcsname{1.9}
\expandafter\def\csname r@cert8vanilla:quant_2x_fp16:sd\endcsname{0.2}
\expandafter\def\csname r@cert8vanilla:quant_4x_int8\endcsname{1.9}
\expandafter\def\csname r@cert8vanilla:quant_4x_int8:sd\endcsname{0.1}
\expandafter\def\csname r@cert8vanilla:quant_8x_int4\endcsname{1.7}
\expandafter\def\csname r@cert8vanilla:quant_8x_int4:sd\endcsname{0.3}
\expandafter\def\csname r@clean:baseline_resnet18\endcsname{95.2}
\expandafter\def\csname r@clean:baseline_resnet18:sd\endcsname{0.1}
\expandafter\def\csname r@clean:dense_small_2x\endcsname{95.2}
\expandafter\def\csname r@clean:dense_small_2x:sd\endcsname{0.0}
\expandafter\def\csname r@clean:dense_small_4x\endcsname{94.6}
\expandafter\def\csname r@clean:dense_small_4x:sd\endcsname{0.2}
\expandafter\def\csname r@clean:dense_small_8x\endcsname{94.0}
\expandafter\def\csname r@clean:dense_small_8x:sd\endcsname{0.1}
\expandafter\def\csname r@clean:kd_2x\endcsname{95.3}
\expandafter\def\csname r@clean:kd_2x:sd\endcsname{0.2}
\expandafter\def\csname r@clean:kd_4x\endcsname{94.9}
\expandafter\def\csname r@clean:kd_4x:sd\endcsname{0.2}
\expandafter\def\csname r@clean:kd_8x\endcsname{94.4}
\expandafter\def\csname r@clean:kd_8x:sd\endcsname{0.2}
\expandafter\def\csname r@clean:prune_2x\endcsname{95.3}
\expandafter\def\csname r@clean:prune_2x:sd\endcsname{0.1}
\expandafter\def\csname r@clean:prune_4x\endcsname{95.4}
\expandafter\def\csname r@clean:prune_4x:sd\endcsname{0.1}
\expandafter\def\csname r@clean:prune_8x\endcsname{95.4}
\expandafter\def\csname r@clean:prune_8x:sd\endcsname{0.1}
\expandafter\def\csname r@clean:quant_2x_fp16\endcsname{95.2}
\expandafter\def\csname r@clean:quant_2x_fp16:sd\endcsname{0.1}
\expandafter\def\csname r@clean:quant_4x_int8\endcsname{95.2}
\expandafter\def\csname r@clean:quant_4x_int8:sd\endcsname{0.0}
\expandafter\def\csname r@clean:quant_8x_int4\endcsname{95.0}
\expandafter\def\csname r@clean:quant_8x_int4:sd\endcsname{0.1}
\expandafter\def\csname r@corr:clean:u8acc\endcsname{0.94}
\expandafter\def\csname r@corr:defclean:cert5def\endcsname{0.98}
\expandafter\def\csname r@corr:defclean:cert8def\endcsname{0.97}
\expandafter\def\csname r@corr:noise8:cert5def\endcsname{0.91}
\expandafter\def\csname r@corr:noise8:cert8def\endcsname{0.92}
\expandafter\def\csname r@corr:noise8:u8acc\endcsname{0.92}
\expandafter\def\csname r@corr:twomask5:cert5def\endcsname{0.98}
\expandafter\def\csname r@corr:twomask8:cert8def\endcsname{0.98}
\expandafter\def\csname r@d:cert5def:dense_small_2x-baseline_resnet18\endcsname{$-$3.8}
\expandafter\def\csname r@d:cert5def:dense_small_2x-baseline_resnet18:abs\endcsname{3.8}
\expandafter\def\csname r@d:cert5def:dense_small_2x-baseline_resnet18:hi\endcsname{+0.4}
\expandafter\def\csname r@d:cert5def:dense_small_2x-baseline_resnet18:lo\endcsname{$-$8.1}
\expandafter\def\csname r@d:cert5def:dense_small_4x-baseline_resnet18\endcsname{$-$6.4}
\expandafter\def\csname r@d:cert5def:dense_small_4x-baseline_resnet18:abs\endcsname{6.4}
\expandafter\def\csname r@d:cert5def:dense_small_4x-baseline_resnet18:hi\endcsname{$-$4.2}
\expandafter\def\csname r@d:cert5def:dense_small_4x-baseline_resnet18:lo\endcsname{$-$8.6}
\expandafter\def\csname r@d:cert5def:dense_small_8x-baseline_resnet18\endcsname{$-$10.4}
\expandafter\def\csname r@d:cert5def:dense_small_8x-baseline_resnet18:abs\endcsname{10.4}
\expandafter\def\csname r@d:cert5def:dense_small_8x-baseline_resnet18:hi\endcsname{$-$6.7}
\expandafter\def\csname r@d:cert5def:dense_small_8x-baseline_resnet18:lo\endcsname{$-$14.2}
\expandafter\def\csname r@d:cert5def:kd_2x-baseline_resnet18\endcsname{$-$0.9}
\expandafter\def\csname r@d:cert5def:kd_2x-baseline_resnet18:abs\endcsname{0.9}
\expandafter\def\csname r@d:cert5def:kd_2x-baseline_resnet18:hi\endcsname{+4.0}
\expandafter\def\csname r@d:cert5def:kd_2x-baseline_resnet18:lo\endcsname{$-$5.9}
\expandafter\def\csname r@d:cert5def:kd_2x-dense_small_2x\endcsname{+2.9}
\expandafter\def\csname r@d:cert5def:kd_2x-dense_small_2x:abs\endcsname{2.9}
\expandafter\def\csname r@d:cert5def:kd_2x-dense_small_2x:hi\endcsname{+4.3}
\expandafter\def\csname r@d:cert5def:kd_2x-dense_small_2x:lo\endcsname{+1.5}
\expandafter\def\csname r@d:cert5def:kd_4x-baseline_resnet18\endcsname{$-$3.8}
\expandafter\def\csname r@d:cert5def:kd_4x-baseline_resnet18:abs\endcsname{3.8}
\expandafter\def\csname r@d:cert5def:kd_4x-baseline_resnet18:hi\endcsname{+0.5}
\expandafter\def\csname r@d:cert5def:kd_4x-baseline_resnet18:lo\endcsname{$-$8.1}
\expandafter\def\csname r@d:cert5def:kd_4x-dense_small_4x\endcsname{+2.6}
\expandafter\def\csname r@d:cert5def:kd_4x-dense_small_4x:abs\endcsname{2.6}
\expandafter\def\csname r@d:cert5def:kd_4x-dense_small_4x:hi\endcsname{+5.2}
\expandafter\def\csname r@d:cert5def:kd_4x-dense_small_4x:lo\endcsname{+0.1}
\expandafter\def\csname r@d:cert5def:kd_8x-baseline_resnet18\endcsname{$-$7.7}
\expandafter\def\csname r@d:cert5def:kd_8x-baseline_resnet18:abs\endcsname{7.7}
\expandafter\def\csname r@d:cert5def:kd_8x-baseline_resnet18:hi\endcsname{$-$6.1}
\expandafter\def\csname r@d:cert5def:kd_8x-baseline_resnet18:lo\endcsname{$-$9.3}
\expandafter\def\csname r@d:cert5def:kd_8x-dense_small_8x\endcsname{+2.8}
\expandafter\def\csname r@d:cert5def:kd_8x-dense_small_8x:abs\endcsname{2.8}
\expandafter\def\csname r@d:cert5def:kd_8x-dense_small_8x:hi\endcsname{+7.0}
\expandafter\def\csname r@d:cert5def:kd_8x-dense_small_8x:lo\endcsname{$-$1.5}
\expandafter\def\csname r@d:cert5def:prune_2x-baseline_resnet18\endcsname{$-$0.2}
\expandafter\def\csname r@d:cert5def:prune_2x-baseline_resnet18:abs\endcsname{0.2}
\expandafter\def\csname r@d:cert5def:prune_2x-baseline_resnet18:hi\endcsname{$-$0.2}
\expandafter\def\csname r@d:cert5def:prune_2x-baseline_resnet18:lo\endcsname{$-$0.2}
\expandafter\def\csname r@d:cert5def:prune_2x-dense_small_2x\endcsname{+3.6}
\expandafter\def\csname r@d:cert5def:prune_2x-dense_small_2x:abs\endcsname{3.6}
\expandafter\def\csname r@d:cert5def:prune_2x-dense_small_2x:hi\endcsname{+7.9}
\expandafter\def\csname r@d:cert5def:prune_2x-dense_small_2x:lo\endcsname{$-$0.6}
\expandafter\def\csname r@d:cert5def:prune_4x-baseline_resnet18\endcsname{$-$0.3}
\expandafter\def\csname r@d:cert5def:prune_4x-baseline_resnet18:abs\endcsname{0.3}
\expandafter\def\csname r@d:cert5def:prune_4x-baseline_resnet18:hi\endcsname{+3.7}
\expandafter\def\csname r@d:cert5def:prune_4x-baseline_resnet18:lo\endcsname{$-$4.3}
\expandafter\def\csname r@d:cert5def:prune_4x-dense_small_4x\endcsname{+6.1}
\expandafter\def\csname r@d:cert5def:prune_4x-dense_small_4x:abs\endcsname{6.1}
\expandafter\def\csname r@d:cert5def:prune_4x-dense_small_4x:hi\endcsname{+8.4}
\expandafter\def\csname r@d:cert5def:prune_4x-dense_small_4x:lo\endcsname{+3.8}
\expandafter\def\csname r@d:cert5def:prune_8x-baseline_resnet18\endcsname{$-$1.5}
\expandafter\def\csname r@d:cert5def:prune_8x-baseline_resnet18:abs\endcsname{1.5}
\expandafter\def\csname r@d:cert5def:prune_8x-baseline_resnet18:hi\endcsname{+1.7}
\expandafter\def\csname r@d:cert5def:prune_8x-baseline_resnet18:lo\endcsname{$-$4.6}
\expandafter\def\csname r@d:cert5def:prune_8x-dense_small_8x\endcsname{+9.0}
\expandafter\def\csname r@d:cert5def:prune_8x-dense_small_8x:abs\endcsname{9.0}
\expandafter\def\csname r@d:cert5def:prune_8x-dense_small_8x:hi\endcsname{+9.7}
\expandafter\def\csname r@d:cert5def:prune_8x-dense_small_8x:lo\endcsname{+8.2}
\expandafter\def\csname r@d:cert5def:quant_2x_fp16-baseline_resnet18\endcsname{+0.0}
\expandafter\def\csname r@d:cert5def:quant_2x_fp16-baseline_resnet18:abs\endcsname{0.0}
\expandafter\def\csname r@d:cert5def:quant_2x_fp16-baseline_resnet18:hi\endcsname{+0.0}
\expandafter\def\csname r@d:cert5def:quant_2x_fp16-baseline_resnet18:lo\endcsname{+0.0}
\expandafter\def\csname r@d:cert5def:quant_4x_int8-baseline_resnet18\endcsname{+0.2}
\expandafter\def\csname r@d:cert5def:quant_4x_int8-baseline_resnet18:abs\endcsname{0.2}
\expandafter\def\csname r@d:cert5def:quant_4x_int8-baseline_resnet18:hi\endcsname{+0.4}
\expandafter\def\csname r@d:cert5def:quant_4x_int8-baseline_resnet18:lo\endcsname{$-$0.0}
\expandafter\def\csname r@d:cert5def:quant_8x_int4-baseline_resnet18\endcsname{$-$0.5}
\expandafter\def\csname r@d:cert5def:quant_8x_int4-baseline_resnet18:abs\endcsname{0.5}
\expandafter\def\csname r@d:cert5def:quant_8x_int4-baseline_resnet18:hi\endcsname{+2.3}
\expandafter\def\csname r@d:cert5def:quant_8x_int4-baseline_resnet18:lo\endcsname{$-$3.3}
\expandafter\def\csname r@d:cert5gain:baseline_resnet18\endcsname{60.6}
\expandafter\def\csname r@d:cert5gain:dense_small_2x\endcsname{57.5}
\expandafter\def\csname r@d:cert5gain:dense_small_4x\endcsname{54.6}
\expandafter\def\csname r@d:cert5gain:dense_small_8x\endcsname{52.2}
\expandafter\def\csname r@d:cert5gain:kd_2x\endcsname{59.6}
\expandafter\def\csname r@d:cert5gain:kd_4x\endcsname{57.5}
\expandafter\def\csname r@d:cert5gain:kd_8x\endcsname{55.8}
\expandafter\def\csname r@d:cert5gain:prune_2x\endcsname{60.4}
\expandafter\def\csname r@d:cert5gain:prune_4x\endcsname{60.0}
\expandafter\def\csname r@d:cert5gain:prune_8x\endcsname{59.2}
\expandafter\def\csname r@d:cert5gain:quant_2x_fp16\endcsname{60.6}
\expandafter\def\csname r@d:cert5gain:quant_4x_int8\endcsname{60.7}
\expandafter\def\csname r@d:cert5gain:quant_8x_int4\endcsname{60.2}
\expandafter\def\csname r@d:cert5vanilla:dense_small_2x-baseline_resnet18\endcsname{$-$0.8}
\expandafter\def\csname r@d:cert5vanilla:dense_small_2x-baseline_resnet18:abs\endcsname{0.8}
\expandafter\def\csname r@d:cert5vanilla:dense_small_2x-baseline_resnet18:hi\endcsname{+1.3}
\expandafter\def\csname r@d:cert5vanilla:dense_small_2x-baseline_resnet18:lo\endcsname{$-$2.9}
\expandafter\def\csname r@d:cert5vanilla:dense_small_4x-baseline_resnet18\endcsname{$-$0.4}
\expandafter\def\csname r@d:cert5vanilla:dense_small_4x-baseline_resnet18:abs\endcsname{0.4}
\expandafter\def\csname r@d:cert5vanilla:dense_small_4x-baseline_resnet18:hi\endcsname{+0.1}
\expandafter\def\csname r@d:cert5vanilla:dense_small_4x-baseline_resnet18:lo\endcsname{$-$1.0}
\expandafter\def\csname r@d:cert5vanilla:dense_small_8x-baseline_resnet18\endcsname{$-$2.1}
\expandafter\def\csname r@d:cert5vanilla:dense_small_8x-baseline_resnet18:abs\endcsname{2.1}
\expandafter\def\csname r@d:cert5vanilla:dense_small_8x-baseline_resnet18:hi\endcsname{+0.5}
\expandafter\def\csname r@d:cert5vanilla:dense_small_8x-baseline_resnet18:lo\endcsname{$-$4.7}
\expandafter\def\csname r@d:cert5vanilla:kd_2x-baseline_resnet18\endcsname{+0.1}
\expandafter\def\csname r@d:cert5vanilla:kd_2x-baseline_resnet18:abs\endcsname{0.1}
\expandafter\def\csname r@d:cert5vanilla:kd_2x-baseline_resnet18:hi\endcsname{+3.1}
\expandafter\def\csname r@d:cert5vanilla:kd_2x-baseline_resnet18:lo\endcsname{$-$2.9}
\expandafter\def\csname r@d:cert5vanilla:kd_2x-dense_small_2x\endcsname{+0.8}
\expandafter\def\csname r@d:cert5vanilla:kd_2x-dense_small_2x:abs\endcsname{0.8}
\expandafter\def\csname r@d:cert5vanilla:kd_2x-dense_small_2x:hi\endcsname{+2.1}
\expandafter\def\csname r@d:cert5vanilla:kd_2x-dense_small_2x:lo\endcsname{$-$0.4}
\expandafter\def\csname r@d:cert5vanilla:kd_4x-baseline_resnet18\endcsname{$-$0.7}
\expandafter\def\csname r@d:cert5vanilla:kd_4x-baseline_resnet18:abs\endcsname{0.7}
\expandafter\def\csname r@d:cert5vanilla:kd_4x-baseline_resnet18:hi\endcsname{+0.8}
\expandafter\def\csname r@d:cert5vanilla:kd_4x-baseline_resnet18:lo\endcsname{$-$2.1}
\expandafter\def\csname r@d:cert5vanilla:kd_4x-dense_small_4x\endcsname{$-$0.2}
\expandafter\def\csname r@d:cert5vanilla:kd_4x-dense_small_4x:abs\endcsname{0.2}
\expandafter\def\csname r@d:cert5vanilla:kd_4x-dense_small_4x:hi\endcsname{+1.5}
\expandafter\def\csname r@d:cert5vanilla:kd_4x-dense_small_4x:lo\endcsname{$-$2.0}
\expandafter\def\csname r@d:cert5vanilla:kd_8x-baseline_resnet18\endcsname{$-$2.9}
\expandafter\def\csname r@d:cert5vanilla:kd_8x-baseline_resnet18:abs\endcsname{2.9}
\expandafter\def\csname r@d:cert5vanilla:kd_8x-baseline_resnet18:hi\endcsname{$-$0.6}
\expandafter\def\csname r@d:cert5vanilla:kd_8x-baseline_resnet18:lo\endcsname{$-$5.1}
\expandafter\def\csname r@d:cert5vanilla:kd_8x-dense_small_8x\endcsname{$-$0.8}
\expandafter\def\csname r@d:cert5vanilla:kd_8x-dense_small_8x:abs\endcsname{0.8}
\expandafter\def\csname r@d:cert5vanilla:kd_8x-dense_small_8x:hi\endcsname{+0.6}
\expandafter\def\csname r@d:cert5vanilla:kd_8x-dense_small_8x:lo\endcsname{$-$2.1}
\expandafter\def\csname r@d:cert5vanilla:prune_2x-baseline_resnet18\endcsname{$-$0.1}
\expandafter\def\csname r@d:cert5vanilla:prune_2x-baseline_resnet18:abs\endcsname{0.1}
\expandafter\def\csname r@d:cert5vanilla:prune_2x-baseline_resnet18:hi\endcsname{+0.9}
\expandafter\def\csname r@d:cert5vanilla:prune_2x-baseline_resnet18:lo\endcsname{$-$1.1}
\expandafter\def\csname r@d:cert5vanilla:prune_2x-dense_small_2x\endcsname{+0.7}
\expandafter\def\csname r@d:cert5vanilla:prune_2x-dense_small_2x:abs\endcsname{0.7}
\expandafter\def\csname r@d:cert5vanilla:prune_2x-dense_small_2x:hi\endcsname{+3.7}
\expandafter\def\csname r@d:cert5vanilla:prune_2x-dense_small_2x:lo\endcsname{$-$2.3}
\expandafter\def\csname r@d:cert5vanilla:prune_4x-baseline_resnet18\endcsname{+0.3}
\expandafter\def\csname r@d:cert5vanilla:prune_4x-baseline_resnet18:abs\endcsname{0.3}
\expandafter\def\csname r@d:cert5vanilla:prune_4x-baseline_resnet18:hi\endcsname{+1.9}
\expandafter\def\csname r@d:cert5vanilla:prune_4x-baseline_resnet18:lo\endcsname{$-$1.4}
\expandafter\def\csname r@d:cert5vanilla:prune_4x-dense_small_4x\endcsname{+0.7}
\expandafter\def\csname r@d:cert5vanilla:prune_4x-dense_small_4x:abs\endcsname{0.7}
\expandafter\def\csname r@d:cert5vanilla:prune_4x-dense_small_4x:hi\endcsname{+2.9}
\expandafter\def\csname r@d:cert5vanilla:prune_4x-dense_small_4x:lo\endcsname{$-$1.5}
\expandafter\def\csname r@d:cert5vanilla:prune_8x-baseline_resnet18\endcsname{$-$0.1}
\expandafter\def\csname r@d:cert5vanilla:prune_8x-baseline_resnet18:abs\endcsname{0.1}
\expandafter\def\csname r@d:cert5vanilla:prune_8x-baseline_resnet18:hi\endcsname{+2.3}
\expandafter\def\csname r@d:cert5vanilla:prune_8x-baseline_resnet18:lo\endcsname{$-$2.5}
\expandafter\def\csname r@d:cert5vanilla:prune_8x-dense_small_8x\endcsname{+2.0}
\expandafter\def\csname r@d:cert5vanilla:prune_8x-dense_small_8x:abs\endcsname{2.0}
\expandafter\def\csname r@d:cert5vanilla:prune_8x-dense_small_8x:hi\endcsname{+6.2}
\expandafter\def\csname r@d:cert5vanilla:prune_8x-dense_small_8x:lo\endcsname{$-$2.2}
\expandafter\def\csname r@d:cert5vanilla:quant_2x_fp16-baseline_resnet18\endcsname{$-$0.0}
\expandafter\def\csname r@d:cert5vanilla:quant_2x_fp16-baseline_resnet18:abs\endcsname{0.0}
\expandafter\def\csname r@d:cert5vanilla:quant_2x_fp16-baseline_resnet18:hi\endcsname{+0.1}
\expandafter\def\csname r@d:cert5vanilla:quant_2x_fp16-baseline_resnet18:lo\endcsname{$-$0.2}
\expandafter\def\csname r@d:cert5vanilla:quant_4x_int8-baseline_resnet18\endcsname{+0.0}
\expandafter\def\csname r@d:cert5vanilla:quant_4x_int8-baseline_resnet18:abs\endcsname{0.0}
\expandafter\def\csname r@d:cert5vanilla:quant_4x_int8-baseline_resnet18:hi\endcsname{+0.2}
\expandafter\def\csname r@d:cert5vanilla:quant_4x_int8-baseline_resnet18:lo\endcsname{$-$0.1}
\expandafter\def\csname r@d:cert5vanilla:quant_8x_int4-baseline_resnet18\endcsname{$-$0.1}
\expandafter\def\csname r@d:cert5vanilla:quant_8x_int4-baseline_resnet18:abs\endcsname{0.1}
\expandafter\def\csname r@d:cert5vanilla:quant_8x_int4-baseline_resnet18:hi\endcsname{+0.6}
\expandafter\def\csname r@d:cert5vanilla:quant_8x_int4-baseline_resnet18:lo\endcsname{$-$0.8}
\expandafter\def\csname r@d:cert8def:dense_small_2x-baseline_resnet18\endcsname{$-$3.0}
\expandafter\def\csname r@d:cert8def:dense_small_2x-baseline_resnet18:abs\endcsname{3.0}
\expandafter\def\csname r@d:cert8def:dense_small_2x-baseline_resnet18:hi\endcsname{$-$2.1}
\expandafter\def\csname r@d:cert8def:dense_small_2x-baseline_resnet18:lo\endcsname{$-$4.0}
\expandafter\def\csname r@d:cert8def:dense_small_4x-baseline_resnet18\endcsname{$-$6.1}
\expandafter\def\csname r@d:cert8def:dense_small_4x-baseline_resnet18:abs\endcsname{6.1}
\expandafter\def\csname r@d:cert8def:dense_small_4x-baseline_resnet18:hi\endcsname{$-$4.6}
\expandafter\def\csname r@d:cert8def:dense_small_4x-baseline_resnet18:lo\endcsname{$-$7.6}
\expandafter\def\csname r@d:cert8def:dense_small_8x-baseline_resnet18\endcsname{$-$9.5}
\expandafter\def\csname r@d:cert8def:dense_small_8x-baseline_resnet18:abs\endcsname{9.5}
\expandafter\def\csname r@d:cert8def:dense_small_8x-baseline_resnet18:hi\endcsname{$-$8.9}
\expandafter\def\csname r@d:cert8def:dense_small_8x-baseline_resnet18:lo\endcsname{$-$10.2}
\expandafter\def\csname r@d:cert8def:kd_2x-baseline_resnet18\endcsname{+0.1}
\expandafter\def\csname r@d:cert8def:kd_2x-baseline_resnet18:abs\endcsname{0.1}
\expandafter\def\csname r@d:cert8def:kd_2x-baseline_resnet18:hi\endcsname{+1.2}
\expandafter\def\csname r@d:cert8def:kd_2x-baseline_resnet18:lo\endcsname{$-$1.0}
\expandafter\def\csname r@d:cert8def:kd_2x-dense_small_2x\endcsname{+3.1}
\expandafter\def\csname r@d:cert8def:kd_2x-dense_small_2x:abs\endcsname{3.1}
\expandafter\def\csname r@d:cert8def:kd_2x-dense_small_2x:hi\endcsname{+5.2}
\expandafter\def\csname r@d:cert8def:kd_2x-dense_small_2x:lo\endcsname{+1.1}
\expandafter\def\csname r@d:cert8def:kd_4x-baseline_resnet18\endcsname{$-$3.2}
\expandafter\def\csname r@d:cert8def:kd_4x-baseline_resnet18:abs\endcsname{3.2}
\expandafter\def\csname r@d:cert8def:kd_4x-baseline_resnet18:hi\endcsname{$-$0.6}
\expandafter\def\csname r@d:cert8def:kd_4x-baseline_resnet18:lo\endcsname{$-$5.8}
\expandafter\def\csname r@d:cert8def:kd_4x-dense_small_4x\endcsname{+2.9}
\expandafter\def\csname r@d:cert8def:kd_4x-dense_small_4x:abs\endcsname{2.9}
\expandafter\def\csname r@d:cert8def:kd_4x-dense_small_4x:hi\endcsname{+6.2}
\expandafter\def\csname r@d:cert8def:kd_4x-dense_small_4x:lo\endcsname{$-$0.4}
\expandafter\def\csname r@d:cert8def:kd_8x-baseline_resnet18\endcsname{$-$7.1}
\expandafter\def\csname r@d:cert8def:kd_8x-baseline_resnet18:abs\endcsname{7.1}
\expandafter\def\csname r@d:cert8def:kd_8x-baseline_resnet18:hi\endcsname{$-$5.8}
\expandafter\def\csname r@d:cert8def:kd_8x-baseline_resnet18:lo\endcsname{$-$8.3}
\expandafter\def\csname r@d:cert8def:kd_8x-dense_small_8x\endcsname{+2.5}
\expandafter\def\csname r@d:cert8def:kd_8x-dense_small_8x:abs\endcsname{2.5}
\expandafter\def\csname r@d:cert8def:kd_8x-dense_small_8x:hi\endcsname{+4.4}
\expandafter\def\csname r@d:cert8def:kd_8x-dense_small_8x:lo\endcsname{+0.6}
\expandafter\def\csname r@d:cert8def:prune_2x-baseline_resnet18\endcsname{+1.4}
\expandafter\def\csname r@d:cert8def:prune_2x-baseline_resnet18:abs\endcsname{1.4}
\expandafter\def\csname r@d:cert8def:prune_2x-baseline_resnet18:hi\endcsname{+2.1}
\expandafter\def\csname r@d:cert8def:prune_2x-baseline_resnet18:lo\endcsname{+0.6}
\expandafter\def\csname r@d:cert8def:prune_2x-dense_small_2x\endcsname{+4.4}
\expandafter\def\csname r@d:cert8def:prune_2x-dense_small_2x:abs\endcsname{4.4}
\expandafter\def\csname r@d:cert8def:prune_2x-dense_small_2x:hi\endcsname{+5.8}
\expandafter\def\csname r@d:cert8def:prune_2x-dense_small_2x:lo\endcsname{+3.0}
\expandafter\def\csname r@d:cert8def:prune_4x-baseline_resnet18\endcsname{+0.6}
\expandafter\def\csname r@d:cert8def:prune_4x-baseline_resnet18:abs\endcsname{0.6}
\expandafter\def\csname r@d:cert8def:prune_4x-baseline_resnet18:hi\endcsname{+1.9}
\expandafter\def\csname r@d:cert8def:prune_4x-baseline_resnet18:lo\endcsname{$-$0.7}
\expandafter\def\csname r@d:cert8def:prune_4x-dense_small_4x\endcsname{+6.7}
\expandafter\def\csname r@d:cert8def:prune_4x-dense_small_4x:abs\endcsname{6.7}
\expandafter\def\csname r@d:cert8def:prune_4x-dense_small_4x:hi\endcsname{+9.5}
\expandafter\def\csname r@d:cert8def:prune_4x-dense_small_4x:lo\endcsname{+3.9}
\expandafter\def\csname r@d:cert8def:prune_8x-baseline_resnet18\endcsname{+0.3}
\expandafter\def\csname r@d:cert8def:prune_8x-baseline_resnet18:abs\endcsname{0.3}
\expandafter\def\csname r@d:cert8def:prune_8x-baseline_resnet18:hi\endcsname{+2.9}
\expandafter\def\csname r@d:cert8def:prune_8x-baseline_resnet18:lo\endcsname{$-$2.4}
\expandafter\def\csname r@d:cert8def:prune_8x-dense_small_8x\endcsname{+9.8}
\expandafter\def\csname r@d:cert8def:prune_8x-dense_small_8x:abs\endcsname{9.8}
\expandafter\def\csname r@d:cert8def:prune_8x-dense_small_8x:hi\endcsname{+12.2}
\expandafter\def\csname r@d:cert8def:prune_8x-dense_small_8x:lo\endcsname{+7.4}
\expandafter\def\csname r@d:cert8def:quant_2x_fp16-baseline_resnet18\endcsname{+0.0}
\expandafter\def\csname r@d:cert8def:quant_2x_fp16-baseline_resnet18:abs\endcsname{0.0}
\expandafter\def\csname r@d:cert8def:quant_2x_fp16-baseline_resnet18:hi\endcsname{+0.0}
\expandafter\def\csname r@d:cert8def:quant_2x_fp16-baseline_resnet18:lo\endcsname{+0.0}
\expandafter\def\csname r@d:cert8def:quant_4x_int8-baseline_resnet18\endcsname{+0.2}
\expandafter\def\csname r@d:cert8def:quant_4x_int8-baseline_resnet18:abs\endcsname{0.2}
\expandafter\def\csname r@d:cert8def:quant_4x_int8-baseline_resnet18:hi\endcsname{+0.6}
\expandafter\def\csname r@d:cert8def:quant_4x_int8-baseline_resnet18:lo\endcsname{$-$0.2}
\expandafter\def\csname r@d:cert8def:quant_8x_int4-baseline_resnet18\endcsname{+0.1}
\expandafter\def\csname r@d:cert8def:quant_8x_int4-baseline_resnet18:abs\endcsname{0.1}
\expandafter\def\csname r@d:cert8def:quant_8x_int4-baseline_resnet18:hi\endcsname{+1.6}
\expandafter\def\csname r@d:cert8def:quant_8x_int4-baseline_resnet18:lo\endcsname{$-$1.4}
\expandafter\def\csname r@d:cert8gain:baseline_resnet18\endcsname{51.6}
\expandafter\def\csname r@d:cert8gain:dense_small_2x\endcsname{48.8}
\expandafter\def\csname r@d:cert8gain:dense_small_4x\endcsname{46.1}
\expandafter\def\csname r@d:cert8gain:dense_small_8x\endcsname{42.9}
\expandafter\def\csname r@d:cert8gain:kd_2x\endcsname{51.6}
\expandafter\def\csname r@d:cert8gain:kd_4x\endcsname{48.7}
\expandafter\def\csname r@d:cert8gain:kd_8x\endcsname{45.5}
\expandafter\def\csname r@d:cert8gain:prune_2x\endcsname{52.9}
\expandafter\def\csname r@d:cert8gain:prune_4x\endcsname{52.2}
\expandafter\def\csname r@d:cert8gain:prune_8x\endcsname{52.0}
\expandafter\def\csname r@d:cert8gain:quant_2x_fp16\endcsname{51.6}
\expandafter\def\csname r@d:cert8gain:quant_4x_int8\endcsname{51.9}
\expandafter\def\csname r@d:cert8gain:quant_8x_int4\endcsname{52.0}
\expandafter\def\csname r@d:cert8vanilla:dense_small_2x-baseline_resnet18\endcsname{$-$0.2}
\expandafter\def\csname r@d:cert8vanilla:dense_small_2x-baseline_resnet18:abs\endcsname{0.2}
\expandafter\def\csname r@d:cert8vanilla:dense_small_2x-baseline_resnet18:hi\endcsname{+0.3}
\expandafter\def\csname r@d:cert8vanilla:dense_small_2x-baseline_resnet18:lo\endcsname{$-$0.8}
\expandafter\def\csname r@d:cert8vanilla:dense_small_4x-baseline_resnet18\endcsname{$-$0.6}
\expandafter\def\csname r@d:cert8vanilla:dense_small_4x-baseline_resnet18:abs\endcsname{0.6}
\expandafter\def\csname r@d:cert8vanilla:dense_small_4x-baseline_resnet18:hi\endcsname{+0.1}
\expandafter\def\csname r@d:cert8vanilla:dense_small_4x-baseline_resnet18:lo\endcsname{$-$1.3}
\expandafter\def\csname r@d:cert8vanilla:dense_small_8x-baseline_resnet18\endcsname{$-$0.8}
\expandafter\def\csname r@d:cert8vanilla:dense_small_8x-baseline_resnet18:abs\endcsname{0.8}
\expandafter\def\csname r@d:cert8vanilla:dense_small_8x-baseline_resnet18:hi\endcsname{+0.2}
\expandafter\def\csname r@d:cert8vanilla:dense_small_8x-baseline_resnet18:lo\endcsname{$-$1.8}
\expandafter\def\csname r@d:cert8vanilla:kd_2x-baseline_resnet18\endcsname{+0.1}
\expandafter\def\csname r@d:cert8vanilla:kd_2x-baseline_resnet18:abs\endcsname{0.1}
\expandafter\def\csname r@d:cert8vanilla:kd_2x-baseline_resnet18:hi\endcsname{+0.1}
\expandafter\def\csname r@d:cert8vanilla:kd_2x-baseline_resnet18:lo\endcsname{+0.1}
\expandafter\def\csname r@d:cert8vanilla:kd_2x-dense_small_2x\endcsname{+0.3}
\expandafter\def\csname r@d:cert8vanilla:kd_2x-dense_small_2x:abs\endcsname{0.3}
\expandafter\def\csname r@d:cert8vanilla:kd_2x-dense_small_2x:hi\endcsname{+0.9}
\expandafter\def\csname r@d:cert8vanilla:kd_2x-dense_small_2x:lo\endcsname{$-$0.2}
\expandafter\def\csname r@d:cert8vanilla:kd_4x-baseline_resnet18\endcsname{$-$0.3}
\expandafter\def\csname r@d:cert8vanilla:kd_4x-baseline_resnet18:abs\endcsname{0.3}
\expandafter\def\csname r@d:cert8vanilla:kd_4x-baseline_resnet18:hi\endcsname{+0.1}
\expandafter\def\csname r@d:cert8vanilla:kd_4x-baseline_resnet18:lo\endcsname{$-$0.6}
\expandafter\def\csname r@d:cert8vanilla:kd_4x-dense_small_4x\endcsname{+0.3}
\expandafter\def\csname r@d:cert8vanilla:kd_4x-dense_small_4x:abs\endcsname{0.3}
\expandafter\def\csname r@d:cert8vanilla:kd_4x-dense_small_4x:hi\endcsname{+1.3}
\expandafter\def\csname r@d:cert8vanilla:kd_4x-dense_small_4x:lo\endcsname{$-$0.7}
\expandafter\def\csname r@d:cert8vanilla:kd_8x-baseline_resnet18\endcsname{$-$0.9}
\expandafter\def\csname r@d:cert8vanilla:kd_8x-baseline_resnet18:abs\endcsname{0.9}
\expandafter\def\csname r@d:cert8vanilla:kd_8x-baseline_resnet18:hi\endcsname{$-$0.2}
\expandafter\def\csname r@d:cert8vanilla:kd_8x-baseline_resnet18:lo\endcsname{$-$1.6}
\expandafter\def\csname r@d:cert8vanilla:kd_8x-dense_small_8x\endcsname{$-$0.1}
\expandafter\def\csname r@d:cert8vanilla:kd_8x-dense_small_8x:abs\endcsname{0.1}
\expandafter\def\csname r@d:cert8vanilla:kd_8x-dense_small_8x:hi\endcsname{+0.9}
\expandafter\def\csname r@d:cert8vanilla:kd_8x-dense_small_8x:lo\endcsname{$-$1.1}
\expandafter\def\csname r@d:cert8vanilla:prune_2x-baseline_resnet18\endcsname{+0.1}
\expandafter\def\csname r@d:cert8vanilla:prune_2x-baseline_resnet18:abs\endcsname{0.1}
\expandafter\def\csname r@d:cert8vanilla:prune_2x-baseline_resnet18:hi\endcsname{+1.2}
\expandafter\def\csname r@d:cert8vanilla:prune_2x-baseline_resnet18:lo\endcsname{$-$1.1}
\expandafter\def\csname r@d:cert8vanilla:prune_2x-dense_small_2x\endcsname{+0.3}
\expandafter\def\csname r@d:cert8vanilla:prune_2x-dense_small_2x:abs\endcsname{0.3}
\expandafter\def\csname r@d:cert8vanilla:prune_2x-dense_small_2x:hi\endcsname{+1.0}
\expandafter\def\csname r@d:cert8vanilla:prune_2x-dense_small_2x:lo\endcsname{$-$0.4}
\expandafter\def\csname r@d:cert8vanilla:prune_4x-baseline_resnet18\endcsname{+0.0}
\expandafter\def\csname r@d:cert8vanilla:prune_4x-baseline_resnet18:abs\endcsname{0.0}
\expandafter\def\csname r@d:cert8vanilla:prune_4x-baseline_resnet18:hi\endcsname{+0.4}
\expandafter\def\csname r@d:cert8vanilla:prune_4x-baseline_resnet18:lo\endcsname{$-$0.3}
\expandafter\def\csname r@d:cert8vanilla:prune_4x-dense_small_4x\endcsname{+0.6}
\expandafter\def\csname r@d:cert8vanilla:prune_4x-dense_small_4x:abs\endcsname{0.6}
\expandafter\def\csname r@d:cert8vanilla:prune_4x-dense_small_4x:hi\endcsname{+1.4}
\expandafter\def\csname r@d:cert8vanilla:prune_4x-dense_small_4x:lo\endcsname{$-$0.1}
\expandafter\def\csname r@d:cert8vanilla:prune_8x-baseline_resnet18\endcsname{$-$0.1}
\expandafter\def\csname r@d:cert8vanilla:prune_8x-baseline_resnet18:abs\endcsname{0.1}
\expandafter\def\csname r@d:cert8vanilla:prune_8x-baseline_resnet18:hi\endcsname{+0.9}
\expandafter\def\csname r@d:cert8vanilla:prune_8x-baseline_resnet18:lo\endcsname{$-$1.1}
\expandafter\def\csname r@d:cert8vanilla:prune_8x-dense_small_8x\endcsname{+0.8}
\expandafter\def\csname r@d:cert8vanilla:prune_8x-dense_small_8x:abs\endcsname{0.8}
\expandafter\def\csname r@d:cert8vanilla:prune_8x-dense_small_8x:hi\endcsname{+2.7}
\expandafter\def\csname r@d:cert8vanilla:prune_8x-dense_small_8x:lo\endcsname{$-$1.1}
\expandafter\def\csname r@d:cert8vanilla:quant_2x_fp16-baseline_resnet18\endcsname{+0.0}
\expandafter\def\csname r@d:cert8vanilla:quant_2x_fp16-baseline_resnet18:abs\endcsname{0.0}
\expandafter\def\csname r@d:cert8vanilla:quant_2x_fp16-baseline_resnet18:hi\endcsname{+0.0}
\expandafter\def\csname r@d:cert8vanilla:quant_2x_fp16-baseline_resnet18:lo\endcsname{+0.0}
\expandafter\def\csname r@d:cert8vanilla:quant_4x_int8-baseline_resnet18\endcsname{$-$0.1}
\expandafter\def\csname r@d:cert8vanilla:quant_4x_int8-baseline_resnet18:abs\endcsname{0.1}
\expandafter\def\csname r@d:cert8vanilla:quant_4x_int8-baseline_resnet18:hi\endcsname{+0.1}
\expandafter\def\csname r@d:cert8vanilla:quant_4x_int8-baseline_resnet18:lo\endcsname{$-$0.2}
\expandafter\def\csname r@d:cert8vanilla:quant_8x_int4-baseline_resnet18\endcsname{$-$0.3}
\expandafter\def\csname r@d:cert8vanilla:quant_8x_int4-baseline_resnet18:abs\endcsname{0.3}
\expandafter\def\csname r@d:cert8vanilla:quant_8x_int4-baseline_resnet18:hi\endcsname{+0.8}
\expandafter\def\csname r@d:cert8vanilla:quant_8x_int4-baseline_resnet18:lo\endcsname{$-$1.3}
\expandafter\def\csname r@d:clean:dense_small_2x-baseline_resnet18\endcsname{$-$0.0}
\expandafter\def\csname r@d:clean:dense_small_2x-baseline_resnet18:abs\endcsname{0.0}
\expandafter\def\csname r@d:clean:dense_small_2x-baseline_resnet18:hi\endcsname{+0.3}
\expandafter\def\csname r@d:clean:dense_small_2x-baseline_resnet18:lo\endcsname{$-$0.3}
\expandafter\def\csname r@d:clean:dense_small_4x-baseline_resnet18\endcsname{$-$0.6}
\expandafter\def\csname r@d:clean:dense_small_4x-baseline_resnet18:abs\endcsname{0.6}
\expandafter\def\csname r@d:clean:dense_small_4x-baseline_resnet18:hi\endcsname{$-$0.3}
\expandafter\def\csname r@d:clean:dense_small_4x-baseline_resnet18:lo\endcsname{$-$0.9}
\expandafter\def\csname r@d:clean:dense_small_8x-baseline_resnet18\endcsname{$-$1.2}
\expandafter\def\csname r@d:clean:dense_small_8x-baseline_resnet18:abs\endcsname{1.2}
\expandafter\def\csname r@d:clean:dense_small_8x-baseline_resnet18:hi\endcsname{$-$0.8}
\expandafter\def\csname r@d:clean:dense_small_8x-baseline_resnet18:lo\endcsname{$-$1.6}
\expandafter\def\csname r@d:clean:kd_2x-baseline_resnet18\endcsname{+0.1}
\expandafter\def\csname r@d:clean:kd_2x-baseline_resnet18:abs\endcsname{0.1}
\expandafter\def\csname r@d:clean:kd_2x-baseline_resnet18:hi\endcsname{+0.5}
\expandafter\def\csname r@d:clean:kd_2x-baseline_resnet18:lo\endcsname{$-$0.2}
\expandafter\def\csname r@d:clean:kd_2x-dense_small_2x\endcsname{+0.1}
\expandafter\def\csname r@d:clean:kd_2x-dense_small_2x:abs\endcsname{0.1}
\expandafter\def\csname r@d:clean:kd_2x-dense_small_2x:hi\endcsname{+0.8}
\expandafter\def\csname r@d:clean:kd_2x-dense_small_2x:lo\endcsname{$-$0.5}
\expandafter\def\csname r@d:clean:kd_4x-baseline_resnet18\endcsname{$-$0.3}
\expandafter\def\csname r@d:clean:kd_4x-baseline_resnet18:abs\endcsname{0.3}
\expandafter\def\csname r@d:clean:kd_4x-baseline_resnet18:hi\endcsname{+0.1}
\expandafter\def\csname r@d:clean:kd_4x-baseline_resnet18:lo\endcsname{$-$0.7}
\expandafter\def\csname r@d:clean:kd_4x-dense_small_4x\endcsname{+0.3}
\expandafter\def\csname r@d:clean:kd_4x-dense_small_4x:abs\endcsname{0.3}
\expandafter\def\csname r@d:clean:kd_4x-dense_small_4x:hi\endcsname{+0.8}
\expandafter\def\csname r@d:clean:kd_4x-dense_small_4x:lo\endcsname{$-$0.2}
\expandafter\def\csname r@d:clean:kd_8x-baseline_resnet18\endcsname{$-$0.8}
\expandafter\def\csname r@d:clean:kd_8x-baseline_resnet18:abs\endcsname{0.8}
\expandafter\def\csname r@d:clean:kd_8x-baseline_resnet18:hi\endcsname{$-$0.2}
\expandafter\def\csname r@d:clean:kd_8x-baseline_resnet18:lo\endcsname{$-$1.5}
\expandafter\def\csname r@d:clean:kd_8x-dense_small_8x\endcsname{+0.4}
\expandafter\def\csname r@d:clean:kd_8x-dense_small_8x:abs\endcsname{0.4}
\expandafter\def\csname r@d:clean:kd_8x-dense_small_8x:hi\endcsname{+0.6}
\expandafter\def\csname r@d:clean:kd_8x-dense_small_8x:lo\endcsname{+0.1}
\expandafter\def\csname r@d:clean:prune_2x-baseline_resnet18\endcsname{+0.1}
\expandafter\def\csname r@d:clean:prune_2x-baseline_resnet18:abs\endcsname{0.1}
\expandafter\def\csname r@d:clean:prune_2x-baseline_resnet18:hi\endcsname{+0.4}
\expandafter\def\csname r@d:clean:prune_2x-baseline_resnet18:lo\endcsname{$-$0.2}
\expandafter\def\csname r@d:clean:prune_2x-dense_small_2x\endcsname{+0.1}
\expandafter\def\csname r@d:clean:prune_2x-dense_small_2x:abs\endcsname{0.1}
\expandafter\def\csname r@d:clean:prune_2x-dense_small_2x:hi\endcsname{+0.5}
\expandafter\def\csname r@d:clean:prune_2x-dense_small_2x:lo\endcsname{$-$0.2}
\expandafter\def\csname r@d:clean:prune_4x-baseline_resnet18\endcsname{+0.2}
\expandafter\def\csname r@d:clean:prune_4x-baseline_resnet18:abs\endcsname{0.2}
\expandafter\def\csname r@d:clean:prune_4x-baseline_resnet18:hi\endcsname{+0.7}
\expandafter\def\csname r@d:clean:prune_4x-baseline_resnet18:lo\endcsname{$-$0.3}
\expandafter\def\csname r@d:clean:prune_4x-dense_small_4x\endcsname{+0.8}
\expandafter\def\csname r@d:clean:prune_4x-dense_small_4x:abs\endcsname{0.8}
\expandafter\def\csname r@d:clean:prune_4x-dense_small_4x:hi\endcsname{+1.5}
\expandafter\def\csname r@d:clean:prune_4x-dense_small_4x:lo\endcsname{+0.1}
\expandafter\def\csname r@d:clean:prune_8x-baseline_resnet18\endcsname{+0.2}
\expandafter\def\csname r@d:clean:prune_8x-baseline_resnet18:abs\endcsname{0.2}
\expandafter\def\csname r@d:clean:prune_8x-baseline_resnet18:hi\endcsname{+0.5}
\expandafter\def\csname r@d:clean:prune_8x-baseline_resnet18:lo\endcsname{$-$0.2}
\expandafter\def\csname r@d:clean:prune_8x-dense_small_8x\endcsname{+1.4}
\expandafter\def\csname r@d:clean:prune_8x-dense_small_8x:abs\endcsname{1.4}
\expandafter\def\csname r@d:clean:prune_8x-dense_small_8x:hi\endcsname{+1.9}
\expandafter\def\csname r@d:clean:prune_8x-dense_small_8x:lo\endcsname{+0.8}
\expandafter\def\csname r@d:clean:quant_2x_fp16-baseline_resnet18\endcsname{+0.0}
\expandafter\def\csname r@d:clean:quant_2x_fp16-baseline_resnet18:abs\endcsname{0.0}
\expandafter\def\csname r@d:clean:quant_2x_fp16-baseline_resnet18:hi\endcsname{+0.0}
\expandafter\def\csname r@d:clean:quant_2x_fp16-baseline_resnet18:lo\endcsname{$-$0.0}
\expandafter\def\csname r@d:clean:quant_4x_int8-baseline_resnet18\endcsname{+0.0}
\expandafter\def\csname r@d:clean:quant_4x_int8-baseline_resnet18:abs\endcsname{0.0}
\expandafter\def\csname r@d:clean:quant_4x_int8-baseline_resnet18:hi\endcsname{+0.2}
\expandafter\def\csname r@d:clean:quant_4x_int8-baseline_resnet18:lo\endcsname{$-$0.1}
\expandafter\def\csname r@d:clean:quant_8x_int4-baseline_resnet18\endcsname{$-$0.2}
\expandafter\def\csname r@d:clean:quant_8x_int4-baseline_resnet18:abs\endcsname{0.2}
\expandafter\def\csname r@d:clean:quant_8x_int4-baseline_resnet18:hi\endcsname{+0.0}
\expandafter\def\csname r@d:clean:quant_8x_int4-baseline_resnet18:lo\endcsname{$-$0.5}
\expandafter\def\csname r@d:def1maskworst5:dense_small_2x-baseline_resnet18\endcsname{$-$0.7}
\expandafter\def\csname r@d:def1maskworst5:dense_small_2x-baseline_resnet18:abs\endcsname{0.7}
\expandafter\def\csname r@d:def1maskworst5:dense_small_2x-baseline_resnet18:hi\endcsname{$-$0.3}
\expandafter\def\csname r@d:def1maskworst5:dense_small_2x-baseline_resnet18:lo\endcsname{$-$1.0}
\expandafter\def\csname r@d:def1maskworst5:dense_small_4x-baseline_resnet18\endcsname{$-$1.0}
\expandafter\def\csname r@d:def1maskworst5:dense_small_4x-baseline_resnet18:abs\endcsname{1.0}
\expandafter\def\csname r@d:def1maskworst5:dense_small_4x-baseline_resnet18:hi\endcsname{$-$0.0}
\expandafter\def\csname r@d:def1maskworst5:dense_small_4x-baseline_resnet18:lo\endcsname{$-$2.0}
\expandafter\def\csname r@d:def1maskworst5:dense_small_8x-baseline_resnet18\endcsname{$-$1.8}
\expandafter\def\csname r@d:def1maskworst5:dense_small_8x-baseline_resnet18:abs\endcsname{1.8}
\expandafter\def\csname r@d:def1maskworst5:dense_small_8x-baseline_resnet18:hi\endcsname{$-$1.0}
\expandafter\def\csname r@d:def1maskworst5:dense_small_8x-baseline_resnet18:lo\endcsname{$-$2.6}
\expandafter\def\csname r@d:def1maskworst5:kd_2x-baseline_resnet18\endcsname{+0.3}
\expandafter\def\csname r@d:def1maskworst5:kd_2x-baseline_resnet18:abs\endcsname{0.3}
\expandafter\def\csname r@d:def1maskworst5:kd_2x-baseline_resnet18:hi\endcsname{+0.6}
\expandafter\def\csname r@d:def1maskworst5:kd_2x-baseline_resnet18:lo\endcsname{$-$0.0}
\expandafter\def\csname r@d:def1maskworst5:kd_2x-dense_small_2x\endcsname{+0.9}
\expandafter\def\csname r@d:def1maskworst5:kd_2x-dense_small_2x:abs\endcsname{0.9}
\expandafter\def\csname r@d:def1maskworst5:kd_2x-dense_small_2x:hi\endcsname{+1.6}
\expandafter\def\csname r@d:def1maskworst5:kd_2x-dense_small_2x:lo\endcsname{+0.3}
\expandafter\def\csname r@d:def1maskworst5:kd_4x-baseline_resnet18\endcsname{$-$0.8}
\expandafter\def\csname r@d:def1maskworst5:kd_4x-baseline_resnet18:abs\endcsname{0.8}
\expandafter\def\csname r@d:def1maskworst5:kd_4x-baseline_resnet18:hi\endcsname{$-$0.2}
\expandafter\def\csname r@d:def1maskworst5:kd_4x-baseline_resnet18:lo\endcsname{$-$1.5}
\expandafter\def\csname r@d:def1maskworst5:kd_4x-dense_small_4x\endcsname{+0.2}
\expandafter\def\csname r@d:def1maskworst5:kd_4x-dense_small_4x:abs\endcsname{0.2}
\expandafter\def\csname r@d:def1maskworst5:kd_4x-dense_small_4x:hi\endcsname{+1.0}
\expandafter\def\csname r@d:def1maskworst5:kd_4x-dense_small_4x:lo\endcsname{$-$0.6}
\expandafter\def\csname r@d:def1maskworst5:kd_8x-baseline_resnet18\endcsname{$-$1.2}
\expandafter\def\csname r@d:def1maskworst5:kd_8x-baseline_resnet18:abs\endcsname{1.2}
\expandafter\def\csname r@d:def1maskworst5:kd_8x-baseline_resnet18:hi\endcsname{+0.3}
\expandafter\def\csname r@d:def1maskworst5:kd_8x-baseline_resnet18:lo\endcsname{$-$2.7}
\expandafter\def\csname r@d:def1maskworst5:kd_8x-dense_small_8x\endcsname{+0.5}
\expandafter\def\csname r@d:def1maskworst5:kd_8x-dense_small_8x:abs\endcsname{0.5}
\expandafter\def\csname r@d:def1maskworst5:kd_8x-dense_small_8x:hi\endcsname{+1.3}
\expandafter\def\csname r@d:def1maskworst5:kd_8x-dense_small_8x:lo\endcsname{$-$0.2}
\expandafter\def\csname r@d:def1maskworst5:prune_2x-baseline_resnet18\endcsname{+0.2}
\expandafter\def\csname r@d:def1maskworst5:prune_2x-baseline_resnet18:abs\endcsname{0.2}
\expandafter\def\csname r@d:def1maskworst5:prune_2x-baseline_resnet18:hi\endcsname{+1.4}
\expandafter\def\csname r@d:def1maskworst5:prune_2x-baseline_resnet18:lo\endcsname{$-$0.9}
\expandafter\def\csname r@d:def1maskworst5:prune_2x-dense_small_2x\endcsname{+0.9}
\expandafter\def\csname r@d:def1maskworst5:prune_2x-dense_small_2x:abs\endcsname{0.9}
\expandafter\def\csname r@d:def1maskworst5:prune_2x-dense_small_2x:hi\endcsname{+2.0}
\expandafter\def\csname r@d:def1maskworst5:prune_2x-dense_small_2x:lo\endcsname{$-$0.2}
\expandafter\def\csname r@d:def1maskworst5:prune_4x-baseline_resnet18\endcsname{+0.2}
\expandafter\def\csname r@d:def1maskworst5:prune_4x-baseline_resnet18:abs\endcsname{0.2}
\expandafter\def\csname r@d:def1maskworst5:prune_4x-baseline_resnet18:hi\endcsname{+1.4}
\expandafter\def\csname r@d:def1maskworst5:prune_4x-baseline_resnet18:lo\endcsname{$-$1.1}
\expandafter\def\csname r@d:def1maskworst5:prune_4x-dense_small_4x\endcsname{+1.2}
\expandafter\def\csname r@d:def1maskworst5:prune_4x-dense_small_4x:abs\endcsname{1.2}
\expandafter\def\csname r@d:def1maskworst5:prune_4x-dense_small_4x:hi\endcsname{+1.9}
\expandafter\def\csname r@d:def1maskworst5:prune_4x-dense_small_4x:lo\endcsname{+0.4}
\expandafter\def\csname r@d:def1maskworst5:prune_8x-baseline_resnet18\endcsname{$-$0.2}
\expandafter\def\csname r@d:def1maskworst5:prune_8x-baseline_resnet18:abs\endcsname{0.2}
\expandafter\def\csname r@d:def1maskworst5:prune_8x-baseline_resnet18:hi\endcsname{+0.8}
\expandafter\def\csname r@d:def1maskworst5:prune_8x-baseline_resnet18:lo\endcsname{$-$1.2}
\expandafter\def\csname r@d:def1maskworst5:prune_8x-dense_small_8x\endcsname{+1.6}
\expandafter\def\csname r@d:def1maskworst5:prune_8x-dense_small_8x:abs\endcsname{1.6}
\expandafter\def\csname r@d:def1maskworst5:prune_8x-dense_small_8x:hi\endcsname{+3.1}
\expandafter\def\csname r@d:def1maskworst5:prune_8x-dense_small_8x:lo\endcsname{+0.1}
\expandafter\def\csname r@d:def1maskworst5:quant_2x_fp16-baseline_resnet18\endcsname{+0.0}
\expandafter\def\csname r@d:def1maskworst5:quant_2x_fp16-baseline_resnet18:abs\endcsname{0.0}
\expandafter\def\csname r@d:def1maskworst5:quant_2x_fp16-baseline_resnet18:hi\endcsname{+0.0}
\expandafter\def\csname r@d:def1maskworst5:quant_2x_fp16-baseline_resnet18:lo\endcsname{+0.0}
\expandafter\def\csname r@d:def1maskworst5:quant_4x_int8-baseline_resnet18\endcsname{$-$0.0}
\expandafter\def\csname r@d:def1maskworst5:quant_4x_int8-baseline_resnet18:abs\endcsname{0.0}
\expandafter\def\csname r@d:def1maskworst5:quant_4x_int8-baseline_resnet18:hi\endcsname{+0.3}
\expandafter\def\csname r@d:def1maskworst5:quant_4x_int8-baseline_resnet18:lo\endcsname{$-$0.3}
\expandafter\def\csname r@d:def1maskworst5:quant_8x_int4-baseline_resnet18\endcsname{$-$0.2}
\expandafter\def\csname r@d:def1maskworst5:quant_8x_int4-baseline_resnet18:abs\endcsname{0.2}
\expandafter\def\csname r@d:def1maskworst5:quant_8x_int4-baseline_resnet18:hi\endcsname{+0.2}
\expandafter\def\csname r@d:def1maskworst5:quant_8x_int4-baseline_resnet18:lo\endcsname{$-$0.5}
\expandafter\def\csname r@d:def2mask5:dense_small_2x-baseline_resnet18\endcsname{$-$0.4}
\expandafter\def\csname r@d:def2mask5:dense_small_2x-baseline_resnet18:abs\endcsname{0.4}
\expandafter\def\csname r@d:def2mask5:dense_small_2x-baseline_resnet18:hi\endcsname{+0.1}
\expandafter\def\csname r@d:def2mask5:dense_small_2x-baseline_resnet18:lo\endcsname{$-$1.0}
\expandafter\def\csname r@d:def2mask5:dense_small_4x-baseline_resnet18\endcsname{$-$1.1}
\expandafter\def\csname r@d:def2mask5:dense_small_4x-baseline_resnet18:abs\endcsname{1.1}
\expandafter\def\csname r@d:def2mask5:dense_small_4x-baseline_resnet18:hi\endcsname{$-$0.5}
\expandafter\def\csname r@d:def2mask5:dense_small_4x-baseline_resnet18:lo\endcsname{$-$1.7}
\expandafter\def\csname r@d:def2mask5:dense_small_8x-baseline_resnet18\endcsname{$-$1.9}
\expandafter\def\csname r@d:def2mask5:dense_small_8x-baseline_resnet18:abs\endcsname{1.9}
\expandafter\def\csname r@d:def2mask5:dense_small_8x-baseline_resnet18:hi\endcsname{$-$1.6}
\expandafter\def\csname r@d:def2mask5:dense_small_8x-baseline_resnet18:lo\endcsname{$-$2.1}
\expandafter\def\csname r@d:def2mask5:kd_2x-baseline_resnet18\endcsname{+0.2}
\expandafter\def\csname r@d:def2mask5:kd_2x-baseline_resnet18:abs\endcsname{0.2}
\expandafter\def\csname r@d:def2mask5:kd_2x-baseline_resnet18:hi\endcsname{+0.8}
\expandafter\def\csname r@d:def2mask5:kd_2x-baseline_resnet18:lo\endcsname{$-$0.4}
\expandafter\def\csname r@d:def2mask5:kd_2x-dense_small_2x\endcsname{+0.6}
\expandafter\def\csname r@d:def2mask5:kd_2x-dense_small_2x:abs\endcsname{0.6}
\expandafter\def\csname r@d:def2mask5:kd_2x-dense_small_2x:hi\endcsname{+1.7}
\expandafter\def\csname r@d:def2mask5:kd_2x-dense_small_2x:lo\endcsname{$-$0.4}
\expandafter\def\csname r@d:def2mask5:kd_4x-baseline_resnet18\endcsname{$-$0.7}
\expandafter\def\csname r@d:def2mask5:kd_4x-baseline_resnet18:abs\endcsname{0.7}
\expandafter\def\csname r@d:def2mask5:kd_4x-baseline_resnet18:hi\endcsname{+0.3}
\expandafter\def\csname r@d:def2mask5:kd_4x-baseline_resnet18:lo\endcsname{$-$1.7}
\expandafter\def\csname r@d:def2mask5:kd_4x-dense_small_4x\endcsname{+0.4}
\expandafter\def\csname r@d:def2mask5:kd_4x-dense_small_4x:abs\endcsname{0.4}
\expandafter\def\csname r@d:def2mask5:kd_4x-dense_small_4x:hi\endcsname{+1.4}
\expandafter\def\csname r@d:def2mask5:kd_4x-dense_small_4x:lo\endcsname{$-$0.6}
\expandafter\def\csname r@d:def2mask5:kd_8x-baseline_resnet18\endcsname{$-$1.3}
\expandafter\def\csname r@d:def2mask5:kd_8x-baseline_resnet18:abs\endcsname{1.3}
\expandafter\def\csname r@d:def2mask5:kd_8x-baseline_resnet18:hi\endcsname{$-$0.8}
\expandafter\def\csname r@d:def2mask5:kd_8x-baseline_resnet18:lo\endcsname{$-$1.8}
\expandafter\def\csname r@d:def2mask5:kd_8x-dense_small_8x\endcsname{+0.6}
\expandafter\def\csname r@d:def2mask5:kd_8x-dense_small_8x:abs\endcsname{0.6}
\expandafter\def\csname r@d:def2mask5:kd_8x-dense_small_8x:hi\endcsname{+1.2}
\expandafter\def\csname r@d:def2mask5:kd_8x-dense_small_8x:lo\endcsname{$-$0.1}
\expandafter\def\csname r@d:def2mask5:prune_2x-baseline_resnet18\endcsname{$-$0.1}
\expandafter\def\csname r@d:def2mask5:prune_2x-baseline_resnet18:abs\endcsname{0.1}
\expandafter\def\csname r@d:def2mask5:prune_2x-baseline_resnet18:hi\endcsname{+0.3}
\expandafter\def\csname r@d:def2mask5:prune_2x-baseline_resnet18:lo\endcsname{$-$0.6}
\expandafter\def\csname r@d:def2mask5:prune_2x-dense_small_2x\endcsname{+0.3}
\expandafter\def\csname r@d:def2mask5:prune_2x-dense_small_2x:abs\endcsname{0.3}
\expandafter\def\csname r@d:def2mask5:prune_2x-dense_small_2x:hi\endcsname{+1.3}
\expandafter\def\csname r@d:def2mask5:prune_2x-dense_small_2x:lo\endcsname{$-$0.7}
\expandafter\def\csname r@d:def2mask5:prune_4x-baseline_resnet18\endcsname{$-$0.0}
\expandafter\def\csname r@d:def2mask5:prune_4x-baseline_resnet18:abs\endcsname{0.0}
\expandafter\def\csname r@d:def2mask5:prune_4x-baseline_resnet18:hi\endcsname{+0.7}
\expandafter\def\csname r@d:def2mask5:prune_4x-baseline_resnet18:lo\endcsname{$-$0.7}
\expandafter\def\csname r@d:def2mask5:prune_4x-dense_small_4x\endcsname{+1.1}
\expandafter\def\csname r@d:def2mask5:prune_4x-dense_small_4x:abs\endcsname{1.1}
\expandafter\def\csname r@d:def2mask5:prune_4x-dense_small_4x:hi\endcsname{+1.4}
\expandafter\def\csname r@d:def2mask5:prune_4x-dense_small_4x:lo\endcsname{+0.8}
\expandafter\def\csname r@d:def2mask5:prune_8x-baseline_resnet18\endcsname{$-$0.3}
\expandafter\def\csname r@d:def2mask5:prune_8x-baseline_resnet18:abs\endcsname{0.3}
\expandafter\def\csname r@d:def2mask5:prune_8x-baseline_resnet18:hi\endcsname{+0.2}
\expandafter\def\csname r@d:def2mask5:prune_8x-baseline_resnet18:lo\endcsname{$-$0.7}
\expandafter\def\csname r@d:def2mask5:prune_8x-dense_small_8x\endcsname{+1.6}
\expandafter\def\csname r@d:def2mask5:prune_8x-dense_small_8x:abs\endcsname{1.6}
\expandafter\def\csname r@d:def2mask5:prune_8x-dense_small_8x:hi\endcsname{+2.2}
\expandafter\def\csname r@d:def2mask5:prune_8x-dense_small_8x:lo\endcsname{+1.1}
\expandafter\def\csname r@d:def2mask5:quant_2x_fp16-baseline_resnet18\endcsname{+0.0}
\expandafter\def\csname r@d:def2mask5:quant_2x_fp16-baseline_resnet18:abs\endcsname{0.0}
\expandafter\def\csname r@d:def2mask5:quant_2x_fp16-baseline_resnet18:hi\endcsname{+0.0}
\expandafter\def\csname r@d:def2mask5:quant_2x_fp16-baseline_resnet18:lo\endcsname{$-$0.0}
\expandafter\def\csname r@d:def2mask5:quant_4x_int8-baseline_resnet18\endcsname{$-$0.0}
\expandafter\def\csname r@d:def2mask5:quant_4x_int8-baseline_resnet18:abs\endcsname{0.0}
\expandafter\def\csname r@d:def2mask5:quant_4x_int8-baseline_resnet18:hi\endcsname{+0.0}
\expandafter\def\csname r@d:def2mask5:quant_4x_int8-baseline_resnet18:lo\endcsname{$-$0.0}
\expandafter\def\csname r@d:def2mask5:quant_8x_int4-baseline_resnet18\endcsname{$-$0.2}
\expandafter\def\csname r@d:def2mask5:quant_8x_int4-baseline_resnet18:abs\endcsname{0.2}
\expandafter\def\csname r@d:def2mask5:quant_8x_int4-baseline_resnet18:hi\endcsname{+0.1}
\expandafter\def\csname r@d:def2mask5:quant_8x_int4-baseline_resnet18:lo\endcsname{$-$0.5}
\expandafter\def\csname r@d:def2mask8:dense_small_2x-baseline_resnet18\endcsname{$-$0.6}
\expandafter\def\csname r@d:def2mask8:dense_small_2x-baseline_resnet18:abs\endcsname{0.6}
\expandafter\def\csname r@d:def2mask8:dense_small_2x-baseline_resnet18:hi\endcsname{$-$0.3}
\expandafter\def\csname r@d:def2mask8:dense_small_2x-baseline_resnet18:lo\endcsname{$-$0.9}
\expandafter\def\csname r@d:def2mask8:dense_small_4x-baseline_resnet18\endcsname{$-$1.4}
\expandafter\def\csname r@d:def2mask8:dense_small_4x-baseline_resnet18:abs\endcsname{1.4}
\expandafter\def\csname r@d:def2mask8:dense_small_4x-baseline_resnet18:hi\endcsname{$-$0.7}
\expandafter\def\csname r@d:def2mask8:dense_small_4x-baseline_resnet18:lo\endcsname{$-$2.0}
\expandafter\def\csname r@d:def2mask8:dense_small_8x-baseline_resnet18\endcsname{$-$2.7}
\expandafter\def\csname r@d:def2mask8:dense_small_8x-baseline_resnet18:abs\endcsname{2.7}
\expandafter\def\csname r@d:def2mask8:dense_small_8x-baseline_resnet18:hi\endcsname{$-$1.8}
\expandafter\def\csname r@d:def2mask8:dense_small_8x-baseline_resnet18:lo\endcsname{$-$3.5}
\expandafter\def\csname r@d:def2mask8:kd_2x-baseline_resnet18\endcsname{$-$0.0}
\expandafter\def\csname r@d:def2mask8:kd_2x-baseline_resnet18:abs\endcsname{0.0}
\expandafter\def\csname r@d:def2mask8:kd_2x-baseline_resnet18:hi\endcsname{+0.6}
\expandafter\def\csname r@d:def2mask8:kd_2x-baseline_resnet18:lo\endcsname{$-$0.6}
\expandafter\def\csname r@d:def2mask8:kd_2x-dense_small_2x\endcsname{+0.6}
\expandafter\def\csname r@d:def2mask8:kd_2x-dense_small_2x:abs\endcsname{0.6}
\expandafter\def\csname r@d:def2mask8:kd_2x-dense_small_2x:hi\endcsname{+1.0}
\expandafter\def\csname r@d:def2mask8:kd_2x-dense_small_2x:lo\endcsname{+0.2}
\expandafter\def\csname r@d:def2mask8:kd_4x-baseline_resnet18\endcsname{$-$1.0}
\expandafter\def\csname r@d:def2mask8:kd_4x-baseline_resnet18:abs\endcsname{1.0}
\expandafter\def\csname r@d:def2mask8:kd_4x-baseline_resnet18:hi\endcsname{$-$0.1}
\expandafter\def\csname r@d:def2mask8:kd_4x-baseline_resnet18:lo\endcsname{$-$2.0}
\expandafter\def\csname r@d:def2mask8:kd_4x-dense_small_4x\endcsname{+0.3}
\expandafter\def\csname r@d:def2mask8:kd_4x-dense_small_4x:abs\endcsname{0.3}
\expandafter\def\csname r@d:def2mask8:kd_4x-dense_small_4x:hi\endcsname{+1.0}
\expandafter\def\csname r@d:def2mask8:kd_4x-dense_small_4x:lo\endcsname{$-$0.3}
\expandafter\def\csname r@d:def2mask8:kd_8x-baseline_resnet18\endcsname{$-$1.7}
\expandafter\def\csname r@d:def2mask8:kd_8x-baseline_resnet18:abs\endcsname{1.7}
\expandafter\def\csname r@d:def2mask8:kd_8x-baseline_resnet18:hi\endcsname{$-$1.6}
\expandafter\def\csname r@d:def2mask8:kd_8x-baseline_resnet18:lo\endcsname{$-$1.9}
\expandafter\def\csname r@d:def2mask8:kd_8x-dense_small_8x\endcsname{+0.9}
\expandafter\def\csname r@d:def2mask8:kd_8x-dense_small_8x:abs\endcsname{0.9}
\expandafter\def\csname r@d:def2mask8:kd_8x-dense_small_8x:hi\endcsname{+1.8}
\expandafter\def\csname r@d:def2mask8:kd_8x-dense_small_8x:lo\endcsname{+0.1}
\expandafter\def\csname r@d:def2mask8:prune_2x-baseline_resnet18\endcsname{$-$0.1}
\expandafter\def\csname r@d:def2mask8:prune_2x-baseline_resnet18:abs\endcsname{0.1}
\expandafter\def\csname r@d:def2mask8:prune_2x-baseline_resnet18:hi\endcsname{+0.7}
\expandafter\def\csname r@d:def2mask8:prune_2x-baseline_resnet18:lo\endcsname{$-$0.9}
\expandafter\def\csname r@d:def2mask8:prune_2x-dense_small_2x\endcsname{+0.5}
\expandafter\def\csname r@d:def2mask8:prune_2x-dense_small_2x:abs\endcsname{0.5}
\expandafter\def\csname r@d:def2mask8:prune_2x-dense_small_2x:hi\endcsname{+1.1}
\expandafter\def\csname r@d:def2mask8:prune_2x-dense_small_2x:lo\endcsname{$-$0.1}
\expandafter\def\csname r@d:def2mask8:prune_4x-baseline_resnet18\endcsname{$-$0.0}
\expandafter\def\csname r@d:def2mask8:prune_4x-baseline_resnet18:abs\endcsname{0.0}
\expandafter\def\csname r@d:def2mask8:prune_4x-baseline_resnet18:hi\endcsname{+0.7}
\expandafter\def\csname r@d:def2mask8:prune_4x-baseline_resnet18:lo\endcsname{$-$0.7}
\expandafter\def\csname r@d:def2mask8:prune_4x-dense_small_4x\endcsname{+1.4}
\expandafter\def\csname r@d:def2mask8:prune_4x-dense_small_4x:abs\endcsname{1.4}
\expandafter\def\csname r@d:def2mask8:prune_4x-dense_small_4x:hi\endcsname{+1.6}
\expandafter\def\csname r@d:def2mask8:prune_4x-dense_small_4x:lo\endcsname{+1.1}
\expandafter\def\csname r@d:def2mask8:prune_8x-baseline_resnet18\endcsname{$-$0.3}
\expandafter\def\csname r@d:def2mask8:prune_8x-baseline_resnet18:abs\endcsname{0.3}
\expandafter\def\csname r@d:def2mask8:prune_8x-baseline_resnet18:hi\endcsname{+0.3}
\expandafter\def\csname r@d:def2mask8:prune_8x-baseline_resnet18:lo\endcsname{$-$1.0}
\expandafter\def\csname r@d:def2mask8:prune_8x-dense_small_8x\endcsname{+2.3}
\expandafter\def\csname r@d:def2mask8:prune_8x-dense_small_8x:abs\endcsname{2.3}
\expandafter\def\csname r@d:def2mask8:prune_8x-dense_small_8x:hi\endcsname{+2.8}
\expandafter\def\csname r@d:def2mask8:prune_8x-dense_small_8x:lo\endcsname{+1.9}
\expandafter\def\csname r@d:def2mask8:quant_2x_fp16-baseline_resnet18\endcsname{$-$0.0}
\expandafter\def\csname r@d:def2mask8:quant_2x_fp16-baseline_resnet18:abs\endcsname{0.0}
\expandafter\def\csname r@d:def2mask8:quant_2x_fp16-baseline_resnet18:hi\endcsname{+0.0}
\expandafter\def\csname r@d:def2mask8:quant_2x_fp16-baseline_resnet18:lo\endcsname{$-$0.0}
\expandafter\def\csname r@d:def2mask8:quant_4x_int8-baseline_resnet18\endcsname{$-$0.0}
\expandafter\def\csname r@d:def2mask8:quant_4x_int8-baseline_resnet18:abs\endcsname{0.0}
\expandafter\def\csname r@d:def2mask8:quant_4x_int8-baseline_resnet18:hi\endcsname{+0.0}
\expandafter\def\csname r@d:def2mask8:quant_4x_int8-baseline_resnet18:lo\endcsname{$-$0.0}
\expandafter\def\csname r@d:def2mask8:quant_8x_int4-baseline_resnet18\endcsname{$-$0.2}
\expandafter\def\csname r@d:def2mask8:quant_8x_int4-baseline_resnet18:abs\endcsname{0.2}
\expandafter\def\csname r@d:def2mask8:quant_8x_int4-baseline_resnet18:hi\endcsname{+0.3}
\expandafter\def\csname r@d:def2mask8:quant_8x_int4-baseline_resnet18:lo\endcsname{$-$0.8}
\expandafter\def\csname r@d:defclean5pc:dense_small_2x-baseline_resnet18\endcsname{$-$0.5}
\expandafter\def\csname r@d:defclean5pc:dense_small_2x-baseline_resnet18:abs\endcsname{0.5}
\expandafter\def\csname r@d:defclean5pc:dense_small_2x-baseline_resnet18:hi\endcsname{+0.5}
\expandafter\def\csname r@d:defclean5pc:dense_small_2x-baseline_resnet18:lo\endcsname{$-$1.5}
\expandafter\def\csname r@d:defclean5pc:dense_small_4x-baseline_resnet18\endcsname{$-$0.8}
\expandafter\def\csname r@d:defclean5pc:dense_small_4x-baseline_resnet18:abs\endcsname{0.8}
\expandafter\def\csname r@d:defclean5pc:dense_small_4x-baseline_resnet18:hi\endcsname{+0.5}
\expandafter\def\csname r@d:defclean5pc:dense_small_4x-baseline_resnet18:lo\endcsname{$-$2.0}
\expandafter\def\csname r@d:defclean5pc:dense_small_8x-baseline_resnet18\endcsname{$-$1.4}
\expandafter\def\csname r@d:defclean5pc:dense_small_8x-baseline_resnet18:abs\endcsname{1.4}
\expandafter\def\csname r@d:defclean5pc:dense_small_8x-baseline_resnet18:hi\endcsname{+0.5}
\expandafter\def\csname r@d:defclean5pc:dense_small_8x-baseline_resnet18:lo\endcsname{$-$3.3}
\expandafter\def\csname r@d:defclean5pc:kd_2x-baseline_resnet18\endcsname{+0.2}
\expandafter\def\csname r@d:defclean5pc:kd_2x-baseline_resnet18:abs\endcsname{0.2}
\expandafter\def\csname r@d:defclean5pc:kd_2x-baseline_resnet18:hi\endcsname{+0.5}
\expandafter\def\csname r@d:defclean5pc:kd_2x-baseline_resnet18:lo\endcsname{$-$0.2}
\expandafter\def\csname r@d:defclean5pc:kd_2x-dense_small_2x\endcsname{+0.7}
\expandafter\def\csname r@d:defclean5pc:kd_2x-dense_small_2x:abs\endcsname{0.7}
\expandafter\def\csname r@d:defclean5pc:kd_2x-dense_small_2x:hi\endcsname{+2.0}
\expandafter\def\csname r@d:defclean5pc:kd_2x-dense_small_2x:lo\endcsname{$-$0.6}
\expandafter\def\csname r@d:defclean5pc:kd_4x-baseline_resnet18\endcsname{$-$0.8}
\expandafter\def\csname r@d:defclean5pc:kd_4x-baseline_resnet18:abs\endcsname{0.8}
\expandafter\def\csname r@d:defclean5pc:kd_4x-baseline_resnet18:hi\endcsname{$-$0.6}
\expandafter\def\csname r@d:defclean5pc:kd_4x-baseline_resnet18:lo\endcsname{$-$1.0}
\expandafter\def\csname r@d:defclean5pc:kd_4x-dense_small_4x\endcsname{$-$0.0}
\expandafter\def\csname r@d:defclean5pc:kd_4x-dense_small_4x:abs\endcsname{0.0}
\expandafter\def\csname r@d:defclean5pc:kd_4x-dense_small_4x:hi\endcsname{+1.1}
\expandafter\def\csname r@d:defclean5pc:kd_4x-dense_small_4x:lo\endcsname{$-$1.2}
\expandafter\def\csname r@d:defclean5pc:kd_8x-baseline_resnet18\endcsname{$-$1.1}
\expandafter\def\csname r@d:defclean5pc:kd_8x-baseline_resnet18:abs\endcsname{1.1}
\expandafter\def\csname r@d:defclean5pc:kd_8x-baseline_resnet18:hi\endcsname{+0.1}
\expandafter\def\csname r@d:defclean5pc:kd_8x-baseline_resnet18:lo\endcsname{$-$2.2}
\expandafter\def\csname r@d:defclean5pc:kd_8x-dense_small_8x\endcsname{+0.3}
\expandafter\def\csname r@d:defclean5pc:kd_8x-dense_small_8x:abs\endcsname{0.3}
\expandafter\def\csname r@d:defclean5pc:kd_8x-dense_small_8x:hi\endcsname{+2.1}
\expandafter\def\csname r@d:defclean5pc:kd_8x-dense_small_8x:lo\endcsname{$-$1.5}
\expandafter\def\csname r@d:defclean5pc:prune_2x-baseline_resnet18\endcsname{$-$0.3}
\expandafter\def\csname r@d:defclean5pc:prune_2x-baseline_resnet18:abs\endcsname{0.3}
\expandafter\def\csname r@d:defclean5pc:prune_2x-baseline_resnet18:hi\endcsname{+0.5}
\expandafter\def\csname r@d:defclean5pc:prune_2x-baseline_resnet18:lo\endcsname{$-$1.0}
\expandafter\def\csname r@d:defclean5pc:prune_2x-dense_small_2x\endcsname{+0.3}
\expandafter\def\csname r@d:defclean5pc:prune_2x-dense_small_2x:abs\endcsname{0.3}
\expandafter\def\csname r@d:defclean5pc:prune_2x-dense_small_2x:hi\endcsname{+1.8}
\expandafter\def\csname r@d:defclean5pc:prune_2x-dense_small_2x:lo\endcsname{$-$1.2}
\expandafter\def\csname r@d:defclean5pc:prune_4x-baseline_resnet18\endcsname{$-$0.1}
\expandafter\def\csname r@d:defclean5pc:prune_4x-baseline_resnet18:abs\endcsname{0.1}
\expandafter\def\csname r@d:defclean5pc:prune_4x-baseline_resnet18:hi\endcsname{+0.8}
\expandafter\def\csname r@d:defclean5pc:prune_4x-baseline_resnet18:lo\endcsname{$-$0.9}
\expandafter\def\csname r@d:defclean5pc:prune_4x-dense_small_4x\endcsname{+0.7}
\expandafter\def\csname r@d:defclean5pc:prune_4x-dense_small_4x:abs\endcsname{0.7}
\expandafter\def\csname r@d:defclean5pc:prune_4x-dense_small_4x:hi\endcsname{+1.1}
\expandafter\def\csname r@d:defclean5pc:prune_4x-dense_small_4x:lo\endcsname{+0.3}
\expandafter\def\csname r@d:defclean5pc:prune_8x-baseline_resnet18\endcsname{$-$0.2}
\expandafter\def\csname r@d:defclean5pc:prune_8x-baseline_resnet18:abs\endcsname{0.2}
\expandafter\def\csname r@d:defclean5pc:prune_8x-baseline_resnet18:hi\endcsname{+0.1}
\expandafter\def\csname r@d:defclean5pc:prune_8x-baseline_resnet18:lo\endcsname{$-$0.5}
\expandafter\def\csname r@d:defclean5pc:prune_8x-dense_small_8x\endcsname{+1.1}
\expandafter\def\csname r@d:defclean5pc:prune_8x-dense_small_8x:abs\endcsname{1.1}
\expandafter\def\csname r@d:defclean5pc:prune_8x-dense_small_8x:hi\endcsname{+3.0}
\expandafter\def\csname r@d:defclean5pc:prune_8x-dense_small_8x:lo\endcsname{$-$0.7}
\expandafter\def\csname r@d:defclean5pc:quant_2x_fp16-baseline_resnet18\endcsname{+0.0}
\expandafter\def\csname r@d:defclean5pc:quant_2x_fp16-baseline_resnet18:abs\endcsname{0.0}
\expandafter\def\csname r@d:defclean5pc:quant_2x_fp16-baseline_resnet18:hi\endcsname{+0.0}
\expandafter\def\csname r@d:defclean5pc:quant_2x_fp16-baseline_resnet18:lo\endcsname{+0.0}
\expandafter\def\csname r@d:defclean5pc:quant_4x_int8-baseline_resnet18\endcsname{+0.1}
\expandafter\def\csname r@d:defclean5pc:quant_4x_int8-baseline_resnet18:abs\endcsname{0.1}
\expandafter\def\csname r@d:defclean5pc:quant_4x_int8-baseline_resnet18:hi\endcsname{+0.5}
\expandafter\def\csname r@d:defclean5pc:quant_4x_int8-baseline_resnet18:lo\endcsname{$-$0.2}
\expandafter\def\csname r@d:defclean5pc:quant_8x_int4-baseline_resnet18\endcsname{$-$0.1}
\expandafter\def\csname r@d:defclean5pc:quant_8x_int4-baseline_resnet18:abs\endcsname{0.1}
\expandafter\def\csname r@d:defclean5pc:quant_8x_int4-baseline_resnet18:hi\endcsname{+0.2}
\expandafter\def\csname r@d:defclean5pc:quant_8x_int4-baseline_resnet18:lo\endcsname{$-$0.4}
\expandafter\def\csname r@d:defclean:dense_small_2x-baseline_resnet18\endcsname{$-$0.4}
\expandafter\def\csname r@d:defclean:dense_small_2x-baseline_resnet18:abs\endcsname{0.4}
\expandafter\def\csname r@d:defclean:dense_small_2x-baseline_resnet18:hi\endcsname{+0.1}
\expandafter\def\csname r@d:defclean:dense_small_2x-baseline_resnet18:lo\endcsname{$-$0.8}
\expandafter\def\csname r@d:defclean:dense_small_4x-baseline_resnet18\endcsname{$-$1.0}
\expandafter\def\csname r@d:defclean:dense_small_4x-baseline_resnet18:abs\endcsname{1.0}
\expandafter\def\csname r@d:defclean:dense_small_4x-baseline_resnet18:hi\endcsname{$-$0.2}
\expandafter\def\csname r@d:defclean:dense_small_4x-baseline_resnet18:lo\endcsname{$-$1.8}
\expandafter\def\csname r@d:defclean:dense_small_8x-baseline_resnet18\endcsname{$-$1.6}
\expandafter\def\csname r@d:defclean:dense_small_8x-baseline_resnet18:abs\endcsname{1.6}
\expandafter\def\csname r@d:defclean:dense_small_8x-baseline_resnet18:hi\endcsname{$-$1.1}
\expandafter\def\csname r@d:defclean:dense_small_8x-baseline_resnet18:lo\endcsname{$-$2.1}
\expandafter\def\csname r@d:defclean:kd_2x-baseline_resnet18\endcsname{+0.1}
\expandafter\def\csname r@d:defclean:kd_2x-baseline_resnet18:abs\endcsname{0.1}
\expandafter\def\csname r@d:defclean:kd_2x-baseline_resnet18:hi\endcsname{+0.2}
\expandafter\def\csname r@d:defclean:kd_2x-baseline_resnet18:lo\endcsname{$-$0.1}
\expandafter\def\csname r@d:defclean:kd_2x-dense_small_2x\endcsname{+0.4}
\expandafter\def\csname r@d:defclean:kd_2x-dense_small_2x:abs\endcsname{0.4}
\expandafter\def\csname r@d:defclean:kd_2x-dense_small_2x:hi\endcsname{+0.9}
\expandafter\def\csname r@d:defclean:kd_2x-dense_small_2x:lo\endcsname{$-$0.0}
\expandafter\def\csname r@d:defclean:kd_4x-baseline_resnet18\endcsname{$-$0.4}
\expandafter\def\csname r@d:defclean:kd_4x-baseline_resnet18:abs\endcsname{0.4}
\expandafter\def\csname r@d:defclean:kd_4x-baseline_resnet18:hi\endcsname{$-$0.2}
\expandafter\def\csname r@d:defclean:kd_4x-baseline_resnet18:lo\endcsname{$-$0.6}
\expandafter\def\csname r@d:defclean:kd_4x-dense_small_4x\endcsname{+0.6}
\expandafter\def\csname r@d:defclean:kd_4x-dense_small_4x:abs\endcsname{0.6}
\expandafter\def\csname r@d:defclean:kd_4x-dense_small_4x:hi\endcsname{+1.4}
\expandafter\def\csname r@d:defclean:kd_4x-dense_small_4x:lo\endcsname{$-$0.3}
\expandafter\def\csname r@d:defclean:kd_8x-baseline_resnet18\endcsname{$-$1.2}
\expandafter\def\csname r@d:defclean:kd_8x-baseline_resnet18:abs\endcsname{1.2}
\expandafter\def\csname r@d:defclean:kd_8x-baseline_resnet18:hi\endcsname{$-$1.0}
\expandafter\def\csname r@d:defclean:kd_8x-baseline_resnet18:lo\endcsname{$-$1.3}
\expandafter\def\csname r@d:defclean:kd_8x-dense_small_8x\endcsname{+0.4}
\expandafter\def\csname r@d:defclean:kd_8x-dense_small_8x:abs\endcsname{0.4}
\expandafter\def\csname r@d:defclean:kd_8x-dense_small_8x:hi\endcsname{+0.8}
\expandafter\def\csname r@d:defclean:kd_8x-dense_small_8x:lo\endcsname{+0.0}
\expandafter\def\csname r@d:defclean:prune_2x-baseline_resnet18\endcsname{$-$0.1}
\expandafter\def\csname r@d:defclean:prune_2x-baseline_resnet18:abs\endcsname{0.1}
\expandafter\def\csname r@d:defclean:prune_2x-baseline_resnet18:hi\endcsname{+0.2}
\expandafter\def\csname r@d:defclean:prune_2x-baseline_resnet18:lo\endcsname{$-$0.5}
\expandafter\def\csname r@d:defclean:prune_2x-dense_small_2x\endcsname{+0.2}
\expandafter\def\csname r@d:defclean:prune_2x-dense_small_2x:abs\endcsname{0.2}
\expandafter\def\csname r@d:defclean:prune_2x-dense_small_2x:hi\endcsname{+0.9}
\expandafter\def\csname r@d:defclean:prune_2x-dense_small_2x:lo\endcsname{$-$0.5}
\expandafter\def\csname r@d:defclean:prune_4x-baseline_resnet18\endcsname{$-$0.0}
\expandafter\def\csname r@d:defclean:prune_4x-baseline_resnet18:abs\endcsname{0.0}
\expandafter\def\csname r@d:defclean:prune_4x-baseline_resnet18:hi\endcsname{+0.1}
\expandafter\def\csname r@d:defclean:prune_4x-baseline_resnet18:lo\endcsname{$-$0.1}
\expandafter\def\csname r@d:defclean:prune_4x-dense_small_4x\endcsname{+1.0}
\expandafter\def\csname r@d:defclean:prune_4x-dense_small_4x:abs\endcsname{1.0}
\expandafter\def\csname r@d:defclean:prune_4x-dense_small_4x:hi\endcsname{+1.8}
\expandafter\def\csname r@d:defclean:prune_4x-dense_small_4x:lo\endcsname{+0.2}
\expandafter\def\csname r@d:defclean:prune_8x-baseline_resnet18\endcsname{$-$0.2}
\expandafter\def\csname r@d:defclean:prune_8x-baseline_resnet18:abs\endcsname{0.2}
\expandafter\def\csname r@d:defclean:prune_8x-baseline_resnet18:hi\endcsname{+0.1}
\expandafter\def\csname r@d:defclean:prune_8x-baseline_resnet18:lo\endcsname{$-$0.5}
\expandafter\def\csname r@d:defclean:prune_8x-dense_small_8x\endcsname{+1.4}
\expandafter\def\csname r@d:defclean:prune_8x-dense_small_8x:abs\endcsname{1.4}
\expandafter\def\csname r@d:defclean:prune_8x-dense_small_8x:hi\endcsname{+2.0}
\expandafter\def\csname r@d:defclean:prune_8x-dense_small_8x:lo\endcsname{+0.8}
\expandafter\def\csname r@d:defclean:quant_2x_fp16-baseline_resnet18\endcsname{+0.0}
\expandafter\def\csname r@d:defclean:quant_2x_fp16-baseline_resnet18:abs\endcsname{0.0}
\expandafter\def\csname r@d:defclean:quant_2x_fp16-baseline_resnet18:hi\endcsname{+0.0}
\expandafter\def\csname r@d:defclean:quant_2x_fp16-baseline_resnet18:lo\endcsname{$-$0.0}
\expandafter\def\csname r@d:defclean:quant_4x_int8-baseline_resnet18\endcsname{$-$0.0}
\expandafter\def\csname r@d:defclean:quant_4x_int8-baseline_resnet18:abs\endcsname{0.0}
\expandafter\def\csname r@d:defclean:quant_4x_int8-baseline_resnet18:hi\endcsname{+0.1}
\expandafter\def\csname r@d:defclean:quant_4x_int8-baseline_resnet18:lo\endcsname{$-$0.1}
\expandafter\def\csname r@d:defclean:quant_8x_int4-baseline_resnet18\endcsname{$-$0.3}
\expandafter\def\csname r@d:defclean:quant_8x_int4-baseline_resnet18:abs\endcsname{0.3}
\expandafter\def\csname r@d:defclean:quant_8x_int4-baseline_resnet18:hi\endcsname{+0.1}
\expandafter\def\csname r@d:defclean:quant_8x_int4-baseline_resnet18:lo\endcsname{$-$0.6}
\expandafter\def\csname r@d:l5robust:dense_small_2x-baseline_resnet18\endcsname{$-$1.5}
\expandafter\def\csname r@d:l5robust:dense_small_2x-baseline_resnet18:abs\endcsname{1.5}
\expandafter\def\csname r@d:l5robust:dense_small_2x-baseline_resnet18:hi\endcsname{+0.2}
\expandafter\def\csname r@d:l5robust:dense_small_2x-baseline_resnet18:lo\endcsname{$-$3.3}
\expandafter\def\csname r@d:l5robust:dense_small_4x-baseline_resnet18\endcsname{$-$2.9}
\expandafter\def\csname r@d:l5robust:dense_small_4x-baseline_resnet18:abs\endcsname{2.9}
\expandafter\def\csname r@d:l5robust:dense_small_4x-baseline_resnet18:hi\endcsname{+0.2}
\expandafter\def\csname r@d:l5robust:dense_small_4x-baseline_resnet18:lo\endcsname{$-$6.1}
\expandafter\def\csname r@d:l5robust:dense_small_8x-baseline_resnet18\endcsname{$-$3.6}
\expandafter\def\csname r@d:l5robust:dense_small_8x-baseline_resnet18:abs\endcsname{3.6}
\expandafter\def\csname r@d:l5robust:dense_small_8x-baseline_resnet18:hi\endcsname{$-$2.7}
\expandafter\def\csname r@d:l5robust:dense_small_8x-baseline_resnet18:lo\endcsname{$-$4.5}
\expandafter\def\csname r@d:l5robust:kd_2x-baseline_resnet18\endcsname{+2.1}
\expandafter\def\csname r@d:l5robust:kd_2x-baseline_resnet18:abs\endcsname{2.1}
\expandafter\def\csname r@d:l5robust:kd_2x-baseline_resnet18:hi\endcsname{+3.2}
\expandafter\def\csname r@d:l5robust:kd_2x-baseline_resnet18:lo\endcsname{+1.0}
\expandafter\def\csname r@d:l5robust:kd_2x-dense_small_2x\endcsname{+3.6}
\expandafter\def\csname r@d:l5robust:kd_2x-dense_small_2x:abs\endcsname{3.6}
\expandafter\def\csname r@d:l5robust:kd_2x-dense_small_2x:hi\endcsname{+5.2}
\expandafter\def\csname r@d:l5robust:kd_2x-dense_small_2x:lo\endcsname{+2.1}
\expandafter\def\csname r@d:l5robust:kd_4x-baseline_resnet18\endcsname{$-$0.6}
\expandafter\def\csname r@d:l5robust:kd_4x-baseline_resnet18:abs\endcsname{0.6}
\expandafter\def\csname r@d:l5robust:kd_4x-baseline_resnet18:hi\endcsname{+5.2}
\expandafter\def\csname r@d:l5robust:kd_4x-baseline_resnet18:lo\endcsname{$-$6.3}
\expandafter\def\csname r@d:l5robust:kd_4x-dense_small_4x\endcsname{+2.4}
\expandafter\def\csname r@d:l5robust:kd_4x-dense_small_4x:abs\endcsname{2.4}
\expandafter\def\csname r@d:l5robust:kd_4x-dense_small_4x:hi\endcsname{+6.2}
\expandafter\def\csname r@d:l5robust:kd_4x-dense_small_4x:lo\endcsname{$-$1.5}
\expandafter\def\csname r@d:l5robust:kd_8x-baseline_resnet18\endcsname{$-$2.5}
\expandafter\def\csname r@d:l5robust:kd_8x-baseline_resnet18:abs\endcsname{2.5}
\expandafter\def\csname r@d:l5robust:kd_8x-baseline_resnet18:hi\endcsname{$-$1.0}
\expandafter\def\csname r@d:l5robust:kd_8x-baseline_resnet18:lo\endcsname{$-$4.0}
\expandafter\def\csname r@d:l5robust:kd_8x-dense_small_8x\endcsname{+1.1}
\expandafter\def\csname r@d:l5robust:kd_8x-dense_small_8x:abs\endcsname{1.1}
\expandafter\def\csname r@d:l5robust:kd_8x-dense_small_8x:hi\endcsname{+2.8}
\expandafter\def\csname r@d:l5robust:kd_8x-dense_small_8x:lo\endcsname{$-$0.6}
\expandafter\def\csname r@d:l5robust:prune_2x-baseline_resnet18\endcsname{+1.3}
\expandafter\def\csname r@d:l5robust:prune_2x-baseline_resnet18:abs\endcsname{1.3}
\expandafter\def\csname r@d:l5robust:prune_2x-baseline_resnet18:hi\endcsname{+3.1}
\expandafter\def\csname r@d:l5robust:prune_2x-baseline_resnet18:lo\endcsname{$-$0.6}
\expandafter\def\csname r@d:l5robust:prune_2x-dense_small_2x\endcsname{+2.8}
\expandafter\def\csname r@d:l5robust:prune_2x-dense_small_2x:abs\endcsname{2.8}
\expandafter\def\csname r@d:l5robust:prune_2x-dense_small_2x:hi\endcsname{+4.4}
\expandafter\def\csname r@d:l5robust:prune_2x-dense_small_2x:lo\endcsname{+1.2}
\expandafter\def\csname r@d:l5robust:prune_4x-baseline_resnet18\endcsname{+0.1}
\expandafter\def\csname r@d:l5robust:prune_4x-baseline_resnet18:abs\endcsname{0.1}
\expandafter\def\csname r@d:l5robust:prune_4x-baseline_resnet18:hi\endcsname{+0.8}
\expandafter\def\csname r@d:l5robust:prune_4x-baseline_resnet18:lo\endcsname{$-$0.6}
\expandafter\def\csname r@d:l5robust:prune_4x-dense_small_4x\endcsname{+3.0}
\expandafter\def\csname r@d:l5robust:prune_4x-dense_small_4x:abs\endcsname{3.0}
\expandafter\def\csname r@d:l5robust:prune_4x-dense_small_4x:hi\endcsname{+6.9}
\expandafter\def\csname r@d:l5robust:prune_4x-dense_small_4x:lo\endcsname{$-$0.8}
\expandafter\def\csname r@d:l5robust:prune_8x-baseline_resnet18\endcsname{+0.5}
\expandafter\def\csname r@d:l5robust:prune_8x-baseline_resnet18:abs\endcsname{0.5}
\expandafter\def\csname r@d:l5robust:prune_8x-baseline_resnet18:hi\endcsname{+3.9}
\expandafter\def\csname r@d:l5robust:prune_8x-baseline_resnet18:lo\endcsname{$-$3.0}
\expandafter\def\csname r@d:l5robust:prune_8x-dense_small_8x\endcsname{+4.1}
\expandafter\def\csname r@d:l5robust:prune_8x-dense_small_8x:abs\endcsname{4.1}
\expandafter\def\csname r@d:l5robust:prune_8x-dense_small_8x:hi\endcsname{+6.8}
\expandafter\def\csname r@d:l5robust:prune_8x-dense_small_8x:lo\endcsname{+1.3}
\expandafter\def\csname r@d:l5robust:quant_2x_fp16-baseline_resnet18\endcsname{$-$0.3}
\expandafter\def\csname r@d:l5robust:quant_2x_fp16-baseline_resnet18:abs\endcsname{0.3}
\expandafter\def\csname r@d:l5robust:quant_2x_fp16-baseline_resnet18:hi\endcsname{+1.6}
\expandafter\def\csname r@d:l5robust:quant_2x_fp16-baseline_resnet18:lo\endcsname{$-$2.2}
\expandafter\def\csname r@d:l5robust:quant_4x_int8-baseline_resnet18\endcsname{+1.9}
\expandafter\def\csname r@d:l5robust:quant_4x_int8-baseline_resnet18:abs\endcsname{1.9}
\expandafter\def\csname r@d:l5robust:quant_4x_int8-baseline_resnet18:hi\endcsname{+4.6}
\expandafter\def\csname r@d:l5robust:quant_4x_int8-baseline_resnet18:lo\endcsname{$-$0.7}
\expandafter\def\csname r@d:l5robust:quant_8x_int4-baseline_resnet18\endcsname{+0.3}
\expandafter\def\csname r@d:l5robust:quant_8x_int4-baseline_resnet18:abs\endcsname{0.3}
\expandafter\def\csname r@d:l5robust:quant_8x_int4-baseline_resnet18:hi\endcsname{+1.2}
\expandafter\def\csname r@d:l5robust:quant_8x_int4-baseline_resnet18:lo\endcsname{$-$0.5}
\expandafter\def\csname r@d:l5tgthit:dense_small_2x-baseline_resnet18\endcsname{+0.8}
\expandafter\def\csname r@d:l5tgthit:dense_small_2x-baseline_resnet18:abs\endcsname{0.8}
\expandafter\def\csname r@d:l5tgthit:dense_small_2x-baseline_resnet18:hi\endcsname{+8.8}
\expandafter\def\csname r@d:l5tgthit:dense_small_2x-baseline_resnet18:lo\endcsname{$-$7.3}
\expandafter\def\csname r@d:l5tgthit:dense_small_4x-baseline_resnet18\endcsname{+6.1}
\expandafter\def\csname r@d:l5tgthit:dense_small_4x-baseline_resnet18:abs\endcsname{6.1}
\expandafter\def\csname r@d:l5tgthit:dense_small_4x-baseline_resnet18:hi\endcsname{+10.0}
\expandafter\def\csname r@d:l5tgthit:dense_small_4x-baseline_resnet18:lo\endcsname{+2.2}
\expandafter\def\csname r@d:l5tgthit:dense_small_8x-baseline_resnet18\endcsname{+7.6}
\expandafter\def\csname r@d:l5tgthit:dense_small_8x-baseline_resnet18:abs\endcsname{7.6}
\expandafter\def\csname r@d:l5tgthit:dense_small_8x-baseline_resnet18:hi\endcsname{+16.7}
\expandafter\def\csname r@d:l5tgthit:dense_small_8x-baseline_resnet18:lo\endcsname{$-$1.6}
\expandafter\def\csname r@d:l5tgthit:kd_2x-baseline_resnet18\endcsname{$-$4.2}
\expandafter\def\csname r@d:l5tgthit:kd_2x-baseline_resnet18:abs\endcsname{4.2}
\expandafter\def\csname r@d:l5tgthit:kd_2x-baseline_resnet18:hi\endcsname{$-$0.5}
\expandafter\def\csname r@d:l5tgthit:kd_2x-baseline_resnet18:lo\endcsname{$-$8.0}
\expandafter\def\csname r@d:l5tgthit:kd_2x-dense_small_2x\endcsname{$-$5.0}
\expandafter\def\csname r@d:l5tgthit:kd_2x-dense_small_2x:abs\endcsname{5.0}
\expandafter\def\csname r@d:l5tgthit:kd_2x-dense_small_2x:hi\endcsname{+0.7}
\expandafter\def\csname r@d:l5tgthit:kd_2x-dense_small_2x:lo\endcsname{$-$10.7}
\expandafter\def\csname r@d:l5tgthit:kd_4x-baseline_resnet18\endcsname{$-$0.5}
\expandafter\def\csname r@d:l5tgthit:kd_4x-baseline_resnet18:abs\endcsname{0.5}
\expandafter\def\csname r@d:l5tgthit:kd_4x-baseline_resnet18:hi\endcsname{+2.7}
\expandafter\def\csname r@d:l5tgthit:kd_4x-baseline_resnet18:lo\endcsname{$-$3.6}
\expandafter\def\csname r@d:l5tgthit:kd_4x-dense_small_4x\endcsname{$-$6.6}
\expandafter\def\csname r@d:l5tgthit:kd_4x-dense_small_4x:abs\endcsname{6.6}
\expandafter\def\csname r@d:l5tgthit:kd_4x-dense_small_4x:hi\endcsname{$-$1.1}
\expandafter\def\csname r@d:l5tgthit:kd_4x-dense_small_4x:lo\endcsname{$-$12.0}
\expandafter\def\csname r@d:l5tgthit:kd_8x-baseline_resnet18\endcsname{$-$0.9}
\expandafter\def\csname r@d:l5tgthit:kd_8x-baseline_resnet18:abs\endcsname{0.9}
\expandafter\def\csname r@d:l5tgthit:kd_8x-baseline_resnet18:hi\endcsname{+6.1}
\expandafter\def\csname r@d:l5tgthit:kd_8x-baseline_resnet18:lo\endcsname{$-$7.9}
\expandafter\def\csname r@d:l5tgthit:kd_8x-dense_small_8x\endcsname{$-$8.5}
\expandafter\def\csname r@d:l5tgthit:kd_8x-dense_small_8x:abs\endcsname{8.5}
\expandafter\def\csname r@d:l5tgthit:kd_8x-dense_small_8x:hi\endcsname{$-$3.6}
\expandafter\def\csname r@d:l5tgthit:kd_8x-dense_small_8x:lo\endcsname{$-$13.4}
\expandafter\def\csname r@d:l5tgthit:prune_2x-baseline_resnet18\endcsname{$-$1.4}
\expandafter\def\csname r@d:l5tgthit:prune_2x-baseline_resnet18:abs\endcsname{1.4}
\expandafter\def\csname r@d:l5tgthit:prune_2x-baseline_resnet18:hi\endcsname{+1.4}
\expandafter\def\csname r@d:l5tgthit:prune_2x-baseline_resnet18:lo\endcsname{$-$4.2}
\expandafter\def\csname r@d:l5tgthit:prune_2x-dense_small_2x\endcsname{$-$2.2}
\expandafter\def\csname r@d:l5tgthit:prune_2x-dense_small_2x:abs\endcsname{2.2}
\expandafter\def\csname r@d:l5tgthit:prune_2x-dense_small_2x:hi\endcsname{+6.0}
\expandafter\def\csname r@d:l5tgthit:prune_2x-dense_small_2x:lo\endcsname{$-$10.3}
\expandafter\def\csname r@d:l5tgthit:prune_4x-baseline_resnet18\endcsname{+0.1}
\expandafter\def\csname r@d:l5tgthit:prune_4x-baseline_resnet18:abs\endcsname{0.1}
\expandafter\def\csname r@d:l5tgthit:prune_4x-baseline_resnet18:hi\endcsname{+6.6}
\expandafter\def\csname r@d:l5tgthit:prune_4x-baseline_resnet18:lo\endcsname{$-$6.5}
\expandafter\def\csname r@d:l5tgthit:prune_4x-dense_small_4x\endcsname{$-$6.0}
\expandafter\def\csname r@d:l5tgthit:prune_4x-dense_small_4x:abs\endcsname{6.0}
\expandafter\def\csname r@d:l5tgthit:prune_4x-dense_small_4x:hi\endcsname{$-$3.3}
\expandafter\def\csname r@d:l5tgthit:prune_4x-dense_small_4x:lo\endcsname{$-$8.7}
\expandafter\def\csname r@d:l5tgthit:prune_8x-baseline_resnet18\endcsname{+0.3}
\expandafter\def\csname r@d:l5tgthit:prune_8x-baseline_resnet18:abs\endcsname{0.3}
\expandafter\def\csname r@d:l5tgthit:prune_8x-baseline_resnet18:hi\endcsname{+1.2}
\expandafter\def\csname r@d:l5tgthit:prune_8x-baseline_resnet18:lo\endcsname{$-$0.6}
\expandafter\def\csname r@d:l5tgthit:prune_8x-dense_small_8x\endcsname{$-$7.3}
\expandafter\def\csname r@d:l5tgthit:prune_8x-dense_small_8x:abs\endcsname{7.3}
\expandafter\def\csname r@d:l5tgthit:prune_8x-dense_small_8x:hi\endcsname{+1.9}
\expandafter\def\csname r@d:l5tgthit:prune_8x-dense_small_8x:lo\endcsname{$-$16.4}
\expandafter\def\csname r@d:l5tgthit:quant_2x_fp16-baseline_resnet18\endcsname{+0.6}
\expandafter\def\csname r@d:l5tgthit:quant_2x_fp16-baseline_resnet18:abs\endcsname{0.6}
\expandafter\def\csname r@d:l5tgthit:quant_2x_fp16-baseline_resnet18:hi\endcsname{+1.6}
\expandafter\def\csname r@d:l5tgthit:quant_2x_fp16-baseline_resnet18:lo\endcsname{$-$0.3}
\expandafter\def\csname r@d:l5tgthit:quant_4x_int8-baseline_resnet18\endcsname{$-$1.2}
\expandafter\def\csname r@d:l5tgthit:quant_4x_int8-baseline_resnet18:abs\endcsname{1.2}
\expandafter\def\csname r@d:l5tgthit:quant_4x_int8-baseline_resnet18:hi\endcsname{+1.0}
\expandafter\def\csname r@d:l5tgthit:quant_4x_int8-baseline_resnet18:lo\endcsname{$-$3.5}
\expandafter\def\csname r@d:l5tgthit:quant_8x_int4-baseline_resnet18\endcsname{+1.7}
\expandafter\def\csname r@d:l5tgthit:quant_8x_int4-baseline_resnet18:abs\endcsname{1.7}
\expandafter\def\csname r@d:l5tgthit:quant_8x_int4-baseline_resnet18:hi\endcsname{+5.6}
\expandafter\def\csname r@d:l5tgthit:quant_8x_int4-baseline_resnet18:lo\endcsname{$-$2.2}
\expandafter\def\csname r@d:l8robust:dense_small_2x-baseline_resnet18\endcsname{+0.0}
\expandafter\def\csname r@d:l8robust:dense_small_2x-baseline_resnet18:abs\endcsname{0.0}
\expandafter\def\csname r@d:l8robust:dense_small_2x-baseline_resnet18:hi\endcsname{+0.2}
\expandafter\def\csname r@d:l8robust:dense_small_2x-baseline_resnet18:lo\endcsname{$-$0.1}
\expandafter\def\csname r@d:l8robust:dense_small_4x-baseline_resnet18\endcsname{+0.0}
\expandafter\def\csname r@d:l8robust:dense_small_4x-baseline_resnet18:abs\endcsname{0.0}
\expandafter\def\csname r@d:l8robust:dense_small_4x-baseline_resnet18:hi\endcsname{+0.0}
\expandafter\def\csname r@d:l8robust:dense_small_4x-baseline_resnet18:lo\endcsname{+0.0}
\expandafter\def\csname r@d:l8robust:dense_small_8x-baseline_resnet18\endcsname{+0.0}
\expandafter\def\csname r@d:l8robust:dense_small_8x-baseline_resnet18:abs\endcsname{0.0}
\expandafter\def\csname r@d:l8robust:dense_small_8x-baseline_resnet18:hi\endcsname{+0.0}
\expandafter\def\csname r@d:l8robust:dense_small_8x-baseline_resnet18:lo\endcsname{+0.0}
\expandafter\def\csname r@d:l8robust:kd_2x-baseline_resnet18\endcsname{+0.2}
\expandafter\def\csname r@d:l8robust:kd_2x-baseline_resnet18:abs\endcsname{0.2}
\expandafter\def\csname r@d:l8robust:kd_2x-baseline_resnet18:hi\endcsname{+0.7}
\expandafter\def\csname r@d:l8robust:kd_2x-baseline_resnet18:lo\endcsname{$-$0.4}
\expandafter\def\csname r@d:l8robust:kd_2x-dense_small_2x\endcsname{+0.1}
\expandafter\def\csname r@d:l8robust:kd_2x-dense_small_2x:abs\endcsname{0.1}
\expandafter\def\csname r@d:l8robust:kd_2x-dense_small_2x:hi\endcsname{+0.7}
\expandafter\def\csname r@d:l8robust:kd_2x-dense_small_2x:lo\endcsname{$-$0.4}
\expandafter\def\csname r@d:l8robust:kd_4x-baseline_resnet18\endcsname{+0.0}
\expandafter\def\csname r@d:l8robust:kd_4x-baseline_resnet18:abs\endcsname{0.0}
\expandafter\def\csname r@d:l8robust:kd_4x-baseline_resnet18:hi\endcsname{+0.2}
\expandafter\def\csname r@d:l8robust:kd_4x-baseline_resnet18:lo\endcsname{$-$0.1}
\expandafter\def\csname r@d:l8robust:kd_4x-dense_small_4x\endcsname{+0.0}
\expandafter\def\csname r@d:l8robust:kd_4x-dense_small_4x:abs\endcsname{0.0}
\expandafter\def\csname r@d:l8robust:kd_4x-dense_small_4x:hi\endcsname{+0.2}
\expandafter\def\csname r@d:l8robust:kd_4x-dense_small_4x:lo\endcsname{$-$0.1}
\expandafter\def\csname r@d:l8robust:kd_8x-baseline_resnet18\endcsname{+0.0}
\expandafter\def\csname r@d:l8robust:kd_8x-baseline_resnet18:abs\endcsname{0.0}
\expandafter\def\csname r@d:l8robust:kd_8x-baseline_resnet18:hi\endcsname{+0.0}
\expandafter\def\csname r@d:l8robust:kd_8x-baseline_resnet18:lo\endcsname{+0.0}
\expandafter\def\csname r@d:l8robust:kd_8x-dense_small_8x\endcsname{+0.0}
\expandafter\def\csname r@d:l8robust:kd_8x-dense_small_8x:abs\endcsname{0.0}
\expandafter\def\csname r@d:l8robust:kd_8x-dense_small_8x:hi\endcsname{+0.0}
\expandafter\def\csname r@d:l8robust:kd_8x-dense_small_8x:lo\endcsname{+0.0}
\expandafter\def\csname r@d:l8robust:prune_2x-baseline_resnet18\endcsname{+0.1}
\expandafter\def\csname r@d:l8robust:prune_2x-baseline_resnet18:abs\endcsname{0.1}
\expandafter\def\csname r@d:l8robust:prune_2x-baseline_resnet18:hi\endcsname{+0.4}
\expandafter\def\csname r@d:l8robust:prune_2x-baseline_resnet18:lo\endcsname{$-$0.2}
\expandafter\def\csname r@d:l8robust:prune_2x-dense_small_2x\endcsname{+0.0}
\expandafter\def\csname r@d:l8robust:prune_2x-dense_small_2x:abs\endcsname{0.0}
\expandafter\def\csname r@d:l8robust:prune_2x-dense_small_2x:hi\endcsname{+0.4}
\expandafter\def\csname r@d:l8robust:prune_2x-dense_small_2x:lo\endcsname{$-$0.3}
\expandafter\def\csname r@d:l8robust:prune_4x-baseline_resnet18\endcsname{+0.2}
\expandafter\def\csname r@d:l8robust:prune_4x-baseline_resnet18:abs\endcsname{0.2}
\expandafter\def\csname r@d:l8robust:prune_4x-baseline_resnet18:hi\endcsname{+0.5}
\expandafter\def\csname r@d:l8robust:prune_4x-baseline_resnet18:lo\endcsname{$-$0.2}
\expandafter\def\csname r@d:l8robust:prune_4x-dense_small_4x\endcsname{+0.2}
\expandafter\def\csname r@d:l8robust:prune_4x-dense_small_4x:abs\endcsname{0.2}
\expandafter\def\csname r@d:l8robust:prune_4x-dense_small_4x:hi\endcsname{+0.5}
\expandafter\def\csname r@d:l8robust:prune_4x-dense_small_4x:lo\endcsname{$-$0.2}
\expandafter\def\csname r@d:l8robust:prune_8x-baseline_resnet18\endcsname{+0.1}
\expandafter\def\csname r@d:l8robust:prune_8x-baseline_resnet18:abs\endcsname{0.1}
\expandafter\def\csname r@d:l8robust:prune_8x-baseline_resnet18:hi\endcsname{+0.3}
\expandafter\def\csname r@d:l8robust:prune_8x-baseline_resnet18:lo\endcsname{$-$0.1}
\expandafter\def\csname r@d:l8robust:prune_8x-dense_small_8x\endcsname{+0.1}
\expandafter\def\csname r@d:l8robust:prune_8x-dense_small_8x:abs\endcsname{0.1}
\expandafter\def\csname r@d:l8robust:prune_8x-dense_small_8x:hi\endcsname{+0.3}
\expandafter\def\csname r@d:l8robust:prune_8x-dense_small_8x:lo\endcsname{$-$0.1}
\expandafter\def\csname r@d:l8robust:quant_2x_fp16-baseline_resnet18\endcsname{+0.0}
\expandafter\def\csname r@d:l8robust:quant_2x_fp16-baseline_resnet18:abs\endcsname{0.0}
\expandafter\def\csname r@d:l8robust:quant_2x_fp16-baseline_resnet18:hi\endcsname{+0.0}
\expandafter\def\csname r@d:l8robust:quant_2x_fp16-baseline_resnet18:lo\endcsname{+0.0}
\expandafter\def\csname r@d:l8robust:quant_4x_int8-baseline_resnet18\endcsname{+0.1}
\expandafter\def\csname r@d:l8robust:quant_4x_int8-baseline_resnet18:abs\endcsname{0.1}
\expandafter\def\csname r@d:l8robust:quant_4x_int8-baseline_resnet18:hi\endcsname{+0.3}
\expandafter\def\csname r@d:l8robust:quant_4x_int8-baseline_resnet18:lo\endcsname{$-$0.0}
\expandafter\def\csname r@d:l8robust:quant_8x_int4-baseline_resnet18\endcsname{+0.1}
\expandafter\def\csname r@d:l8robust:quant_8x_int4-baseline_resnet18:abs\endcsname{0.1}
\expandafter\def\csname r@d:l8robust:quant_8x_int4-baseline_resnet18:hi\endcsname{+0.2}
\expandafter\def\csname r@d:l8robust:quant_8x_int4-baseline_resnet18:lo\endcsname{$-$0.1}
\expandafter\def\csname r@d:l8tgthit:dense_small_2x-baseline_resnet18\endcsname{$-$0.6}
\expandafter\def\csname r@d:l8tgthit:dense_small_2x-baseline_resnet18:abs\endcsname{0.6}
\expandafter\def\csname r@d:l8tgthit:dense_small_2x-baseline_resnet18:hi\endcsname{+1.2}
\expandafter\def\csname r@d:l8tgthit:dense_small_2x-baseline_resnet18:lo\endcsname{$-$2.3}
\expandafter\def\csname r@d:l8tgthit:dense_small_4x-baseline_resnet18\endcsname{+1.1}
\expandafter\def\csname r@d:l8tgthit:dense_small_4x-baseline_resnet18:abs\endcsname{1.1}
\expandafter\def\csname r@d:l8tgthit:dense_small_4x-baseline_resnet18:hi\endcsname{+3.9}
\expandafter\def\csname r@d:l8tgthit:dense_small_4x-baseline_resnet18:lo\endcsname{$-$1.6}
\expandafter\def\csname r@d:l8tgthit:dense_small_8x-baseline_resnet18\endcsname{+1.0}
\expandafter\def\csname r@d:l8tgthit:dense_small_8x-baseline_resnet18:abs\endcsname{1.0}
\expandafter\def\csname r@d:l8tgthit:dense_small_8x-baseline_resnet18:hi\endcsname{+3.6}
\expandafter\def\csname r@d:l8tgthit:dense_small_8x-baseline_resnet18:lo\endcsname{$-$1.6}
\expandafter\def\csname r@d:l8tgthit:kd_2x-baseline_resnet18\endcsname{$-$1.1}
\expandafter\def\csname r@d:l8tgthit:kd_2x-baseline_resnet18:abs\endcsname{1.1}
\expandafter\def\csname r@d:l8tgthit:kd_2x-baseline_resnet18:hi\endcsname{+0.2}
\expandafter\def\csname r@d:l8tgthit:kd_2x-baseline_resnet18:lo\endcsname{$-$2.4}
\expandafter\def\csname r@d:l8tgthit:kd_2x-dense_small_2x\endcsname{$-$0.5}
\expandafter\def\csname r@d:l8tgthit:kd_2x-dense_small_2x:abs\endcsname{0.5}
\expandafter\def\csname r@d:l8tgthit:kd_2x-dense_small_2x:hi\endcsname{+0.4}
\expandafter\def\csname r@d:l8tgthit:kd_2x-dense_small_2x:lo\endcsname{$-$1.5}
\expandafter\def\csname r@d:l8tgthit:kd_4x-baseline_resnet18\endcsname{$-$0.3}
\expandafter\def\csname r@d:l8tgthit:kd_4x-baseline_resnet18:abs\endcsname{0.3}
\expandafter\def\csname r@d:l8tgthit:kd_4x-baseline_resnet18:hi\endcsname{+0.7}
\expandafter\def\csname r@d:l8tgthit:kd_4x-baseline_resnet18:lo\endcsname{$-$1.3}
\expandafter\def\csname r@d:l8tgthit:kd_4x-dense_small_4x\endcsname{$-$1.4}
\expandafter\def\csname r@d:l8tgthit:kd_4x-dense_small_4x:abs\endcsname{1.4}
\expandafter\def\csname r@d:l8tgthit:kd_4x-dense_small_4x:hi\endcsname{+1.3}
\expandafter\def\csname r@d:l8tgthit:kd_4x-dense_small_4x:lo\endcsname{$-$4.1}
\expandafter\def\csname r@d:l8tgthit:kd_8x-baseline_resnet18\endcsname{$-$0.8}
\expandafter\def\csname r@d:l8tgthit:kd_8x-baseline_resnet18:abs\endcsname{0.8}
\expandafter\def\csname r@d:l8tgthit:kd_8x-baseline_resnet18:hi\endcsname{$-$0.5}
\expandafter\def\csname r@d:l8tgthit:kd_8x-baseline_resnet18:lo\endcsname{$-$1.0}
\expandafter\def\csname r@d:l8tgthit:kd_8x-dense_small_8x\endcsname{$-$1.8}
\expandafter\def\csname r@d:l8tgthit:kd_8x-dense_small_8x:abs\endcsname{1.8}
\expandafter\def\csname r@d:l8tgthit:kd_8x-dense_small_8x:hi\endcsname{+0.6}
\expandafter\def\csname r@d:l8tgthit:kd_8x-dense_small_8x:lo\endcsname{$-$4.2}
\expandafter\def\csname r@d:l8tgthit:prune_2x-baseline_resnet18\endcsname{$-$0.7}
\expandafter\def\csname r@d:l8tgthit:prune_2x-baseline_resnet18:abs\endcsname{0.7}
\expandafter\def\csname r@d:l8tgthit:prune_2x-baseline_resnet18:hi\endcsname{+2.2}
\expandafter\def\csname r@d:l8tgthit:prune_2x-baseline_resnet18:lo\endcsname{$-$3.7}
\expandafter\def\csname r@d:l8tgthit:prune_2x-dense_small_2x\endcsname{$-$0.2}
\expandafter\def\csname r@d:l8tgthit:prune_2x-dense_small_2x:abs\endcsname{0.2}
\expandafter\def\csname r@d:l8tgthit:prune_2x-dense_small_2x:hi\endcsname{+4.0}
\expandafter\def\csname r@d:l8tgthit:prune_2x-dense_small_2x:lo\endcsname{$-$4.3}
\expandafter\def\csname r@d:l8tgthit:prune_4x-baseline_resnet18\endcsname{+0.2}
\expandafter\def\csname r@d:l8tgthit:prune_4x-baseline_resnet18:abs\endcsname{0.2}
\expandafter\def\csname r@d:l8tgthit:prune_4x-baseline_resnet18:hi\endcsname{+2.0}
\expandafter\def\csname r@d:l8tgthit:prune_4x-baseline_resnet18:lo\endcsname{$-$1.7}
\expandafter\def\csname r@d:l8tgthit:prune_4x-dense_small_4x\endcsname{$-$0.9}
\expandafter\def\csname r@d:l8tgthit:prune_4x-dense_small_4x:abs\endcsname{0.9}
\expandafter\def\csname r@d:l8tgthit:prune_4x-dense_small_4x:hi\endcsname{+1.1}
\expandafter\def\csname r@d:l8tgthit:prune_4x-dense_small_4x:lo\endcsname{$-$3.0}
\expandafter\def\csname r@d:l8tgthit:prune_8x-baseline_resnet18\endcsname{$-$0.1}
\expandafter\def\csname r@d:l8tgthit:prune_8x-baseline_resnet18:abs\endcsname{0.1}
\expandafter\def\csname r@d:l8tgthit:prune_8x-baseline_resnet18:hi\endcsname{+2.1}
\expandafter\def\csname r@d:l8tgthit:prune_8x-baseline_resnet18:lo\endcsname{$-$2.3}
\expandafter\def\csname r@d:l8tgthit:prune_8x-dense_small_8x\endcsname{$-$1.1}
\expandafter\def\csname r@d:l8tgthit:prune_8x-dense_small_8x:abs\endcsname{1.1}
\expandafter\def\csname r@d:l8tgthit:prune_8x-dense_small_8x:hi\endcsname{+2.6}
\expandafter\def\csname r@d:l8tgthit:prune_8x-dense_small_8x:lo\endcsname{$-$4.8}
\expandafter\def\csname r@d:l8tgthit:quant_2x_fp16-baseline_resnet18\endcsname{+0.3}
\expandafter\def\csname r@d:l8tgthit:quant_2x_fp16-baseline_resnet18:abs\endcsname{0.3}
\expandafter\def\csname r@d:l8tgthit:quant_2x_fp16-baseline_resnet18:hi\endcsname{+1.9}
\expandafter\def\csname r@d:l8tgthit:quant_2x_fp16-baseline_resnet18:lo\endcsname{$-$1.2}
\expandafter\def\csname r@d:l8tgthit:quant_4x_int8-baseline_resnet18\endcsname{$-$0.2}
\expandafter\def\csname r@d:l8tgthit:quant_4x_int8-baseline_resnet18:abs\endcsname{0.2}
\expandafter\def\csname r@d:l8tgthit:quant_4x_int8-baseline_resnet18:hi\endcsname{+0.8}
\expandafter\def\csname r@d:l8tgthit:quant_4x_int8-baseline_resnet18:lo\endcsname{$-$1.3}
\expandafter\def\csname r@d:l8tgthit:quant_8x_int4-baseline_resnet18\endcsname{$-$0.1}
\expandafter\def\csname r@d:l8tgthit:quant_8x_int4-baseline_resnet18:abs\endcsname{0.1}
\expandafter\def\csname r@d:l8tgthit:quant_8x_int4-baseline_resnet18:hi\endcsname{+2.5}
\expandafter\def\csname r@d:l8tgthit:quant_8x_int4-baseline_resnet18:lo\endcsname{$-$2.7}
\expandafter\def\csname r@d:noise8acc:dense_small_2x-baseline_resnet18\endcsname{$-$0.5}
\expandafter\def\csname r@d:noise8acc:dense_small_2x-baseline_resnet18:abs\endcsname{0.5}
\expandafter\def\csname r@d:noise8acc:dense_small_2x-baseline_resnet18:hi\endcsname{+0.5}
\expandafter\def\csname r@d:noise8acc:dense_small_2x-baseline_resnet18:lo\endcsname{$-$1.5}
\expandafter\def\csname r@d:noise8acc:dense_small_4x-baseline_resnet18\endcsname{$-$2.8}
\expandafter\def\csname r@d:noise8acc:dense_small_4x-baseline_resnet18:abs\endcsname{2.8}
\expandafter\def\csname r@d:noise8acc:dense_small_4x-baseline_resnet18:hi\endcsname{$-$1.6}
\expandafter\def\csname r@d:noise8acc:dense_small_4x-baseline_resnet18:lo\endcsname{$-$4.1}
\expandafter\def\csname r@d:noise8acc:dense_small_8x-baseline_resnet18\endcsname{$-$3.7}
\expandafter\def\csname r@d:noise8acc:dense_small_8x-baseline_resnet18:abs\endcsname{3.7}
\expandafter\def\csname r@d:noise8acc:dense_small_8x-baseline_resnet18:hi\endcsname{$-$1.5}
\expandafter\def\csname r@d:noise8acc:dense_small_8x-baseline_resnet18:lo\endcsname{$-$6.0}
\expandafter\def\csname r@d:noise8acc:kd_2x-baseline_resnet18\endcsname{$-$1.0}
\expandafter\def\csname r@d:noise8acc:kd_2x-baseline_resnet18:abs\endcsname{1.0}
\expandafter\def\csname r@d:noise8acc:kd_2x-baseline_resnet18:hi\endcsname{+2.7}
\expandafter\def\csname r@d:noise8acc:kd_2x-baseline_resnet18:lo\endcsname{$-$4.7}
\expandafter\def\csname r@d:noise8acc:kd_2x-dense_small_2x\endcsname{$-$0.5}
\expandafter\def\csname r@d:noise8acc:kd_2x-dense_small_2x:abs\endcsname{0.5}
\expandafter\def\csname r@d:noise8acc:kd_2x-dense_small_2x:hi\endcsname{+2.4}
\expandafter\def\csname r@d:noise8acc:kd_2x-dense_small_2x:lo\endcsname{$-$3.4}
\expandafter\def\csname r@d:noise8acc:kd_4x-baseline_resnet18\endcsname{$-$1.4}
\expandafter\def\csname r@d:noise8acc:kd_4x-baseline_resnet18:abs\endcsname{1.4}
\expandafter\def\csname r@d:noise8acc:kd_4x-baseline_resnet18:hi\endcsname{$-$1.1}
\expandafter\def\csname r@d:noise8acc:kd_4x-baseline_resnet18:lo\endcsname{$-$1.8}
\expandafter\def\csname r@d:noise8acc:kd_4x-dense_small_4x\endcsname{+1.4}
\expandafter\def\csname r@d:noise8acc:kd_4x-dense_small_4x:abs\endcsname{1.4}
\expandafter\def\csname r@d:noise8acc:kd_4x-dense_small_4x:hi\endcsname{+2.4}
\expandafter\def\csname r@d:noise8acc:kd_4x-dense_small_4x:lo\endcsname{+0.4}
\expandafter\def\csname r@d:noise8acc:kd_8x-baseline_resnet18\endcsname{$-$2.9}
\expandafter\def\csname r@d:noise8acc:kd_8x-baseline_resnet18:abs\endcsname{2.9}
\expandafter\def\csname r@d:noise8acc:kd_8x-baseline_resnet18:hi\endcsname{$-$1.2}
\expandafter\def\csname r@d:noise8acc:kd_8x-baseline_resnet18:lo\endcsname{$-$4.6}
\expandafter\def\csname r@d:noise8acc:kd_8x-dense_small_8x\endcsname{+0.8}
\expandafter\def\csname r@d:noise8acc:kd_8x-dense_small_8x:abs\endcsname{0.8}
\expandafter\def\csname r@d:noise8acc:kd_8x-dense_small_8x:hi\endcsname{+4.3}
\expandafter\def\csname r@d:noise8acc:kd_8x-dense_small_8x:lo\endcsname{$-$2.6}
\expandafter\def\csname r@d:noise8acc:prune_2x-baseline_resnet18\endcsname{+0.1}
\expandafter\def\csname r@d:noise8acc:prune_2x-baseline_resnet18:abs\endcsname{0.1}
\expandafter\def\csname r@d:noise8acc:prune_2x-baseline_resnet18:hi\endcsname{+0.3}
\expandafter\def\csname r@d:noise8acc:prune_2x-baseline_resnet18:lo\endcsname{$-$0.1}
\expandafter\def\csname r@d:noise8acc:prune_2x-dense_small_2x\endcsname{+0.6}
\expandafter\def\csname r@d:noise8acc:prune_2x-dense_small_2x:abs\endcsname{0.6}
\expandafter\def\csname r@d:noise8acc:prune_2x-dense_small_2x:hi\endcsname{+1.4}
\expandafter\def\csname r@d:noise8acc:prune_2x-dense_small_2x:lo\endcsname{$-$0.3}
\expandafter\def\csname r@d:noise8acc:prune_4x-baseline_resnet18\endcsname{+0.1}
\expandafter\def\csname r@d:noise8acc:prune_4x-baseline_resnet18:abs\endcsname{0.1}
\expandafter\def\csname r@d:noise8acc:prune_4x-baseline_resnet18:hi\endcsname{+1.0}
\expandafter\def\csname r@d:noise8acc:prune_4x-baseline_resnet18:lo\endcsname{$-$0.7}
\expandafter\def\csname r@d:noise8acc:prune_4x-dense_small_4x\endcsname{+3.0}
\expandafter\def\csname r@d:noise8acc:prune_4x-dense_small_4x:abs\endcsname{3.0}
\expandafter\def\csname r@d:noise8acc:prune_4x-dense_small_4x:hi\endcsname{+4.8}
\expandafter\def\csname r@d:noise8acc:prune_4x-dense_small_4x:lo\endcsname{+1.2}
\expandafter\def\csname r@d:noise8acc:prune_8x-baseline_resnet18\endcsname{$-$0.2}
\expandafter\def\csname r@d:noise8acc:prune_8x-baseline_resnet18:abs\endcsname{0.2}
\expandafter\def\csname r@d:noise8acc:prune_8x-baseline_resnet18:hi\endcsname{+1.4}
\expandafter\def\csname r@d:noise8acc:prune_8x-baseline_resnet18:lo\endcsname{$-$1.7}
\expandafter\def\csname r@d:noise8acc:prune_8x-dense_small_8x\endcsname{+3.6}
\expandafter\def\csname r@d:noise8acc:prune_8x-dense_small_8x:abs\endcsname{3.6}
\expandafter\def\csname r@d:noise8acc:prune_8x-dense_small_8x:hi\endcsname{+5.6}
\expandafter\def\csname r@d:noise8acc:prune_8x-dense_small_8x:lo\endcsname{+1.5}
\expandafter\def\csname r@d:noise8acc:quant_2x_fp16-baseline_resnet18\endcsname{+0.0}
\expandafter\def\csname r@d:noise8acc:quant_2x_fp16-baseline_resnet18:abs\endcsname{0.0}
\expandafter\def\csname r@d:noise8acc:quant_2x_fp16-baseline_resnet18:hi\endcsname{+0.0}
\expandafter\def\csname r@d:noise8acc:quant_2x_fp16-baseline_resnet18:lo\endcsname{$-$0.0}
\expandafter\def\csname r@d:noise8acc:quant_4x_int8-baseline_resnet18\endcsname{$-$0.0}
\expandafter\def\csname r@d:noise8acc:quant_4x_int8-baseline_resnet18:abs\endcsname{0.0}
\expandafter\def\csname r@d:noise8acc:quant_4x_int8-baseline_resnet18:hi\endcsname{+0.2}
\expandafter\def\csname r@d:noise8acc:quant_4x_int8-baseline_resnet18:lo\endcsname{$-$0.3}
\expandafter\def\csname r@d:noise8acc:quant_8x_int4-baseline_resnet18\endcsname{$-$1.6}
\expandafter\def\csname r@d:noise8acc:quant_8x_int4-baseline_resnet18:abs\endcsname{1.6}
\expandafter\def\csname r@d:noise8acc:quant_8x_int4-baseline_resnet18:hi\endcsname{$-$0.7}
\expandafter\def\csname r@d:noise8acc:quant_8x_int4-baseline_resnet18:lo\endcsname{$-$2.5}
\expandafter\def\csname r@d:tl5noise:kd_2x-dense_small_2x\endcsname{$-$1.3}
\expandafter\def\csname r@d:tl5noise:kd_2x-dense_small_2x:abs\endcsname{1.3}
\expandafter\def\csname r@d:tl5noise:kd_2x-dense_small_2x:hi\endcsname{+2.5}
\expandafter\def\csname r@d:tl5noise:kd_2x-dense_small_2x:lo\endcsname{$-$5.1}
\expandafter\def\csname r@d:tl5noise:kd_4x-dense_small_4x\endcsname{$-$0.6}
\expandafter\def\csname r@d:tl5noise:kd_4x-dense_small_4x:abs\endcsname{0.6}
\expandafter\def\csname r@d:tl5noise:kd_4x-dense_small_4x:hi\endcsname{+3.2}
\expandafter\def\csname r@d:tl5noise:kd_4x-dense_small_4x:lo\endcsname{$-$4.3}
\expandafter\def\csname r@d:tl5noise:kd_8x-dense_small_8x\endcsname{+1.0}
\expandafter\def\csname r@d:tl5noise:kd_8x-dense_small_8x:abs\endcsname{1.0}
\expandafter\def\csname r@d:tl5noise:kd_8x-dense_small_8x:hi\endcsname{+5.3}
\expandafter\def\csname r@d:tl5noise:kd_8x-dense_small_8x:lo\endcsname{$-$3.3}
\expandafter\def\csname r@d:tl5noise:prune_2x-dense_small_2x\endcsname{$-$2.5}
\expandafter\def\csname r@d:tl5noise:prune_2x-dense_small_2x:abs\endcsname{2.5}
\expandafter\def\csname r@d:tl5noise:prune_2x-dense_small_2x:hi\endcsname{+0.9}
\expandafter\def\csname r@d:tl5noise:prune_2x-dense_small_2x:lo\endcsname{$-$5.9}
\expandafter\def\csname r@d:tl5noise:prune_4x-dense_small_4x\endcsname{$-$2.0}
\expandafter\def\csname r@d:tl5noise:prune_4x-dense_small_4x:abs\endcsname{2.0}
\expandafter\def\csname r@d:tl5noise:prune_4x-dense_small_4x:hi\endcsname{+0.2}
\expandafter\def\csname r@d:tl5noise:prune_4x-dense_small_4x:lo\endcsname{$-$4.2}
\expandafter\def\csname r@d:tl5noise:prune_8x-dense_small_8x\endcsname{$-$2.3}
\expandafter\def\csname r@d:tl5noise:prune_8x-dense_small_8x:abs\endcsname{2.3}
\expandafter\def\csname r@d:tl5noise:prune_8x-dense_small_8x:hi\endcsname{+2.2}
\expandafter\def\csname r@d:tl5noise:prune_8x-dense_small_8x:lo\endcsname{$-$6.8}
\expandafter\def\csname r@d:tl5ratecomptofull:kd_2x-dense_small_2x\endcsname{+2.9}
\expandafter\def\csname r@d:tl5ratecomptofull:kd_2x-dense_small_2x:abs\endcsname{2.9}
\expandafter\def\csname r@d:tl5ratecomptofull:kd_2x-dense_small_2x:hi\endcsname{+9.1}
\expandafter\def\csname r@d:tl5ratecomptofull:kd_2x-dense_small_2x:lo\endcsname{$-$3.2}
\expandafter\def\csname r@d:tl5ratecomptofull:kd_4x-dense_small_4x\endcsname{+1.7}
\expandafter\def\csname r@d:tl5ratecomptofull:kd_4x-dense_small_4x:abs\endcsname{1.7}
\expandafter\def\csname r@d:tl5ratecomptofull:kd_4x-dense_small_4x:hi\endcsname{+3.0}
\expandafter\def\csname r@d:tl5ratecomptofull:kd_4x-dense_small_4x:lo\endcsname{+0.5}
\expandafter\def\csname r@d:tl5ratecomptofull:kd_8x-dense_small_8x\endcsname{+1.2}
\expandafter\def\csname r@d:tl5ratecomptofull:kd_8x-dense_small_8x:abs\endcsname{1.2}
\expandafter\def\csname r@d:tl5ratecomptofull:kd_8x-dense_small_8x:hi\endcsname{+3.3}
\expandafter\def\csname r@d:tl5ratecomptofull:kd_8x-dense_small_8x:lo\endcsname{$-$0.9}
\expandafter\def\csname r@d:tl5ratecomptofull:prune_2x-dense_small_2x\endcsname{+18.3}
\expandafter\def\csname r@d:tl5ratecomptofull:prune_2x-dense_small_2x:abs\endcsname{18.3}
\expandafter\def\csname r@d:tl5ratecomptofull:prune_2x-dense_small_2x:hi\endcsname{+23.0}
\expandafter\def\csname r@d:tl5ratecomptofull:prune_2x-dense_small_2x:lo\endcsname{+13.6}
\expandafter\def\csname r@d:tl5ratecomptofull:prune_4x-dense_small_4x\endcsname{+19.3}
\expandafter\def\csname r@d:tl5ratecomptofull:prune_4x-dense_small_4x:abs\endcsname{19.3}
\expandafter\def\csname r@d:tl5ratecomptofull:prune_4x-dense_small_4x:hi\endcsname{+27.3}
\expandafter\def\csname r@d:tl5ratecomptofull:prune_4x-dense_small_4x:lo\endcsname{+11.3}
\expandafter\def\csname r@d:tl5ratecomptofull:prune_8x-dense_small_8x\endcsname{+17.6}
\expandafter\def\csname r@d:tl5ratecomptofull:prune_8x-dense_small_8x:abs\endcsname{17.6}
\expandafter\def\csname r@d:tl5ratecomptofull:prune_8x-dense_small_8x:hi\endcsname{+28.0}
\expandafter\def\csname r@d:tl5ratecomptofull:prune_8x-dense_small_8x:lo\endcsname{+7.3}
\expandafter\def\csname r@d:tl5ratefulltocomp:kd_2x-dense_small_2x\endcsname{+0.3}
\expandafter\def\csname r@d:tl5ratefulltocomp:kd_2x-dense_small_2x:abs\endcsname{0.3}
\expandafter\def\csname r@d:tl5ratefulltocomp:kd_2x-dense_small_2x:hi\endcsname{+4.4}
\expandafter\def\csname r@d:tl5ratefulltocomp:kd_2x-dense_small_2x:lo\endcsname{$-$3.7}
\expandafter\def\csname r@d:tl5ratefulltocomp:kd_4x-dense_small_4x\endcsname{$-$0.6}
\expandafter\def\csname r@d:tl5ratefulltocomp:kd_4x-dense_small_4x:abs\endcsname{0.6}
\expandafter\def\csname r@d:tl5ratefulltocomp:kd_4x-dense_small_4x:hi\endcsname{+7.0}
\expandafter\def\csname r@d:tl5ratefulltocomp:kd_4x-dense_small_4x:lo\endcsname{$-$8.2}
\expandafter\def\csname r@d:tl5ratefulltocomp:kd_8x-dense_small_8x\endcsname{+3.2}
\expandafter\def\csname r@d:tl5ratefulltocomp:kd_8x-dense_small_8x:abs\endcsname{3.2}
\expandafter\def\csname r@d:tl5ratefulltocomp:kd_8x-dense_small_8x:hi\endcsname{+7.0}
\expandafter\def\csname r@d:tl5ratefulltocomp:kd_8x-dense_small_8x:lo\endcsname{$-$0.5}
\expandafter\def\csname r@d:tl5ratefulltocomp:prune_2x-dense_small_2x\endcsname{+5.8}
\expandafter\def\csname r@d:tl5ratefulltocomp:prune_2x-dense_small_2x:abs\endcsname{5.8}
\expandafter\def\csname r@d:tl5ratefulltocomp:prune_2x-dense_small_2x:hi\endcsname{+13.6}
\expandafter\def\csname r@d:tl5ratefulltocomp:prune_2x-dense_small_2x:lo\endcsname{$-$2.0}
\expandafter\def\csname r@d:tl5ratefulltocomp:prune_4x-dense_small_4x\endcsname{+6.8}
\expandafter\def\csname r@d:tl5ratefulltocomp:prune_4x-dense_small_4x:abs\endcsname{6.8}
\expandafter\def\csname r@d:tl5ratefulltocomp:prune_4x-dense_small_4x:hi\endcsname{+19.9}
\expandafter\def\csname r@d:tl5ratefulltocomp:prune_4x-dense_small_4x:lo\endcsname{$-$6.3}
\expandafter\def\csname r@d:tl5ratefulltocomp:prune_8x-dense_small_8x\endcsname{+10.3}
\expandafter\def\csname r@d:tl5ratefulltocomp:prune_8x-dense_small_8x:abs\endcsname{10.3}
\expandafter\def\csname r@d:tl5ratefulltocomp:prune_8x-dense_small_8x:hi\endcsname{+20.7}
\expandafter\def\csname r@d:tl5ratefulltocomp:prune_8x-dense_small_8x:lo\endcsname{$-$0.1}
\expandafter\def\csname r@d:tu8hitcomptofull:kd_2x-dense_small_2x\endcsname{+3.5}
\expandafter\def\csname r@d:tu8hitcomptofull:kd_2x-dense_small_2x:abs\endcsname{3.5}
\expandafter\def\csname r@d:tu8hitcomptofull:kd_2x-dense_small_2x:hi\endcsname{+15.5}
\expandafter\def\csname r@d:tu8hitcomptofull:kd_2x-dense_small_2x:lo\endcsname{$-$8.5}
\expandafter\def\csname r@d:tu8hitcomptofull:kd_4x-dense_small_4x\endcsname{+2.1}
\expandafter\def\csname r@d:tu8hitcomptofull:kd_4x-dense_small_4x:abs\endcsname{2.1}
\expandafter\def\csname r@d:tu8hitcomptofull:kd_4x-dense_small_4x:hi\endcsname{+10.9}
\expandafter\def\csname r@d:tu8hitcomptofull:kd_4x-dense_small_4x:lo\endcsname{$-$6.7}
\expandafter\def\csname r@d:tu8hitcomptofull:kd_8x-dense_small_8x\endcsname{$-$0.5}
\expandafter\def\csname r@d:tu8hitcomptofull:kd_8x-dense_small_8x:abs\endcsname{0.5}
\expandafter\def\csname r@d:tu8hitcomptofull:kd_8x-dense_small_8x:hi\endcsname{+5.6}
\expandafter\def\csname r@d:tu8hitcomptofull:kd_8x-dense_small_8x:lo\endcsname{$-$6.6}
\expandafter\def\csname r@d:tu8hitcomptofull:prune_2x-dense_small_2x\endcsname{+16.1}
\expandafter\def\csname r@d:tu8hitcomptofull:prune_2x-dense_small_2x:abs\endcsname{16.1}
\expandafter\def\csname r@d:tu8hitcomptofull:prune_2x-dense_small_2x:hi\endcsname{+30.8}
\expandafter\def\csname r@d:tu8hitcomptofull:prune_2x-dense_small_2x:lo\endcsname{+1.3}
\expandafter\def\csname r@d:tu8hitcomptofull:prune_4x-dense_small_4x\endcsname{+17.6}
\expandafter\def\csname r@d:tu8hitcomptofull:prune_4x-dense_small_4x:abs\endcsname{17.6}
\expandafter\def\csname r@d:tu8hitcomptofull:prune_4x-dense_small_4x:hi\endcsname{+25.8}
\expandafter\def\csname r@d:tu8hitcomptofull:prune_4x-dense_small_4x:lo\endcsname{+9.4}
\expandafter\def\csname r@d:tu8hitcomptofull:prune_8x-dense_small_8x\endcsname{+19.4}
\expandafter\def\csname r@d:tu8hitcomptofull:prune_8x-dense_small_8x:abs\endcsname{19.4}
\expandafter\def\csname r@d:tu8hitcomptofull:prune_8x-dense_small_8x:hi\endcsname{+27.7}
\expandafter\def\csname r@d:tu8hitcomptofull:prune_8x-dense_small_8x:lo\endcsname{+11.2}
\expandafter\def\csname r@d:tu8hitfulltocomp:kd_2x-dense_small_2x\endcsname{+0.1}
\expandafter\def\csname r@d:tu8hitfulltocomp:kd_2x-dense_small_2x:abs\endcsname{0.1}
\expandafter\def\csname r@d:tu8hitfulltocomp:kd_2x-dense_small_2x:hi\endcsname{+5.4}
\expandafter\def\csname r@d:tu8hitfulltocomp:kd_2x-dense_small_2x:lo\endcsname{$-$5.3}
\expandafter\def\csname r@d:tu8hitfulltocomp:kd_4x-dense_small_4x\endcsname{$-$1.5}
\expandafter\def\csname r@d:tu8hitfulltocomp:kd_4x-dense_small_4x:abs\endcsname{1.5}
\expandafter\def\csname r@d:tu8hitfulltocomp:kd_4x-dense_small_4x:hi\endcsname{+2.3}
\expandafter\def\csname r@d:tu8hitfulltocomp:kd_4x-dense_small_4x:lo\endcsname{$-$5.3}
\expandafter\def\csname r@d:tu8hitfulltocomp:kd_8x-dense_small_8x\endcsname{$-$0.9}
\expandafter\def\csname r@d:tu8hitfulltocomp:kd_8x-dense_small_8x:abs\endcsname{0.9}
\expandafter\def\csname r@d:tu8hitfulltocomp:kd_8x-dense_small_8x:hi\endcsname{+1.4}
\expandafter\def\csname r@d:tu8hitfulltocomp:kd_8x-dense_small_8x:lo\endcsname{$-$3.3}
\expandafter\def\csname r@d:tu8hitfulltocomp:prune_2x-dense_small_2x\endcsname{+9.8}
\expandafter\def\csname r@d:tu8hitfulltocomp:prune_2x-dense_small_2x:abs\endcsname{9.8}
\expandafter\def\csname r@d:tu8hitfulltocomp:prune_2x-dense_small_2x:hi\endcsname{+17.0}
\expandafter\def\csname r@d:tu8hitfulltocomp:prune_2x-dense_small_2x:lo\endcsname{+2.7}
\expandafter\def\csname r@d:tu8hitfulltocomp:prune_4x-dense_small_4x\endcsname{+8.1}
\expandafter\def\csname r@d:tu8hitfulltocomp:prune_4x-dense_small_4x:abs\endcsname{8.1}
\expandafter\def\csname r@d:tu8hitfulltocomp:prune_4x-dense_small_4x:hi\endcsname{+20.7}
\expandafter\def\csname r@d:tu8hitfulltocomp:prune_4x-dense_small_4x:lo\endcsname{$-$4.5}
\expandafter\def\csname r@d:tu8hitfulltocomp:prune_8x-dense_small_8x\endcsname{+13.1}
\expandafter\def\csname r@d:tu8hitfulltocomp:prune_8x-dense_small_8x:abs\endcsname{13.1}
\expandafter\def\csname r@d:tu8hitfulltocomp:prune_8x-dense_small_8x:hi\endcsname{+23.3}
\expandafter\def\csname r@d:tu8hitfulltocomp:prune_8x-dense_small_8x:lo\endcsname{+3.0}
\expandafter\def\csname r@d:u5acc:dense_small_2x-baseline_resnet18\endcsname{$-$4.3}
\expandafter\def\csname r@d:u5acc:dense_small_2x-baseline_resnet18:abs\endcsname{4.3}
\expandafter\def\csname r@d:u5acc:dense_small_2x-baseline_resnet18:hi\endcsname{+1.0}
\expandafter\def\csname r@d:u5acc:dense_small_2x-baseline_resnet18:lo\endcsname{$-$9.6}
\expandafter\def\csname r@d:u5acc:dense_small_4x-baseline_resnet18\endcsname{$-$6.1}
\expandafter\def\csname r@d:u5acc:dense_small_4x-baseline_resnet18:abs\endcsname{6.1}
\expandafter\def\csname r@d:u5acc:dense_small_4x-baseline_resnet18:hi\endcsname{$-$0.1}
\expandafter\def\csname r@d:u5acc:dense_small_4x-baseline_resnet18:lo\endcsname{$-$12.0}
\expandafter\def\csname r@d:u5acc:dense_small_8x-baseline_resnet18\endcsname{$-$6.3}
\expandafter\def\csname r@d:u5acc:dense_small_8x-baseline_resnet18:abs\endcsname{6.3}
\expandafter\def\csname r@d:u5acc:dense_small_8x-baseline_resnet18:hi\endcsname{$-$2.1}
\expandafter\def\csname r@d:u5acc:dense_small_8x-baseline_resnet18:lo\endcsname{$-$10.4}
\expandafter\def\csname r@d:u5acc:kd_2x-baseline_resnet18\endcsname{$-$1.1}
\expandafter\def\csname r@d:u5acc:kd_2x-baseline_resnet18:abs\endcsname{1.1}
\expandafter\def\csname r@d:u5acc:kd_2x-baseline_resnet18:hi\endcsname{+3.1}
\expandafter\def\csname r@d:u5acc:kd_2x-baseline_resnet18:lo\endcsname{$-$5.2}
\expandafter\def\csname r@d:u5acc:kd_2x-dense_small_2x\endcsname{+3.3}
\expandafter\def\csname r@d:u5acc:kd_2x-dense_small_2x:abs\endcsname{3.3}
\expandafter\def\csname r@d:u5acc:kd_2x-dense_small_2x:hi\endcsname{+7.4}
\expandafter\def\csname r@d:u5acc:kd_2x-dense_small_2x:lo\endcsname{$-$0.9}
\expandafter\def\csname r@d:u5acc:kd_4x-baseline_resnet18\endcsname{$-$3.3}
\expandafter\def\csname r@d:u5acc:kd_4x-baseline_resnet18:abs\endcsname{3.3}
\expandafter\def\csname r@d:u5acc:kd_4x-baseline_resnet18:hi\endcsname{+4.5}
\expandafter\def\csname r@d:u5acc:kd_4x-baseline_resnet18:lo\endcsname{$-$11.1}
\expandafter\def\csname r@d:u5acc:kd_4x-dense_small_4x\endcsname{+2.8}
\expandafter\def\csname r@d:u5acc:kd_4x-dense_small_4x:abs\endcsname{2.8}
\expandafter\def\csname r@d:u5acc:kd_4x-dense_small_4x:hi\endcsname{+8.7}
\expandafter\def\csname r@d:u5acc:kd_4x-dense_small_4x:lo\endcsname{$-$3.1}
\expandafter\def\csname r@d:u5acc:kd_8x-baseline_resnet18\endcsname{$-$7.8}
\expandafter\def\csname r@d:u5acc:kd_8x-baseline_resnet18:abs\endcsname{7.8}
\expandafter\def\csname r@d:u5acc:kd_8x-baseline_resnet18:hi\endcsname{$-$1.4}
\expandafter\def\csname r@d:u5acc:kd_8x-baseline_resnet18:lo\endcsname{$-$14.2}
\expandafter\def\csname r@d:u5acc:kd_8x-dense_small_8x\endcsname{$-$1.5}
\expandafter\def\csname r@d:u5acc:kd_8x-dense_small_8x:abs\endcsname{1.5}
\expandafter\def\csname r@d:u5acc:kd_8x-dense_small_8x:hi\endcsname{+6.1}
\expandafter\def\csname r@d:u5acc:kd_8x-dense_small_8x:lo\endcsname{$-$9.2}
\expandafter\def\csname r@d:u5acc:prune_2x-baseline_resnet18\endcsname{+0.9}
\expandafter\def\csname r@d:u5acc:prune_2x-baseline_resnet18:abs\endcsname{0.9}
\expandafter\def\csname r@d:u5acc:prune_2x-baseline_resnet18:hi\endcsname{+5.9}
\expandafter\def\csname r@d:u5acc:prune_2x-baseline_resnet18:lo\endcsname{$-$4.0}
\expandafter\def\csname r@d:u5acc:prune_2x-dense_small_2x\endcsname{+5.2}
\expandafter\def\csname r@d:u5acc:prune_2x-dense_small_2x:abs\endcsname{5.2}
\expandafter\def\csname r@d:u5acc:prune_2x-dense_small_2x:hi\endcsname{+10.0}
\expandafter\def\csname r@d:u5acc:prune_2x-dense_small_2x:lo\endcsname{+0.5}
\expandafter\def\csname r@d:u5acc:prune_4x-baseline_resnet18\endcsname{+0.5}
\expandafter\def\csname r@d:u5acc:prune_4x-baseline_resnet18:abs\endcsname{0.5}
\expandafter\def\csname r@d:u5acc:prune_4x-baseline_resnet18:hi\endcsname{+4.7}
\expandafter\def\csname r@d:u5acc:prune_4x-baseline_resnet18:lo\endcsname{$-$3.7}
\expandafter\def\csname r@d:u5acc:prune_4x-dense_small_4x\endcsname{+6.6}
\expandafter\def\csname r@d:u5acc:prune_4x-dense_small_4x:abs\endcsname{6.6}
\expandafter\def\csname r@d:u5acc:prune_4x-dense_small_4x:hi\endcsname{+14.6}
\expandafter\def\csname r@d:u5acc:prune_4x-dense_small_4x:lo\endcsname{$-$1.4}
\expandafter\def\csname r@d:u5acc:prune_8x-baseline_resnet18\endcsname{$-$0.9}
\expandafter\def\csname r@d:u5acc:prune_8x-baseline_resnet18:abs\endcsname{0.9}
\expandafter\def\csname r@d:u5acc:prune_8x-baseline_resnet18:hi\endcsname{+9.8}
\expandafter\def\csname r@d:u5acc:prune_8x-baseline_resnet18:lo\endcsname{$-$11.7}
\expandafter\def\csname r@d:u5acc:prune_8x-dense_small_8x\endcsname{+5.3}
\expandafter\def\csname r@d:u5acc:prune_8x-dense_small_8x:abs\endcsname{5.3}
\expandafter\def\csname r@d:u5acc:prune_8x-dense_small_8x:hi\endcsname{+17.3}
\expandafter\def\csname r@d:u5acc:prune_8x-dense_small_8x:lo\endcsname{$-$6.6}
\expandafter\def\csname r@d:u5acc:quant_2x_fp16-baseline_resnet18\endcsname{$-$0.6}
\expandafter\def\csname r@d:u5acc:quant_2x_fp16-baseline_resnet18:abs\endcsname{0.6}
\expandafter\def\csname r@d:u5acc:quant_2x_fp16-baseline_resnet18:hi\endcsname{+1.2}
\expandafter\def\csname r@d:u5acc:quant_2x_fp16-baseline_resnet18:lo\endcsname{$-$2.3}
\expandafter\def\csname r@d:u5acc:quant_4x_int8-baseline_resnet18\endcsname{+1.6}
\expandafter\def\csname r@d:u5acc:quant_4x_int8-baseline_resnet18:abs\endcsname{1.6}
\expandafter\def\csname r@d:u5acc:quant_4x_int8-baseline_resnet18:hi\endcsname{+4.9}
\expandafter\def\csname r@d:u5acc:quant_4x_int8-baseline_resnet18:lo\endcsname{$-$1.7}
\expandafter\def\csname r@d:u5acc:quant_8x_int4-baseline_resnet18\endcsname{+0.1}
\expandafter\def\csname r@d:u5acc:quant_8x_int4-baseline_resnet18:abs\endcsname{0.1}
\expandafter\def\csname r@d:u5acc:quant_8x_int4-baseline_resnet18:hi\endcsname{+1.9}
\expandafter\def\csname r@d:u5acc:quant_8x_int4-baseline_resnet18:lo\endcsname{$-$1.8}
\expandafter\def\csname r@d:u5hit:dense_small_2x-baseline_resnet18\endcsname{+1.2}
\expandafter\def\csname r@d:u5hit:dense_small_2x-baseline_resnet18:abs\endcsname{1.2}
\expandafter\def\csname r@d:u5hit:dense_small_2x-baseline_resnet18:hi\endcsname{+2.6}
\expandafter\def\csname r@d:u5hit:dense_small_2x-baseline_resnet18:lo\endcsname{$-$0.2}
\expandafter\def\csname r@d:u5hit:dense_small_4x-baseline_resnet18\endcsname{+2.1}
\expandafter\def\csname r@d:u5hit:dense_small_4x-baseline_resnet18:abs\endcsname{2.1}
\expandafter\def\csname r@d:u5hit:dense_small_4x-baseline_resnet18:hi\endcsname{+6.5}
\expandafter\def\csname r@d:u5hit:dense_small_4x-baseline_resnet18:lo\endcsname{$-$2.2}
\expandafter\def\csname r@d:u5hit:dense_small_8x-baseline_resnet18\endcsname{+0.9}
\expandafter\def\csname r@d:u5hit:dense_small_8x-baseline_resnet18:abs\endcsname{0.9}
\expandafter\def\csname r@d:u5hit:dense_small_8x-baseline_resnet18:hi\endcsname{+3.3}
\expandafter\def\csname r@d:u5hit:dense_small_8x-baseline_resnet18:lo\endcsname{$-$1.4}
\expandafter\def\csname r@d:u5hit:kd_2x-baseline_resnet18\endcsname{+0.1}
\expandafter\def\csname r@d:u5hit:kd_2x-baseline_resnet18:abs\endcsname{0.1}
\expandafter\def\csname r@d:u5hit:kd_2x-baseline_resnet18:hi\endcsname{+5.0}
\expandafter\def\csname r@d:u5hit:kd_2x-baseline_resnet18:lo\endcsname{$-$4.8}
\expandafter\def\csname r@d:u5hit:kd_2x-dense_small_2x\endcsname{$-$1.1}
\expandafter\def\csname r@d:u5hit:kd_2x-dense_small_2x:abs\endcsname{1.1}
\expandafter\def\csname r@d:u5hit:kd_2x-dense_small_2x:hi\endcsname{+2.4}
\expandafter\def\csname r@d:u5hit:kd_2x-dense_small_2x:lo\endcsname{$-$4.6}
\expandafter\def\csname r@d:u5hit:kd_4x-baseline_resnet18\endcsname{+2.1}
\expandafter\def\csname r@d:u5hit:kd_4x-baseline_resnet18:abs\endcsname{2.1}
\expandafter\def\csname r@d:u5hit:kd_4x-baseline_resnet18:hi\endcsname{+5.8}
\expandafter\def\csname r@d:u5hit:kd_4x-baseline_resnet18:lo\endcsname{$-$1.7}
\expandafter\def\csname r@d:u5hit:kd_4x-dense_small_4x\endcsname{$-$0.1}
\expandafter\def\csname r@d:u5hit:kd_4x-dense_small_4x:abs\endcsname{0.1}
\expandafter\def\csname r@d:u5hit:kd_4x-dense_small_4x:hi\endcsname{+7.9}
\expandafter\def\csname r@d:u5hit:kd_4x-dense_small_4x:lo\endcsname{$-$8.1}
\expandafter\def\csname r@d:u5hit:kd_8x-baseline_resnet18\endcsname{+0.7}
\expandafter\def\csname r@d:u5hit:kd_8x-baseline_resnet18:abs\endcsname{0.7}
\expandafter\def\csname r@d:u5hit:kd_8x-baseline_resnet18:hi\endcsname{+1.8}
\expandafter\def\csname r@d:u5hit:kd_8x-baseline_resnet18:lo\endcsname{$-$0.4}
\expandafter\def\csname r@d:u5hit:kd_8x-dense_small_8x\endcsname{$-$0.2}
\expandafter\def\csname r@d:u5hit:kd_8x-dense_small_8x:abs\endcsname{0.2}
\expandafter\def\csname r@d:u5hit:kd_8x-dense_small_8x:hi\endcsname{+2.8}
\expandafter\def\csname r@d:u5hit:kd_8x-dense_small_8x:lo\endcsname{$-$3.3}
\expandafter\def\csname r@d:u5hit:prune_2x-baseline_resnet18\endcsname{$-$0.8}
\expandafter\def\csname r@d:u5hit:prune_2x-baseline_resnet18:abs\endcsname{0.8}
\expandafter\def\csname r@d:u5hit:prune_2x-baseline_resnet18:hi\endcsname{+0.7}
\expandafter\def\csname r@d:u5hit:prune_2x-baseline_resnet18:lo\endcsname{$-$2.3}
\expandafter\def\csname r@d:u5hit:prune_2x-dense_small_2x\endcsname{$-$2.0}
\expandafter\def\csname r@d:u5hit:prune_2x-dense_small_2x:abs\endcsname{2.0}
\expandafter\def\csname r@d:u5hit:prune_2x-dense_small_2x:hi\endcsname{$-$1.8}
\expandafter\def\csname r@d:u5hit:prune_2x-dense_small_2x:lo\endcsname{$-$2.1}
\expandafter\def\csname r@d:u5hit:prune_4x-baseline_resnet18\endcsname{+0.3}
\expandafter\def\csname r@d:u5hit:prune_4x-baseline_resnet18:abs\endcsname{0.3}
\expandafter\def\csname r@d:u5hit:prune_4x-baseline_resnet18:hi\endcsname{+3.4}
\expandafter\def\csname r@d:u5hit:prune_4x-baseline_resnet18:lo\endcsname{$-$2.9}
\expandafter\def\csname r@d:u5hit:prune_4x-dense_small_4x\endcsname{$-$1.9}
\expandafter\def\csname r@d:u5hit:prune_4x-dense_small_4x:abs\endcsname{1.9}
\expandafter\def\csname r@d:u5hit:prune_4x-dense_small_4x:hi\endcsname{+4.9}
\expandafter\def\csname r@d:u5hit:prune_4x-dense_small_4x:lo\endcsname{$-$8.6}
\expandafter\def\csname r@d:u5hit:prune_8x-baseline_resnet18\endcsname{$-$1.0}
\expandafter\def\csname r@d:u5hit:prune_8x-baseline_resnet18:abs\endcsname{1.0}
\expandafter\def\csname r@d:u5hit:prune_8x-baseline_resnet18:hi\endcsname{+2.3}
\expandafter\def\csname r@d:u5hit:prune_8x-baseline_resnet18:lo\endcsname{$-$4.3}
\expandafter\def\csname r@d:u5hit:prune_8x-dense_small_8x\endcsname{$-$2.0}
\expandafter\def\csname r@d:u5hit:prune_8x-dense_small_8x:abs\endcsname{2.0}
\expandafter\def\csname r@d:u5hit:prune_8x-dense_small_8x:hi\endcsname{+3.2}
\expandafter\def\csname r@d:u5hit:prune_8x-dense_small_8x:lo\endcsname{$-$7.2}
\expandafter\def\csname r@d:u5hit:quant_2x_fp16-baseline_resnet18\endcsname{+0.2}
\expandafter\def\csname r@d:u5hit:quant_2x_fp16-baseline_resnet18:abs\endcsname{0.2}
\expandafter\def\csname r@d:u5hit:quant_2x_fp16-baseline_resnet18:hi\endcsname{+3.7}
\expandafter\def\csname r@d:u5hit:quant_2x_fp16-baseline_resnet18:lo\endcsname{$-$3.2}
\expandafter\def\csname r@d:u5hit:quant_4x_int8-baseline_resnet18\endcsname{$-$0.3}
\expandafter\def\csname r@d:u5hit:quant_4x_int8-baseline_resnet18:abs\endcsname{0.3}
\expandafter\def\csname r@d:u5hit:quant_4x_int8-baseline_resnet18:hi\endcsname{+2.9}
\expandafter\def\csname r@d:u5hit:quant_4x_int8-baseline_resnet18:lo\endcsname{$-$3.6}
\expandafter\def\csname r@d:u5hit:quant_8x_int4-baseline_resnet18\endcsname{+1.0}
\expandafter\def\csname r@d:u5hit:quant_8x_int4-baseline_resnet18:abs\endcsname{1.0}
\expandafter\def\csname r@d:u5hit:quant_8x_int4-baseline_resnet18:hi\endcsname{+2.1}
\expandafter\def\csname r@d:u5hit:quant_8x_int4-baseline_resnet18:lo\endcsname{$-$0.1}
\expandafter\def\csname r@d:u8acc:dense_small_2x-baseline_resnet18\endcsname{$-$1.9}
\expandafter\def\csname r@d:u8acc:dense_small_2x-baseline_resnet18:abs\endcsname{1.9}
\expandafter\def\csname r@d:u8acc:dense_small_2x-baseline_resnet18:hi\endcsname{+4.3}
\expandafter\def\csname r@d:u8acc:dense_small_2x-baseline_resnet18:lo\endcsname{$-$8.2}
\expandafter\def\csname r@d:u8acc:dense_small_4x-baseline_resnet18\endcsname{$-$4.7}
\expandafter\def\csname r@d:u8acc:dense_small_4x-baseline_resnet18:abs\endcsname{4.7}
\expandafter\def\csname r@d:u8acc:dense_small_4x-baseline_resnet18:hi\endcsname{$-$0.2}
\expandafter\def\csname r@d:u8acc:dense_small_4x-baseline_resnet18:lo\endcsname{$-$9.3}
\expandafter\def\csname r@d:u8acc:dense_small_8x-baseline_resnet18\endcsname{$-$6.7}
\expandafter\def\csname r@d:u8acc:dense_small_8x-baseline_resnet18:abs\endcsname{6.7}
\expandafter\def\csname r@d:u8acc:dense_small_8x-baseline_resnet18:hi\endcsname{$-$1.0}
\expandafter\def\csname r@d:u8acc:dense_small_8x-baseline_resnet18:lo\endcsname{$-$12.3}
\expandafter\def\csname r@d:u8acc:kd_2x-baseline_resnet18\endcsname{+1.3}
\expandafter\def\csname r@d:u8acc:kd_2x-baseline_resnet18:abs\endcsname{1.3}
\expandafter\def\csname r@d:u8acc:kd_2x-baseline_resnet18:hi\endcsname{+3.8}
\expandafter\def\csname r@d:u8acc:kd_2x-baseline_resnet18:lo\endcsname{$-$1.2}
\expandafter\def\csname r@d:u8acc:kd_2x-dense_small_2x\endcsname{+3.2}
\expandafter\def\csname r@d:u8acc:kd_2x-dense_small_2x:abs\endcsname{3.2}
\expandafter\def\csname r@d:u8acc:kd_2x-dense_small_2x:hi\endcsname{+10.1}
\expandafter\def\csname r@d:u8acc:kd_2x-dense_small_2x:lo\endcsname{$-$3.6}
\expandafter\def\csname r@d:u8acc:kd_4x-baseline_resnet18\endcsname{$-$1.7}
\expandafter\def\csname r@d:u8acc:kd_4x-baseline_resnet18:abs\endcsname{1.7}
\expandafter\def\csname r@d:u8acc:kd_4x-baseline_resnet18:hi\endcsname{+4.4}
\expandafter\def\csname r@d:u8acc:kd_4x-baseline_resnet18:lo\endcsname{$-$7.8}
\expandafter\def\csname r@d:u8acc:kd_4x-dense_small_4x\endcsname{+3.0}
\expandafter\def\csname r@d:u8acc:kd_4x-dense_small_4x:abs\endcsname{3.0}
\expandafter\def\csname r@d:u8acc:kd_4x-dense_small_4x:hi\endcsname{+12.4}
\expandafter\def\csname r@d:u8acc:kd_4x-dense_small_4x:lo\endcsname{$-$6.3}
\expandafter\def\csname r@d:u8acc:kd_8x-baseline_resnet18\endcsname{$-$4.6}
\expandafter\def\csname r@d:u8acc:kd_8x-baseline_resnet18:abs\endcsname{4.6}
\expandafter\def\csname r@d:u8acc:kd_8x-baseline_resnet18:hi\endcsname{$-$1.2}
\expandafter\def\csname r@d:u8acc:kd_8x-baseline_resnet18:lo\endcsname{$-$8.1}
\expandafter\def\csname r@d:u8acc:kd_8x-dense_small_8x\endcsname{+2.0}
\expandafter\def\csname r@d:u8acc:kd_8x-dense_small_8x:abs\endcsname{2.0}
\expandafter\def\csname r@d:u8acc:kd_8x-dense_small_8x:hi\endcsname{+6.4}
\expandafter\def\csname r@d:u8acc:kd_8x-dense_small_8x:lo\endcsname{$-$2.3}
\expandafter\def\csname r@d:u8acc:prune_2x-baseline_resnet18\endcsname{+1.4}
\expandafter\def\csname r@d:u8acc:prune_2x-baseline_resnet18:abs\endcsname{1.4}
\expandafter\def\csname r@d:u8acc:prune_2x-baseline_resnet18:hi\endcsname{+7.9}
\expandafter\def\csname r@d:u8acc:prune_2x-baseline_resnet18:lo\endcsname{$-$5.2}
\expandafter\def\csname r@d:u8acc:prune_2x-dense_small_2x\endcsname{+3.3}
\expandafter\def\csname r@d:u8acc:prune_2x-dense_small_2x:abs\endcsname{3.3}
\expandafter\def\csname r@d:u8acc:prune_2x-dense_small_2x:hi\endcsname{+15.6}
\expandafter\def\csname r@d:u8acc:prune_2x-dense_small_2x:lo\endcsname{$-$9.0}
\expandafter\def\csname r@d:u8acc:prune_4x-baseline_resnet18\endcsname{+3.2}
\expandafter\def\csname r@d:u8acc:prune_4x-baseline_resnet18:abs\endcsname{3.2}
\expandafter\def\csname r@d:u8acc:prune_4x-baseline_resnet18:hi\endcsname{+5.6}
\expandafter\def\csname r@d:u8acc:prune_4x-baseline_resnet18:lo\endcsname{+0.8}
\expandafter\def\csname r@d:u8acc:prune_4x-dense_small_4x\endcsname{+7.9}
\expandafter\def\csname r@d:u8acc:prune_4x-dense_small_4x:abs\endcsname{7.9}
\expandafter\def\csname r@d:u8acc:prune_4x-dense_small_4x:hi\endcsname{+13.0}
\expandafter\def\csname r@d:u8acc:prune_4x-dense_small_4x:lo\endcsname{+2.9}
\expandafter\def\csname r@d:u8acc:prune_8x-baseline_resnet18\endcsname{+0.5}
\expandafter\def\csname r@d:u8acc:prune_8x-baseline_resnet18:abs\endcsname{0.5}
\expandafter\def\csname r@d:u8acc:prune_8x-baseline_resnet18:hi\endcsname{+5.3}
\expandafter\def\csname r@d:u8acc:prune_8x-baseline_resnet18:lo\endcsname{$-$4.4}
\expandafter\def\csname r@d:u8acc:prune_8x-dense_small_8x\endcsname{+7.1}
\expandafter\def\csname r@d:u8acc:prune_8x-dense_small_8x:abs\endcsname{7.1}
\expandafter\def\csname r@d:u8acc:prune_8x-dense_small_8x:hi\endcsname{+17.1}
\expandafter\def\csname r@d:u8acc:prune_8x-dense_small_8x:lo\endcsname{$-$2.8}
\expandafter\def\csname r@d:u8acc:quant_2x_fp16-baseline_resnet18\endcsname{$-$0.2}
\expandafter\def\csname r@d:u8acc:quant_2x_fp16-baseline_resnet18:abs\endcsname{0.2}
\expandafter\def\csname r@d:u8acc:quant_2x_fp16-baseline_resnet18:hi\endcsname{+1.5}
\expandafter\def\csname r@d:u8acc:quant_2x_fp16-baseline_resnet18:lo\endcsname{$-$1.9}
\expandafter\def\csname r@d:u8acc:quant_4x_int8-baseline_resnet18\endcsname{+1.5}
\expandafter\def\csname r@d:u8acc:quant_4x_int8-baseline_resnet18:abs\endcsname{1.5}
\expandafter\def\csname r@d:u8acc:quant_4x_int8-baseline_resnet18:hi\endcsname{+3.5}
\expandafter\def\csname r@d:u8acc:quant_4x_int8-baseline_resnet18:lo\endcsname{$-$0.5}
\expandafter\def\csname r@d:u8acc:quant_8x_int4-baseline_resnet18\endcsname{$-$2.2}
\expandafter\def\csname r@d:u8acc:quant_8x_int4-baseline_resnet18:abs\endcsname{2.2}
\expandafter\def\csname r@d:u8acc:quant_8x_int4-baseline_resnet18:hi\endcsname{+0.7}
\expandafter\def\csname r@d:u8acc:quant_8x_int4-baseline_resnet18:lo\endcsname{$-$5.1}
\expandafter\def\csname r@d:u8hit:dense_small_2x-baseline_resnet18\endcsname{$-$6.4}
\expandafter\def\csname r@d:u8hit:dense_small_2x-baseline_resnet18:abs\endcsname{6.4}
\expandafter\def\csname r@d:u8hit:dense_small_2x-baseline_resnet18:hi\endcsname{+12.2}
\expandafter\def\csname r@d:u8hit:dense_small_2x-baseline_resnet18:lo\endcsname{$-$25.0}
\expandafter\def\csname r@d:u8hit:dense_small_4x-baseline_resnet18\endcsname{$-$0.1}
\expandafter\def\csname r@d:u8hit:dense_small_4x-baseline_resnet18:abs\endcsname{0.1}
\expandafter\def\csname r@d:u8hit:dense_small_4x-baseline_resnet18:hi\endcsname{+4.9}
\expandafter\def\csname r@d:u8hit:dense_small_4x-baseline_resnet18:lo\endcsname{$-$5.0}
\expandafter\def\csname r@d:u8hit:dense_small_8x-baseline_resnet18\endcsname{$-$0.5}
\expandafter\def\csname r@d:u8hit:dense_small_8x-baseline_resnet18:abs\endcsname{0.5}
\expandafter\def\csname r@d:u8hit:dense_small_8x-baseline_resnet18:hi\endcsname{+15.4}
\expandafter\def\csname r@d:u8hit:dense_small_8x-baseline_resnet18:lo\endcsname{$-$16.5}
\expandafter\def\csname r@d:u8hit:kd_2x-baseline_resnet18\endcsname{$-$5.1}
\expandafter\def\csname r@d:u8hit:kd_2x-baseline_resnet18:abs\endcsname{5.1}
\expandafter\def\csname r@d:u8hit:kd_2x-baseline_resnet18:hi\endcsname{+5.5}
\expandafter\def\csname r@d:u8hit:kd_2x-baseline_resnet18:lo\endcsname{$-$15.8}
\expandafter\def\csname r@d:u8hit:kd_2x-dense_small_2x\endcsname{+1.3}
\expandafter\def\csname r@d:u8hit:kd_2x-dense_small_2x:abs\endcsname{1.3}
\expandafter\def\csname r@d:u8hit:kd_2x-dense_small_2x:hi\endcsname{+13.4}
\expandafter\def\csname r@d:u8hit:kd_2x-dense_small_2x:lo\endcsname{$-$10.8}
\expandafter\def\csname r@d:u8hit:kd_4x-baseline_resnet18\endcsname{$-$0.6}
\expandafter\def\csname r@d:u8hit:kd_4x-baseline_resnet18:abs\endcsname{0.6}
\expandafter\def\csname r@d:u8hit:kd_4x-baseline_resnet18:hi\endcsname{+0.8}
\expandafter\def\csname r@d:u8hit:kd_4x-baseline_resnet18:lo\endcsname{$-$2.0}
\expandafter\def\csname r@d:u8hit:kd_4x-dense_small_4x\endcsname{$-$0.5}
\expandafter\def\csname r@d:u8hit:kd_4x-dense_small_4x:abs\endcsname{0.5}
\expandafter\def\csname r@d:u8hit:kd_4x-dense_small_4x:hi\endcsname{+3.3}
\expandafter\def\csname r@d:u8hit:kd_4x-dense_small_4x:lo\endcsname{$-$4.3}
\expandafter\def\csname r@d:u8hit:kd_8x-baseline_resnet18\endcsname{$-$1.5}
\expandafter\def\csname r@d:u8hit:kd_8x-baseline_resnet18:abs\endcsname{1.5}
\expandafter\def\csname r@d:u8hit:kd_8x-baseline_resnet18:hi\endcsname{+9.1}
\expandafter\def\csname r@d:u8hit:kd_8x-baseline_resnet18:lo\endcsname{$-$12.2}
\expandafter\def\csname r@d:u8hit:kd_8x-dense_small_8x\endcsname{$-$1.0}
\expandafter\def\csname r@d:u8hit:kd_8x-dense_small_8x:abs\endcsname{1.0}
\expandafter\def\csname r@d:u8hit:kd_8x-dense_small_8x:hi\endcsname{+10.9}
\expandafter\def\csname r@d:u8hit:kd_8x-dense_small_8x:lo\endcsname{$-$12.9}
\expandafter\def\csname r@d:u8hit:prune_2x-baseline_resnet18\endcsname{$-$1.9}
\expandafter\def\csname r@d:u8hit:prune_2x-baseline_resnet18:abs\endcsname{1.9}
\expandafter\def\csname r@d:u8hit:prune_2x-baseline_resnet18:hi\endcsname{+4.1}
\expandafter\def\csname r@d:u8hit:prune_2x-baseline_resnet18:lo\endcsname{$-$7.9}
\expandafter\def\csname r@d:u8hit:prune_2x-dense_small_2x\endcsname{+4.5}
\expandafter\def\csname r@d:u8hit:prune_2x-dense_small_2x:abs\endcsname{4.5}
\expandafter\def\csname r@d:u8hit:prune_2x-dense_small_2x:hi\endcsname{+27.0}
\expandafter\def\csname r@d:u8hit:prune_2x-dense_small_2x:lo\endcsname{$-$17.9}
\expandafter\def\csname r@d:u8hit:prune_4x-baseline_resnet18\endcsname{$-$3.8}
\expandafter\def\csname r@d:u8hit:prune_4x-baseline_resnet18:abs\endcsname{3.8}
\expandafter\def\csname r@d:u8hit:prune_4x-baseline_resnet18:hi\endcsname{+2.2}
\expandafter\def\csname r@d:u8hit:prune_4x-baseline_resnet18:lo\endcsname{$-$9.9}
\expandafter\def\csname r@d:u8hit:prune_4x-dense_small_4x\endcsname{$-$3.8}
\expandafter\def\csname r@d:u8hit:prune_4x-dense_small_4x:abs\endcsname{3.8}
\expandafter\def\csname r@d:u8hit:prune_4x-dense_small_4x:hi\endcsname{$-$1.9}
\expandafter\def\csname r@d:u8hit:prune_4x-dense_small_4x:lo\endcsname{$-$5.6}
\expandafter\def\csname r@d:u8hit:prune_8x-baseline_resnet18\endcsname{$-$0.7}
\expandafter\def\csname r@d:u8hit:prune_8x-baseline_resnet18:abs\endcsname{0.7}
\expandafter\def\csname r@d:u8hit:prune_8x-baseline_resnet18:hi\endcsname{+1.1}
\expandafter\def\csname r@d:u8hit:prune_8x-baseline_resnet18:lo\endcsname{$-$2.5}
\expandafter\def\csname r@d:u8hit:prune_8x-dense_small_8x\endcsname{$-$0.2}
\expandafter\def\csname r@d:u8hit:prune_8x-dense_small_8x:abs\endcsname{0.2}
\expandafter\def\csname r@d:u8hit:prune_8x-dense_small_8x:hi\endcsname{+17.2}
\expandafter\def\csname r@d:u8hit:prune_8x-dense_small_8x:lo\endcsname{$-$17.6}
\expandafter\def\csname r@d:u8hit:quant_2x_fp16-baseline_resnet18\endcsname{+0.5}
\expandafter\def\csname r@d:u8hit:quant_2x_fp16-baseline_resnet18:abs\endcsname{0.5}
\expandafter\def\csname r@d:u8hit:quant_2x_fp16-baseline_resnet18:hi\endcsname{+2.2}
\expandafter\def\csname r@d:u8hit:quant_2x_fp16-baseline_resnet18:lo\endcsname{$-$1.3}
\expandafter\def\csname r@d:u8hit:quant_4x_int8-baseline_resnet18\endcsname{$-$1.5}
\expandafter\def\csname r@d:u8hit:quant_4x_int8-baseline_resnet18:abs\endcsname{1.5}
\expandafter\def\csname r@d:u8hit:quant_4x_int8-baseline_resnet18:hi\endcsname{+0.3}
\expandafter\def\csname r@d:u8hit:quant_4x_int8-baseline_resnet18:lo\endcsname{$-$3.2}
\expandafter\def\csname r@d:u8hit:quant_8x_int4-baseline_resnet18\endcsname{+3.2}
\expandafter\def\csname r@d:u8hit:quant_8x_int4-baseline_resnet18:abs\endcsname{3.2}
\expandafter\def\csname r@d:u8hit:quant_8x_int4-baseline_resnet18:hi\endcsname{+4.9}
\expandafter\def\csname r@d:u8hit:quant_8x_int4-baseline_resnet18:lo\endcsname{+1.6}
\expandafter\def\csname r@def1maskworst5:baseline_resnet18\endcsname{94.8}
\expandafter\def\csname r@def1maskworst5:baseline_resnet18:sd\endcsname{0.2}
\expandafter\def\csname r@def1maskworst5:dense_small_2x\endcsname{94.1}
\expandafter\def\csname r@def1maskworst5:dense_small_2x:sd\endcsname{0.2}
\expandafter\def\csname r@def1maskworst5:dense_small_4x\endcsname{93.8}
\expandafter\def\csname r@def1maskworst5:dense_small_4x:sd\endcsname{0.2}
\expandafter\def\csname r@def1maskworst5:dense_small_8x\endcsname{93.0}
\expandafter\def\csname r@def1maskworst5:dense_small_8x:sd\endcsname{0.2}
\expandafter\def\csname r@def1maskworst5:kd_2x\endcsname{95.0}
\expandafter\def\csname r@def1maskworst5:kd_2x:sd\endcsname{0.2}
\expandafter\def\csname r@def1maskworst5:kd_4x\endcsname{93.9}
\expandafter\def\csname r@def1maskworst5:kd_4x:sd\endcsname{0.2}
\expandafter\def\csname r@def1maskworst5:kd_8x\endcsname{93.5}
\expandafter\def\csname r@def1maskworst5:kd_8x:sd\endcsname{0.4}
\expandafter\def\csname r@def1maskworst5:prune_2x\endcsname{95.0}
\expandafter\def\csname r@def1maskworst5:prune_2x:sd\endcsname{0.3}
\expandafter\def\csname r@def1maskworst5:prune_4x\endcsname{94.9}
\expandafter\def\csname r@def1maskworst5:prune_4x:sd\endcsname{0.3}
\expandafter\def\csname r@def1maskworst5:prune_8x\endcsname{94.6}
\expandafter\def\csname r@def1maskworst5:prune_8x:sd\endcsname{0.4}
\expandafter\def\csname r@def1maskworst5:quant_2x_fp16\endcsname{94.8}
\expandafter\def\csname r@def1maskworst5:quant_2x_fp16:sd\endcsname{0.2}
\expandafter\def\csname r@def1maskworst5:quant_4x_int8\endcsname{94.7}
\expandafter\def\csname r@def1maskworst5:quant_4x_int8:sd\endcsname{0.3}
\expandafter\def\csname r@def1maskworst5:quant_8x_int4\endcsname{94.6}
\expandafter\def\csname r@def1maskworst5:quant_8x_int4:sd\endcsname{0.1}
\expandafter\def\csname r@def2mask5:baseline_resnet18\endcsname{95.3}
\expandafter\def\csname r@def2mask5:baseline_resnet18:sd\endcsname{0.1}
\expandafter\def\csname r@def2mask5:dense_small_2x\endcsname{94.8}
\expandafter\def\csname r@def2mask5:dense_small_2x:sd\endcsname{0.2}
\expandafter\def\csname r@def2mask5:dense_small_4x\endcsname{94.2}
\expandafter\def\csname r@def2mask5:dense_small_4x:sd\endcsname{0.3}
\expandafter\def\csname r@def2mask5:dense_small_8x\endcsname{93.4}
\expandafter\def\csname r@def2mask5:dense_small_8x:sd\endcsname{0.2}
\expandafter\def\csname r@def2mask5:kd_2x\endcsname{95.4}
\expandafter\def\csname r@def2mask5:kd_2x:sd\endcsname{0.2}
\expandafter\def\csname r@def2mask5:kd_4x\endcsname{94.6}
\expandafter\def\csname r@def2mask5:kd_4x:sd\endcsname{0.3}
\expandafter\def\csname r@def2mask5:kd_8x\endcsname{94.0}
\expandafter\def\csname r@def2mask5:kd_8x:sd\endcsname{0.2}
\expandafter\def\csname r@def2mask5:prune_2x\endcsname{95.1}
\expandafter\def\csname r@def2mask5:prune_2x:sd\endcsname{0.2}
\expandafter\def\csname r@def2mask5:prune_4x\endcsname{95.2}
\expandafter\def\csname r@def2mask5:prune_4x:sd\endcsname{0.4}
\expandafter\def\csname r@def2mask5:prune_8x\endcsname{95.0}
\expandafter\def\csname r@def2mask5:prune_8x:sd\endcsname{0.2}
\expandafter\def\csname r@def2mask5:quant_2x_fp16\endcsname{95.3}
\expandafter\def\csname r@def2mask5:quant_2x_fp16:sd\endcsname{0.1}
\expandafter\def\csname r@def2mask5:quant_4x_int8\endcsname{95.3}
\expandafter\def\csname r@def2mask5:quant_4x_int8:sd\endcsname{0.1}
\expandafter\def\csname r@def2mask5:quant_8x_int4\endcsname{95.1}
\expandafter\def\csname r@def2mask5:quant_8x_int4:sd\endcsname{0.2}
\expandafter\def\csname r@def2mask8:baseline_resnet18\endcsname{93.1}
\expandafter\def\csname r@def2mask8:baseline_resnet18:sd\endcsname{0.2}
\expandafter\def\csname r@def2mask8:dense_small_2x\endcsname{92.5}
\expandafter\def\csname r@def2mask8:dense_small_2x:sd\endcsname{0.0}
\expandafter\def\csname r@def2mask8:dense_small_4x\endcsname{91.8}
\expandafter\def\csname r@def2mask8:dense_small_4x:sd\endcsname{0.1}
\expandafter\def\csname r@def2mask8:dense_small_8x\endcsname{90.5}
\expandafter\def\csname r@def2mask8:dense_small_8x:sd\endcsname{0.2}
\expandafter\def\csname r@def2mask8:kd_2x\endcsname{93.1}
\expandafter\def\csname r@def2mask8:kd_2x:sd\endcsname{0.1}
\expandafter\def\csname r@def2mask8:kd_4x\endcsname{92.1}
\expandafter\def\csname r@def2mask8:kd_4x:sd\endcsname{0.3}
\expandafter\def\csname r@def2mask8:kd_8x\endcsname{91.4}
\expandafter\def\csname r@def2mask8:kd_8x:sd\endcsname{0.2}
\expandafter\def\csname r@def2mask8:prune_2x\endcsname{93.0}
\expandafter\def\csname r@def2mask8:prune_2x:sd\endcsname{0.2}
\expandafter\def\csname r@def2mask8:prune_4x\endcsname{93.1}
\expandafter\def\csname r@def2mask8:prune_4x:sd\endcsname{0.2}
\expandafter\def\csname r@def2mask8:prune_8x\endcsname{92.8}
\expandafter\def\csname r@def2mask8:prune_8x:sd\endcsname{0.1}
\expandafter\def\csname r@def2mask8:quant_2x_fp16\endcsname{93.1}
\expandafter\def\csname r@def2mask8:quant_2x_fp16:sd\endcsname{0.1}
\expandafter\def\csname r@def2mask8:quant_4x_int8\endcsname{93.1}
\expandafter\def\csname r@def2mask8:quant_4x_int8:sd\endcsname{0.2}
\expandafter\def\csname r@def2mask8:quant_8x_int4\endcsname{92.9}
\expandafter\def\csname r@def2mask8:quant_8x_int4:sd\endcsname{0.1}
\expandafter\def\csname r@defclean5pc:baseline_resnet18\endcsname{95.9}
\expandafter\def\csname r@defclean5pc:baseline_resnet18:sd\endcsname{0.3}
\expandafter\def\csname r@defclean5pc:dense_small_2x\endcsname{95.4}
\expandafter\def\csname r@defclean5pc:dense_small_2x:sd\endcsname{0.3}
\expandafter\def\csname r@defclean5pc:dense_small_4x\endcsname{95.1}
\expandafter\def\csname r@defclean5pc:dense_small_4x:sd\endcsname{0.6}
\expandafter\def\csname r@defclean5pc:dense_small_8x\endcsname{94.5}
\expandafter\def\csname r@defclean5pc:dense_small_8x:sd\endcsname{0.6}
\expandafter\def\csname r@defclean5pc:kd_2x\endcsname{96.1}
\expandafter\def\csname r@defclean5pc:kd_2x:sd\endcsname{0.4}
\expandafter\def\csname r@defclean5pc:kd_4x\endcsname{95.1}
\expandafter\def\csname r@defclean5pc:kd_4x:sd\endcsname{0.2}
\expandafter\def\csname r@defclean5pc:kd_8x\endcsname{94.8}
\expandafter\def\csname r@defclean5pc:kd_8x:sd\endcsname{0.2}
\expandafter\def\csname r@defclean5pc:prune_2x\endcsname{95.6}
\expandafter\def\csname r@defclean5pc:prune_2x:sd\endcsname{0.3}
\expandafter\def\csname r@defclean5pc:prune_4x\endcsname{95.8}
\expandafter\def\csname r@defclean5pc:prune_4x:sd\endcsname{0.5}
\expandafter\def\csname r@defclean5pc:prune_8x\endcsname{95.7}
\expandafter\def\csname r@defclean5pc:prune_8x:sd\endcsname{0.4}
\expandafter\def\csname r@defclean5pc:quant_2x_fp16\endcsname{95.9}
\expandafter\def\csname r@defclean5pc:quant_2x_fp16:sd\endcsname{0.3}
\expandafter\def\csname r@defclean5pc:quant_4x_int8\endcsname{96.0}
\expandafter\def\csname r@defclean5pc:quant_4x_int8:sd\endcsname{0.4}
\expandafter\def\csname r@defclean5pc:quant_8x_int4\endcsname{95.8}
\expandafter\def\csname r@defclean5pc:quant_8x_int4:sd\endcsname{0.2}
\expandafter\def\csname r@defclean:baseline_resnet18\endcsname{96.1}
\expandafter\def\csname r@defclean:baseline_resnet18:sd\endcsname{0.1}
\expandafter\def\csname r@defclean:dense_small_2x\endcsname{95.7}
\expandafter\def\csname r@defclean:dense_small_2x:sd\endcsname{0.1}
\expandafter\def\csname r@defclean:dense_small_4x\endcsname{95.1}
\expandafter\def\csname r@defclean:dense_small_4x:sd\endcsname{0.3}
\expandafter\def\csname r@defclean:dense_small_8x\endcsname{94.5}
\expandafter\def\csname r@defclean:dense_small_8x:sd\endcsname{0.1}
\expandafter\def\csname r@defclean:kd_2x\endcsname{96.1}
\expandafter\def\csname r@defclean:kd_2x:sd\endcsname{0.1}
\expandafter\def\csname r@defclean:kd_4x\endcsname{95.7}
\expandafter\def\csname r@defclean:kd_4x:sd\endcsname{0.1}
\expandafter\def\csname r@defclean:kd_8x\endcsname{94.9}
\expandafter\def\csname r@defclean:kd_8x:sd\endcsname{0.0}
\expandafter\def\csname r@defclean:prune_2x\endcsname{95.9}
\expandafter\def\csname r@defclean:prune_2x:sd\endcsname{0.2}
\expandafter\def\csname r@defclean:prune_4x\endcsname{96.1}
\expandafter\def\csname r@defclean:prune_4x:sd\endcsname{0.1}
\expandafter\def\csname r@defclean:prune_8x\endcsname{95.9}
\expandafter\def\csname r@defclean:prune_8x:sd\endcsname{0.2}
\expandafter\def\csname r@defclean:quant_2x_fp16\endcsname{96.1}
\expandafter\def\csname r@defclean:quant_2x_fp16:sd\endcsname{0.1}
\expandafter\def\csname r@defclean:quant_4x_int8\endcsname{96.1}
\expandafter\def\csname r@defclean:quant_4x_int8:sd\endcsname{0.1}
\expandafter\def\csname r@defclean:quant_8x_int4\endcsname{95.8}
\expandafter\def\csname r@defclean:quant_8x_int4:sd\endcsname{0.1}
\expandafter\def\csname r@gtsrb:b:cert5def:dense_small_4x-baseline\endcsname{$-$4.1}
\expandafter\def\csname r@gtsrb:b:cert5def:dense_small_4x-baseline:abs\endcsname{4.1}
\expandafter\def\csname r@gtsrb:b:cert5def:dense_small_4x-baseline:hi\endcsname{$-$2.7}
\expandafter\def\csname r@gtsrb:b:cert5def:dense_small_4x-baseline:lo\endcsname{$-$5.5}
\expandafter\def\csname r@gtsrb:b:cert5def:kd_4x-baseline\endcsname{$-$1.0}
\expandafter\def\csname r@gtsrb:b:cert5def:kd_4x-baseline:abs\endcsname{1.0}
\expandafter\def\csname r@gtsrb:b:cert5def:kd_4x-baseline:hi\endcsname{+0.2}
\expandafter\def\csname r@gtsrb:b:cert5def:kd_4x-baseline:lo\endcsname{$-$2.2}
\expandafter\def\csname r@gtsrb:b:cert5def:kd_4x-dense_small_4x\endcsname{+3.1}
\expandafter\def\csname r@gtsrb:b:cert5def:kd_4x-dense_small_4x:abs\endcsname{3.1}
\expandafter\def\csname r@gtsrb:b:cert5def:kd_4x-dense_small_4x:hi\endcsname{+4.5}
\expandafter\def\csname r@gtsrb:b:cert5def:kd_4x-dense_small_4x:lo\endcsname{+1.7}
\expandafter\def\csname r@gtsrb:b:cert5def:prune_4x-baseline\endcsname{+0.9}
\expandafter\def\csname r@gtsrb:b:cert5def:prune_4x-baseline:abs\endcsname{0.9}
\expandafter\def\csname r@gtsrb:b:cert5def:prune_4x-baseline:hi\endcsname{+1.9}
\expandafter\def\csname r@gtsrb:b:cert5def:prune_4x-baseline:lo\endcsname{$-$0.1}
\expandafter\def\csname r@gtsrb:b:cert5def:prune_4x-dense_small_4x\endcsname{+5.1}
\expandafter\def\csname r@gtsrb:b:cert5def:prune_4x-dense_small_4x:abs\endcsname{5.1}
\expandafter\def\csname r@gtsrb:b:cert5def:prune_4x-dense_small_4x:hi\endcsname{+6.5}
\expandafter\def\csname r@gtsrb:b:cert5def:prune_4x-dense_small_4x:lo\endcsname{+3.7}
\expandafter\def\csname r@gtsrb:b:cert5def:quant_4x_int8-baseline\endcsname{$-$0.1}
\expandafter\def\csname r@gtsrb:b:cert5def:quant_4x_int8-baseline:abs\endcsname{0.1}
\expandafter\def\csname r@gtsrb:b:cert5def:quant_4x_int8-baseline:hi\endcsname{+0.3}
\expandafter\def\csname r@gtsrb:b:cert5def:quant_4x_int8-baseline:lo\endcsname{$-$0.5}
\expandafter\def\csname r@gtsrb:b:cert5vanilla:dense_small_4x-baseline\endcsname{$-$1.5}
\expandafter\def\csname r@gtsrb:b:cert5vanilla:dense_small_4x-baseline:abs\endcsname{1.5}
\expandafter\def\csname r@gtsrb:b:cert5vanilla:dense_small_4x-baseline:hi\endcsname{$-$0.9}
\expandafter\def\csname r@gtsrb:b:cert5vanilla:dense_small_4x-baseline:lo\endcsname{$-$2.1}
\expandafter\def\csname r@gtsrb:b:cert5vanilla:kd_4x-baseline\endcsname{$-$1.1}
\expandafter\def\csname r@gtsrb:b:cert5vanilla:kd_4x-baseline:abs\endcsname{1.1}
\expandafter\def\csname r@gtsrb:b:cert5vanilla:kd_4x-baseline:hi\endcsname{$-$0.4}
\expandafter\def\csname r@gtsrb:b:cert5vanilla:kd_4x-baseline:lo\endcsname{$-$1.7}
\expandafter\def\csname r@gtsrb:b:cert5vanilla:kd_4x-dense_small_4x\endcsname{+0.4}
\expandafter\def\csname r@gtsrb:b:cert5vanilla:kd_4x-dense_small_4x:abs\endcsname{0.4}
\expandafter\def\csname r@gtsrb:b:cert5vanilla:kd_4x-dense_small_4x:hi\endcsname{+1.0}
\expandafter\def\csname r@gtsrb:b:cert5vanilla:kd_4x-dense_small_4x:lo\endcsname{$-$0.2}
\expandafter\def\csname r@gtsrb:b:cert5vanilla:prune_4x-baseline\endcsname{+0.3}
\expandafter\def\csname r@gtsrb:b:cert5vanilla:prune_4x-baseline:abs\endcsname{0.3}
\expandafter\def\csname r@gtsrb:b:cert5vanilla:prune_4x-baseline:hi\endcsname{+0.6}
\expandafter\def\csname r@gtsrb:b:cert5vanilla:prune_4x-baseline:lo\endcsname{$-$0.1}
\expandafter\def\csname r@gtsrb:b:cert5vanilla:prune_4x-dense_small_4x\endcsname{+1.7}
\expandafter\def\csname r@gtsrb:b:cert5vanilla:prune_4x-dense_small_4x:abs\endcsname{1.7}
\expandafter\def\csname r@gtsrb:b:cert5vanilla:prune_4x-dense_small_4x:hi\endcsname{+2.4}
\expandafter\def\csname r@gtsrb:b:cert5vanilla:prune_4x-dense_small_4x:lo\endcsname{+1.1}
\expandafter\def\csname r@gtsrb:b:cert5vanilla:quant_4x_int8-baseline\endcsname{+0.1}
\expandafter\def\csname r@gtsrb:b:cert5vanilla:quant_4x_int8-baseline:abs\endcsname{0.1}
\expandafter\def\csname r@gtsrb:b:cert5vanilla:quant_4x_int8-baseline:hi\endcsname{+0.2}
\expandafter\def\csname r@gtsrb:b:cert5vanilla:quant_4x_int8-baseline:lo\endcsname{$-$0.1}
\expandafter\def\csname r@gtsrb:b:cert8def:dense_small_4x-baseline\endcsname{$-$1.6}
\expandafter\def\csname r@gtsrb:b:cert8def:dense_small_4x-baseline:abs\endcsname{1.6}
\expandafter\def\csname r@gtsrb:b:cert8def:dense_small_4x-baseline:hi\endcsname{$-$0.3}
\expandafter\def\csname r@gtsrb:b:cert8def:dense_small_4x-baseline:lo\endcsname{$-$3.0}
\expandafter\def\csname r@gtsrb:b:cert8def:kd_4x-baseline\endcsname{$-$1.4}
\expandafter\def\csname r@gtsrb:b:cert8def:kd_4x-baseline:abs\endcsname{1.4}
\expandafter\def\csname r@gtsrb:b:cert8def:kd_4x-baseline:hi\endcsname{$-$0.3}
\expandafter\def\csname r@gtsrb:b:cert8def:kd_4x-baseline:lo\endcsname{$-$2.5}
\expandafter\def\csname r@gtsrb:b:cert8def:kd_4x-dense_small_4x\endcsname{+0.2}
\expandafter\def\csname r@gtsrb:b:cert8def:kd_4x-dense_small_4x:abs\endcsname{0.2}
\expandafter\def\csname r@gtsrb:b:cert8def:kd_4x-dense_small_4x:hi\endcsname{+1.5}
\expandafter\def\csname r@gtsrb:b:cert8def:kd_4x-dense_small_4x:lo\endcsname{$-$1.1}
\expandafter\def\csname r@gtsrb:b:cert8def:prune_4x-baseline\endcsname{+0.4}
\expandafter\def\csname r@gtsrb:b:cert8def:prune_4x-baseline:abs\endcsname{0.4}
\expandafter\def\csname r@gtsrb:b:cert8def:prune_4x-baseline:hi\endcsname{+1.3}
\expandafter\def\csname r@gtsrb:b:cert8def:prune_4x-baseline:lo\endcsname{$-$0.6}
\expandafter\def\csname r@gtsrb:b:cert8def:prune_4x-dense_small_4x\endcsname{+2.0}
\expandafter\def\csname r@gtsrb:b:cert8def:prune_4x-dense_small_4x:abs\endcsname{2.0}
\expandafter\def\csname r@gtsrb:b:cert8def:prune_4x-dense_small_4x:hi\endcsname{+3.3}
\expandafter\def\csname r@gtsrb:b:cert8def:prune_4x-dense_small_4x:lo\endcsname{+0.7}
\expandafter\def\csname r@gtsrb:b:cert8def:quant_4x_int8-baseline\endcsname{$-$0.1}
\expandafter\def\csname r@gtsrb:b:cert8def:quant_4x_int8-baseline:abs\endcsname{0.1}
\expandafter\def\csname r@gtsrb:b:cert8def:quant_4x_int8-baseline:hi\endcsname{+0.3}
\expandafter\def\csname r@gtsrb:b:cert8def:quant_4x_int8-baseline:lo\endcsname{$-$0.5}
\expandafter\def\csname r@gtsrb:b:cert8vanilla:dense_small_4x-baseline\endcsname{$-$0.5}
\expandafter\def\csname r@gtsrb:b:cert8vanilla:dense_small_4x-baseline:abs\endcsname{0.5}
\expandafter\def\csname r@gtsrb:b:cert8vanilla:dense_small_4x-baseline:hi\endcsname{$-$0.1}
\expandafter\def\csname r@gtsrb:b:cert8vanilla:dense_small_4x-baseline:lo\endcsname{$-$1.0}
\expandafter\def\csname r@gtsrb:b:cert8vanilla:kd_4x-baseline\endcsname{$-$1.0}
\expandafter\def\csname r@gtsrb:b:cert8vanilla:kd_4x-baseline:abs\endcsname{1.0}
\expandafter\def\csname r@gtsrb:b:cert8vanilla:kd_4x-baseline:hi\endcsname{$-$0.5}
\expandafter\def\csname r@gtsrb:b:cert8vanilla:kd_4x-baseline:lo\endcsname{$-$1.6}
\expandafter\def\csname r@gtsrb:b:cert8vanilla:kd_4x-dense_small_4x\endcsname{$-$0.5}
\expandafter\def\csname r@gtsrb:b:cert8vanilla:kd_4x-dense_small_4x:abs\endcsname{0.5}
\expandafter\def\csname r@gtsrb:b:cert8vanilla:kd_4x-dense_small_4x:hi\endcsname{$-$0.1}
\expandafter\def\csname r@gtsrb:b:cert8vanilla:kd_4x-dense_small_4x:lo\endcsname{$-$0.9}
\expandafter\def\csname r@gtsrb:b:cert8vanilla:prune_4x-baseline\endcsname{$-$0.2}
\expandafter\def\csname r@gtsrb:b:cert8vanilla:prune_4x-baseline:abs\endcsname{0.2}
\expandafter\def\csname r@gtsrb:b:cert8vanilla:prune_4x-baseline:hi\endcsname{+0.1}
\expandafter\def\csname r@gtsrb:b:cert8vanilla:prune_4x-baseline:lo\endcsname{$-$0.5}
\expandafter\def\csname r@gtsrb:b:cert8vanilla:prune_4x-dense_small_4x\endcsname{+0.3}
\expandafter\def\csname r@gtsrb:b:cert8vanilla:prune_4x-dense_small_4x:abs\endcsname{0.3}
\expandafter\def\csname r@gtsrb:b:cert8vanilla:prune_4x-dense_small_4x:hi\endcsname{+0.7}
\expandafter\def\csname r@gtsrb:b:cert8vanilla:prune_4x-dense_small_4x:lo\endcsname{$-$0.1}
\expandafter\def\csname r@gtsrb:b:cert8vanilla:quant_4x_int8-baseline\endcsname{+0.0}
\expandafter\def\csname r@gtsrb:b:cert8vanilla:quant_4x_int8-baseline:abs\endcsname{0.0}
\expandafter\def\csname r@gtsrb:b:cert8vanilla:quant_4x_int8-baseline:hi\endcsname{+0.1}
\expandafter\def\csname r@gtsrb:b:cert8vanilla:quant_4x_int8-baseline:lo\endcsname{+0.0}
\expandafter\def\csname r@gtsrb:cert5def:baseline\endcsname{58.3}
\expandafter\def\csname r@gtsrb:cert5def:baseline:sd\endcsname{0.3}
\expandafter\def\csname r@gtsrb:cert5def:dense_small_4x\endcsname{54.1}
\expandafter\def\csname r@gtsrb:cert5def:dense_small_4x:sd\endcsname{0.5}
\expandafter\def\csname r@gtsrb:cert5def:kd_4x\endcsname{57.3}
\expandafter\def\csname r@gtsrb:cert5def:kd_4x:sd\endcsname{1.0}
\expandafter\def\csname r@gtsrb:cert5def:prune_4x\endcsname{59.2}
\expandafter\def\csname r@gtsrb:cert5def:prune_4x:sd\endcsname{0.0}
\expandafter\def\csname r@gtsrb:cert5def:quant_4x_int8\endcsname{58.2}
\expandafter\def\csname r@gtsrb:cert5def:quant_4x_int8:sd\endcsname{0.2}
\expandafter\def\csname r@gtsrb:cert5vanilla:baseline\endcsname{6.3}
\expandafter\def\csname r@gtsrb:cert5vanilla:baseline:sd\endcsname{0.3}
\expandafter\def\csname r@gtsrb:cert5vanilla:dense_small_4x\endcsname{4.8}
\expandafter\def\csname r@gtsrb:cert5vanilla:dense_small_4x:sd\endcsname{1.2}
\expandafter\def\csname r@gtsrb:cert5vanilla:kd_4x\endcsname{5.2}
\expandafter\def\csname r@gtsrb:cert5vanilla:kd_4x:sd\endcsname{0.8}
\expandafter\def\csname r@gtsrb:cert5vanilla:prune_4x\endcsname{6.6}
\expandafter\def\csname r@gtsrb:cert5vanilla:prune_4x:sd\endcsname{0.5}
\expandafter\def\csname r@gtsrb:cert5vanilla:quant_4x_int8\endcsname{6.4}
\expandafter\def\csname r@gtsrb:cert5vanilla:quant_4x_int8:sd\endcsname{0.3}
\expandafter\def\csname r@gtsrb:cert8def:baseline\endcsname{31.1}
\expandafter\def\csname r@gtsrb:cert8def:baseline:sd\endcsname{0.7}
\expandafter\def\csname r@gtsrb:cert8def:dense_small_4x\endcsname{29.4}
\expandafter\def\csname r@gtsrb:cert8def:dense_small_4x:sd\endcsname{0.5}
\expandafter\def\csname r@gtsrb:cert8def:kd_4x\endcsname{29.7}
\expandafter\def\csname r@gtsrb:cert8def:kd_4x:sd\endcsname{0.9}
\expandafter\def\csname r@gtsrb:cert8def:prune_4x\endcsname{31.4}
\expandafter\def\csname r@gtsrb:cert8def:prune_4x:sd\endcsname{0.5}
\expandafter\def\csname r@gtsrb:cert8def:quant_4x_int8\endcsname{31.0}
\expandafter\def\csname r@gtsrb:cert8def:quant_4x_int8:sd\endcsname{0.8}
\expandafter\def\csname r@gtsrb:cert8vanilla:baseline\endcsname{2.2}
\expandafter\def\csname r@gtsrb:cert8vanilla:baseline:sd\endcsname{1.0}
\expandafter\def\csname r@gtsrb:cert8vanilla:dense_small_4x\endcsname{1.7}
\expandafter\def\csname r@gtsrb:cert8vanilla:dense_small_4x:sd\endcsname{1.4}
\expandafter\def\csname r@gtsrb:cert8vanilla:kd_4x\endcsname{1.2}
\expandafter\def\csname r@gtsrb:cert8vanilla:kd_4x:sd\endcsname{0.3}
\expandafter\def\csname r@gtsrb:cert8vanilla:prune_4x\endcsname{2.0}
\expandafter\def\csname r@gtsrb:cert8vanilla:prune_4x:sd\endcsname{1.5}
\expandafter\def\csname r@gtsrb:cert8vanilla:quant_4x_int8\endcsname{2.2}
\expandafter\def\csname r@gtsrb:cert8vanilla:quant_4x_int8:sd\endcsname{1.0}
\expandafter\def\csname r@gtsrb:clean:baseline\endcsname{99.0}
\expandafter\def\csname r@gtsrb:clean:baseline:sd\endcsname{0.2}
\expandafter\def\csname r@gtsrb:clean:dense_small_4x\endcsname{99.0}
\expandafter\def\csname r@gtsrb:clean:dense_small_4x:sd\endcsname{0.1}
\expandafter\def\csname r@gtsrb:clean:kd_4x\endcsname{98.9}
\expandafter\def\csname r@gtsrb:clean:kd_4x:sd\endcsname{0.3}
\expandafter\def\csname r@gtsrb:clean:prune_4x\endcsname{99.1}
\expandafter\def\csname r@gtsrb:clean:prune_4x:sd\endcsname{0.2}
\expandafter\def\csname r@gtsrb:clean:quant_4x_int8\endcsname{99.0}
\expandafter\def\csname r@gtsrb:clean:quant_4x_int8:sd\endcsname{0.2}
\expandafter\def\csname r@gtsrb:d:cert5def:dense_small_4x-baseline\endcsname{$-$4.1}
\expandafter\def\csname r@gtsrb:d:cert5def:dense_small_4x-baseline:abs\endcsname{4.1}
\expandafter\def\csname r@gtsrb:d:cert5def:dense_small_4x-baseline:hi\endcsname{$-$3.3}
\expandafter\def\csname r@gtsrb:d:cert5def:dense_small_4x-baseline:lo\endcsname{$-$5.0}
\expandafter\def\csname r@gtsrb:d:cert5def:kd_4x-baseline\endcsname{$-$1.0}
\expandafter\def\csname r@gtsrb:d:cert5def:kd_4x-baseline:abs\endcsname{1.0}
\expandafter\def\csname r@gtsrb:d:cert5def:kd_4x-baseline:hi\endcsname{+1.7}
\expandafter\def\csname r@gtsrb:d:cert5def:kd_4x-baseline:lo\endcsname{$-$3.7}
\expandafter\def\csname r@gtsrb:d:cert5def:kd_4x-dense_small_4x\endcsname{+3.1}
\expandafter\def\csname r@gtsrb:d:cert5def:kd_4x-dense_small_4x:abs\endcsname{3.1}
\expandafter\def\csname r@gtsrb:d:cert5def:kd_4x-dense_small_4x:hi\endcsname{+6.7}
\expandafter\def\csname r@gtsrb:d:cert5def:kd_4x-dense_small_4x:lo\endcsname{$-$0.5}
\expandafter\def\csname r@gtsrb:d:cert5def:prune_4x-baseline\endcsname{+0.9}
\expandafter\def\csname r@gtsrb:d:cert5def:prune_4x-baseline:abs\endcsname{0.9}
\expandafter\def\csname r@gtsrb:d:cert5def:prune_4x-baseline:hi\endcsname{+1.6}
\expandafter\def\csname r@gtsrb:d:cert5def:prune_4x-baseline:lo\endcsname{+0.3}
\expandafter\def\csname r@gtsrb:d:cert5def:prune_4x-dense_small_4x\endcsname{+5.1}
\expandafter\def\csname r@gtsrb:d:cert5def:prune_4x-dense_small_4x:abs\endcsname{5.1}
\expandafter\def\csname r@gtsrb:d:cert5def:prune_4x-dense_small_4x:hi\endcsname{+6.3}
\expandafter\def\csname r@gtsrb:d:cert5def:prune_4x-dense_small_4x:lo\endcsname{+3.8}
\expandafter\def\csname r@gtsrb:d:cert5def:quant_4x_int8-baseline\endcsname{$-$0.1}
\expandafter\def\csname r@gtsrb:d:cert5def:quant_4x_int8-baseline:abs\endcsname{0.1}
\expandafter\def\csname r@gtsrb:d:cert5def:quant_4x_int8-baseline:hi\endcsname{+0.3}
\expandafter\def\csname r@gtsrb:d:cert5def:quant_4x_int8-baseline:lo\endcsname{$-$0.5}
\expandafter\def\csname r@gtsrb:d:cert5gain:baseline\endcsname{+52.0}
\expandafter\def\csname r@gtsrb:d:cert5gain:baseline:abs\endcsname{52.0}
\expandafter\def\csname r@gtsrb:d:cert5gain:baseline:hi\endcsname{+53.2}
\expandafter\def\csname r@gtsrb:d:cert5gain:baseline:lo\endcsname{+50.7}
\expandafter\def\csname r@gtsrb:d:cert5gain:dense_small_4x\endcsname{+49.3}
\expandafter\def\csname r@gtsrb:d:cert5gain:dense_small_4x:abs\endcsname{49.3}
\expandafter\def\csname r@gtsrb:d:cert5gain:dense_small_4x:hi\endcsname{+52.2}
\expandafter\def\csname r@gtsrb:d:cert5gain:dense_small_4x:lo\endcsname{+46.4}
\expandafter\def\csname r@gtsrb:d:cert5gain:kd_4x\endcsname{+52.0}
\expandafter\def\csname r@gtsrb:d:cert5gain:kd_4x:abs\endcsname{52.0}
\expandafter\def\csname r@gtsrb:d:cert5gain:kd_4x:hi\endcsname{+55.2}
\expandafter\def\csname r@gtsrb:d:cert5gain:kd_4x:lo\endcsname{+48.9}
\expandafter\def\csname r@gtsrb:d:cert5gain:prune_4x\endcsname{+52.6}
\expandafter\def\csname r@gtsrb:d:cert5gain:prune_4x:abs\endcsname{52.6}
\expandafter\def\csname r@gtsrb:d:cert5gain:prune_4x:hi\endcsname{+53.9}
\expandafter\def\csname r@gtsrb:d:cert5gain:prune_4x:lo\endcsname{+51.4}
\expandafter\def\csname r@gtsrb:d:cert5gain:quant_4x_int8\endcsname{+51.8}
\expandafter\def\csname r@gtsrb:d:cert5gain:quant_4x_int8:abs\endcsname{51.8}
\expandafter\def\csname r@gtsrb:d:cert5gain:quant_4x_int8:hi\endcsname{+52.7}
\expandafter\def\csname r@gtsrb:d:cert5gain:quant_4x_int8:lo\endcsname{+50.9}
\expandafter\def\csname r@gtsrb:d:cert5vanilla:dense_small_4x-baseline\endcsname{$-$1.5}
\expandafter\def\csname r@gtsrb:d:cert5vanilla:dense_small_4x-baseline:abs\endcsname{1.5}
\expandafter\def\csname r@gtsrb:d:cert5vanilla:dense_small_4x-baseline:hi\endcsname{+1.4}
\expandafter\def\csname r@gtsrb:d:cert5vanilla:dense_small_4x-baseline:lo\endcsname{$-$4.4}
\expandafter\def\csname r@gtsrb:d:cert5vanilla:kd_4x-baseline\endcsname{$-$1.1}
\expandafter\def\csname r@gtsrb:d:cert5vanilla:kd_4x-baseline:abs\endcsname{1.1}
\expandafter\def\csname r@gtsrb:d:cert5vanilla:kd_4x-baseline:hi\endcsname{+0.4}
\expandafter\def\csname r@gtsrb:d:cert5vanilla:kd_4x-baseline:lo\endcsname{$-$2.5}
\expandafter\def\csname r@gtsrb:d:cert5vanilla:kd_4x-dense_small_4x\endcsname{+0.4}
\expandafter\def\csname r@gtsrb:d:cert5vanilla:kd_4x-dense_small_4x:abs\endcsname{0.4}
\expandafter\def\csname r@gtsrb:d:cert5vanilla:kd_4x-dense_small_4x:hi\endcsname{+2.7}
\expandafter\def\csname r@gtsrb:d:cert5vanilla:kd_4x-dense_small_4x:lo\endcsname{$-$1.9}
\expandafter\def\csname r@gtsrb:d:cert5vanilla:prune_4x-baseline\endcsname{+0.3}
\expandafter\def\csname r@gtsrb:d:cert5vanilla:prune_4x-baseline:abs\endcsname{0.3}
\expandafter\def\csname r@gtsrb:d:cert5vanilla:prune_4x-baseline:hi\endcsname{+0.9}
\expandafter\def\csname r@gtsrb:d:cert5vanilla:prune_4x-baseline:lo\endcsname{$-$0.4}
\expandafter\def\csname r@gtsrb:d:cert5vanilla:prune_4x-dense_small_4x\endcsname{+1.7}
\expandafter\def\csname r@gtsrb:d:cert5vanilla:prune_4x-dense_small_4x:abs\endcsname{1.7}
\expandafter\def\csname r@gtsrb:d:cert5vanilla:prune_4x-dense_small_4x:hi\endcsname{+4.7}
\expandafter\def\csname r@gtsrb:d:cert5vanilla:prune_4x-dense_small_4x:lo\endcsname{$-$1.2}
\expandafter\def\csname r@gtsrb:d:cert5vanilla:quant_4x_int8-baseline\endcsname{+0.1}
\expandafter\def\csname r@gtsrb:d:cert5vanilla:quant_4x_int8-baseline:abs\endcsname{0.1}
\expandafter\def\csname r@gtsrb:d:cert5vanilla:quant_4x_int8-baseline:hi\endcsname{+0.2}
\expandafter\def\csname r@gtsrb:d:cert5vanilla:quant_4x_int8-baseline:lo\endcsname{$-$0.1}
\expandafter\def\csname r@gtsrb:d:cert8def:dense_small_4x-baseline\endcsname{$-$1.6}
\expandafter\def\csname r@gtsrb:d:cert8def:dense_small_4x-baseline:abs\endcsname{1.6}
\expandafter\def\csname r@gtsrb:d:cert8def:dense_small_4x-baseline:hi\endcsname{$-$0.7}
\expandafter\def\csname r@gtsrb:d:cert8def:dense_small_4x-baseline:lo\endcsname{$-$2.6}
\expandafter\def\csname r@gtsrb:d:cert8def:kd_4x-baseline\endcsname{$-$1.4}
\expandafter\def\csname r@gtsrb:d:cert8def:kd_4x-baseline:abs\endcsname{1.4}
\expandafter\def\csname r@gtsrb:d:cert8def:kd_4x-baseline:hi\endcsname{+0.9}
\expandafter\def\csname r@gtsrb:d:cert8def:kd_4x-baseline:lo\endcsname{$-$3.7}
\expandafter\def\csname r@gtsrb:d:cert8def:kd_4x-dense_small_4x\endcsname{+0.2}
\expandafter\def\csname r@gtsrb:d:cert8def:kd_4x-dense_small_4x:abs\endcsname{0.2}
\expandafter\def\csname r@gtsrb:d:cert8def:kd_4x-dense_small_4x:hi\endcsname{+3.0}
\expandafter\def\csname r@gtsrb:d:cert8def:kd_4x-dense_small_4x:lo\endcsname{$-$2.5}
\expandafter\def\csname r@gtsrb:d:cert8def:prune_4x-baseline\endcsname{+0.4}
\expandafter\def\csname r@gtsrb:d:cert8def:prune_4x-baseline:abs\endcsname{0.4}
\expandafter\def\csname r@gtsrb:d:cert8def:prune_4x-baseline:hi\endcsname{+2.4}
\expandafter\def\csname r@gtsrb:d:cert8def:prune_4x-baseline:lo\endcsname{$-$1.6}
\expandafter\def\csname r@gtsrb:d:cert8def:prune_4x-dense_small_4x\endcsname{+2.0}
\expandafter\def\csname r@gtsrb:d:cert8def:prune_4x-dense_small_4x:abs\endcsname{2.0}
\expandafter\def\csname r@gtsrb:d:cert8def:prune_4x-dense_small_4x:hi\endcsname{+3.1}
\expandafter\def\csname r@gtsrb:d:cert8def:prune_4x-dense_small_4x:lo\endcsname{+0.9}
\expandafter\def\csname r@gtsrb:d:cert8def:quant_4x_int8-baseline\endcsname{$-$0.1}
\expandafter\def\csname r@gtsrb:d:cert8def:quant_4x_int8-baseline:abs\endcsname{0.1}
\expandafter\def\csname r@gtsrb:d:cert8def:quant_4x_int8-baseline:hi\endcsname{+0.9}
\expandafter\def\csname r@gtsrb:d:cert8def:quant_4x_int8-baseline:lo\endcsname{$-$1.0}
\expandafter\def\csname r@gtsrb:d:cert8gain:baseline\endcsname{+28.9}
\expandafter\def\csname r@gtsrb:d:cert8gain:baseline:abs\endcsname{28.9}
\expandafter\def\csname r@gtsrb:d:cert8gain:baseline:hi\endcsname{+32.6}
\expandafter\def\csname r@gtsrb:d:cert8gain:baseline:lo\endcsname{+25.1}
\expandafter\def\csname r@gtsrb:d:cert8gain:dense_small_4x\endcsname{+27.7}
\expandafter\def\csname r@gtsrb:d:cert8gain:dense_small_4x:abs\endcsname{27.7}
\expandafter\def\csname r@gtsrb:d:cert8gain:dense_small_4x:hi\endcsname{+30.1}
\expandafter\def\csname r@gtsrb:d:cert8gain:dense_small_4x:lo\endcsname{+25.3}
\expandafter\def\csname r@gtsrb:d:cert8gain:kd_4x\endcsname{+28.5}
\expandafter\def\csname r@gtsrb:d:cert8gain:kd_4x:abs\endcsname{28.5}
\expandafter\def\csname r@gtsrb:d:cert8gain:kd_4x:hi\endcsname{+31.3}
\expandafter\def\csname r@gtsrb:d:cert8gain:kd_4x:lo\endcsname{+25.7}
\expandafter\def\csname r@gtsrb:d:cert8gain:prune_4x\endcsname{+29.4}
\expandafter\def\csname r@gtsrb:d:cert8gain:prune_4x:abs\endcsname{29.4}
\expandafter\def\csname r@gtsrb:d:cert8gain:prune_4x:hi\endcsname{+34.3}
\expandafter\def\csname r@gtsrb:d:cert8gain:prune_4x:lo\endcsname{+24.6}
\expandafter\def\csname r@gtsrb:d:cert8gain:quant_4x_int8\endcsname{+28.8}
\expandafter\def\csname r@gtsrb:d:cert8gain:quant_4x_int8:abs\endcsname{28.8}
\expandafter\def\csname r@gtsrb:d:cert8gain:quant_4x_int8:hi\endcsname{+33.1}
\expandafter\def\csname r@gtsrb:d:cert8gain:quant_4x_int8:lo\endcsname{+24.4}
\expandafter\def\csname r@gtsrb:d:cert8vanilla:dense_small_4x-baseline\endcsname{$-$0.5}
\expandafter\def\csname r@gtsrb:d:cert8vanilla:dense_small_4x-baseline:abs\endcsname{0.5}
\expandafter\def\csname r@gtsrb:d:cert8vanilla:dense_small_4x-baseline:hi\endcsname{+4.7}
\expandafter\def\csname r@gtsrb:d:cert8vanilla:dense_small_4x-baseline:lo\endcsname{$-$5.7}
\expandafter\def\csname r@gtsrb:d:cert8vanilla:kd_4x-baseline\endcsname{$-$1.0}
\expandafter\def\csname r@gtsrb:d:cert8vanilla:kd_4x-baseline:abs\endcsname{1.0}
\expandafter\def\csname r@gtsrb:d:cert8vanilla:kd_4x-baseline:hi\endcsname{+2.0}
\expandafter\def\csname r@gtsrb:d:cert8vanilla:kd_4x-baseline:lo\endcsname{$-$4.0}
\expandafter\def\csname r@gtsrb:d:cert8vanilla:kd_4x-dense_small_4x\endcsname{$-$0.5}
\expandafter\def\csname r@gtsrb:d:cert8vanilla:kd_4x-dense_small_4x:abs\endcsname{0.5}
\expandafter\def\csname r@gtsrb:d:cert8vanilla:kd_4x-dense_small_4x:hi\endcsname{+2.8}
\expandafter\def\csname r@gtsrb:d:cert8vanilla:kd_4x-dense_small_4x:lo\endcsname{$-$3.8}
\expandafter\def\csname r@gtsrb:d:cert8vanilla:prune_4x-baseline\endcsname{$-$0.2}
\expandafter\def\csname r@gtsrb:d:cert8vanilla:prune_4x-baseline:abs\endcsname{0.2}
\expandafter\def\csname r@gtsrb:d:cert8vanilla:prune_4x-baseline:hi\endcsname{+1.6}
\expandafter\def\csname r@gtsrb:d:cert8vanilla:prune_4x-baseline:lo\endcsname{$-$2.0}
\expandafter\def\csname r@gtsrb:d:cert8vanilla:prune_4x-dense_small_4x\endcsname{+0.3}
\expandafter\def\csname r@gtsrb:d:cert8vanilla:prune_4x-dense_small_4x:abs\endcsname{0.3}
\expandafter\def\csname r@gtsrb:d:cert8vanilla:prune_4x-dense_small_4x:hi\endcsname{+6.0}
\expandafter\def\csname r@gtsrb:d:cert8vanilla:prune_4x-dense_small_4x:lo\endcsname{$-$5.4}
\expandafter\def\csname r@gtsrb:d:cert8vanilla:quant_4x_int8-baseline\endcsname{+0.0}
\expandafter\def\csname r@gtsrb:d:cert8vanilla:quant_4x_int8-baseline:abs\endcsname{0.0}
\expandafter\def\csname r@gtsrb:d:cert8vanilla:quant_4x_int8-baseline:hi\endcsname{+0.2}
\expandafter\def\csname r@gtsrb:d:cert8vanilla:quant_4x_int8-baseline:lo\endcsname{$-$0.1}
\expandafter\def\csname r@gtsrb:d:clean:dense_small_4x-baseline\endcsname{$-$0.0}
\expandafter\def\csname r@gtsrb:d:clean:dense_small_4x-baseline:abs\endcsname{0.0}
\expandafter\def\csname r@gtsrb:d:clean:dense_small_4x-baseline:hi\endcsname{+0.8}
\expandafter\def\csname r@gtsrb:d:clean:dense_small_4x-baseline:lo\endcsname{$-$0.8}
\expandafter\def\csname r@gtsrb:d:clean:kd_4x-baseline\endcsname{$-$0.1}
\expandafter\def\csname r@gtsrb:d:clean:kd_4x-baseline:abs\endcsname{0.1}
\expandafter\def\csname r@gtsrb:d:clean:kd_4x-baseline:hi\endcsname{+0.8}
\expandafter\def\csname r@gtsrb:d:clean:kd_4x-baseline:lo\endcsname{$-$1.1}
\expandafter\def\csname r@gtsrb:d:clean:kd_4x-dense_small_4x\endcsname{$-$0.1}
\expandafter\def\csname r@gtsrb:d:clean:kd_4x-dense_small_4x:abs\endcsname{0.1}
\expandafter\def\csname r@gtsrb:d:clean:kd_4x-dense_small_4x:hi\endcsname{+0.8}
\expandafter\def\csname r@gtsrb:d:clean:kd_4x-dense_small_4x:lo\endcsname{$-$1.0}
\expandafter\def\csname r@gtsrb:d:clean:prune_4x-baseline\endcsname{+0.1}
\expandafter\def\csname r@gtsrb:d:clean:prune_4x-baseline:abs\endcsname{0.1}
\expandafter\def\csname r@gtsrb:d:clean:prune_4x-baseline:hi\endcsname{+0.2}
\expandafter\def\csname r@gtsrb:d:clean:prune_4x-baseline:lo\endcsname{$-$0.1}
\expandafter\def\csname r@gtsrb:d:clean:prune_4x-dense_small_4x\endcsname{+0.1}
\expandafter\def\csname r@gtsrb:d:clean:prune_4x-dense_small_4x:abs\endcsname{0.1}
\expandafter\def\csname r@gtsrb:d:clean:prune_4x-dense_small_4x:hi\endcsname{+1.0}
\expandafter\def\csname r@gtsrb:d:clean:prune_4x-dense_small_4x:lo\endcsname{$-$0.9}
\expandafter\def\csname r@gtsrb:d:clean:quant_4x_int8-baseline\endcsname{$-$0.0}
\expandafter\def\csname r@gtsrb:d:clean:quant_4x_int8-baseline:abs\endcsname{0.0}
\expandafter\def\csname r@gtsrb:d:clean:quant_4x_int8-baseline:hi\endcsname{+0.0}
\expandafter\def\csname r@gtsrb:d:clean:quant_4x_int8-baseline:lo\endcsname{$-$0.0}
\expandafter\def\csname r@gtsrb:d:defclean:dense_small_4x-baseline\endcsname{+0.2}
\expandafter\def\csname r@gtsrb:d:defclean:dense_small_4x-baseline:abs\endcsname{0.2}
\expandafter\def\csname r@gtsrb:d:defclean:dense_small_4x-baseline:hi\endcsname{+0.6}
\expandafter\def\csname r@gtsrb:d:defclean:dense_small_4x-baseline:lo\endcsname{$-$0.3}
\expandafter\def\csname r@gtsrb:d:defclean:kd_4x-baseline\endcsname{+0.3}
\expandafter\def\csname r@gtsrb:d:defclean:kd_4x-baseline:abs\endcsname{0.3}
\expandafter\def\csname r@gtsrb:d:defclean:kd_4x-baseline:hi\endcsname{+0.7}
\expandafter\def\csname r@gtsrb:d:defclean:kd_4x-baseline:lo\endcsname{$-$0.2}
\expandafter\def\csname r@gtsrb:d:defclean:kd_4x-dense_small_4x\endcsname{+0.1}
\expandafter\def\csname r@gtsrb:d:defclean:kd_4x-dense_small_4x:abs\endcsname{0.1}
\expandafter\def\csname r@gtsrb:d:defclean:kd_4x-dense_small_4x:hi\endcsname{+0.2}
\expandafter\def\csname r@gtsrb:d:defclean:kd_4x-dense_small_4x:lo\endcsname{$-$0.0}
\expandafter\def\csname r@gtsrb:d:defclean:prune_4x-baseline\endcsname{+0.0}
\expandafter\def\csname r@gtsrb:d:defclean:prune_4x-baseline:abs\endcsname{0.0}
\expandafter\def\csname r@gtsrb:d:defclean:prune_4x-baseline:hi\endcsname{+0.6}
\expandafter\def\csname r@gtsrb:d:defclean:prune_4x-baseline:lo\endcsname{$-$0.6}
\expandafter\def\csname r@gtsrb:d:defclean:prune_4x-dense_small_4x\endcsname{$-$0.1}
\expandafter\def\csname r@gtsrb:d:defclean:prune_4x-dense_small_4x:abs\endcsname{0.1}
\expandafter\def\csname r@gtsrb:d:defclean:prune_4x-dense_small_4x:hi\endcsname{+0.3}
\expandafter\def\csname r@gtsrb:d:defclean:prune_4x-dense_small_4x:lo\endcsname{$-$0.6}
\expandafter\def\csname r@gtsrb:d:defclean:quant_4x_int8-baseline\endcsname{+0.0}
\expandafter\def\csname r@gtsrb:d:defclean:quant_4x_int8-baseline:abs\endcsname{0.0}
\expandafter\def\csname r@gtsrb:d:defclean:quant_4x_int8-baseline:hi\endcsname{+0.1}
\expandafter\def\csname r@gtsrb:d:defclean:quant_4x_int8-baseline:lo\endcsname{$-$0.0}
\expandafter\def\csname r@gtsrb:d:l5robust:dense_small_4x-baseline\endcsname{$-$4.0}
\expandafter\def\csname r@gtsrb:d:l5robust:dense_small_4x-baseline:abs\endcsname{4.0}
\expandafter\def\csname r@gtsrb:d:l5robust:dense_small_4x-baseline:hi\endcsname{+5.2}
\expandafter\def\csname r@gtsrb:d:l5robust:dense_small_4x-baseline:lo\endcsname{$-$13.2}
\expandafter\def\csname r@gtsrb:d:l5robust:kd_4x-baseline\endcsname{+6.3}
\expandafter\def\csname r@gtsrb:d:l5robust:kd_4x-baseline:abs\endcsname{6.3}
\expandafter\def\csname r@gtsrb:d:l5robust:kd_4x-baseline:hi\endcsname{+8.5}
\expandafter\def\csname r@gtsrb:d:l5robust:kd_4x-baseline:lo\endcsname{+4.1}
\expandafter\def\csname r@gtsrb:d:l5robust:kd_4x-dense_small_4x\endcsname{+10.3}
\expandafter\def\csname r@gtsrb:d:l5robust:kd_4x-dense_small_4x:abs\endcsname{10.3}
\expandafter\def\csname r@gtsrb:d:l5robust:kd_4x-dense_small_4x:hi\endcsname{+17.4}
\expandafter\def\csname r@gtsrb:d:l5robust:kd_4x-dense_small_4x:lo\endcsname{+3.2}
\expandafter\def\csname r@gtsrb:d:l5robust:prune_4x-baseline\endcsname{$-$0.1}
\expandafter\def\csname r@gtsrb:d:l5robust:prune_4x-baseline:abs\endcsname{0.1}
\expandafter\def\csname r@gtsrb:d:l5robust:prune_4x-baseline:hi\endcsname{+4.4}
\expandafter\def\csname r@gtsrb:d:l5robust:prune_4x-baseline:lo\endcsname{$-$4.5}
\expandafter\def\csname r@gtsrb:d:l5robust:prune_4x-dense_small_4x\endcsname{+3.9}
\expandafter\def\csname r@gtsrb:d:l5robust:prune_4x-dense_small_4x:abs\endcsname{3.9}
\expandafter\def\csname r@gtsrb:d:l5robust:prune_4x-dense_small_4x:hi\endcsname{+15.9}
\expandafter\def\csname r@gtsrb:d:l5robust:prune_4x-dense_small_4x:lo\endcsname{$-$8.0}
\expandafter\def\csname r@gtsrb:d:l5robust:quant_4x_int8-baseline\endcsname{$-$1.6}
\expandafter\def\csname r@gtsrb:d:l5robust:quant_4x_int8-baseline:abs\endcsname{1.6}
\expandafter\def\csname r@gtsrb:d:l5robust:quant_4x_int8-baseline:hi\endcsname{+6.4}
\expandafter\def\csname r@gtsrb:d:l5robust:quant_4x_int8-baseline:lo\endcsname{$-$9.6}
\expandafter\def\csname r@gtsrb:d:l5tgthit:dense_small_4x-baseline\endcsname{+1.6}
\expandafter\def\csname r@gtsrb:d:l5tgthit:dense_small_4x-baseline:abs\endcsname{1.6}
\expandafter\def\csname r@gtsrb:d:l5tgthit:dense_small_4x-baseline:hi\endcsname{+6.9}
\expandafter\def\csname r@gtsrb:d:l5tgthit:dense_small_4x-baseline:lo\endcsname{$-$3.8}
\expandafter\def\csname r@gtsrb:d:l5tgthit:kd_4x-baseline\endcsname{$-$1.1}
\expandafter\def\csname r@gtsrb:d:l5tgthit:kd_4x-baseline:abs\endcsname{1.1}
\expandafter\def\csname r@gtsrb:d:l5tgthit:kd_4x-baseline:hi\endcsname{+5.3}
\expandafter\def\csname r@gtsrb:d:l5tgthit:kd_4x-baseline:lo\endcsname{$-$7.4}
\expandafter\def\csname r@gtsrb:d:l5tgthit:kd_4x-dense_small_4x\endcsname{$-$2.6}
\expandafter\def\csname r@gtsrb:d:l5tgthit:kd_4x-dense_small_4x:abs\endcsname{2.6}
\expandafter\def\csname r@gtsrb:d:l5tgthit:kd_4x-dense_small_4x:hi\endcsname{$-$1.2}
\expandafter\def\csname r@gtsrb:d:l5tgthit:kd_4x-dense_small_4x:lo\endcsname{$-$4.0}
\expandafter\def\csname r@gtsrb:d:l5tgthit:prune_4x-baseline\endcsname{$-$0.6}
\expandafter\def\csname r@gtsrb:d:l5tgthit:prune_4x-baseline:abs\endcsname{0.6}
\expandafter\def\csname r@gtsrb:d:l5tgthit:prune_4x-baseline:hi\endcsname{+2.7}
\expandafter\def\csname r@gtsrb:d:l5tgthit:prune_4x-baseline:lo\endcsname{$-$3.8}
\expandafter\def\csname r@gtsrb:d:l5tgthit:prune_4x-dense_small_4x\endcsname{$-$2.1}
\expandafter\def\csname r@gtsrb:d:l5tgthit:prune_4x-dense_small_4x:abs\endcsname{2.1}
\expandafter\def\csname r@gtsrb:d:l5tgthit:prune_4x-dense_small_4x:hi\endcsname{+4.9}
\expandafter\def\csname r@gtsrb:d:l5tgthit:prune_4x-dense_small_4x:lo\endcsname{$-$9.2}
\expandafter\def\csname r@gtsrb:d:l5tgthit:quant_4x_int8-baseline\endcsname{+0.2}
\expandafter\def\csname r@gtsrb:d:l5tgthit:quant_4x_int8-baseline:abs\endcsname{0.2}
\expandafter\def\csname r@gtsrb:d:l5tgthit:quant_4x_int8-baseline:hi\endcsname{+2.2}
\expandafter\def\csname r@gtsrb:d:l5tgthit:quant_4x_int8-baseline:lo\endcsname{$-$1.8}
\expandafter\def\csname r@gtsrb:d:l8robust:dense_small_4x-baseline\endcsname{$-$0.6}
\expandafter\def\csname r@gtsrb:d:l8robust:dense_small_4x-baseline:abs\endcsname{0.6}
\expandafter\def\csname r@gtsrb:d:l8robust:dense_small_4x-baseline:hi\endcsname{+2.2}
\expandafter\def\csname r@gtsrb:d:l8robust:dense_small_4x-baseline:lo\endcsname{$-$3.4}
\expandafter\def\csname r@gtsrb:d:l8robust:kd_4x-baseline\endcsname{+5.4}
\expandafter\def\csname r@gtsrb:d:l8robust:kd_4x-baseline:abs\endcsname{5.4}
\expandafter\def\csname r@gtsrb:d:l8robust:kd_4x-baseline:hi\endcsname{+11.4}
\expandafter\def\csname r@gtsrb:d:l8robust:kd_4x-baseline:lo\endcsname{$-$0.6}
\expandafter\def\csname r@gtsrb:d:l8robust:kd_4x-dense_small_4x\endcsname{+6.0}
\expandafter\def\csname r@gtsrb:d:l8robust:kd_4x-dense_small_4x:abs\endcsname{6.0}
\expandafter\def\csname r@gtsrb:d:l8robust:kd_4x-dense_small_4x:hi\endcsname{+14.6}
\expandafter\def\csname r@gtsrb:d:l8robust:kd_4x-dense_small_4x:lo\endcsname{$-$2.6}
\expandafter\def\csname r@gtsrb:d:l8robust:prune_4x-baseline\endcsname{$-$0.0}
\expandafter\def\csname r@gtsrb:d:l8robust:prune_4x-baseline:abs\endcsname{0.0}
\expandafter\def\csname r@gtsrb:d:l8robust:prune_4x-baseline:hi\endcsname{+1.1}
\expandafter\def\csname r@gtsrb:d:l8robust:prune_4x-baseline:lo\endcsname{$-$1.2}
\expandafter\def\csname r@gtsrb:d:l8robust:prune_4x-dense_small_4x\endcsname{+0.6}
\expandafter\def\csname r@gtsrb:d:l8robust:prune_4x-dense_small_4x:abs\endcsname{0.6}
\expandafter\def\csname r@gtsrb:d:l8robust:prune_4x-dense_small_4x:hi\endcsname{+4.3}
\expandafter\def\csname r@gtsrb:d:l8robust:prune_4x-dense_small_4x:lo\endcsname{$-$3.2}
\expandafter\def\csname r@gtsrb:d:l8robust:quant_4x_int8-baseline\endcsname{$-$0.3}
\expandafter\def\csname r@gtsrb:d:l8robust:quant_4x_int8-baseline:abs\endcsname{0.3}
\expandafter\def\csname r@gtsrb:d:l8robust:quant_4x_int8-baseline:hi\endcsname{+1.2}
\expandafter\def\csname r@gtsrb:d:l8robust:quant_4x_int8-baseline:lo\endcsname{$-$1.8}
\expandafter\def\csname r@gtsrb:d:l8tgthit:dense_small_4x-baseline\endcsname{+1.2}
\expandafter\def\csname r@gtsrb:d:l8tgthit:dense_small_4x-baseline:abs\endcsname{1.2}
\expandafter\def\csname r@gtsrb:d:l8tgthit:dense_small_4x-baseline:hi\endcsname{+13.8}
\expandafter\def\csname r@gtsrb:d:l8tgthit:dense_small_4x-baseline:lo\endcsname{$-$11.4}
\expandafter\def\csname r@gtsrb:d:l8tgthit:kd_4x-baseline\endcsname{$-$4.2}
\expandafter\def\csname r@gtsrb:d:l8tgthit:kd_4x-baseline:abs\endcsname{4.2}
\expandafter\def\csname r@gtsrb:d:l8tgthit:kd_4x-baseline:hi\endcsname{+6.5}
\expandafter\def\csname r@gtsrb:d:l8tgthit:kd_4x-baseline:lo\endcsname{$-$15.0}
\expandafter\def\csname r@gtsrb:d:l8tgthit:kd_4x-dense_small_4x\endcsname{$-$5.4}
\expandafter\def\csname r@gtsrb:d:l8tgthit:kd_4x-dense_small_4x:abs\endcsname{5.4}
\expandafter\def\csname r@gtsrb:d:l8tgthit:kd_4x-dense_small_4x:hi\endcsname{$-$0.6}
\expandafter\def\csname r@gtsrb:d:l8tgthit:kd_4x-dense_small_4x:lo\endcsname{$-$10.1}
\expandafter\def\csname r@gtsrb:d:l8tgthit:prune_4x-baseline\endcsname{+0.3}
\expandafter\def\csname r@gtsrb:d:l8tgthit:prune_4x-baseline:abs\endcsname{0.3}
\expandafter\def\csname r@gtsrb:d:l8tgthit:prune_4x-baseline:hi\endcsname{+2.4}
\expandafter\def\csname r@gtsrb:d:l8tgthit:prune_4x-baseline:lo\endcsname{$-$1.8}
\expandafter\def\csname r@gtsrb:d:l8tgthit:prune_4x-dense_small_4x\endcsname{$-$0.9}
\expandafter\def\csname r@gtsrb:d:l8tgthit:prune_4x-dense_small_4x:abs\endcsname{0.9}
\expandafter\def\csname r@gtsrb:d:l8tgthit:prune_4x-dense_small_4x:hi\endcsname{+11.0}
\expandafter\def\csname r@gtsrb:d:l8tgthit:prune_4x-dense_small_4x:lo\endcsname{$-$12.7}
\expandafter\def\csname r@gtsrb:d:l8tgthit:quant_4x_int8-baseline\endcsname{+0.4}
\expandafter\def\csname r@gtsrb:d:l8tgthit:quant_4x_int8-baseline:abs\endcsname{0.4}
\expandafter\def\csname r@gtsrb:d:l8tgthit:quant_4x_int8-baseline:hi\endcsname{+2.2}
\expandafter\def\csname r@gtsrb:d:l8tgthit:quant_4x_int8-baseline:lo\endcsname{$-$1.3}
\expandafter\def\csname r@gtsrb:d:noise8acc:dense_small_4x-baseline\endcsname{$-$0.1}
\expandafter\def\csname r@gtsrb:d:noise8acc:dense_small_4x-baseline:abs\endcsname{0.1}
\expandafter\def\csname r@gtsrb:d:noise8acc:dense_small_4x-baseline:hi\endcsname{+1.1}
\expandafter\def\csname r@gtsrb:d:noise8acc:dense_small_4x-baseline:lo\endcsname{$-$1.4}
\expandafter\def\csname r@gtsrb:d:noise8acc:kd_4x-baseline\endcsname{$-$0.3}
\expandafter\def\csname r@gtsrb:d:noise8acc:kd_4x-baseline:abs\endcsname{0.3}
\expandafter\def\csname r@gtsrb:d:noise8acc:kd_4x-baseline:hi\endcsname{+1.2}
\expandafter\def\csname r@gtsrb:d:noise8acc:kd_4x-baseline:lo\endcsname{$-$1.8}
\expandafter\def\csname r@gtsrb:d:noise8acc:kd_4x-dense_small_4x\endcsname{$-$0.1}
\expandafter\def\csname r@gtsrb:d:noise8acc:kd_4x-dense_small_4x:abs\endcsname{0.1}
\expandafter\def\csname r@gtsrb:d:noise8acc:kd_4x-dense_small_4x:hi\endcsname{+0.4}
\expandafter\def\csname r@gtsrb:d:noise8acc:kd_4x-dense_small_4x:lo\endcsname{$-$0.7}
\expandafter\def\csname r@gtsrb:d:noise8acc:prune_4x-baseline\endcsname{+0.2}
\expandafter\def\csname r@gtsrb:d:noise8acc:prune_4x-baseline:abs\endcsname{0.2}
\expandafter\def\csname r@gtsrb:d:noise8acc:prune_4x-baseline:hi\endcsname{+0.3}
\expandafter\def\csname r@gtsrb:d:noise8acc:prune_4x-baseline:lo\endcsname{+0.0}
\expandafter\def\csname r@gtsrb:d:noise8acc:prune_4x-dense_small_4x\endcsname{+0.3}
\expandafter\def\csname r@gtsrb:d:noise8acc:prune_4x-dense_small_4x:abs\endcsname{0.3}
\expandafter\def\csname r@gtsrb:d:noise8acc:prune_4x-dense_small_4x:hi\endcsname{+1.6}
\expandafter\def\csname r@gtsrb:d:noise8acc:prune_4x-dense_small_4x:lo\endcsname{$-$1.1}
\expandafter\def\csname r@gtsrb:d:noise8acc:quant_4x_int8-baseline\endcsname{+0.0}
\expandafter\def\csname r@gtsrb:d:noise8acc:quant_4x_int8-baseline:abs\endcsname{0.0}
\expandafter\def\csname r@gtsrb:d:noise8acc:quant_4x_int8-baseline:hi\endcsname{+0.1}
\expandafter\def\csname r@gtsrb:d:noise8acc:quant_4x_int8-baseline:lo\endcsname{$-$0.1}
\expandafter\def\csname r@gtsrb:d:tl5noisefulltocomp:kd_4x-dense_small_4x\endcsname{+1.6}
\expandafter\def\csname r@gtsrb:d:tl5noisefulltocomp:kd_4x-dense_small_4x:abs\endcsname{1.6}
\expandafter\def\csname r@gtsrb:d:tl5noisefulltocomp:kd_4x-dense_small_4x:hi\endcsname{+5.6}
\expandafter\def\csname r@gtsrb:d:tl5noisefulltocomp:kd_4x-dense_small_4x:lo\endcsname{$-$2.5}
\expandafter\def\csname r@gtsrb:d:tl5noisefulltocomp:prune_4x-dense_small_4x\endcsname{+0.1}
\expandafter\def\csname r@gtsrb:d:tl5noisefulltocomp:prune_4x-dense_small_4x:abs\endcsname{0.1}
\expandafter\def\csname r@gtsrb:d:tl5noisefulltocomp:prune_4x-dense_small_4x:hi\endcsname{+5.4}
\expandafter\def\csname r@gtsrb:d:tl5noisefulltocomp:prune_4x-dense_small_4x:lo\endcsname{$-$5.2}
\expandafter\def\csname r@gtsrb:d:tl5ratecomptofull:kd_4x-dense_small_4x\endcsname{+8.2}
\expandafter\def\csname r@gtsrb:d:tl5ratecomptofull:kd_4x-dense_small_4x:abs\endcsname{8.2}
\expandafter\def\csname r@gtsrb:d:tl5ratecomptofull:kd_4x-dense_small_4x:hi\endcsname{+15.3}
\expandafter\def\csname r@gtsrb:d:tl5ratecomptofull:kd_4x-dense_small_4x:lo\endcsname{+1.1}
\expandafter\def\csname r@gtsrb:d:tl5ratecomptofull:prune_4x-dense_small_4x\endcsname{+48.8}
\expandafter\def\csname r@gtsrb:d:tl5ratecomptofull:prune_4x-dense_small_4x:abs\endcsname{48.8}
\expandafter\def\csname r@gtsrb:d:tl5ratecomptofull:prune_4x-dense_small_4x:hi\endcsname{+63.0}
\expandafter\def\csname r@gtsrb:d:tl5ratecomptofull:prune_4x-dense_small_4x:lo\endcsname{+34.6}
\expandafter\def\csname r@gtsrb:d:tl5ratefulltocomp:kd_4x-dense_small_4x\endcsname{+2.8}
\expandafter\def\csname r@gtsrb:d:tl5ratefulltocomp:kd_4x-dense_small_4x:abs\endcsname{2.8}
\expandafter\def\csname r@gtsrb:d:tl5ratefulltocomp:kd_4x-dense_small_4x:hi\endcsname{+9.0}
\expandafter\def\csname r@gtsrb:d:tl5ratefulltocomp:kd_4x-dense_small_4x:lo\endcsname{$-$3.4}
\expandafter\def\csname r@gtsrb:d:tl5ratefulltocomp:prune_4x-dense_small_4x\endcsname{+38.1}
\expandafter\def\csname r@gtsrb:d:tl5ratefulltocomp:prune_4x-dense_small_4x:abs\endcsname{38.1}
\expandafter\def\csname r@gtsrb:d:tl5ratefulltocomp:prune_4x-dense_small_4x:hi\endcsname{+51.5}
\expandafter\def\csname r@gtsrb:d:tl5ratefulltocomp:prune_4x-dense_small_4x:lo\endcsname{+24.6}
\expandafter\def\csname r@gtsrb:d:tu8hitcomptofull:kd_4x-dense_small_4x\endcsname{+1.2}
\expandafter\def\csname r@gtsrb:d:tu8hitcomptofull:kd_4x-dense_small_4x:abs\endcsname{1.2}
\expandafter\def\csname r@gtsrb:d:tu8hitcomptofull:kd_4x-dense_small_4x:hi\endcsname{+3.2}
\expandafter\def\csname r@gtsrb:d:tu8hitcomptofull:kd_4x-dense_small_4x:lo\endcsname{$-$0.7}
\expandafter\def\csname r@gtsrb:d:tu8hitcomptofull:prune_4x-dense_small_4x\endcsname{+4.6}
\expandafter\def\csname r@gtsrb:d:tu8hitcomptofull:prune_4x-dense_small_4x:abs\endcsname{4.6}
\expandafter\def\csname r@gtsrb:d:tu8hitcomptofull:prune_4x-dense_small_4x:hi\endcsname{+6.6}
\expandafter\def\csname r@gtsrb:d:tu8hitcomptofull:prune_4x-dense_small_4x:lo\endcsname{+2.5}
\expandafter\def\csname r@gtsrb:d:tu8hitfulltocomp:kd_4x-dense_small_4x\endcsname{+1.3}
\expandafter\def\csname r@gtsrb:d:tu8hitfulltocomp:kd_4x-dense_small_4x:abs\endcsname{1.3}
\expandafter\def\csname r@gtsrb:d:tu8hitfulltocomp:kd_4x-dense_small_4x:hi\endcsname{+2.2}
\expandafter\def\csname r@gtsrb:d:tu8hitfulltocomp:kd_4x-dense_small_4x:lo\endcsname{+0.5}
\expandafter\def\csname r@gtsrb:d:tu8hitfulltocomp:prune_4x-dense_small_4x\endcsname{+4.0}
\expandafter\def\csname r@gtsrb:d:tu8hitfulltocomp:prune_4x-dense_small_4x:abs\endcsname{4.0}
\expandafter\def\csname r@gtsrb:d:tu8hitfulltocomp:prune_4x-dense_small_4x:hi\endcsname{+7.6}
\expandafter\def\csname r@gtsrb:d:tu8hitfulltocomp:prune_4x-dense_small_4x:lo\endcsname{+0.4}
\expandafter\def\csname r@gtsrb:d:u5acc:dense_small_4x-baseline\endcsname{+0.1}
\expandafter\def\csname r@gtsrb:d:u5acc:dense_small_4x-baseline:abs\endcsname{0.1}
\expandafter\def\csname r@gtsrb:d:u5acc:dense_small_4x-baseline:hi\endcsname{+2.7}
\expandafter\def\csname r@gtsrb:d:u5acc:dense_small_4x-baseline:lo\endcsname{$-$2.4}
\expandafter\def\csname r@gtsrb:d:u5acc:kd_4x-baseline\endcsname{$-$0.9}
\expandafter\def\csname r@gtsrb:d:u5acc:kd_4x-baseline:abs\endcsname{0.9}
\expandafter\def\csname r@gtsrb:d:u5acc:kd_4x-baseline:hi\endcsname{+2.3}
\expandafter\def\csname r@gtsrb:d:u5acc:kd_4x-baseline:lo\endcsname{$-$4.1}
\expandafter\def\csname r@gtsrb:d:u5acc:kd_4x-dense_small_4x\endcsname{$-$1.1}
\expandafter\def\csname r@gtsrb:d:u5acc:kd_4x-dense_small_4x:abs\endcsname{1.1}
\expandafter\def\csname r@gtsrb:d:u5acc:kd_4x-dense_small_4x:hi\endcsname{$-$0.4}
\expandafter\def\csname r@gtsrb:d:u5acc:kd_4x-dense_small_4x:lo\endcsname{$-$1.7}
\expandafter\def\csname r@gtsrb:d:u5acc:prune_4x-baseline\endcsname{+0.2}
\expandafter\def\csname r@gtsrb:d:u5acc:prune_4x-baseline:abs\endcsname{0.2}
\expandafter\def\csname r@gtsrb:d:u5acc:prune_4x-baseline:hi\endcsname{+0.6}
\expandafter\def\csname r@gtsrb:d:u5acc:prune_4x-baseline:lo\endcsname{$-$0.1}
\expandafter\def\csname r@gtsrb:d:u5acc:prune_4x-dense_small_4x\endcsname{+0.1}
\expandafter\def\csname r@gtsrb:d:u5acc:prune_4x-dense_small_4x:abs\endcsname{0.1}
\expandafter\def\csname r@gtsrb:d:u5acc:prune_4x-dense_small_4x:hi\endcsname{+2.4}
\expandafter\def\csname r@gtsrb:d:u5acc:prune_4x-dense_small_4x:lo\endcsname{$-$2.2}
\expandafter\def\csname r@gtsrb:d:u5acc:quant_4x_int8-baseline\endcsname{+0.0}
\expandafter\def\csname r@gtsrb:d:u5acc:quant_4x_int8-baseline:abs\endcsname{0.0}
\expandafter\def\csname r@gtsrb:d:u5acc:quant_4x_int8-baseline:hi\endcsname{+0.3}
\expandafter\def\csname r@gtsrb:d:u5acc:quant_4x_int8-baseline:lo\endcsname{$-$0.3}
\expandafter\def\csname r@gtsrb:d:u8acc:dense_small_4x-baseline\endcsname{$-$0.7}
\expandafter\def\csname r@gtsrb:d:u8acc:dense_small_4x-baseline:abs\endcsname{0.7}
\expandafter\def\csname r@gtsrb:d:u8acc:dense_small_4x-baseline:hi\endcsname{+6.4}
\expandafter\def\csname r@gtsrb:d:u8acc:dense_small_4x-baseline:lo\endcsname{$-$7.8}
\expandafter\def\csname r@gtsrb:d:u8acc:kd_4x-baseline\endcsname{$-$1.9}
\expandafter\def\csname r@gtsrb:d:u8acc:kd_4x-baseline:abs\endcsname{1.9}
\expandafter\def\csname r@gtsrb:d:u8acc:kd_4x-baseline:hi\endcsname{+7.0}
\expandafter\def\csname r@gtsrb:d:u8acc:kd_4x-baseline:lo\endcsname{$-$10.8}
\expandafter\def\csname r@gtsrb:d:u8acc:kd_4x-dense_small_4x\endcsname{$-$1.2}
\expandafter\def\csname r@gtsrb:d:u8acc:kd_4x-dense_small_4x:abs\endcsname{1.2}
\expandafter\def\csname r@gtsrb:d:u8acc:kd_4x-dense_small_4x:hi\endcsname{+2.9}
\expandafter\def\csname r@gtsrb:d:u8acc:kd_4x-dense_small_4x:lo\endcsname{$-$5.3}
\expandafter\def\csname r@gtsrb:d:u8acc:prune_4x-baseline\endcsname{+0.7}
\expandafter\def\csname r@gtsrb:d:u8acc:prune_4x-baseline:abs\endcsname{0.7}
\expandafter\def\csname r@gtsrb:d:u8acc:prune_4x-baseline:hi\endcsname{+1.2}
\expandafter\def\csname r@gtsrb:d:u8acc:prune_4x-baseline:lo\endcsname{+0.2}
\expandafter\def\csname r@gtsrb:d:u8acc:prune_4x-dense_small_4x\endcsname{+1.4}
\expandafter\def\csname r@gtsrb:d:u8acc:prune_4x-dense_small_4x:abs\endcsname{1.4}
\expandafter\def\csname r@gtsrb:d:u8acc:prune_4x-dense_small_4x:hi\endcsname{+8.9}
\expandafter\def\csname r@gtsrb:d:u8acc:prune_4x-dense_small_4x:lo\endcsname{$-$6.2}
\expandafter\def\csname r@gtsrb:d:u8acc:quant_4x_int8-baseline\endcsname{+0.3}
\expandafter\def\csname r@gtsrb:d:u8acc:quant_4x_int8-baseline:abs\endcsname{0.3}
\expandafter\def\csname r@gtsrb:d:u8acc:quant_4x_int8-baseline:hi\endcsname{+1.0}
\expandafter\def\csname r@gtsrb:d:u8acc:quant_4x_int8-baseline:lo\endcsname{$-$0.4}
\expandafter\def\csname r@gtsrb:d:u8hit:dense_small_4x-baseline\endcsname{+0.5}
\expandafter\def\csname r@gtsrb:d:u8hit:dense_small_4x-baseline:abs\endcsname{0.5}
\expandafter\def\csname r@gtsrb:d:u8hit:dense_small_4x-baseline:hi\endcsname{+3.8}
\expandafter\def\csname r@gtsrb:d:u8hit:dense_small_4x-baseline:lo\endcsname{$-$2.8}
\expandafter\def\csname r@gtsrb:d:u8hit:kd_4x-baseline\endcsname{+1.4}
\expandafter\def\csname r@gtsrb:d:u8hit:kd_4x-baseline:abs\endcsname{1.4}
\expandafter\def\csname r@gtsrb:d:u8hit:kd_4x-baseline:hi\endcsname{+4.3}
\expandafter\def\csname r@gtsrb:d:u8hit:kd_4x-baseline:lo\endcsname{$-$1.4}
\expandafter\def\csname r@gtsrb:d:u8hit:kd_4x-dense_small_4x\endcsname{+0.9}
\expandafter\def\csname r@gtsrb:d:u8hit:kd_4x-dense_small_4x:abs\endcsname{0.9}
\expandafter\def\csname r@gtsrb:d:u8hit:kd_4x-dense_small_4x:hi\endcsname{+4.7}
\expandafter\def\csname r@gtsrb:d:u8hit:kd_4x-dense_small_4x:lo\endcsname{$-$2.8}
\expandafter\def\csname r@gtsrb:d:u8hit:prune_4x-baseline\endcsname{+0.2}
\expandafter\def\csname r@gtsrb:d:u8hit:prune_4x-baseline:abs\endcsname{0.2}
\expandafter\def\csname r@gtsrb:d:u8hit:prune_4x-baseline:hi\endcsname{+1.8}
\expandafter\def\csname r@gtsrb:d:u8hit:prune_4x-baseline:lo\endcsname{$-$1.3}
\expandafter\def\csname r@gtsrb:d:u8hit:prune_4x-dense_small_4x\endcsname{$-$0.3}
\expandafter\def\csname r@gtsrb:d:u8hit:prune_4x-dense_small_4x:abs\endcsname{0.3}
\expandafter\def\csname r@gtsrb:d:u8hit:prune_4x-dense_small_4x:hi\endcsname{+1.5}
\expandafter\def\csname r@gtsrb:d:u8hit:prune_4x-dense_small_4x:lo\endcsname{$-$2.1}
\expandafter\def\csname r@gtsrb:d:u8hit:quant_4x_int8-baseline\endcsname{+0.4}
\expandafter\def\csname r@gtsrb:d:u8hit:quant_4x_int8-baseline:abs\endcsname{0.4}
\expandafter\def\csname r@gtsrb:d:u8hit:quant_4x_int8-baseline:hi\endcsname{+0.9}
\expandafter\def\csname r@gtsrb:d:u8hit:quant_4x_int8-baseline:lo\endcsname{$-$0.2}
\expandafter\def\csname r@gtsrb:defclean:baseline\endcsname{98.3}
\expandafter\def\csname r@gtsrb:defclean:baseline:sd\endcsname{0.2}
\expandafter\def\csname r@gtsrb:defclean:dense_small_4x\endcsname{98.5}
\expandafter\def\csname r@gtsrb:defclean:dense_small_4x:sd\endcsname{0.1}
\expandafter\def\csname r@gtsrb:defclean:kd_4x\endcsname{98.6}
\expandafter\def\csname r@gtsrb:defclean:kd_4x:sd\endcsname{0.1}
\expandafter\def\csname r@gtsrb:defclean:prune_4x\endcsname{98.4}
\expandafter\def\csname r@gtsrb:defclean:prune_4x:sd\endcsname{0.1}
\expandafter\def\csname r@gtsrb:defclean:quant_4x_int8\endcsname{98.4}
\expandafter\def\csname r@gtsrb:defclean:quant_4x_int8:sd\endcsname{0.2}
\expandafter\def\csname r@gtsrb:l5robust:baseline\endcsname{30.8}
\expandafter\def\csname r@gtsrb:l5robust:baseline:sd\endcsname{2.1}
\expandafter\def\csname r@gtsrb:l5robust:dense_small_4x\endcsname{26.8}
\expandafter\def\csname r@gtsrb:l5robust:dense_small_4x:sd\endcsname{2.2}
\expandafter\def\csname r@gtsrb:l5robust:kd_4x\endcsname{37.1}
\expandafter\def\csname r@gtsrb:l5robust:kd_4x:sd\endcsname{1.7}
\expandafter\def\csname r@gtsrb:l5robust:prune_4x\endcsname{30.8}
\expandafter\def\csname r@gtsrb:l5robust:prune_4x:sd\endcsname{2.7}
\expandafter\def\csname r@gtsrb:l5robust:quant_4x_int8\endcsname{29.3}
\expandafter\def\csname r@gtsrb:l5robust:quant_4x_int8:sd\endcsname{2.7}
\expandafter\def\csname r@gtsrb:l5tgthit:baseline\endcsname{16.7}
\expandafter\def\csname r@gtsrb:l5tgthit:baseline:sd\endcsname{2.0}
\expandafter\def\csname r@gtsrb:l5tgthit:dense_small_4x\endcsname{18.3}
\expandafter\def\csname r@gtsrb:l5tgthit:dense_small_4x:sd\endcsname{0.2}
\expandafter\def\csname r@gtsrb:l5tgthit:kd_4x\endcsname{15.6}
\expandafter\def\csname r@gtsrb:l5tgthit:kd_4x:sd\endcsname{0.8}
\expandafter\def\csname r@gtsrb:l5tgthit:prune_4x\endcsname{16.1}
\expandafter\def\csname r@gtsrb:l5tgthit:prune_4x:sd\endcsname{2.6}
\expandafter\def\csname r@gtsrb:l5tgthit:quant_4x_int8\endcsname{16.9}
\expandafter\def\csname r@gtsrb:l5tgthit:quant_4x_int8:sd\endcsname{1.6}
\expandafter\def\csname r@gtsrb:l8robust:baseline\endcsname{2.0}
\expandafter\def\csname r@gtsrb:l8robust:baseline:sd\endcsname{0.5}
\expandafter\def\csname r@gtsrb:l8robust:dense_small_4x\endcsname{1.4}
\expandafter\def\csname r@gtsrb:l8robust:dense_small_4x:sd\endcsname{0.8}
\expandafter\def\csname r@gtsrb:l8robust:kd_4x\endcsname{7.4}
\expandafter\def\csname r@gtsrb:l8robust:kd_4x:sd\endcsname{2.7}
\expandafter\def\csname r@gtsrb:l8robust:prune_4x\endcsname{2.0}
\expandafter\def\csname r@gtsrb:l8robust:prune_4x:sd\endcsname{1.0}
\expandafter\def\csname r@gtsrb:l8robust:quant_4x_int8\endcsname{1.7}
\expandafter\def\csname r@gtsrb:l8robust:quant_4x_int8:sd\endcsname{0.3}
\expandafter\def\csname r@gtsrb:l8tgthit:baseline\endcsname{78.1}
\expandafter\def\csname r@gtsrb:l8tgthit:baseline:sd\endcsname{3.8}
\expandafter\def\csname r@gtsrb:l8tgthit:dense_small_4x\endcsname{79.3}
\expandafter\def\csname r@gtsrb:l8tgthit:dense_small_4x:sd\endcsname{1.3}
\expandafter\def\csname r@gtsrb:l8tgthit:kd_4x\endcsname{73.9}
\expandafter\def\csname r@gtsrb:l8tgthit:kd_4x:sd\endcsname{1.9}
\expandafter\def\csname r@gtsrb:l8tgthit:prune_4x\endcsname{78.4}
\expandafter\def\csname r@gtsrb:l8tgthit:prune_4x:sd\endcsname{3.6}
\expandafter\def\csname r@gtsrb:l8tgthit:quant_4x_int8\endcsname{78.5}
\expandafter\def\csname r@gtsrb:l8tgthit:quant_4x_int8:sd\endcsname{3.3}
\expandafter\def\csname r@gtsrb:noise8acc:baseline\endcsname{91.3}
\expandafter\def\csname r@gtsrb:noise8acc:baseline:sd\endcsname{0.2}
\expandafter\def\csname r@gtsrb:noise8acc:dense_small_4x\endcsname{91.1}
\expandafter\def\csname r@gtsrb:noise8acc:dense_small_4x:sd\endcsname{0.3}
\expandafter\def\csname r@gtsrb:noise8acc:kd_4x\endcsname{91.0}
\expandafter\def\csname r@gtsrb:noise8acc:kd_4x:sd\endcsname{0.5}
\expandafter\def\csname r@gtsrb:noise8acc:prune_4x\endcsname{91.4}
\expandafter\def\csname r@gtsrb:noise8acc:prune_4x:sd\endcsname{0.2}
\expandafter\def\csname r@gtsrb:noise8acc:quant_4x_int8\endcsname{91.3}
\expandafter\def\csname r@gtsrb:noise8acc:quant_4x_int8:sd\endcsname{0.1}
\expandafter\def\csname r@gtsrb:nseeds\endcsname{3}
\expandafter\def\csname r@gtsrb:prop:defended:cleanaccsubset:baseline\endcsname{0.984}
\expandafter\def\csname r@gtsrb:prop:defended:cleanaccsubset:dense_small_4x\endcsname{0.983}
\expandafter\def\csname r@gtsrb:prop:defended:cleanaccsubset:kd_4x\endcsname{0.990}
\expandafter\def\csname r@gtsrb:prop:defended:cleanaccsubset:prune_4x\endcsname{0.983}
\expandafter\def\csname r@gtsrb:prop:defended:cleanaccsubset:quant_4x_int8\endcsname{0.984}
\expandafter\def\csname r@gtsrb:prop:defended:occgrey8allpos:baseline\endcsname{0.823}
\expandafter\def\csname r@gtsrb:prop:defended:occgrey8allpos:dense_small_4x\endcsname{0.819}
\expandafter\def\csname r@gtsrb:prop:defended:occgrey8allpos:kd_4x\endcsname{0.821}
\expandafter\def\csname r@gtsrb:prop:defended:occgrey8allpos:prune_4x\endcsname{0.822}
\expandafter\def\csname r@gtsrb:prop:defended:occgrey8allpos:quant_4x_int8\endcsname{0.820}
\expandafter\def\csname r@gtsrb:prop:defended:occnoise8mean:baseline\endcsname{0.953}
\expandafter\def\csname r@gtsrb:prop:defended:occnoise8mean:dense_small_4x\endcsname{0.952}
\expandafter\def\csname r@gtsrb:prop:defended:occnoise8mean:kd_4x\endcsname{0.961}
\expandafter\def\csname r@gtsrb:prop:defended:occnoise8mean:prune_4x\endcsname{0.953}
\expandafter\def\csname r@gtsrb:prop:defended:occnoise8mean:quant_4x_int8\endcsname{0.954}
\expandafter\def\csname r@gtsrb:prop:vanilla:cleanaccsubset:baseline\endcsname{0.987}
\expandafter\def\csname r@gtsrb:prop:vanilla:cleanaccsubset:dense_small_4x\endcsname{0.990}
\expandafter\def\csname r@gtsrb:prop:vanilla:cleanaccsubset:kd_4x\endcsname{0.990}
\expandafter\def\csname r@gtsrb:prop:vanilla:cleanaccsubset:prune_4x\endcsname{0.988}
\expandafter\def\csname r@gtsrb:prop:vanilla:cleanaccsubset:quant_4x_int8\endcsname{0.988}
\expandafter\def\csname r@gtsrb:prop:vanilla:occgrey8allpos:baseline\endcsname{0.211}
\expandafter\def\csname r@gtsrb:prop:vanilla:occgrey8allpos:dense_small_4x\endcsname{0.208}
\expandafter\def\csname r@gtsrb:prop:vanilla:occgrey8allpos:kd_4x\endcsname{0.198}
\expandafter\def\csname r@gtsrb:prop:vanilla:occgrey8allpos:prune_4x\endcsname{0.219}
\expandafter\def\csname r@gtsrb:prop:vanilla:occgrey8allpos:quant_4x_int8\endcsname{0.210}
\expandafter\def\csname r@gtsrb:prop:vanilla:occnoise8mean:baseline\endcsname{0.921}
\expandafter\def\csname r@gtsrb:prop:vanilla:occnoise8mean:dense_small_4x\endcsname{0.921}
\expandafter\def\csname r@gtsrb:prop:vanilla:occnoise8mean:kd_4x\endcsname{0.919}
\expandafter\def\csname r@gtsrb:prop:vanilla:occnoise8mean:prune_4x\endcsname{0.921}
\expandafter\def\csname r@gtsrb:prop:vanilla:occnoise8mean:quant_4x_int8\endcsname{0.921}
\expandafter\def\csname r@gtsrb:tl5noisefulltocomp:dense_small_4x\endcsname{17.3}
\expandafter\def\csname r@gtsrb:tl5noisefulltocomp:dense_small_4x:sd\endcsname{2.3}
\expandafter\def\csname r@gtsrb:tl5noisefulltocomp:kd_4x\endcsname{18.9}
\expandafter\def\csname r@gtsrb:tl5noisefulltocomp:kd_4x:sd\endcsname{1.2}
\expandafter\def\csname r@gtsrb:tl5noisefulltocomp:prune_4x\endcsname{17.4}
\expandafter\def\csname r@gtsrb:tl5noisefulltocomp:prune_4x:sd\endcsname{1.1}
\expandafter\def\csname r@gtsrb:tl5noisefulltocomp:quant_4x_int8\endcsname{17.6}
\expandafter\def\csname r@gtsrb:tl5noisefulltocomp:quant_4x_int8:sd\endcsname{1.0}
\expandafter\def\csname r@gtsrb:tl5ratecomptofull:dense_small_4x\endcsname{24.9}
\expandafter\def\csname r@gtsrb:tl5ratecomptofull:dense_small_4x:sd\endcsname{3.9}
\expandafter\def\csname r@gtsrb:tl5ratecomptofull:kd_4x\endcsname{33.0}
\expandafter\def\csname r@gtsrb:tl5ratecomptofull:kd_4x:sd\endcsname{4.8}
\expandafter\def\csname r@gtsrb:tl5ratecomptofull:prune_4x\endcsname{73.7}
\expandafter\def\csname r@gtsrb:tl5ratecomptofull:prune_4x:sd\endcsname{2.9}
\expandafter\def\csname r@gtsrb:tl5ratecomptofull:quant_4x_int8\endcsname{92.1}
\expandafter\def\csname r@gtsrb:tl5ratecomptofull:quant_4x_int8:sd\endcsname{0.3}
\expandafter\def\csname r@gtsrb:tl5ratefulltocomp:dense_small_4x\endcsname{32.9}
\expandafter\def\csname r@gtsrb:tl5ratefulltocomp:dense_small_4x:sd\endcsname{5.4}
\expandafter\def\csname r@gtsrb:tl5ratefulltocomp:kd_4x\endcsname{35.6}
\expandafter\def\csname r@gtsrb:tl5ratefulltocomp:kd_4x:sd\endcsname{3.0}
\expandafter\def\csname r@gtsrb:tl5ratefulltocomp:prune_4x\endcsname{70.9}
\expandafter\def\csname r@gtsrb:tl5ratefulltocomp:prune_4x:sd\endcsname{1.5}
\expandafter\def\csname r@gtsrb:tl5ratefulltocomp:quant_4x_int8\endcsname{90.7}
\expandafter\def\csname r@gtsrb:tl5ratefulltocomp:quant_4x_int8:sd\endcsname{1.1}
\expandafter\def\csname r@gtsrb:tu8hitcomptofull:dense_small_4x\endcsname{2.6}
\expandafter\def\csname r@gtsrb:tu8hitcomptofull:dense_small_4x:sd\endcsname{0.4}
\expandafter\def\csname r@gtsrb:tu8hitcomptofull:kd_4x\endcsname{3.8}
\expandafter\def\csname r@gtsrb:tu8hitcomptofull:kd_4x:sd\endcsname{1.1}
\expandafter\def\csname r@gtsrb:tu8hitcomptofull:prune_4x\endcsname{7.2}
\expandafter\def\csname r@gtsrb:tu8hitcomptofull:prune_4x:sd\endcsname{1.2}
\expandafter\def\csname r@gtsrb:tu8hitcomptofull:quant_4x_int8\endcsname{7.3}
\expandafter\def\csname r@gtsrb:tu8hitcomptofull:quant_4x_int8:sd\endcsname{1.4}
\expandafter\def\csname r@gtsrb:tu8hitfulltocomp:dense_small_4x\endcsname{2.7}
\expandafter\def\csname r@gtsrb:tu8hitfulltocomp:dense_small_4x:sd\endcsname{0.6}
\expandafter\def\csname r@gtsrb:tu8hitfulltocomp:kd_4x\endcsname{4.1}
\expandafter\def\csname r@gtsrb:tu8hitfulltocomp:kd_4x:sd\endcsname{0.5}
\expandafter\def\csname r@gtsrb:tu8hitfulltocomp:prune_4x\endcsname{6.7}
\expandafter\def\csname r@gtsrb:tu8hitfulltocomp:prune_4x:sd\endcsname{0.9}
\expandafter\def\csname r@gtsrb:tu8hitfulltocomp:quant_4x_int8\endcsname{6.9}
\expandafter\def\csname r@gtsrb:tu8hitfulltocomp:quant_4x_int8:sd\endcsname{1.1}
\expandafter\def\csname r@gtsrb:u5acc:baseline\endcsname{94.3}
\expandafter\def\csname r@gtsrb:u5acc:baseline:sd\endcsname{0.4}
\expandafter\def\csname r@gtsrb:u5acc:dense_small_4x\endcsname{94.4}
\expandafter\def\csname r@gtsrb:u5acc:dense_small_4x:sd\endcsname{0.7}
\expandafter\def\csname r@gtsrb:u5acc:kd_4x\endcsname{93.4}
\expandafter\def\csname r@gtsrb:u5acc:kd_4x:sd\endcsname{0.9}
\expandafter\def\csname r@gtsrb:u5acc:prune_4x\endcsname{94.5}
\expandafter\def\csname r@gtsrb:u5acc:prune_4x:sd\endcsname{0.3}
\expandafter\def\csname r@gtsrb:u5acc:quant_4x_int8\endcsname{94.3}
\expandafter\def\csname r@gtsrb:u5acc:quant_4x_int8:sd\endcsname{0.5}
\expandafter\def\csname r@gtsrb:u8acc:baseline\endcsname{83.8}
\expandafter\def\csname r@gtsrb:u8acc:baseline:sd\endcsname{1.0}
\expandafter\def\csname r@gtsrb:u8acc:dense_small_4x\endcsname{83.1}
\expandafter\def\csname r@gtsrb:u8acc:dense_small_4x:sd\endcsname{1.8}
\expandafter\def\csname r@gtsrb:u8acc:kd_4x\endcsname{81.9}
\expandafter\def\csname r@gtsrb:u8acc:kd_4x:sd\endcsname{2.6}
\expandafter\def\csname r@gtsrb:u8acc:prune_4x\endcsname{84.5}
\expandafter\def\csname r@gtsrb:u8acc:prune_4x:sd\endcsname{1.2}
\expandafter\def\csname r@gtsrb:u8acc:quant_4x_int8\endcsname{84.1}
\expandafter\def\csname r@gtsrb:u8acc:quant_4x_int8:sd\endcsname{1.2}
\expandafter\def\csname r@gtsrb:u8hit:baseline\endcsname{6.9}
\expandafter\def\csname r@gtsrb:u8hit:baseline:sd\endcsname{1.2}
\expandafter\def\csname r@gtsrb:u8hit:dense_small_4x\endcsname{7.4}
\expandafter\def\csname r@gtsrb:u8hit:dense_small_4x:sd\endcsname{1.0}
\expandafter\def\csname r@gtsrb:u8hit:kd_4x\endcsname{8.3}
\expandafter\def\csname r@gtsrb:u8hit:kd_4x:sd\endcsname{0.5}
\expandafter\def\csname r@gtsrb:u8hit:prune_4x\endcsname{7.1}
\expandafter\def\csname r@gtsrb:u8hit:prune_4x:sd\endcsname{1.0}
\expandafter\def\csname r@gtsrb:u8hit:quant_4x_int8\endcsname{7.3}
\expandafter\def\csname r@gtsrb:u8hit:quant_4x_int8:sd\endcsname{1.4}
\expandafter\def\csname r@gtsrb:why:defended:cleanaccsubset:cert5def\endcsname{$-$0.19}
\expandafter\def\csname r@gtsrb:why:defended:cleanaccsubset:cert5def:hi\endcsname{+0.58}
\expandafter\def\csname r@gtsrb:why:defended:cleanaccsubset:cert5def:lo\endcsname{$-$0.74}
\expandafter\def\csname r@gtsrb:why:defended:cleanaccsubset:cert8def\endcsname{$-$0.06}
\expandafter\def\csname r@gtsrb:why:defended:cleanaccsubset:cert8def:hi\endcsname{+0.59}
\expandafter\def\csname r@gtsrb:why:defended:cleanaccsubset:cert8def:lo\endcsname{$-$0.54}
\expandafter\def\csname r@gtsrb:why:defended:gradconc8:cert5def\endcsname{$-$0.17}
\expandafter\def\csname r@gtsrb:why:defended:gradconc8:cert5def:hi\endcsname{+0.62}
\expandafter\def\csname r@gtsrb:why:defended:gradconc8:cert5def:lo\endcsname{$-$0.70}
\expandafter\def\csname r@gtsrb:why:defended:gradconc8:cert5def:p\endcsname{$-$0.09}
\expandafter\def\csname r@gtsrb:why:defended:gradconc8:cert8def\endcsname{$-$0.49}
\expandafter\def\csname r@gtsrb:why:defended:gradconc8:cert8def:hi\endcsname{+0.00}
\expandafter\def\csname r@gtsrb:why:defended:gradconc8:cert8def:lo\endcsname{$-$0.81}
\expandafter\def\csname r@gtsrb:why:defended:gradconc8:cert8def:p\endcsname{$-$0.53}
\expandafter\def\csname r@gtsrb:why:defended:gradl2mean:cert5def\endcsname{+0.01}
\expandafter\def\csname r@gtsrb:why:defended:gradl2mean:cert5def:hi\endcsname{+0.56}
\expandafter\def\csname r@gtsrb:why:defended:gradl2mean:cert5def:lo\endcsname{$-$0.63}
\expandafter\def\csname r@gtsrb:why:defended:gradl2mean:cert5def:p\endcsname{$-$0.24}
\expandafter\def\csname r@gtsrb:why:defended:gradl2mean:cert8def\endcsname{$-$0.20}
\expandafter\def\csname r@gtsrb:why:defended:gradl2mean:cert8def:hi\endcsname{+0.33}
\expandafter\def\csname r@gtsrb:why:defended:gradl2mean:cert8def:lo\endcsname{$-$0.81}
\expandafter\def\csname r@gtsrb:why:defended:gradl2mean:cert8def:p\endcsname{$-$0.42}
\expandafter\def\csname r@gtsrb:why:defended:marginmedian:cert5def\endcsname{$-$0.18}
\expandafter\def\csname r@gtsrb:why:defended:marginmedian:cert5def:hi\endcsname{+0.45}
\expandafter\def\csname r@gtsrb:why:defended:marginmedian:cert5def:lo\endcsname{$-$0.45}
\expandafter\def\csname r@gtsrb:why:defended:marginmedian:cert5def:p\endcsname{$-$0.11}
\expandafter\def\csname r@gtsrb:why:defended:marginmedian:cert8def\endcsname{$-$0.52}
\expandafter\def\csname r@gtsrb:why:defended:marginmedian:cert8def:hi\endcsname{+0.01}
\expandafter\def\csname r@gtsrb:why:defended:marginmedian:cert8def:lo\endcsname{$-$0.71}
\expandafter\def\csname r@gtsrb:why:defended:marginmedian:cert8def:p\endcsname{$-$0.55}
\expandafter\def\csname r@gtsrb:why:defended:occgrey8allpos:cert5def\endcsname{+0.10}
\expandafter\def\csname r@gtsrb:why:defended:occgrey8allpos:cert5def:hi\endcsname{+0.37}
\expandafter\def\csname r@gtsrb:why:defended:occgrey8allpos:cert5def:lo\endcsname{$-$0.14}
\expandafter\def\csname r@gtsrb:why:defended:occgrey8allpos:cert5def:p\endcsname{+0.22}
\expandafter\def\csname r@gtsrb:why:defended:occgrey8allpos:cert8def\endcsname{+0.27}
\expandafter\def\csname r@gtsrb:why:defended:occgrey8allpos:cert8def:hi\endcsname{+0.65}
\expandafter\def\csname r@gtsrb:why:defended:occgrey8allpos:cert8def:lo\endcsname{$-$0.22}
\expandafter\def\csname r@gtsrb:why:defended:occgrey8allpos:cert8def:p\endcsname{+0.34}
\expandafter\def\csname r@gtsrb:why:defended:occnoise8mean:cert5def\endcsname{+0.01}
\expandafter\def\csname r@gtsrb:why:defended:occnoise8mean:cert5def:hi\endcsname{+0.68}
\expandafter\def\csname r@gtsrb:why:defended:occnoise8mean:cert5def:lo\endcsname{$-$0.54}
\expandafter\def\csname r@gtsrb:why:defended:occnoise8mean:cert5def:p\endcsname{+0.32}
\expandafter\def\csname r@gtsrb:why:defended:occnoise8mean:cert8def\endcsname{$-$0.20}
\expandafter\def\csname r@gtsrb:why:defended:occnoise8mean:cert8def:hi\endcsname{+0.28}
\expandafter\def\csname r@gtsrb:why:defended:occnoise8mean:cert8def:lo\endcsname{$-$0.67}
\expandafter\def\csname r@gtsrb:why:defended:occnoise8mean:cert8def:p\endcsname{$-$0.27}
\expandafter\def\csname r@gtsrb:why:vanilla:cleanaccsubset:l5robust\endcsname{+0.05}
\expandafter\def\csname r@gtsrb:why:vanilla:cleanaccsubset:l5robust:hi\endcsname{+0.72}
\expandafter\def\csname r@gtsrb:why:vanilla:cleanaccsubset:l5robust:lo\endcsname{$-$0.76}
\expandafter\def\csname r@gtsrb:why:vanilla:cleanaccsubset:u8acc\endcsname{$-$0.13}
\expandafter\def\csname r@gtsrb:why:vanilla:cleanaccsubset:u8acc:hi\endcsname{+0.35}
\expandafter\def\csname r@gtsrb:why:vanilla:cleanaccsubset:u8acc:lo\endcsname{$-$0.70}
\expandafter\def\csname r@gtsrb:why:vanilla:gradconc8:l5robust\endcsname{$-$0.07}
\expandafter\def\csname r@gtsrb:why:vanilla:gradconc8:l5robust:hi\endcsname{+0.54}
\expandafter\def\csname r@gtsrb:why:vanilla:gradconc8:l5robust:lo\endcsname{$-$0.74}
\expandafter\def\csname r@gtsrb:why:vanilla:gradconc8:l5robust:p\endcsname{$-$0.06}
\expandafter\def\csname r@gtsrb:why:vanilla:gradconc8:u8acc\endcsname{+0.04}
\expandafter\def\csname r@gtsrb:why:vanilla:gradconc8:u8acc:hi\endcsname{+0.58}
\expandafter\def\csname r@gtsrb:why:vanilla:gradconc8:u8acc:lo\endcsname{$-$0.91}
\expandafter\def\csname r@gtsrb:why:vanilla:gradconc8:u8acc:p\endcsname{+0.01}
\expandafter\def\csname r@gtsrb:why:vanilla:gradl2mean:l5robust\endcsname{+0.23}
\expandafter\def\csname r@gtsrb:why:vanilla:gradl2mean:l5robust:hi\endcsname{+0.77}
\expandafter\def\csname r@gtsrb:why:vanilla:gradl2mean:l5robust:lo\endcsname{$-$0.26}
\expandafter\def\csname r@gtsrb:why:vanilla:gradl2mean:l5robust:p\endcsname{+0.25}
\expandafter\def\csname r@gtsrb:why:vanilla:gradl2mean:u8acc\endcsname{+0.10}
\expandafter\def\csname r@gtsrb:why:vanilla:gradl2mean:u8acc:hi\endcsname{+0.43}
\expandafter\def\csname r@gtsrb:why:vanilla:gradl2mean:u8acc:lo\endcsname{$-$0.27}
\expandafter\def\csname r@gtsrb:why:vanilla:gradl2mean:u8acc:p\endcsname{+0.07}
\expandafter\def\csname r@gtsrb:why:vanilla:marginmedian:l5robust\endcsname{+0.36}
\expandafter\def\csname r@gtsrb:why:vanilla:marginmedian:l5robust:hi\endcsname{+0.58}
\expandafter\def\csname r@gtsrb:why:vanilla:marginmedian:l5robust:lo\endcsname{$-$0.23}
\expandafter\def\csname r@gtsrb:why:vanilla:marginmedian:l5robust:p\endcsname{+0.37}
\expandafter\def\csname r@gtsrb:why:vanilla:marginmedian:u8acc\endcsname{$-$0.01}
\expandafter\def\csname r@gtsrb:why:vanilla:marginmedian:u8acc:hi\endcsname{+0.39}
\expandafter\def\csname r@gtsrb:why:vanilla:marginmedian:u8acc:lo\endcsname{$-$0.49}
\expandafter\def\csname r@gtsrb:why:vanilla:marginmedian:u8acc:p\endcsname{$-$0.03}
\expandafter\def\csname r@gtsrb:why:vanilla:occgrey8allpos:l5robust\endcsname{$-$0.49}
\expandafter\def\csname r@gtsrb:why:vanilla:occgrey8allpos:l5robust:hi\endcsname{+0.01}
\expandafter\def\csname r@gtsrb:why:vanilla:occgrey8allpos:l5robust:lo\endcsname{$-$0.78}
\expandafter\def\csname r@gtsrb:why:vanilla:occgrey8allpos:l5robust:p\endcsname{$-$0.50}
\expandafter\def\csname r@gtsrb:why:vanilla:occgrey8allpos:u8acc\endcsname{$-$0.24}
\expandafter\def\csname r@gtsrb:why:vanilla:occgrey8allpos:u8acc:hi\endcsname{+0.03}
\expandafter\def\csname r@gtsrb:why:vanilla:occgrey8allpos:u8acc:lo\endcsname{$-$0.49}
\expandafter\def\csname r@gtsrb:why:vanilla:occgrey8allpos:u8acc:p\endcsname{$-$0.23}
\expandafter\def\csname r@gtsrb:why:vanilla:occnoise8mean:l5robust\endcsname{$-$0.21}
\expandafter\def\csname r@gtsrb:why:vanilla:occnoise8mean:l5robust:hi\endcsname{+0.29}
\expandafter\def\csname r@gtsrb:why:vanilla:occnoise8mean:l5robust:lo\endcsname{$-$0.75}
\expandafter\def\csname r@gtsrb:why:vanilla:occnoise8mean:l5robust:p\endcsname{$-$0.32}
\expandafter\def\csname r@gtsrb:why:vanilla:occnoise8mean:u8acc\endcsname{+0.22}
\expandafter\def\csname r@gtsrb:why:vanilla:occnoise8mean:u8acc:hi\endcsname{+0.74}
\expandafter\def\csname r@gtsrb:why:vanilla:occnoise8mean:u8acc:lo\endcsname{$-$0.44}
\expandafter\def\csname r@gtsrb:why:vanilla:occnoise8mean:u8acc:p\endcsname{+0.40}
\expandafter\def\csname r@inette:b:cert5def:dense_small_4x-baseline\endcsname{+3.8}
\expandafter\def\csname r@inette:b:cert5def:dense_small_4x-baseline:abs\endcsname{3.8}
\expandafter\def\csname r@inette:b:cert5def:dense_small_4x-baseline:hi\endcsname{+7.0}
\expandafter\def\csname r@inette:b:cert5def:dense_small_4x-baseline:lo\endcsname{+0.6}
\expandafter\def\csname r@inette:b:cert5def:kd_4x-baseline\endcsname{+3.0}
\expandafter\def\csname r@inette:b:cert5def:kd_4x-baseline:abs\endcsname{3.0}
\expandafter\def\csname r@inette:b:cert5def:kd_4x-baseline:hi\endcsname{+5.6}
\expandafter\def\csname r@inette:b:cert5def:kd_4x-baseline:lo\endcsname{+0.4}
\expandafter\def\csname r@inette:b:cert5def:kd_4x-dense_small_4x\endcsname{$-$0.8}
\expandafter\def\csname r@inette:b:cert5def:kd_4x-dense_small_4x:abs\endcsname{0.8}
\expandafter\def\csname r@inette:b:cert5def:kd_4x-dense_small_4x:hi\endcsname{+2.2}
\expandafter\def\csname r@inette:b:cert5def:kd_4x-dense_small_4x:lo\endcsname{$-$4.0}
\expandafter\def\csname r@inette:b:cert5def:prune_4x-baseline\endcsname{+0.0}
\expandafter\def\csname r@inette:b:cert5def:prune_4x-baseline:abs\endcsname{0.0}
\expandafter\def\csname r@inette:b:cert5def:prune_4x-baseline:hi\endcsname{+1.6}
\expandafter\def\csname r@inette:b:cert5def:prune_4x-baseline:lo\endcsname{$-$1.6}
\expandafter\def\csname r@inette:b:cert5def:prune_4x-dense_small_4x\endcsname{$-$3.8}
\expandafter\def\csname r@inette:b:cert5def:prune_4x-dense_small_4x:abs\endcsname{3.8}
\expandafter\def\csname r@inette:b:cert5def:prune_4x-dense_small_4x:hi\endcsname{$-$0.6}
\expandafter\def\csname r@inette:b:cert5def:prune_4x-dense_small_4x:lo\endcsname{$-$7.0}
\expandafter\def\csname r@inette:b:cert5def:quant_4x_int8-baseline\endcsname{+0.0}
\expandafter\def\csname r@inette:b:cert5def:quant_4x_int8-baseline:abs\endcsname{0.0}
\expandafter\def\csname r@inette:b:cert5def:quant_4x_int8-baseline:hi\endcsname{+1.0}
\expandafter\def\csname r@inette:b:cert5def:quant_4x_int8-baseline:lo\endcsname{$-$1.0}
\expandafter\def\csname r@inette:b:cert5vanilla:dense_small_4x-baseline\endcsname{$-$2.2}
\expandafter\def\csname r@inette:b:cert5vanilla:dense_small_4x-baseline:abs\endcsname{2.2}
\expandafter\def\csname r@inette:b:cert5vanilla:dense_small_4x-baseline:hi\endcsname{+1.2}
\expandafter\def\csname r@inette:b:cert5vanilla:dense_small_4x-baseline:lo\endcsname{$-$5.6}
\expandafter\def\csname r@inette:b:cert5vanilla:kd_4x-baseline\endcsname{+0.6}
\expandafter\def\csname r@inette:b:cert5vanilla:kd_4x-baseline:abs\endcsname{0.6}
\expandafter\def\csname r@inette:b:cert5vanilla:kd_4x-baseline:hi\endcsname{+3.6}
\expandafter\def\csname r@inette:b:cert5vanilla:kd_4x-baseline:lo\endcsname{$-$2.4}
\expandafter\def\csname r@inette:b:cert5vanilla:kd_4x-dense_small_4x\endcsname{+2.8}
\expandafter\def\csname r@inette:b:cert5vanilla:kd_4x-dense_small_4x:abs\endcsname{2.8}
\expandafter\def\csname r@inette:b:cert5vanilla:kd_4x-dense_small_4x:hi\endcsname{+6.2}
\expandafter\def\csname r@inette:b:cert5vanilla:kd_4x-dense_small_4x:lo\endcsname{$-$0.6}
\expandafter\def\csname r@inette:b:cert5vanilla:prune_4x-baseline\endcsname{+0.2}
\expandafter\def\csname r@inette:b:cert5vanilla:prune_4x-baseline:abs\endcsname{0.2}
\expandafter\def\csname r@inette:b:cert5vanilla:prune_4x-baseline:hi\endcsname{+2.0}
\expandafter\def\csname r@inette:b:cert5vanilla:prune_4x-baseline:lo\endcsname{$-$1.6}
\expandafter\def\csname r@inette:b:cert5vanilla:prune_4x-dense_small_4x\endcsname{+2.4}
\expandafter\def\csname r@inette:b:cert5vanilla:prune_4x-dense_small_4x:abs\endcsname{2.4}
\expandafter\def\csname r@inette:b:cert5vanilla:prune_4x-dense_small_4x:hi\endcsname{+5.6}
\expandafter\def\csname r@inette:b:cert5vanilla:prune_4x-dense_small_4x:lo\endcsname{$-$0.8}
\expandafter\def\csname r@inette:b:cert5vanilla:quant_4x_int8-baseline\endcsname{+0.4}
\expandafter\def\csname r@inette:b:cert5vanilla:quant_4x_int8-baseline:abs\endcsname{0.4}
\expandafter\def\csname r@inette:b:cert5vanilla:quant_4x_int8-baseline:hi\endcsname{+1.0}
\expandafter\def\csname r@inette:b:cert5vanilla:quant_4x_int8-baseline:lo\endcsname{+0.0}
\expandafter\def\csname r@inette:b:cert8def:dense_small_4x-baseline\endcsname{+2.6}
\expandafter\def\csname r@inette:b:cert8def:dense_small_4x-baseline:abs\endcsname{2.6}
\expandafter\def\csname r@inette:b:cert8def:dense_small_4x-baseline:hi\endcsname{+6.2}
\expandafter\def\csname r@inette:b:cert8def:dense_small_4x-baseline:lo\endcsname{$-$1.2}
\expandafter\def\csname r@inette:b:cert8def:kd_4x-baseline\endcsname{+4.2}
\expandafter\def\csname r@inette:b:cert8def:kd_4x-baseline:abs\endcsname{4.2}
\expandafter\def\csname r@inette:b:cert8def:kd_4x-baseline:hi\endcsname{+7.2}
\expandafter\def\csname r@inette:b:cert8def:kd_4x-baseline:lo\endcsname{+1.2}
\expandafter\def\csname r@inette:b:cert8def:kd_4x-dense_small_4x\endcsname{+1.6}
\expandafter\def\csname r@inette:b:cert8def:kd_4x-dense_small_4x:abs\endcsname{1.6}
\expandafter\def\csname r@inette:b:cert8def:kd_4x-dense_small_4x:hi\endcsname{+5.2}
\expandafter\def\csname r@inette:b:cert8def:kd_4x-dense_small_4x:lo\endcsname{$-$2.0}
\expandafter\def\csname r@inette:b:cert8def:prune_4x-baseline\endcsname{$-$0.4}
\expandafter\def\csname r@inette:b:cert8def:prune_4x-baseline:abs\endcsname{0.4}
\expandafter\def\csname r@inette:b:cert8def:prune_4x-baseline:hi\endcsname{+2.2}
\expandafter\def\csname r@inette:b:cert8def:prune_4x-baseline:lo\endcsname{$-$3.0}
\expandafter\def\csname r@inette:b:cert8def:prune_4x-dense_small_4x\endcsname{$-$3.0}
\expandafter\def\csname r@inette:b:cert8def:prune_4x-dense_small_4x:abs\endcsname{3.0}
\expandafter\def\csname r@inette:b:cert8def:prune_4x-dense_small_4x:hi\endcsname{+0.8}
\expandafter\def\csname r@inette:b:cert8def:prune_4x-dense_small_4x:lo\endcsname{$-$6.6}
\expandafter\def\csname r@inette:b:cert8def:quant_4x_int8-baseline\endcsname{$-$0.4}
\expandafter\def\csname r@inette:b:cert8def:quant_4x_int8-baseline:abs\endcsname{0.4}
\expandafter\def\csname r@inette:b:cert8def:quant_4x_int8-baseline:hi\endcsname{+0.6}
\expandafter\def\csname r@inette:b:cert8def:quant_4x_int8-baseline:lo\endcsname{$-$1.4}
\expandafter\def\csname r@inette:b:cert8vanilla:dense_small_4x-baseline\endcsname{$-$2.2}
\expandafter\def\csname r@inette:b:cert8vanilla:dense_small_4x-baseline:abs\endcsname{2.2}
\expandafter\def\csname r@inette:b:cert8vanilla:dense_small_4x-baseline:hi\endcsname{+1.0}
\expandafter\def\csname r@inette:b:cert8vanilla:dense_small_4x-baseline:lo\endcsname{$-$5.4}
\expandafter\def\csname r@inette:b:cert8vanilla:kd_4x-baseline\endcsname{+1.4}
\expandafter\def\csname r@inette:b:cert8vanilla:kd_4x-baseline:abs\endcsname{1.4}
\expandafter\def\csname r@inette:b:cert8vanilla:kd_4x-baseline:hi\endcsname{+4.2}
\expandafter\def\csname r@inette:b:cert8vanilla:kd_4x-baseline:lo\endcsname{$-$1.2}
\expandafter\def\csname r@inette:b:cert8vanilla:kd_4x-dense_small_4x\endcsname{+3.6}
\expandafter\def\csname r@inette:b:cert8vanilla:kd_4x-dense_small_4x:abs\endcsname{3.6}
\expandafter\def\csname r@inette:b:cert8vanilla:kd_4x-dense_small_4x:hi\endcsname{+6.8}
\expandafter\def\csname r@inette:b:cert8vanilla:kd_4x-dense_small_4x:lo\endcsname{+0.4}
\expandafter\def\csname r@inette:b:cert8vanilla:prune_4x-baseline\endcsname{+0.0}
\expandafter\def\csname r@inette:b:cert8vanilla:prune_4x-baseline:abs\endcsname{0.0}
\expandafter\def\csname r@inette:b:cert8vanilla:prune_4x-baseline:hi\endcsname{+2.2}
\expandafter\def\csname r@inette:b:cert8vanilla:prune_4x-baseline:lo\endcsname{$-$2.2}
\expandafter\def\csname r@inette:b:cert8vanilla:prune_4x-dense_small_4x\endcsname{+2.2}
\expandafter\def\csname r@inette:b:cert8vanilla:prune_4x-dense_small_4x:abs\endcsname{2.2}
\expandafter\def\csname r@inette:b:cert8vanilla:prune_4x-dense_small_4x:hi\endcsname{+5.4}
\expandafter\def\csname r@inette:b:cert8vanilla:prune_4x-dense_small_4x:lo\endcsname{$-$1.0}
\expandafter\def\csname r@inette:b:cert8vanilla:quant_4x_int8-baseline\endcsname{+0.2}
\expandafter\def\csname r@inette:b:cert8vanilla:quant_4x_int8-baseline:abs\endcsname{0.2}
\expandafter\def\csname r@inette:b:cert8vanilla:quant_4x_int8-baseline:hi\endcsname{+1.0}
\expandafter\def\csname r@inette:b:cert8vanilla:quant_4x_int8-baseline:lo\endcsname{$-$0.6}
\expandafter\def\csname r@inette:cert5def:baseline\endcsname{65.6}
\expandafter\def\csname r@inette:cert5def:baseline:sd\endcsname{0.0}
\expandafter\def\csname r@inette:cert5def:dense_small_4x\endcsname{69.4}
\expandafter\def\csname r@inette:cert5def:dense_small_4x:sd\endcsname{0.0}
\expandafter\def\csname r@inette:cert5def:kd_4x\endcsname{68.6}
\expandafter\def\csname r@inette:cert5def:kd_4x:sd\endcsname{0.0}
\expandafter\def\csname r@inette:cert5def:prune_4x\endcsname{65.6}
\expandafter\def\csname r@inette:cert5def:prune_4x:sd\endcsname{0.0}
\expandafter\def\csname r@inette:cert5def:quant_4x_int8\endcsname{65.6}
\expandafter\def\csname r@inette:cert5def:quant_4x_int8:sd\endcsname{0.0}
\expandafter\def\csname r@inette:cert5vanilla:baseline\endcsname{39.0}
\expandafter\def\csname r@inette:cert5vanilla:baseline:sd\endcsname{0.0}
\expandafter\def\csname r@inette:cert5vanilla:dense_small_4x\endcsname{36.8}
\expandafter\def\csname r@inette:cert5vanilla:dense_small_4x:sd\endcsname{0.0}
\expandafter\def\csname r@inette:cert5vanilla:kd_4x\endcsname{39.6}
\expandafter\def\csname r@inette:cert5vanilla:kd_4x:sd\endcsname{0.0}
\expandafter\def\csname r@inette:cert5vanilla:prune_4x\endcsname{39.2}
\expandafter\def\csname r@inette:cert5vanilla:prune_4x:sd\endcsname{0.0}
\expandafter\def\csname r@inette:cert5vanilla:quant_4x_int8\endcsname{39.4}
\expandafter\def\csname r@inette:cert5vanilla:quant_4x_int8:sd\endcsname{0.0}
\expandafter\def\csname r@inette:cert8def:baseline\endcsname{53.4}
\expandafter\def\csname r@inette:cert8def:baseline:sd\endcsname{0.0}
\expandafter\def\csname r@inette:cert8def:dense_small_4x\endcsname{56.0}
\expandafter\def\csname r@inette:cert8def:dense_small_4x:sd\endcsname{0.0}
\expandafter\def\csname r@inette:cert8def:kd_4x\endcsname{57.6}
\expandafter\def\csname r@inette:cert8def:kd_4x:sd\endcsname{0.0}
\expandafter\def\csname r@inette:cert8def:prune_4x\endcsname{53.0}
\expandafter\def\csname r@inette:cert8def:prune_4x:sd\endcsname{0.0}
\expandafter\def\csname r@inette:cert8def:quant_4x_int8\endcsname{53.0}
\expandafter\def\csname r@inette:cert8def:quant_4x_int8:sd\endcsname{0.0}
\expandafter\def\csname r@inette:cert8vanilla:baseline\endcsname{18.4}
\expandafter\def\csname r@inette:cert8vanilla:baseline:sd\endcsname{0.0}
\expandafter\def\csname r@inette:cert8vanilla:dense_small_4x\endcsname{16.2}
\expandafter\def\csname r@inette:cert8vanilla:dense_small_4x:sd\endcsname{0.0}
\expandafter\def\csname r@inette:cert8vanilla:kd_4x\endcsname{19.8}
\expandafter\def\csname r@inette:cert8vanilla:kd_4x:sd\endcsname{0.0}
\expandafter\def\csname r@inette:cert8vanilla:prune_4x\endcsname{18.4}
\expandafter\def\csname r@inette:cert8vanilla:prune_4x:sd\endcsname{0.0}
\expandafter\def\csname r@inette:cert8vanilla:quant_4x_int8\endcsname{18.6}
\expandafter\def\csname r@inette:cert8vanilla:quant_4x_int8:sd\endcsname{0.0}
\expandafter\def\csname r@inette:clean:baseline\endcsname{90.3}
\expandafter\def\csname r@inette:clean:baseline:sd\endcsname{0.0}
\expandafter\def\csname r@inette:clean:dense_small_4x\endcsname{90.1}
\expandafter\def\csname r@inette:clean:dense_small_4x:sd\endcsname{0.0}
\expandafter\def\csname r@inette:clean:kd_4x\endcsname{91.4}
\expandafter\def\csname r@inette:clean:kd_4x:sd\endcsname{0.0}
\expandafter\def\csname r@inette:clean:prune_4x\endcsname{90.2}
\expandafter\def\csname r@inette:clean:prune_4x:sd\endcsname{0.0}
\expandafter\def\csname r@inette:clean:quant_4x_int8\endcsname{90.3}
\expandafter\def\csname r@inette:clean:quant_4x_int8:sd\endcsname{0.0}
\expandafter\def\csname r@inette:d:cert5def:dense_small_4x-baseline\endcsname{+3.8}
\expandafter\def\csname r@inette:d:cert5def:dense_small_4x-baseline:abs\endcsname{3.8}
\expandafter\def\csname r@inette:d:cert5def:kd_4x-baseline\endcsname{+3.0}
\expandafter\def\csname r@inette:d:cert5def:kd_4x-baseline:abs\endcsname{3.0}
\expandafter\def\csname r@inette:d:cert5def:kd_4x-dense_small_4x\endcsname{$-$0.8}
\expandafter\def\csname r@inette:d:cert5def:kd_4x-dense_small_4x:abs\endcsname{0.8}
\expandafter\def\csname r@inette:d:cert5def:prune_4x-baseline\endcsname{+0.0}
\expandafter\def\csname r@inette:d:cert5def:prune_4x-baseline:abs\endcsname{0.0}
\expandafter\def\csname r@inette:d:cert5def:prune_4x-dense_small_4x\endcsname{$-$3.8}
\expandafter\def\csname r@inette:d:cert5def:prune_4x-dense_small_4x:abs\endcsname{3.8}
\expandafter\def\csname r@inette:d:cert5def:quant_4x_int8-baseline\endcsname{+0.0}
\expandafter\def\csname r@inette:d:cert5def:quant_4x_int8-baseline:abs\endcsname{0.0}
\expandafter\def\csname r@inette:d:cert5gain:baseline\endcsname{+26.6}
\expandafter\def\csname r@inette:d:cert5gain:baseline:abs\endcsname{26.6}
\expandafter\def\csname r@inette:d:cert5gain:dense_small_4x\endcsname{+32.6}
\expandafter\def\csname r@inette:d:cert5gain:dense_small_4x:abs\endcsname{32.6}
\expandafter\def\csname r@inette:d:cert5gain:kd_4x\endcsname{+29.0}
\expandafter\def\csname r@inette:d:cert5gain:kd_4x:abs\endcsname{29.0}
\expandafter\def\csname r@inette:d:cert5gain:prune_4x\endcsname{+26.4}
\expandafter\def\csname r@inette:d:cert5gain:prune_4x:abs\endcsname{26.4}
\expandafter\def\csname r@inette:d:cert5gain:quant_4x_int8\endcsname{+26.2}
\expandafter\def\csname r@inette:d:cert5gain:quant_4x_int8:abs\endcsname{26.2}
\expandafter\def\csname r@inette:d:cert5vanilla:dense_small_4x-baseline\endcsname{$-$2.2}
\expandafter\def\csname r@inette:d:cert5vanilla:dense_small_4x-baseline:abs\endcsname{2.2}
\expandafter\def\csname r@inette:d:cert5vanilla:kd_4x-baseline\endcsname{+0.6}
\expandafter\def\csname r@inette:d:cert5vanilla:kd_4x-baseline:abs\endcsname{0.6}
\expandafter\def\csname r@inette:d:cert5vanilla:kd_4x-dense_small_4x\endcsname{+2.8}
\expandafter\def\csname r@inette:d:cert5vanilla:kd_4x-dense_small_4x:abs\endcsname{2.8}
\expandafter\def\csname r@inette:d:cert5vanilla:prune_4x-baseline\endcsname{+0.2}
\expandafter\def\csname r@inette:d:cert5vanilla:prune_4x-baseline:abs\endcsname{0.2}
\expandafter\def\csname r@inette:d:cert5vanilla:prune_4x-dense_small_4x\endcsname{+2.4}
\expandafter\def\csname r@inette:d:cert5vanilla:prune_4x-dense_small_4x:abs\endcsname{2.4}
\expandafter\def\csname r@inette:d:cert5vanilla:quant_4x_int8-baseline\endcsname{+0.4}
\expandafter\def\csname r@inette:d:cert5vanilla:quant_4x_int8-baseline:abs\endcsname{0.4}
\expandafter\def\csname r@inette:d:cert8def:dense_small_4x-baseline\endcsname{+2.6}
\expandafter\def\csname r@inette:d:cert8def:dense_small_4x-baseline:abs\endcsname{2.6}
\expandafter\def\csname r@inette:d:cert8def:kd_4x-baseline\endcsname{+4.2}
\expandafter\def\csname r@inette:d:cert8def:kd_4x-baseline:abs\endcsname{4.2}
\expandafter\def\csname r@inette:d:cert8def:kd_4x-dense_small_4x\endcsname{+1.6}
\expandafter\def\csname r@inette:d:cert8def:kd_4x-dense_small_4x:abs\endcsname{1.6}
\expandafter\def\csname r@inette:d:cert8def:prune_4x-baseline\endcsname{$-$0.4}
\expandafter\def\csname r@inette:d:cert8def:prune_4x-baseline:abs\endcsname{0.4}
\expandafter\def\csname r@inette:d:cert8def:prune_4x-dense_small_4x\endcsname{$-$3.0}
\expandafter\def\csname r@inette:d:cert8def:prune_4x-dense_small_4x:abs\endcsname{3.0}
\expandafter\def\csname r@inette:d:cert8def:quant_4x_int8-baseline\endcsname{$-$0.4}
\expandafter\def\csname r@inette:d:cert8def:quant_4x_int8-baseline:abs\endcsname{0.4}
\expandafter\def\csname r@inette:d:cert8gain:baseline\endcsname{+35.0}
\expandafter\def\csname r@inette:d:cert8gain:baseline:abs\endcsname{35.0}
\expandafter\def\csname r@inette:d:cert8gain:dense_small_4x\endcsname{+39.8}
\expandafter\def\csname r@inette:d:cert8gain:dense_small_4x:abs\endcsname{39.8}
\expandafter\def\csname r@inette:d:cert8gain:kd_4x\endcsname{+37.8}
\expandafter\def\csname r@inette:d:cert8gain:kd_4x:abs\endcsname{37.8}
\expandafter\def\csname r@inette:d:cert8gain:prune_4x\endcsname{+34.6}
\expandafter\def\csname r@inette:d:cert8gain:prune_4x:abs\endcsname{34.6}
\expandafter\def\csname r@inette:d:cert8gain:quant_4x_int8\endcsname{+34.4}
\expandafter\def\csname r@inette:d:cert8gain:quant_4x_int8:abs\endcsname{34.4}
\expandafter\def\csname r@inette:d:cert8vanilla:dense_small_4x-baseline\endcsname{$-$2.2}
\expandafter\def\csname r@inette:d:cert8vanilla:dense_small_4x-baseline:abs\endcsname{2.2}
\expandafter\def\csname r@inette:d:cert8vanilla:kd_4x-baseline\endcsname{+1.4}
\expandafter\def\csname r@inette:d:cert8vanilla:kd_4x-baseline:abs\endcsname{1.4}
\expandafter\def\csname r@inette:d:cert8vanilla:kd_4x-dense_small_4x\endcsname{+3.6}
\expandafter\def\csname r@inette:d:cert8vanilla:kd_4x-dense_small_4x:abs\endcsname{3.6}
\expandafter\def\csname r@inette:d:cert8vanilla:prune_4x-baseline\endcsname{+0.0}
\expandafter\def\csname r@inette:d:cert8vanilla:prune_4x-baseline:abs\endcsname{0.0}
\expandafter\def\csname r@inette:d:cert8vanilla:prune_4x-dense_small_4x\endcsname{+2.2}
\expandafter\def\csname r@inette:d:cert8vanilla:prune_4x-dense_small_4x:abs\endcsname{2.2}
\expandafter\def\csname r@inette:d:cert8vanilla:quant_4x_int8-baseline\endcsname{+0.2}
\expandafter\def\csname r@inette:d:cert8vanilla:quant_4x_int8-baseline:abs\endcsname{0.2}
\expandafter\def\csname r@inette:d:clean:dense_small_4x-baseline\endcsname{$-$0.2}
\expandafter\def\csname r@inette:d:clean:dense_small_4x-baseline:abs\endcsname{0.2}
\expandafter\def\csname r@inette:d:clean:kd_4x-baseline\endcsname{+1.1}
\expandafter\def\csname r@inette:d:clean:kd_4x-baseline:abs\endcsname{1.1}
\expandafter\def\csname r@inette:d:clean:kd_4x-dense_small_4x\endcsname{+1.3}
\expandafter\def\csname r@inette:d:clean:kd_4x-dense_small_4x:abs\endcsname{1.3}
\expandafter\def\csname r@inette:d:clean:prune_4x-baseline\endcsname{$-$0.1}
\expandafter\def\csname r@inette:d:clean:prune_4x-baseline:abs\endcsname{0.1}
\expandafter\def\csname r@inette:d:clean:prune_4x-dense_small_4x\endcsname{+0.1}
\expandafter\def\csname r@inette:d:clean:prune_4x-dense_small_4x:abs\endcsname{0.1}
\expandafter\def\csname r@inette:d:clean:quant_4x_int8-baseline\endcsname{$-$0.0}
\expandafter\def\csname r@inette:d:clean:quant_4x_int8-baseline:abs\endcsname{0.0}
\expandafter\def\csname r@inette:d:defclean:dense_small_4x-baseline\endcsname{+2.5}
\expandafter\def\csname r@inette:d:defclean:dense_small_4x-baseline:abs\endcsname{2.5}
\expandafter\def\csname r@inette:d:defclean:kd_4x-baseline\endcsname{+1.8}
\expandafter\def\csname r@inette:d:defclean:kd_4x-baseline:abs\endcsname{1.8}
\expandafter\def\csname r@inette:d:defclean:kd_4x-dense_small_4x\endcsname{$-$0.7}
\expandafter\def\csname r@inette:d:defclean:kd_4x-dense_small_4x:abs\endcsname{0.7}
\expandafter\def\csname r@inette:d:defclean:prune_4x-baseline\endcsname{+0.0}
\expandafter\def\csname r@inette:d:defclean:prune_4x-baseline:abs\endcsname{0.0}
\expandafter\def\csname r@inette:d:defclean:prune_4x-dense_small_4x\endcsname{$-$2.4}
\expandafter\def\csname r@inette:d:defclean:prune_4x-dense_small_4x:abs\endcsname{2.4}
\expandafter\def\csname r@inette:d:defclean:quant_4x_int8-baseline\endcsname{$-$0.1}
\expandafter\def\csname r@inette:d:defclean:quant_4x_int8-baseline:abs\endcsname{0.1}
\expandafter\def\csname r@inette:d:l5robust:dense_small_4x-baseline\endcsname{+1.8}
\expandafter\def\csname r@inette:d:l5robust:dense_small_4x-baseline:abs\endcsname{1.8}
\expandafter\def\csname r@inette:d:l5robust:kd_4x-baseline\endcsname{+6.2}
\expandafter\def\csname r@inette:d:l5robust:kd_4x-baseline:abs\endcsname{6.2}
\expandafter\def\csname r@inette:d:l5robust:kd_4x-dense_small_4x\endcsname{+4.4}
\expandafter\def\csname r@inette:d:l5robust:kd_4x-dense_small_4x:abs\endcsname{4.4}
\expandafter\def\csname r@inette:d:l5robust:prune_4x-baseline\endcsname{$-$0.6}
\expandafter\def\csname r@inette:d:l5robust:prune_4x-baseline:abs\endcsname{0.6}
\expandafter\def\csname r@inette:d:l5robust:prune_4x-dense_small_4x\endcsname{$-$2.4}
\expandafter\def\csname r@inette:d:l5robust:prune_4x-dense_small_4x:abs\endcsname{2.4}
\expandafter\def\csname r@inette:d:l5robust:quant_4x_int8-baseline\endcsname{+0.6}
\expandafter\def\csname r@inette:d:l5robust:quant_4x_int8-baseline:abs\endcsname{0.6}
\expandafter\def\csname r@inette:d:l5tgthit:dense_small_4x-baseline\endcsname{$-$4.6}
\expandafter\def\csname r@inette:d:l5tgthit:dense_small_4x-baseline:abs\endcsname{4.6}
\expandafter\def\csname r@inette:d:l5tgthit:kd_4x-baseline\endcsname{$-$3.9}
\expandafter\def\csname r@inette:d:l5tgthit:kd_4x-baseline:abs\endcsname{3.9}
\expandafter\def\csname r@inette:d:l5tgthit:kd_4x-dense_small_4x\endcsname{+0.7}
\expandafter\def\csname r@inette:d:l5tgthit:kd_4x-dense_small_4x:abs\endcsname{0.7}
\expandafter\def\csname r@inette:d:l5tgthit:prune_4x-baseline\endcsname{+1.7}
\expandafter\def\csname r@inette:d:l5tgthit:prune_4x-baseline:abs\endcsname{1.7}
\expandafter\def\csname r@inette:d:l5tgthit:prune_4x-dense_small_4x\endcsname{+6.3}
\expandafter\def\csname r@inette:d:l5tgthit:prune_4x-dense_small_4x:abs\endcsname{6.3}
\expandafter\def\csname r@inette:d:l5tgthit:quant_4x_int8-baseline\endcsname{+1.5}
\expandafter\def\csname r@inette:d:l5tgthit:quant_4x_int8-baseline:abs\endcsname{1.5}
\expandafter\def\csname r@inette:d:l8robust:dense_small_4x-baseline\endcsname{+0.0}
\expandafter\def\csname r@inette:d:l8robust:dense_small_4x-baseline:abs\endcsname{0.0}
\expandafter\def\csname r@inette:d:l8robust:kd_4x-baseline\endcsname{+1.0}
\expandafter\def\csname r@inette:d:l8robust:kd_4x-baseline:abs\endcsname{1.0}
\expandafter\def\csname r@inette:d:l8robust:kd_4x-dense_small_4x\endcsname{+1.0}
\expandafter\def\csname r@inette:d:l8robust:kd_4x-dense_small_4x:abs\endcsname{1.0}
\expandafter\def\csname r@inette:d:l8robust:prune_4x-baseline\endcsname{+0.0}
\expandafter\def\csname r@inette:d:l8robust:prune_4x-baseline:abs\endcsname{0.0}
\expandafter\def\csname r@inette:d:l8robust:prune_4x-dense_small_4x\endcsname{+0.0}
\expandafter\def\csname r@inette:d:l8robust:prune_4x-dense_small_4x:abs\endcsname{0.0}
\expandafter\def\csname r@inette:d:l8robust:quant_4x_int8-baseline\endcsname{+0.2}
\expandafter\def\csname r@inette:d:l8robust:quant_4x_int8-baseline:abs\endcsname{0.2}
\expandafter\def\csname r@inette:d:l8tgthit:dense_small_4x-baseline\endcsname{$-$1.1}
\expandafter\def\csname r@inette:d:l8tgthit:dense_small_4x-baseline:abs\endcsname{1.1}
\expandafter\def\csname r@inette:d:l8tgthit:kd_4x-baseline\endcsname{$-$2.4}
\expandafter\def\csname r@inette:d:l8tgthit:kd_4x-baseline:abs\endcsname{2.4}
\expandafter\def\csname r@inette:d:l8tgthit:kd_4x-dense_small_4x\endcsname{$-$1.3}
\expandafter\def\csname r@inette:d:l8tgthit:kd_4x-dense_small_4x:abs\endcsname{1.3}
\expandafter\def\csname r@inette:d:l8tgthit:prune_4x-baseline\endcsname{+2.0}
\expandafter\def\csname r@inette:d:l8tgthit:prune_4x-baseline:abs\endcsname{2.0}
\expandafter\def\csname r@inette:d:l8tgthit:prune_4x-dense_small_4x\endcsname{+3.0}
\expandafter\def\csname r@inette:d:l8tgthit:prune_4x-dense_small_4x:abs\endcsname{3.0}
\expandafter\def\csname r@inette:d:l8tgthit:quant_4x_int8-baseline\endcsname{$-$0.9}
\expandafter\def\csname r@inette:d:l8tgthit:quant_4x_int8-baseline:abs\endcsname{0.9}
\expandafter\def\csname r@inette:d:noise8acc:dense_small_4x-baseline\endcsname{$-$0.6}
\expandafter\def\csname r@inette:d:noise8acc:dense_small_4x-baseline:abs\endcsname{0.6}
\expandafter\def\csname r@inette:d:noise8acc:kd_4x-baseline\endcsname{+1.2}
\expandafter\def\csname r@inette:d:noise8acc:kd_4x-baseline:abs\endcsname{1.2}
\expandafter\def\csname r@inette:d:noise8acc:kd_4x-dense_small_4x\endcsname{+1.8}
\expandafter\def\csname r@inette:d:noise8acc:kd_4x-dense_small_4x:abs\endcsname{1.8}
\expandafter\def\csname r@inette:d:noise8acc:prune_4x-baseline\endcsname{+0.4}
\expandafter\def\csname r@inette:d:noise8acc:prune_4x-baseline:abs\endcsname{0.4}
\expandafter\def\csname r@inette:d:noise8acc:prune_4x-dense_small_4x\endcsname{+1.0}
\expandafter\def\csname r@inette:d:noise8acc:prune_4x-dense_small_4x:abs\endcsname{1.0}
\expandafter\def\csname r@inette:d:noise8acc:quant_4x_int8-baseline\endcsname{+0.0}
\expandafter\def\csname r@inette:d:noise8acc:quant_4x_int8-baseline:abs\endcsname{0.0}
\expandafter\def\csname r@inette:d:tl5noisefulltocomp:kd_4x-dense_small_4x\endcsname{$-$1.1}
\expandafter\def\csname r@inette:d:tl5noisefulltocomp:kd_4x-dense_small_4x:abs\endcsname{1.1}
\expandafter\def\csname r@inette:d:tl5noisefulltocomp:prune_4x-dense_small_4x\endcsname{$-$0.1}
\expandafter\def\csname r@inette:d:tl5noisefulltocomp:prune_4x-dense_small_4x:abs\endcsname{0.1}
\expandafter\def\csname r@inette:d:tl5ratecomptofull:kd_4x-dense_small_4x\endcsname{+8.4}
\expandafter\def\csname r@inette:d:tl5ratecomptofull:kd_4x-dense_small_4x:abs\endcsname{8.4}
\expandafter\def\csname r@inette:d:tl5ratecomptofull:prune_4x-dense_small_4x\endcsname{+41.2}
\expandafter\def\csname r@inette:d:tl5ratecomptofull:prune_4x-dense_small_4x:abs\endcsname{41.2}
\expandafter\def\csname r@inette:d:tl5ratefulltocomp:kd_4x-dense_small_4x\endcsname{$-$2.2}
\expandafter\def\csname r@inette:d:tl5ratefulltocomp:kd_4x-dense_small_4x:abs\endcsname{2.2}
\expandafter\def\csname r@inette:d:tl5ratefulltocomp:prune_4x-dense_small_4x\endcsname{+35.5}
\expandafter\def\csname r@inette:d:tl5ratefulltocomp:prune_4x-dense_small_4x:abs\endcsname{35.5}
\expandafter\def\csname r@inette:d:tu8hitcomptofull:kd_4x-dense_small_4x\endcsname{+9.8}
\expandafter\def\csname r@inette:d:tu8hitcomptofull:kd_4x-dense_small_4x:abs\endcsname{9.8}
\expandafter\def\csname r@inette:d:tu8hitcomptofull:prune_4x-dense_small_4x\endcsname{+24.4}
\expandafter\def\csname r@inette:d:tu8hitcomptofull:prune_4x-dense_small_4x:abs\endcsname{24.4}
\expandafter\def\csname r@inette:d:tu8hitfulltocomp:kd_4x-dense_small_4x\endcsname{+12.8}
\expandafter\def\csname r@inette:d:tu8hitfulltocomp:kd_4x-dense_small_4x:abs\endcsname{12.8}
\expandafter\def\csname r@inette:d:tu8hitfulltocomp:prune_4x-dense_small_4x\endcsname{+33.0}
\expandafter\def\csname r@inette:d:tu8hitfulltocomp:prune_4x-dense_small_4x:abs\endcsname{33.0}
\expandafter\def\csname r@inette:d:u5acc:dense_small_4x-baseline\endcsname{$-$1.0}
\expandafter\def\csname r@inette:d:u5acc:dense_small_4x-baseline:abs\endcsname{1.0}
\expandafter\def\csname r@inette:d:u5acc:kd_4x-baseline\endcsname{+2.6}
\expandafter\def\csname r@inette:d:u5acc:kd_4x-baseline:abs\endcsname{2.6}
\expandafter\def\csname r@inette:d:u5acc:kd_4x-dense_small_4x\endcsname{+3.5}
\expandafter\def\csname r@inette:d:u5acc:kd_4x-dense_small_4x:abs\endcsname{3.5}
\expandafter\def\csname r@inette:d:u5acc:prune_4x-baseline\endcsname{+0.5}
\expandafter\def\csname r@inette:d:u5acc:prune_4x-baseline:abs\endcsname{0.5}
\expandafter\def\csname r@inette:d:u5acc:prune_4x-dense_small_4x\endcsname{+1.5}
\expandafter\def\csname r@inette:d:u5acc:prune_4x-dense_small_4x:abs\endcsname{1.5}
\expandafter\def\csname r@inette:d:u5acc:quant_4x_int8-baseline\endcsname{$-$2.3}
\expandafter\def\csname r@inette:d:u5acc:quant_4x_int8-baseline:abs\endcsname{2.3}
\expandafter\def\csname r@inette:d:u8acc:dense_small_4x-baseline\endcsname{+9.3}
\expandafter\def\csname r@inette:d:u8acc:dense_small_4x-baseline:abs\endcsname{9.3}
\expandafter\def\csname r@inette:d:u8acc:kd_4x-baseline\endcsname{+7.7}
\expandafter\def\csname r@inette:d:u8acc:kd_4x-baseline:abs\endcsname{7.7}
\expandafter\def\csname r@inette:d:u8acc:kd_4x-dense_small_4x\endcsname{$-$1.7}
\expandafter\def\csname r@inette:d:u8acc:kd_4x-dense_small_4x:abs\endcsname{1.7}
\expandafter\def\csname r@inette:d:u8acc:prune_4x-baseline\endcsname{$-$0.5}
\expandafter\def\csname r@inette:d:u8acc:prune_4x-baseline:abs\endcsname{0.5}
\expandafter\def\csname r@inette:d:u8acc:prune_4x-dense_small_4x\endcsname{$-$9.9}
\expandafter\def\csname r@inette:d:u8acc:prune_4x-dense_small_4x:abs\endcsname{9.9}
\expandafter\def\csname r@inette:d:u8acc:quant_4x_int8-baseline\endcsname{+1.3}
\expandafter\def\csname r@inette:d:u8acc:quant_4x_int8-baseline:abs\endcsname{1.3}
\expandafter\def\csname r@inette:d:u8hit:dense_small_4x-baseline\endcsname{$-$12.5}
\expandafter\def\csname r@inette:d:u8hit:dense_small_4x-baseline:abs\endcsname{12.5}
\expandafter\def\csname r@inette:d:u8hit:kd_4x-baseline\endcsname{$-$8.5}
\expandafter\def\csname r@inette:d:u8hit:kd_4x-baseline:abs\endcsname{8.5}
\expandafter\def\csname r@inette:d:u8hit:kd_4x-dense_small_4x\endcsname{+4.0}
\expandafter\def\csname r@inette:d:u8hit:kd_4x-dense_small_4x:abs\endcsname{4.0}
\expandafter\def\csname r@inette:d:u8hit:prune_4x-baseline\endcsname{+0.9}
\expandafter\def\csname r@inette:d:u8hit:prune_4x-baseline:abs\endcsname{0.9}
\expandafter\def\csname r@inette:d:u8hit:prune_4x-dense_small_4x\endcsname{+13.4}
\expandafter\def\csname r@inette:d:u8hit:prune_4x-dense_small_4x:abs\endcsname{13.4}
\expandafter\def\csname r@inette:d:u8hit:quant_4x_int8-baseline\endcsname{$-$1.7}
\expandafter\def\csname r@inette:d:u8hit:quant_4x_int8-baseline:abs\endcsname{1.7}
\expandafter\def\csname r@inette:defclean:baseline\endcsname{88.5}
\expandafter\def\csname r@inette:defclean:baseline:sd\endcsname{0.0}
\expandafter\def\csname r@inette:defclean:dense_small_4x\endcsname{91.0}
\expandafter\def\csname r@inette:defclean:dense_small_4x:sd\endcsname{0.0}
\expandafter\def\csname r@inette:defclean:kd_4x\endcsname{90.3}
\expandafter\def\csname r@inette:defclean:kd_4x:sd\endcsname{0.0}
\expandafter\def\csname r@inette:defclean:prune_4x\endcsname{88.6}
\expandafter\def\csname r@inette:defclean:prune_4x:sd\endcsname{0.0}
\expandafter\def\csname r@inette:defclean:quant_4x_int8\endcsname{88.5}
\expandafter\def\csname r@inette:defclean:quant_4x_int8:sd\endcsname{0.0}
\expandafter\def\csname r@inette:l5robust:baseline\endcsname{10.4}
\expandafter\def\csname r@inette:l5robust:baseline:sd\endcsname{0.0}
\expandafter\def\csname r@inette:l5robust:dense_small_4x\endcsname{12.2}
\expandafter\def\csname r@inette:l5robust:dense_small_4x:sd\endcsname{0.0}
\expandafter\def\csname r@inette:l5robust:kd_4x\endcsname{16.6}
\expandafter\def\csname r@inette:l5robust:kd_4x:sd\endcsname{0.0}
\expandafter\def\csname r@inette:l5robust:prune_4x\endcsname{9.8}
\expandafter\def\csname r@inette:l5robust:prune_4x:sd\endcsname{0.0}
\expandafter\def\csname r@inette:l5robust:quant_4x_int8\endcsname{11.0}
\expandafter\def\csname r@inette:l5robust:quant_4x_int8:sd\endcsname{0.0}
\expandafter\def\csname r@inette:l5tgthit:baseline\endcsname{56.8}
\expandafter\def\csname r@inette:l5tgthit:baseline:sd\endcsname{0.0}
\expandafter\def\csname r@inette:l5tgthit:dense_small_4x\endcsname{52.2}
\expandafter\def\csname r@inette:l5tgthit:dense_small_4x:sd\endcsname{0.0}
\expandafter\def\csname r@inette:l5tgthit:kd_4x\endcsname{52.8}
\expandafter\def\csname r@inette:l5tgthit:kd_4x:sd\endcsname{0.0}
\expandafter\def\csname r@inette:l5tgthit:prune_4x\endcsname{58.4}
\expandafter\def\csname r@inette:l5tgthit:prune_4x:sd\endcsname{0.0}
\expandafter\def\csname r@inette:l5tgthit:quant_4x_int8\endcsname{58.3}
\expandafter\def\csname r@inette:l5tgthit:quant_4x_int8:sd\endcsname{0.0}
\expandafter\def\csname r@inette:l8robust:baseline\endcsname{0.0}
\expandafter\def\csname r@inette:l8robust:baseline:sd\endcsname{0.0}
\expandafter\def\csname r@inette:l8robust:dense_small_4x\endcsname{0.0}
\expandafter\def\csname r@inette:l8robust:dense_small_4x:sd\endcsname{0.0}
\expandafter\def\csname r@inette:l8robust:kd_4x\endcsname{1.0}
\expandafter\def\csname r@inette:l8robust:kd_4x:sd\endcsname{0.0}
\expandafter\def\csname r@inette:l8robust:prune_4x\endcsname{0.0}
\expandafter\def\csname r@inette:l8robust:prune_4x:sd\endcsname{0.0}
\expandafter\def\csname r@inette:l8robust:quant_4x_int8\endcsname{0.2}
\expandafter\def\csname r@inette:l8robust:quant_4x_int8:sd\endcsname{0.0}
\expandafter\def\csname r@inette:l8tgthit:baseline\endcsname{95.2}
\expandafter\def\csname r@inette:l8tgthit:baseline:sd\endcsname{0.0}
\expandafter\def\csname r@inette:l8tgthit:dense_small_4x\endcsname{94.1}
\expandafter\def\csname r@inette:l8tgthit:dense_small_4x:sd\endcsname{0.0}
\expandafter\def\csname r@inette:l8tgthit:kd_4x\endcsname{92.8}
\expandafter\def\csname r@inette:l8tgthit:kd_4x:sd\endcsname{0.0}
\expandafter\def\csname r@inette:l8tgthit:prune_4x\endcsname{97.2}
\expandafter\def\csname r@inette:l8tgthit:prune_4x:sd\endcsname{0.0}
\expandafter\def\csname r@inette:l8tgthit:quant_4x_int8\endcsname{94.3}
\expandafter\def\csname r@inette:l8tgthit:quant_4x_int8:sd\endcsname{0.0}
\expandafter\def\csname r@inette:noise8acc:baseline\endcsname{87.6}
\expandafter\def\csname r@inette:noise8acc:baseline:sd\endcsname{0.0}
\expandafter\def\csname r@inette:noise8acc:dense_small_4x\endcsname{87.0}
\expandafter\def\csname r@inette:noise8acc:dense_small_4x:sd\endcsname{0.0}
\expandafter\def\csname r@inette:noise8acc:kd_4x\endcsname{88.8}
\expandafter\def\csname r@inette:noise8acc:kd_4x:sd\endcsname{0.0}
\expandafter\def\csname r@inette:noise8acc:prune_4x\endcsname{88.0}
\expandafter\def\csname r@inette:noise8acc:prune_4x:sd\endcsname{0.0}
\expandafter\def\csname r@inette:noise8acc:quant_4x_int8\endcsname{87.6}
\expandafter\def\csname r@inette:noise8acc:quant_4x_int8:sd\endcsname{0.0}
\expandafter\def\csname r@inette:nseeds\endcsname{1}
\expandafter\def\csname r@inette:prop:defended:cleanaccsubset:baseline\endcsname{0.890}
\expandafter\def\csname r@inette:prop:defended:cleanaccsubset:dense_small_4x\endcsname{0.918}
\expandafter\def\csname r@inette:prop:defended:cleanaccsubset:kd_4x\endcsname{0.928}
\expandafter\def\csname r@inette:prop:defended:cleanaccsubset:prune_4x\endcsname{0.890}
\expandafter\def\csname r@inette:prop:defended:cleanaccsubset:quant_4x_int8\endcsname{0.892}
\expandafter\def\csname r@inette:prop:defended:occgrey8allpos:baseline\endcsname{0.790}
\expandafter\def\csname r@inette:prop:defended:occgrey8allpos:dense_small_4x\endcsname{0.836}
\expandafter\def\csname r@inette:prop:defended:occgrey8allpos:kd_4x\endcsname{0.832}
\expandafter\def\csname r@inette:prop:defended:occgrey8allpos:prune_4x\endcsname{0.792}
\expandafter\def\csname r@inette:prop:defended:occgrey8allpos:quant_4x_int8\endcsname{0.788}
\expandafter\def\csname r@inette:prop:defended:occnoise8mean:baseline\endcsname{0.866}
\expandafter\def\csname r@inette:prop:defended:occnoise8mean:dense_small_4x\endcsname{0.906}
\expandafter\def\csname r@inette:prop:defended:occnoise8mean:kd_4x\endcsname{0.900}
\expandafter\def\csname r@inette:prop:defended:occnoise8mean:prune_4x\endcsname{0.867}
\expandafter\def\csname r@inette:prop:defended:occnoise8mean:quant_4x_int8\endcsname{0.867}
\expandafter\def\csname r@inette:prop:vanilla:cleanaccsubset:baseline\endcsname{0.916}
\expandafter\def\csname r@inette:prop:vanilla:cleanaccsubset:dense_small_4x\endcsname{0.920}
\expandafter\def\csname r@inette:prop:vanilla:cleanaccsubset:kd_4x\endcsname{0.920}
\expandafter\def\csname r@inette:prop:vanilla:cleanaccsubset:prune_4x\endcsname{0.914}
\expandafter\def\csname r@inette:prop:vanilla:cleanaccsubset:quant_4x_int8\endcsname{0.916}
\expandafter\def\csname r@inette:prop:vanilla:occgrey8allpos:baseline\endcsname{0.734}
\expandafter\def\csname r@inette:prop:vanilla:occgrey8allpos:dense_small_4x\endcsname{0.698}
\expandafter\def\csname r@inette:prop:vanilla:occgrey8allpos:kd_4x\endcsname{0.760}
\expandafter\def\csname r@inette:prop:vanilla:occgrey8allpos:prune_4x\endcsname{0.704}
\expandafter\def\csname r@inette:prop:vanilla:occgrey8allpos:quant_4x_int8\endcsname{0.730}
\expandafter\def\csname r@inette:prop:vanilla:occnoise8mean:baseline\endcsname{0.896}
\expandafter\def\csname r@inette:prop:vanilla:occnoise8mean:dense_small_4x\endcsname{0.895}
\expandafter\def\csname r@inette:prop:vanilla:occnoise8mean:kd_4x\endcsname{0.902}
\expandafter\def\csname r@inette:prop:vanilla:occnoise8mean:prune_4x\endcsname{0.895}
\expandafter\def\csname r@inette:prop:vanilla:occnoise8mean:quant_4x_int8\endcsname{0.896}
\expandafter\def\csname r@inette:tl5noisefulltocomp:dense_small_4x\endcsname{3.3}
\expandafter\def\csname r@inette:tl5noisefulltocomp:dense_small_4x:sd\endcsname{0.0}
\expandafter\def\csname r@inette:tl5noisefulltocomp:kd_4x\endcsname{2.3}
\expandafter\def\csname r@inette:tl5noisefulltocomp:kd_4x:sd\endcsname{0.0}
\expandafter\def\csname r@inette:tl5noisefulltocomp:prune_4x\endcsname{3.2}
\expandafter\def\csname r@inette:tl5noisefulltocomp:prune_4x:sd\endcsname{0.0}
\expandafter\def\csname r@inette:tl5noisefulltocomp:quant_4x_int8\endcsname{3.2}
\expandafter\def\csname r@inette:tl5noisefulltocomp:quant_4x_int8:sd\endcsname{0.0}
\expandafter\def\csname r@inette:tl5ratecomptofull:dense_small_4x\endcsname{7.1}
\expandafter\def\csname r@inette:tl5ratecomptofull:dense_small_4x:sd\endcsname{0.0}
\expandafter\def\csname r@inette:tl5ratecomptofull:kd_4x\endcsname{15.5}
\expandafter\def\csname r@inette:tl5ratecomptofull:kd_4x:sd\endcsname{0.0}
\expandafter\def\csname r@inette:tl5ratecomptofull:prune_4x\endcsname{48.3}
\expandafter\def\csname r@inette:tl5ratecomptofull:prune_4x:sd\endcsname{0.0}
\expandafter\def\csname r@inette:tl5ratecomptofull:quant_4x_int8\endcsname{93.8}
\expandafter\def\csname r@inette:tl5ratecomptofull:quant_4x_int8:sd\endcsname{0.0}
\expandafter\def\csname r@inette:tl5ratefulltocomp:dense_small_4x\endcsname{7.4}
\expandafter\def\csname r@inette:tl5ratefulltocomp:dense_small_4x:sd\endcsname{0.0}
\expandafter\def\csname r@inette:tl5ratefulltocomp:kd_4x\endcsname{5.3}
\expandafter\def\csname r@inette:tl5ratefulltocomp:kd_4x:sd\endcsname{0.0}
\expandafter\def\csname r@inette:tl5ratefulltocomp:prune_4x\endcsname{42.9}
\expandafter\def\csname r@inette:tl5ratefulltocomp:prune_4x:sd\endcsname{0.0}
\expandafter\def\csname r@inette:tl5ratefulltocomp:quant_4x_int8\endcsname{63.5}
\expandafter\def\csname r@inette:tl5ratefulltocomp:quant_4x_int8:sd\endcsname{0.0}
\expandafter\def\csname r@inette:tu8hitcomptofull:dense_small_4x\endcsname{23.5}
\expandafter\def\csname r@inette:tu8hitcomptofull:dense_small_4x:sd\endcsname{0.0}
\expandafter\def\csname r@inette:tu8hitcomptofull:kd_4x\endcsname{33.3}
\expandafter\def\csname r@inette:tu8hitcomptofull:kd_4x:sd\endcsname{0.0}
\expandafter\def\csname r@inette:tu8hitcomptofull:prune_4x\endcsname{47.9}
\expandafter\def\csname r@inette:tu8hitcomptofull:prune_4x:sd\endcsname{0.0}
\expandafter\def\csname r@inette:tu8hitcomptofull:quant_4x_int8\endcsname{50.3}
\expandafter\def\csname r@inette:tu8hitcomptofull:quant_4x_int8:sd\endcsname{0.0}
\expandafter\def\csname r@inette:tu8hitfulltocomp:dense_small_4x\endcsname{16.3}
\expandafter\def\csname r@inette:tu8hitfulltocomp:dense_small_4x:sd\endcsname{0.0}
\expandafter\def\csname r@inette:tu8hitfulltocomp:kd_4x\endcsname{29.1}
\expandafter\def\csname r@inette:tu8hitfulltocomp:kd_4x:sd\endcsname{0.0}
\expandafter\def\csname r@inette:tu8hitfulltocomp:prune_4x\endcsname{49.3}
\expandafter\def\csname r@inette:tu8hitfulltocomp:prune_4x:sd\endcsname{0.0}
\expandafter\def\csname r@inette:tu8hitfulltocomp:quant_4x_int8\endcsname{48.1}
\expandafter\def\csname r@inette:tu8hitfulltocomp:quant_4x_int8:sd\endcsname{0.0}
\expandafter\def\csname r@inette:u5acc:baseline\endcsname{82.0}
\expandafter\def\csname r@inette:u5acc:baseline:sd\endcsname{0.0}
\expandafter\def\csname r@inette:u5acc:dense_small_4x\endcsname{81.0}
\expandafter\def\csname r@inette:u5acc:dense_small_4x:sd\endcsname{0.0}
\expandafter\def\csname r@inette:u5acc:kd_4x\endcsname{84.6}
\expandafter\def\csname r@inette:u5acc:kd_4x:sd\endcsname{0.0}
\expandafter\def\csname r@inette:u5acc:prune_4x\endcsname{82.5}
\expandafter\def\csname r@inette:u5acc:prune_4x:sd\endcsname{0.0}
\expandafter\def\csname r@inette:u5acc:quant_4x_int8\endcsname{79.7}
\expandafter\def\csname r@inette:u5acc:quant_4x_int8:sd\endcsname{0.0}
\expandafter\def\csname r@inette:u8acc:baseline\endcsname{52.3}
\expandafter\def\csname r@inette:u8acc:baseline:sd\endcsname{0.0}
\expandafter\def\csname r@inette:u8acc:dense_small_4x\endcsname{61.7}
\expandafter\def\csname r@inette:u8acc:dense_small_4x:sd\endcsname{0.0}
\expandafter\def\csname r@inette:u8acc:kd_4x\endcsname{60.0}
\expandafter\def\csname r@inette:u8acc:kd_4x:sd\endcsname{0.0}
\expandafter\def\csname r@inette:u8acc:prune_4x\endcsname{51.8}
\expandafter\def\csname r@inette:u8acc:prune_4x:sd\endcsname{0.0}
\expandafter\def\csname r@inette:u8acc:quant_4x_int8\endcsname{53.6}
\expandafter\def\csname r@inette:u8acc:quant_4x_int8:sd\endcsname{0.0}
\expandafter\def\csname r@inette:u8hit:baseline\endcsname{50.0}
\expandafter\def\csname r@inette:u8hit:baseline:sd\endcsname{0.0}
\expandafter\def\csname r@inette:u8hit:dense_small_4x\endcsname{37.5}
\expandafter\def\csname r@inette:u8hit:dense_small_4x:sd\endcsname{0.0}
\expandafter\def\csname r@inette:u8hit:kd_4x\endcsname{41.5}
\expandafter\def\csname r@inette:u8hit:kd_4x:sd\endcsname{0.0}
\expandafter\def\csname r@inette:u8hit:prune_4x\endcsname{50.9}
\expandafter\def\csname r@inette:u8hit:prune_4x:sd\endcsname{0.0}
\expandafter\def\csname r@inette:u8hit:quant_4x_int8\endcsname{48.4}
\expandafter\def\csname r@inette:u8hit:quant_4x_int8:sd\endcsname{0.0}
\expandafter\def\csname r@j9:d:l5robust:dense_small_2x-baseline_resnet18\endcsname{$-$1.5}
\expandafter\def\csname r@j9:d:l5robust:dense_small_2x-baseline_resnet18:abs\endcsname{1.5}
\expandafter\def\csname r@j9:d:l5robust:dense_small_2x-baseline_resnet18:hi\endcsname{+0.2}
\expandafter\def\csname r@j9:d:l5robust:dense_small_2x-baseline_resnet18:lo\endcsname{$-$3.3}
\expandafter\def\csname r@j9:d:l5robust:dense_small_4x-baseline_resnet18\endcsname{$-$2.9}
\expandafter\def\csname r@j9:d:l5robust:dense_small_4x-baseline_resnet18:abs\endcsname{2.9}
\expandafter\def\csname r@j9:d:l5robust:dense_small_4x-baseline_resnet18:hi\endcsname{+0.2}
\expandafter\def\csname r@j9:d:l5robust:dense_small_4x-baseline_resnet18:lo\endcsname{$-$6.1}
\expandafter\def\csname r@j9:d:l5robust:dense_small_8x-baseline_resnet18\endcsname{$-$3.6}
\expandafter\def\csname r@j9:d:l5robust:dense_small_8x-baseline_resnet18:abs\endcsname{3.6}
\expandafter\def\csname r@j9:d:l5robust:dense_small_8x-baseline_resnet18:hi\endcsname{$-$2.7}
\expandafter\def\csname r@j9:d:l5robust:dense_small_8x-baseline_resnet18:lo\endcsname{$-$4.5}
\expandafter\def\csname r@j9:d:l5robust:kd_2x-baseline_resnet18\endcsname{+2.1}
\expandafter\def\csname r@j9:d:l5robust:kd_2x-baseline_resnet18:abs\endcsname{2.1}
\expandafter\def\csname r@j9:d:l5robust:kd_2x-baseline_resnet18:hi\endcsname{+3.2}
\expandafter\def\csname r@j9:d:l5robust:kd_2x-baseline_resnet18:lo\endcsname{+1.0}
\expandafter\def\csname r@j9:d:l5robust:kd_4x-baseline_resnet18\endcsname{$-$0.6}
\expandafter\def\csname r@j9:d:l5robust:kd_4x-baseline_resnet18:abs\endcsname{0.6}
\expandafter\def\csname r@j9:d:l5robust:kd_4x-baseline_resnet18:hi\endcsname{+5.2}
\expandafter\def\csname r@j9:d:l5robust:kd_4x-baseline_resnet18:lo\endcsname{$-$6.3}
\expandafter\def\csname r@j9:d:l5robust:kd_8x-baseline_resnet18\endcsname{$-$2.5}
\expandafter\def\csname r@j9:d:l5robust:kd_8x-baseline_resnet18:abs\endcsname{2.5}
\expandafter\def\csname r@j9:d:l5robust:kd_8x-baseline_resnet18:hi\endcsname{$-$1.0}
\expandafter\def\csname r@j9:d:l5robust:kd_8x-baseline_resnet18:lo\endcsname{$-$4.0}
\expandafter\def\csname r@j9:d:l5robust:prune_2x-baseline_resnet18\endcsname{+1.3}
\expandafter\def\csname r@j9:d:l5robust:prune_2x-baseline_resnet18:abs\endcsname{1.3}
\expandafter\def\csname r@j9:d:l5robust:prune_2x-baseline_resnet18:hi\endcsname{+3.1}
\expandafter\def\csname r@j9:d:l5robust:prune_2x-baseline_resnet18:lo\endcsname{$-$0.6}
\expandafter\def\csname r@j9:d:l5robust:prune_2x-dense_small_2x\endcsname{+2.8}
\expandafter\def\csname r@j9:d:l5robust:prune_2x-dense_small_2x:abs\endcsname{2.8}
\expandafter\def\csname r@j9:d:l5robust:prune_2x-dense_small_2x:hi\endcsname{+4.4}
\expandafter\def\csname r@j9:d:l5robust:prune_2x-dense_small_2x:lo\endcsname{+1.2}
\expandafter\def\csname r@j9:d:l5robust:prune_4x-baseline_resnet18\endcsname{+0.1}
\expandafter\def\csname r@j9:d:l5robust:prune_4x-baseline_resnet18:abs\endcsname{0.1}
\expandafter\def\csname r@j9:d:l5robust:prune_4x-baseline_resnet18:hi\endcsname{+0.8}
\expandafter\def\csname r@j9:d:l5robust:prune_4x-baseline_resnet18:lo\endcsname{$-$0.6}
\expandafter\def\csname r@j9:d:l5robust:prune_4x-dense_small_4x\endcsname{+3.0}
\expandafter\def\csname r@j9:d:l5robust:prune_4x-dense_small_4x:abs\endcsname{3.0}
\expandafter\def\csname r@j9:d:l5robust:prune_4x-dense_small_4x:hi\endcsname{+6.9}
\expandafter\def\csname r@j9:d:l5robust:prune_4x-dense_small_4x:lo\endcsname{$-$0.8}
\expandafter\def\csname r@j9:d:l5robust:prune_8x-baseline_resnet18\endcsname{+0.5}
\expandafter\def\csname r@j9:d:l5robust:prune_8x-baseline_resnet18:abs\endcsname{0.5}
\expandafter\def\csname r@j9:d:l5robust:prune_8x-baseline_resnet18:hi\endcsname{+3.9}
\expandafter\def\csname r@j9:d:l5robust:prune_8x-baseline_resnet18:lo\endcsname{$-$3.0}
\expandafter\def\csname r@j9:d:l5robust:prune_8x-dense_small_8x\endcsname{+4.1}
\expandafter\def\csname r@j9:d:l5robust:prune_8x-dense_small_8x:abs\endcsname{4.1}
\expandafter\def\csname r@j9:d:l5robust:prune_8x-dense_small_8x:hi\endcsname{+6.8}
\expandafter\def\csname r@j9:d:l5robust:prune_8x-dense_small_8x:lo\endcsname{+1.3}
\expandafter\def\csname r@j9:d:l5robust:quant_2x_fp16-baseline_resnet18\endcsname{$-$0.3}
\expandafter\def\csname r@j9:d:l5robust:quant_2x_fp16-baseline_resnet18:abs\endcsname{0.3}
\expandafter\def\csname r@j9:d:l5robust:quant_2x_fp16-baseline_resnet18:hi\endcsname{+1.6}
\expandafter\def\csname r@j9:d:l5robust:quant_2x_fp16-baseline_resnet18:lo\endcsname{$-$2.2}
\expandafter\def\csname r@j9:d:l5robust:quant_4x_int8-baseline_resnet18\endcsname{+1.9}
\expandafter\def\csname r@j9:d:l5robust:quant_4x_int8-baseline_resnet18:abs\endcsname{1.9}
\expandafter\def\csname r@j9:d:l5robust:quant_4x_int8-baseline_resnet18:hi\endcsname{+4.6}
\expandafter\def\csname r@j9:d:l5robust:quant_4x_int8-baseline_resnet18:lo\endcsname{$-$0.7}
\expandafter\def\csname r@j9:d:l5robust:quant_8x_int4-baseline_resnet18\endcsname{+0.3}
\expandafter\def\csname r@j9:d:l5robust:quant_8x_int4-baseline_resnet18:abs\endcsname{0.3}
\expandafter\def\csname r@j9:d:l5robust:quant_8x_int4-baseline_resnet18:hi\endcsname{+1.2}
\expandafter\def\csname r@j9:d:l5robust:quant_8x_int4-baseline_resnet18:lo\endcsname{$-$0.5}
\expandafter\def\csname r@j9:d:l5tgthit:dense_small_2x-baseline_resnet18\endcsname{+0.8}
\expandafter\def\csname r@j9:d:l5tgthit:dense_small_2x-baseline_resnet18:abs\endcsname{0.8}
\expandafter\def\csname r@j9:d:l5tgthit:dense_small_2x-baseline_resnet18:hi\endcsname{+8.8}
\expandafter\def\csname r@j9:d:l5tgthit:dense_small_2x-baseline_resnet18:lo\endcsname{$-$7.3}
\expandafter\def\csname r@j9:d:l5tgthit:dense_small_4x-baseline_resnet18\endcsname{+6.1}
\expandafter\def\csname r@j9:d:l5tgthit:dense_small_4x-baseline_resnet18:abs\endcsname{6.1}
\expandafter\def\csname r@j9:d:l5tgthit:dense_small_4x-baseline_resnet18:hi\endcsname{+10.0}
\expandafter\def\csname r@j9:d:l5tgthit:dense_small_4x-baseline_resnet18:lo\endcsname{+2.2}
\expandafter\def\csname r@j9:d:l5tgthit:dense_small_8x-baseline_resnet18\endcsname{+7.6}
\expandafter\def\csname r@j9:d:l5tgthit:dense_small_8x-baseline_resnet18:abs\endcsname{7.6}
\expandafter\def\csname r@j9:d:l5tgthit:dense_small_8x-baseline_resnet18:hi\endcsname{+16.7}
\expandafter\def\csname r@j9:d:l5tgthit:dense_small_8x-baseline_resnet18:lo\endcsname{$-$1.6}
\expandafter\def\csname r@j9:d:l5tgthit:kd_2x-baseline_resnet18\endcsname{$-$4.2}
\expandafter\def\csname r@j9:d:l5tgthit:kd_2x-baseline_resnet18:abs\endcsname{4.2}
\expandafter\def\csname r@j9:d:l5tgthit:kd_2x-baseline_resnet18:hi\endcsname{$-$0.5}
\expandafter\def\csname r@j9:d:l5tgthit:kd_2x-baseline_resnet18:lo\endcsname{$-$8.0}
\expandafter\def\csname r@j9:d:l5tgthit:kd_4x-baseline_resnet18\endcsname{$-$0.5}
\expandafter\def\csname r@j9:d:l5tgthit:kd_4x-baseline_resnet18:abs\endcsname{0.5}
\expandafter\def\csname r@j9:d:l5tgthit:kd_4x-baseline_resnet18:hi\endcsname{+2.7}
\expandafter\def\csname r@j9:d:l5tgthit:kd_4x-baseline_resnet18:lo\endcsname{$-$3.6}
\expandafter\def\csname r@j9:d:l5tgthit:kd_8x-baseline_resnet18\endcsname{$-$0.9}
\expandafter\def\csname r@j9:d:l5tgthit:kd_8x-baseline_resnet18:abs\endcsname{0.9}
\expandafter\def\csname r@j9:d:l5tgthit:kd_8x-baseline_resnet18:hi\endcsname{+6.1}
\expandafter\def\csname r@j9:d:l5tgthit:kd_8x-baseline_resnet18:lo\endcsname{$-$7.9}
\expandafter\def\csname r@j9:d:l5tgthit:prune_2x-baseline_resnet18\endcsname{$-$1.4}
\expandafter\def\csname r@j9:d:l5tgthit:prune_2x-baseline_resnet18:abs\endcsname{1.4}
\expandafter\def\csname r@j9:d:l5tgthit:prune_2x-baseline_resnet18:hi\endcsname{+1.4}
\expandafter\def\csname r@j9:d:l5tgthit:prune_2x-baseline_resnet18:lo\endcsname{$-$4.2}
\expandafter\def\csname r@j9:d:l5tgthit:prune_2x-dense_small_2x\endcsname{$-$2.2}
\expandafter\def\csname r@j9:d:l5tgthit:prune_2x-dense_small_2x:abs\endcsname{2.2}
\expandafter\def\csname r@j9:d:l5tgthit:prune_2x-dense_small_2x:hi\endcsname{+6.0}
\expandafter\def\csname r@j9:d:l5tgthit:prune_2x-dense_small_2x:lo\endcsname{$-$10.3}
\expandafter\def\csname r@j9:d:l5tgthit:prune_4x-baseline_resnet18\endcsname{+0.1}
\expandafter\def\csname r@j9:d:l5tgthit:prune_4x-baseline_resnet18:abs\endcsname{0.1}
\expandafter\def\csname r@j9:d:l5tgthit:prune_4x-baseline_resnet18:hi\endcsname{+6.6}
\expandafter\def\csname r@j9:d:l5tgthit:prune_4x-baseline_resnet18:lo\endcsname{$-$6.5}
\expandafter\def\csname r@j9:d:l5tgthit:prune_4x-dense_small_4x\endcsname{$-$6.0}
\expandafter\def\csname r@j9:d:l5tgthit:prune_4x-dense_small_4x:abs\endcsname{6.0}
\expandafter\def\csname r@j9:d:l5tgthit:prune_4x-dense_small_4x:hi\endcsname{$-$3.3}
\expandafter\def\csname r@j9:d:l5tgthit:prune_4x-dense_small_4x:lo\endcsname{$-$8.7}
\expandafter\def\csname r@j9:d:l5tgthit:prune_8x-baseline_resnet18\endcsname{+0.3}
\expandafter\def\csname r@j9:d:l5tgthit:prune_8x-baseline_resnet18:abs\endcsname{0.3}
\expandafter\def\csname r@j9:d:l5tgthit:prune_8x-baseline_resnet18:hi\endcsname{+1.2}
\expandafter\def\csname r@j9:d:l5tgthit:prune_8x-baseline_resnet18:lo\endcsname{$-$0.6}
\expandafter\def\csname r@j9:d:l5tgthit:prune_8x-dense_small_8x\endcsname{$-$7.3}
\expandafter\def\csname r@j9:d:l5tgthit:prune_8x-dense_small_8x:abs\endcsname{7.3}
\expandafter\def\csname r@j9:d:l5tgthit:prune_8x-dense_small_8x:hi\endcsname{+1.9}
\expandafter\def\csname r@j9:d:l5tgthit:prune_8x-dense_small_8x:lo\endcsname{$-$16.4}
\expandafter\def\csname r@j9:d:l5tgthit:quant_2x_fp16-baseline_resnet18\endcsname{+0.6}
\expandafter\def\csname r@j9:d:l5tgthit:quant_2x_fp16-baseline_resnet18:abs\endcsname{0.6}
\expandafter\def\csname r@j9:d:l5tgthit:quant_2x_fp16-baseline_resnet18:hi\endcsname{+1.6}
\expandafter\def\csname r@j9:d:l5tgthit:quant_2x_fp16-baseline_resnet18:lo\endcsname{$-$0.3}
\expandafter\def\csname r@j9:d:l5tgthit:quant_4x_int8-baseline_resnet18\endcsname{$-$1.2}
\expandafter\def\csname r@j9:d:l5tgthit:quant_4x_int8-baseline_resnet18:abs\endcsname{1.2}
\expandafter\def\csname r@j9:d:l5tgthit:quant_4x_int8-baseline_resnet18:hi\endcsname{+1.0}
\expandafter\def\csname r@j9:d:l5tgthit:quant_4x_int8-baseline_resnet18:lo\endcsname{$-$3.5}
\expandafter\def\csname r@j9:d:l5tgthit:quant_8x_int4-baseline_resnet18\endcsname{+1.7}
\expandafter\def\csname r@j9:d:l5tgthit:quant_8x_int4-baseline_resnet18:abs\endcsname{1.7}
\expandafter\def\csname r@j9:d:l5tgthit:quant_8x_int4-baseline_resnet18:hi\endcsname{+5.6}
\expandafter\def\csname r@j9:d:l5tgthit:quant_8x_int4-baseline_resnet18:lo\endcsname{$-$2.2}
\expandafter\def\csname r@j9:d:l8robust:dense_small_2x-baseline_resnet18\endcsname{+0.0}
\expandafter\def\csname r@j9:d:l8robust:dense_small_2x-baseline_resnet18:abs\endcsname{0.0}
\expandafter\def\csname r@j9:d:l8robust:dense_small_2x-baseline_resnet18:hi\endcsname{+0.2}
\expandafter\def\csname r@j9:d:l8robust:dense_small_2x-baseline_resnet18:lo\endcsname{$-$0.1}
\expandafter\def\csname r@j9:d:l8robust:dense_small_4x-baseline_resnet18\endcsname{+0.0}
\expandafter\def\csname r@j9:d:l8robust:dense_small_4x-baseline_resnet18:abs\endcsname{0.0}
\expandafter\def\csname r@j9:d:l8robust:dense_small_4x-baseline_resnet18:hi\endcsname{+0.0}
\expandafter\def\csname r@j9:d:l8robust:dense_small_4x-baseline_resnet18:lo\endcsname{+0.0}
\expandafter\def\csname r@j9:d:l8robust:dense_small_8x-baseline_resnet18\endcsname{+0.0}
\expandafter\def\csname r@j9:d:l8robust:dense_small_8x-baseline_resnet18:abs\endcsname{0.0}
\expandafter\def\csname r@j9:d:l8robust:dense_small_8x-baseline_resnet18:hi\endcsname{+0.0}
\expandafter\def\csname r@j9:d:l8robust:dense_small_8x-baseline_resnet18:lo\endcsname{+0.0}
\expandafter\def\csname r@j9:d:l8robust:kd_2x-baseline_resnet18\endcsname{+0.2}
\expandafter\def\csname r@j9:d:l8robust:kd_2x-baseline_resnet18:abs\endcsname{0.2}
\expandafter\def\csname r@j9:d:l8robust:kd_2x-baseline_resnet18:hi\endcsname{+0.7}
\expandafter\def\csname r@j9:d:l8robust:kd_2x-baseline_resnet18:lo\endcsname{$-$0.4}
\expandafter\def\csname r@j9:d:l8robust:kd_4x-baseline_resnet18\endcsname{+0.0}
\expandafter\def\csname r@j9:d:l8robust:kd_4x-baseline_resnet18:abs\endcsname{0.0}
\expandafter\def\csname r@j9:d:l8robust:kd_4x-baseline_resnet18:hi\endcsname{+0.2}
\expandafter\def\csname r@j9:d:l8robust:kd_4x-baseline_resnet18:lo\endcsname{$-$0.1}
\expandafter\def\csname r@j9:d:l8robust:kd_8x-baseline_resnet18\endcsname{+0.0}
\expandafter\def\csname r@j9:d:l8robust:kd_8x-baseline_resnet18:abs\endcsname{0.0}
\expandafter\def\csname r@j9:d:l8robust:kd_8x-baseline_resnet18:hi\endcsname{+0.0}
\expandafter\def\csname r@j9:d:l8robust:kd_8x-baseline_resnet18:lo\endcsname{+0.0}
\expandafter\def\csname r@j9:d:l8robust:prune_2x-baseline_resnet18\endcsname{+0.1}
\expandafter\def\csname r@j9:d:l8robust:prune_2x-baseline_resnet18:abs\endcsname{0.1}
\expandafter\def\csname r@j9:d:l8robust:prune_2x-baseline_resnet18:hi\endcsname{+0.4}
\expandafter\def\csname r@j9:d:l8robust:prune_2x-baseline_resnet18:lo\endcsname{$-$0.2}
\expandafter\def\csname r@j9:d:l8robust:prune_2x-dense_small_2x\endcsname{+0.0}
\expandafter\def\csname r@j9:d:l8robust:prune_2x-dense_small_2x:abs\endcsname{0.0}
\expandafter\def\csname r@j9:d:l8robust:prune_2x-dense_small_2x:hi\endcsname{+0.4}
\expandafter\def\csname r@j9:d:l8robust:prune_2x-dense_small_2x:lo\endcsname{$-$0.3}
\expandafter\def\csname r@j9:d:l8robust:prune_4x-baseline_resnet18\endcsname{+0.2}
\expandafter\def\csname r@j9:d:l8robust:prune_4x-baseline_resnet18:abs\endcsname{0.2}
\expandafter\def\csname r@j9:d:l8robust:prune_4x-baseline_resnet18:hi\endcsname{+0.5}
\expandafter\def\csname r@j9:d:l8robust:prune_4x-baseline_resnet18:lo\endcsname{$-$0.2}
\expandafter\def\csname r@j9:d:l8robust:prune_4x-dense_small_4x\endcsname{+0.2}
\expandafter\def\csname r@j9:d:l8robust:prune_4x-dense_small_4x:abs\endcsname{0.2}
\expandafter\def\csname r@j9:d:l8robust:prune_4x-dense_small_4x:hi\endcsname{+0.5}
\expandafter\def\csname r@j9:d:l8robust:prune_4x-dense_small_4x:lo\endcsname{$-$0.2}
\expandafter\def\csname r@j9:d:l8robust:prune_8x-baseline_resnet18\endcsname{+0.1}
\expandafter\def\csname r@j9:d:l8robust:prune_8x-baseline_resnet18:abs\endcsname{0.1}
\expandafter\def\csname r@j9:d:l8robust:prune_8x-baseline_resnet18:hi\endcsname{+0.3}
\expandafter\def\csname r@j9:d:l8robust:prune_8x-baseline_resnet18:lo\endcsname{$-$0.1}
\expandafter\def\csname r@j9:d:l8robust:prune_8x-dense_small_8x\endcsname{+0.1}
\expandafter\def\csname r@j9:d:l8robust:prune_8x-dense_small_8x:abs\endcsname{0.1}
\expandafter\def\csname r@j9:d:l8robust:prune_8x-dense_small_8x:hi\endcsname{+0.3}
\expandafter\def\csname r@j9:d:l8robust:prune_8x-dense_small_8x:lo\endcsname{$-$0.1}
\expandafter\def\csname r@j9:d:l8robust:quant_2x_fp16-baseline_resnet18\endcsname{+0.0}
\expandafter\def\csname r@j9:d:l8robust:quant_2x_fp16-baseline_resnet18:abs\endcsname{0.0}
\expandafter\def\csname r@j9:d:l8robust:quant_2x_fp16-baseline_resnet18:hi\endcsname{+0.0}
\expandafter\def\csname r@j9:d:l8robust:quant_2x_fp16-baseline_resnet18:lo\endcsname{+0.0}
\expandafter\def\csname r@j9:d:l8robust:quant_4x_int8-baseline_resnet18\endcsname{+0.1}
\expandafter\def\csname r@j9:d:l8robust:quant_4x_int8-baseline_resnet18:abs\endcsname{0.1}
\expandafter\def\csname r@j9:d:l8robust:quant_4x_int8-baseline_resnet18:hi\endcsname{+0.3}
\expandafter\def\csname r@j9:d:l8robust:quant_4x_int8-baseline_resnet18:lo\endcsname{$-$0.0}
\expandafter\def\csname r@j9:d:l8robust:quant_8x_int4-baseline_resnet18\endcsname{+0.1}
\expandafter\def\csname r@j9:d:l8robust:quant_8x_int4-baseline_resnet18:abs\endcsname{0.1}
\expandafter\def\csname r@j9:d:l8robust:quant_8x_int4-baseline_resnet18:hi\endcsname{+0.2}
\expandafter\def\csname r@j9:d:l8robust:quant_8x_int4-baseline_resnet18:lo\endcsname{$-$0.1}
\expandafter\def\csname r@j9:d:lm5robust:dense_small_4x-baseline_resnet18\endcsname{$-$1.8}
\expandafter\def\csname r@j9:d:lm5robust:dense_small_4x-baseline_resnet18:abs\endcsname{1.8}
\expandafter\def\csname r@j9:d:lm5robust:dense_small_4x-baseline_resnet18:hi\endcsname{+1.7}
\expandafter\def\csname r@j9:d:lm5robust:dense_small_4x-baseline_resnet18:lo\endcsname{$-$5.3}
\expandafter\def\csname r@j9:d:lm5robust:kd_4x-baseline_resnet18\endcsname{$-$0.2}
\expandafter\def\csname r@j9:d:lm5robust:kd_4x-baseline_resnet18:abs\endcsname{0.2}
\expandafter\def\csname r@j9:d:lm5robust:kd_4x-baseline_resnet18:hi\endcsname{+2.7}
\expandafter\def\csname r@j9:d:lm5robust:kd_4x-baseline_resnet18:lo\endcsname{$-$3.1}
\expandafter\def\csname r@j9:d:lm5robust:prune_4x-baseline_resnet18\endcsname{+1.0}
\expandafter\def\csname r@j9:d:lm5robust:prune_4x-baseline_resnet18:abs\endcsname{1.0}
\expandafter\def\csname r@j9:d:lm5robust:prune_4x-baseline_resnet18:hi\endcsname{+2.7}
\expandafter\def\csname r@j9:d:lm5robust:prune_4x-baseline_resnet18:lo\endcsname{$-$0.7}
\expandafter\def\csname r@j9:d:lm5robust:prune_4x-dense_small_4x\endcsname{+2.8}
\expandafter\def\csname r@j9:d:lm5robust:prune_4x-dense_small_4x:abs\endcsname{2.8}
\expandafter\def\csname r@j9:d:lm5robust:prune_4x-dense_small_4x:hi\endcsname{+6.5}
\expandafter\def\csname r@j9:d:lm5robust:prune_4x-dense_small_4x:lo\endcsname{$-$0.9}
\expandafter\def\csname r@j9:d:lm5robust:quant_4x_int8-baseline_resnet18\endcsname{+2.2}
\expandafter\def\csname r@j9:d:lm5robust:quant_4x_int8-baseline_resnet18:abs\endcsname{2.2}
\expandafter\def\csname r@j9:d:lm5robust:quant_4x_int8-baseline_resnet18:hi\endcsname{+4.0}
\expandafter\def\csname r@j9:d:lm5robust:quant_4x_int8-baseline_resnet18:lo\endcsname{+0.3}
\expandafter\def\csname r@j9:d:lm5tgthit:dense_small_4x-baseline_resnet18\endcsname{+7.7}
\expandafter\def\csname r@j9:d:lm5tgthit:dense_small_4x-baseline_resnet18:abs\endcsname{7.7}
\expandafter\def\csname r@j9:d:lm5tgthit:dense_small_4x-baseline_resnet18:hi\endcsname{+11.7}
\expandafter\def\csname r@j9:d:lm5tgthit:dense_small_4x-baseline_resnet18:lo\endcsname{+3.6}
\expandafter\def\csname r@j9:d:lm5tgthit:kd_4x-baseline_resnet18\endcsname{$-$1.8}
\expandafter\def\csname r@j9:d:lm5tgthit:kd_4x-baseline_resnet18:abs\endcsname{1.8}
\expandafter\def\csname r@j9:d:lm5tgthit:kd_4x-baseline_resnet18:hi\endcsname{+3.7}
\expandafter\def\csname r@j9:d:lm5tgthit:kd_4x-baseline_resnet18:lo\endcsname{$-$7.2}
\expandafter\def\csname r@j9:d:lm5tgthit:prune_4x-baseline_resnet18\endcsname{$-$0.4}
\expandafter\def\csname r@j9:d:lm5tgthit:prune_4x-baseline_resnet18:abs\endcsname{0.4}
\expandafter\def\csname r@j9:d:lm5tgthit:prune_4x-baseline_resnet18:hi\endcsname{+4.9}
\expandafter\def\csname r@j9:d:lm5tgthit:prune_4x-baseline_resnet18:lo\endcsname{$-$5.7}
\expandafter\def\csname r@j9:d:lm5tgthit:prune_4x-dense_small_4x\endcsname{$-$8.1}
\expandafter\def\csname r@j9:d:lm5tgthit:prune_4x-dense_small_4x:abs\endcsname{8.1}
\expandafter\def\csname r@j9:d:lm5tgthit:prune_4x-dense_small_4x:hi\endcsname{$-$3.6}
\expandafter\def\csname r@j9:d:lm5tgthit:prune_4x-dense_small_4x:lo\endcsname{$-$12.5}
\expandafter\def\csname r@j9:d:lm5tgthit:quant_4x_int8-baseline_resnet18\endcsname{$-$1.1}
\expandafter\def\csname r@j9:d:lm5tgthit:quant_4x_int8-baseline_resnet18:abs\endcsname{1.1}
\expandafter\def\csname r@j9:d:lm5tgthit:quant_4x_int8-baseline_resnet18:hi\endcsname{+0.2}
\expandafter\def\csname r@j9:d:lm5tgthit:quant_4x_int8-baseline_resnet18:lo\endcsname{$-$2.4}
\expandafter\def\csname r@j9:d:lm8robust:dense_small_4x-baseline_resnet18\endcsname{+0.0}
\expandafter\def\csname r@j9:d:lm8robust:dense_small_4x-baseline_resnet18:abs\endcsname{0.0}
\expandafter\def\csname r@j9:d:lm8robust:dense_small_4x-baseline_resnet18:hi\endcsname{+0.2}
\expandafter\def\csname r@j9:d:lm8robust:dense_small_4x-baseline_resnet18:lo\endcsname{$-$0.1}
\expandafter\def\csname r@j9:d:lm8robust:kd_4x-baseline_resnet18\endcsname{+0.1}
\expandafter\def\csname r@j9:d:lm8robust:kd_4x-baseline_resnet18:abs\endcsname{0.1}
\expandafter\def\csname r@j9:d:lm8robust:kd_4x-baseline_resnet18:hi\endcsname{+0.4}
\expandafter\def\csname r@j9:d:lm8robust:kd_4x-baseline_resnet18:lo\endcsname{$-$0.2}
\expandafter\def\csname r@j9:d:lm8robust:prune_4x-baseline_resnet18\endcsname{+0.1}
\expandafter\def\csname r@j9:d:lm8robust:prune_4x-baseline_resnet18:abs\endcsname{0.1}
\expandafter\def\csname r@j9:d:lm8robust:prune_4x-baseline_resnet18:hi\endcsname{+0.5}
\expandafter\def\csname r@j9:d:lm8robust:prune_4x-baseline_resnet18:lo\endcsname{$-$0.3}
\expandafter\def\csname r@j9:d:lm8robust:prune_4x-dense_small_4x\endcsname{+0.1}
\expandafter\def\csname r@j9:d:lm8robust:prune_4x-dense_small_4x:abs\endcsname{0.1}
\expandafter\def\csname r@j9:d:lm8robust:prune_4x-dense_small_4x:hi\endcsname{+0.6}
\expandafter\def\csname r@j9:d:lm8robust:prune_4x-dense_small_4x:lo\endcsname{$-$0.5}
\expandafter\def\csname r@j9:d:lm8robust:quant_4x_int8-baseline_resnet18\endcsname{+0.0}
\expandafter\def\csname r@j9:d:lm8robust:quant_4x_int8-baseline_resnet18:abs\endcsname{0.0}
\expandafter\def\csname r@j9:d:lm8robust:quant_4x_int8-baseline_resnet18:hi\endcsname{+0.2}
\expandafter\def\csname r@j9:d:lm8robust:quant_4x_int8-baseline_resnet18:lo\endcsname{$-$0.1}
\expandafter\def\csname r@j9:d:u5acc:dense_small_2x-baseline_resnet18\endcsname{$-$4.3}
\expandafter\def\csname r@j9:d:u5acc:dense_small_2x-baseline_resnet18:abs\endcsname{4.3}
\expandafter\def\csname r@j9:d:u5acc:dense_small_2x-baseline_resnet18:hi\endcsname{+1.0}
\expandafter\def\csname r@j9:d:u5acc:dense_small_2x-baseline_resnet18:lo\endcsname{$-$9.6}
\expandafter\def\csname r@j9:d:u5acc:dense_small_4x-baseline_resnet18\endcsname{$-$6.1}
\expandafter\def\csname r@j9:d:u5acc:dense_small_4x-baseline_resnet18:abs\endcsname{6.1}
\expandafter\def\csname r@j9:d:u5acc:dense_small_4x-baseline_resnet18:hi\endcsname{$-$0.1}
\expandafter\def\csname r@j9:d:u5acc:dense_small_4x-baseline_resnet18:lo\endcsname{$-$12.0}
\expandafter\def\csname r@j9:d:u5acc:dense_small_8x-baseline_resnet18\endcsname{$-$6.3}
\expandafter\def\csname r@j9:d:u5acc:dense_small_8x-baseline_resnet18:abs\endcsname{6.3}
\expandafter\def\csname r@j9:d:u5acc:dense_small_8x-baseline_resnet18:hi\endcsname{$-$2.1}
\expandafter\def\csname r@j9:d:u5acc:dense_small_8x-baseline_resnet18:lo\endcsname{$-$10.4}
\expandafter\def\csname r@j9:d:u5acc:kd_2x-baseline_resnet18\endcsname{$-$1.1}
\expandafter\def\csname r@j9:d:u5acc:kd_2x-baseline_resnet18:abs\endcsname{1.1}
\expandafter\def\csname r@j9:d:u5acc:kd_2x-baseline_resnet18:hi\endcsname{+3.1}
\expandafter\def\csname r@j9:d:u5acc:kd_2x-baseline_resnet18:lo\endcsname{$-$5.2}
\expandafter\def\csname r@j9:d:u5acc:kd_4x-baseline_resnet18\endcsname{$-$3.3}
\expandafter\def\csname r@j9:d:u5acc:kd_4x-baseline_resnet18:abs\endcsname{3.3}
\expandafter\def\csname r@j9:d:u5acc:kd_4x-baseline_resnet18:hi\endcsname{+4.5}
\expandafter\def\csname r@j9:d:u5acc:kd_4x-baseline_resnet18:lo\endcsname{$-$11.1}
\expandafter\def\csname r@j9:d:u5acc:kd_8x-baseline_resnet18\endcsname{$-$7.8}
\expandafter\def\csname r@j9:d:u5acc:kd_8x-baseline_resnet18:abs\endcsname{7.8}
\expandafter\def\csname r@j9:d:u5acc:kd_8x-baseline_resnet18:hi\endcsname{$-$1.4}
\expandafter\def\csname r@j9:d:u5acc:kd_8x-baseline_resnet18:lo\endcsname{$-$14.2}
\expandafter\def\csname r@j9:d:u5acc:prune_2x-baseline_resnet18\endcsname{+0.9}
\expandafter\def\csname r@j9:d:u5acc:prune_2x-baseline_resnet18:abs\endcsname{0.9}
\expandafter\def\csname r@j9:d:u5acc:prune_2x-baseline_resnet18:hi\endcsname{+5.9}
\expandafter\def\csname r@j9:d:u5acc:prune_2x-baseline_resnet18:lo\endcsname{$-$4.0}
\expandafter\def\csname r@j9:d:u5acc:prune_2x-dense_small_2x\endcsname{+5.2}
\expandafter\def\csname r@j9:d:u5acc:prune_2x-dense_small_2x:abs\endcsname{5.2}
\expandafter\def\csname r@j9:d:u5acc:prune_2x-dense_small_2x:hi\endcsname{+10.0}
\expandafter\def\csname r@j9:d:u5acc:prune_2x-dense_small_2x:lo\endcsname{+0.5}
\expandafter\def\csname r@j9:d:u5acc:prune_4x-baseline_resnet18\endcsname{+0.5}
\expandafter\def\csname r@j9:d:u5acc:prune_4x-baseline_resnet18:abs\endcsname{0.5}
\expandafter\def\csname r@j9:d:u5acc:prune_4x-baseline_resnet18:hi\endcsname{+4.7}
\expandafter\def\csname r@j9:d:u5acc:prune_4x-baseline_resnet18:lo\endcsname{$-$3.7}
\expandafter\def\csname r@j9:d:u5acc:prune_4x-dense_small_4x\endcsname{+6.6}
\expandafter\def\csname r@j9:d:u5acc:prune_4x-dense_small_4x:abs\endcsname{6.6}
\expandafter\def\csname r@j9:d:u5acc:prune_4x-dense_small_4x:hi\endcsname{+14.6}
\expandafter\def\csname r@j9:d:u5acc:prune_4x-dense_small_4x:lo\endcsname{$-$1.4}
\expandafter\def\csname r@j9:d:u5acc:prune_8x-baseline_resnet18\endcsname{$-$0.9}
\expandafter\def\csname r@j9:d:u5acc:prune_8x-baseline_resnet18:abs\endcsname{0.9}
\expandafter\def\csname r@j9:d:u5acc:prune_8x-baseline_resnet18:hi\endcsname{+9.8}
\expandafter\def\csname r@j9:d:u5acc:prune_8x-baseline_resnet18:lo\endcsname{$-$11.7}
\expandafter\def\csname r@j9:d:u5acc:prune_8x-dense_small_8x\endcsname{+5.3}
\expandafter\def\csname r@j9:d:u5acc:prune_8x-dense_small_8x:abs\endcsname{5.3}
\expandafter\def\csname r@j9:d:u5acc:prune_8x-dense_small_8x:hi\endcsname{+17.3}
\expandafter\def\csname r@j9:d:u5acc:prune_8x-dense_small_8x:lo\endcsname{$-$6.6}
\expandafter\def\csname r@j9:d:u5acc:quant_2x_fp16-baseline_resnet18\endcsname{$-$0.6}
\expandafter\def\csname r@j9:d:u5acc:quant_2x_fp16-baseline_resnet18:abs\endcsname{0.6}
\expandafter\def\csname r@j9:d:u5acc:quant_2x_fp16-baseline_resnet18:hi\endcsname{+1.2}
\expandafter\def\csname r@j9:d:u5acc:quant_2x_fp16-baseline_resnet18:lo\endcsname{$-$2.3}
\expandafter\def\csname r@j9:d:u5acc:quant_4x_int8-baseline_resnet18\endcsname{+1.6}
\expandafter\def\csname r@j9:d:u5acc:quant_4x_int8-baseline_resnet18:abs\endcsname{1.6}
\expandafter\def\csname r@j9:d:u5acc:quant_4x_int8-baseline_resnet18:hi\endcsname{+4.9}
\expandafter\def\csname r@j9:d:u5acc:quant_4x_int8-baseline_resnet18:lo\endcsname{$-$1.7}
\expandafter\def\csname r@j9:d:u5acc:quant_8x_int4-baseline_resnet18\endcsname{+0.1}
\expandafter\def\csname r@j9:d:u5acc:quant_8x_int4-baseline_resnet18:abs\endcsname{0.1}
\expandafter\def\csname r@j9:d:u5acc:quant_8x_int4-baseline_resnet18:hi\endcsname{+1.9}
\expandafter\def\csname r@j9:d:u5acc:quant_8x_int4-baseline_resnet18:lo\endcsname{$-$1.8}
\expandafter\def\csname r@j9:d:u8acc:dense_small_2x-baseline_resnet18\endcsname{$-$1.9}
\expandafter\def\csname r@j9:d:u8acc:dense_small_2x-baseline_resnet18:abs\endcsname{1.9}
\expandafter\def\csname r@j9:d:u8acc:dense_small_2x-baseline_resnet18:hi\endcsname{+4.3}
\expandafter\def\csname r@j9:d:u8acc:dense_small_2x-baseline_resnet18:lo\endcsname{$-$8.2}
\expandafter\def\csname r@j9:d:u8acc:dense_small_4x-baseline_resnet18\endcsname{$-$4.7}
\expandafter\def\csname r@j9:d:u8acc:dense_small_4x-baseline_resnet18:abs\endcsname{4.7}
\expandafter\def\csname r@j9:d:u8acc:dense_small_4x-baseline_resnet18:hi\endcsname{$-$0.2}
\expandafter\def\csname r@j9:d:u8acc:dense_small_4x-baseline_resnet18:lo\endcsname{$-$9.3}
\expandafter\def\csname r@j9:d:u8acc:dense_small_8x-baseline_resnet18\endcsname{$-$6.7}
\expandafter\def\csname r@j9:d:u8acc:dense_small_8x-baseline_resnet18:abs\endcsname{6.7}
\expandafter\def\csname r@j9:d:u8acc:dense_small_8x-baseline_resnet18:hi\endcsname{$-$1.0}
\expandafter\def\csname r@j9:d:u8acc:dense_small_8x-baseline_resnet18:lo\endcsname{$-$12.3}
\expandafter\def\csname r@j9:d:u8acc:kd_2x-baseline_resnet18\endcsname{+1.3}
\expandafter\def\csname r@j9:d:u8acc:kd_2x-baseline_resnet18:abs\endcsname{1.3}
\expandafter\def\csname r@j9:d:u8acc:kd_2x-baseline_resnet18:hi\endcsname{+3.8}
\expandafter\def\csname r@j9:d:u8acc:kd_2x-baseline_resnet18:lo\endcsname{$-$1.2}
\expandafter\def\csname r@j9:d:u8acc:kd_4x-baseline_resnet18\endcsname{$-$1.7}
\expandafter\def\csname r@j9:d:u8acc:kd_4x-baseline_resnet18:abs\endcsname{1.7}
\expandafter\def\csname r@j9:d:u8acc:kd_4x-baseline_resnet18:hi\endcsname{+4.4}
\expandafter\def\csname r@j9:d:u8acc:kd_4x-baseline_resnet18:lo\endcsname{$-$7.8}
\expandafter\def\csname r@j9:d:u8acc:kd_8x-baseline_resnet18\endcsname{$-$4.6}
\expandafter\def\csname r@j9:d:u8acc:kd_8x-baseline_resnet18:abs\endcsname{4.6}
\expandafter\def\csname r@j9:d:u8acc:kd_8x-baseline_resnet18:hi\endcsname{$-$1.2}
\expandafter\def\csname r@j9:d:u8acc:kd_8x-baseline_resnet18:lo\endcsname{$-$8.1}
\expandafter\def\csname r@j9:d:u8acc:prune_2x-baseline_resnet18\endcsname{+1.4}
\expandafter\def\csname r@j9:d:u8acc:prune_2x-baseline_resnet18:abs\endcsname{1.4}
\expandafter\def\csname r@j9:d:u8acc:prune_2x-baseline_resnet18:hi\endcsname{+7.9}
\expandafter\def\csname r@j9:d:u8acc:prune_2x-baseline_resnet18:lo\endcsname{$-$5.2}
\expandafter\def\csname r@j9:d:u8acc:prune_2x-dense_small_2x\endcsname{+3.3}
\expandafter\def\csname r@j9:d:u8acc:prune_2x-dense_small_2x:abs\endcsname{3.3}
\expandafter\def\csname r@j9:d:u8acc:prune_2x-dense_small_2x:hi\endcsname{+15.6}
\expandafter\def\csname r@j9:d:u8acc:prune_2x-dense_small_2x:lo\endcsname{$-$9.0}
\expandafter\def\csname r@j9:d:u8acc:prune_4x-baseline_resnet18\endcsname{+3.2}
\expandafter\def\csname r@j9:d:u8acc:prune_4x-baseline_resnet18:abs\endcsname{3.2}
\expandafter\def\csname r@j9:d:u8acc:prune_4x-baseline_resnet18:hi\endcsname{+5.6}
\expandafter\def\csname r@j9:d:u8acc:prune_4x-baseline_resnet18:lo\endcsname{+0.8}
\expandafter\def\csname r@j9:d:u8acc:prune_4x-dense_small_4x\endcsname{+7.9}
\expandafter\def\csname r@j9:d:u8acc:prune_4x-dense_small_4x:abs\endcsname{7.9}
\expandafter\def\csname r@j9:d:u8acc:prune_4x-dense_small_4x:hi\endcsname{+13.0}
\expandafter\def\csname r@j9:d:u8acc:prune_4x-dense_small_4x:lo\endcsname{+2.9}
\expandafter\def\csname r@j9:d:u8acc:prune_8x-baseline_resnet18\endcsname{+0.5}
\expandafter\def\csname r@j9:d:u8acc:prune_8x-baseline_resnet18:abs\endcsname{0.5}
\expandafter\def\csname r@j9:d:u8acc:prune_8x-baseline_resnet18:hi\endcsname{+5.3}
\expandafter\def\csname r@j9:d:u8acc:prune_8x-baseline_resnet18:lo\endcsname{$-$4.4}
\expandafter\def\csname r@j9:d:u8acc:prune_8x-dense_small_8x\endcsname{+7.1}
\expandafter\def\csname r@j9:d:u8acc:prune_8x-dense_small_8x:abs\endcsname{7.1}
\expandafter\def\csname r@j9:d:u8acc:prune_8x-dense_small_8x:hi\endcsname{+17.1}
\expandafter\def\csname r@j9:d:u8acc:prune_8x-dense_small_8x:lo\endcsname{$-$2.8}
\expandafter\def\csname r@j9:d:u8acc:quant_2x_fp16-baseline_resnet18\endcsname{$-$0.2}
\expandafter\def\csname r@j9:d:u8acc:quant_2x_fp16-baseline_resnet18:abs\endcsname{0.2}
\expandafter\def\csname r@j9:d:u8acc:quant_2x_fp16-baseline_resnet18:hi\endcsname{+1.5}
\expandafter\def\csname r@j9:d:u8acc:quant_2x_fp16-baseline_resnet18:lo\endcsname{$-$1.9}
\expandafter\def\csname r@j9:d:u8acc:quant_4x_int8-baseline_resnet18\endcsname{+1.5}
\expandafter\def\csname r@j9:d:u8acc:quant_4x_int8-baseline_resnet18:abs\endcsname{1.5}
\expandafter\def\csname r@j9:d:u8acc:quant_4x_int8-baseline_resnet18:hi\endcsname{+3.5}
\expandafter\def\csname r@j9:d:u8acc:quant_4x_int8-baseline_resnet18:lo\endcsname{$-$0.5}
\expandafter\def\csname r@j9:d:u8acc:quant_8x_int4-baseline_resnet18\endcsname{$-$2.2}
\expandafter\def\csname r@j9:d:u8acc:quant_8x_int4-baseline_resnet18:abs\endcsname{2.2}
\expandafter\def\csname r@j9:d:u8acc:quant_8x_int4-baseline_resnet18:hi\endcsname{+0.7}
\expandafter\def\csname r@j9:d:u8acc:quant_8x_int4-baseline_resnet18:lo\endcsname{$-$5.1}
\expandafter\def\csname r@j9:d:uu5acc:dense_small_2x-baseline_resnet18\endcsname{$-$3.3}
\expandafter\def\csname r@j9:d:uu5acc:dense_small_2x-baseline_resnet18:abs\endcsname{3.3}
\expandafter\def\csname r@j9:d:uu5acc:dense_small_2x-baseline_resnet18:hi\endcsname{+3.5}
\expandafter\def\csname r@j9:d:uu5acc:dense_small_2x-baseline_resnet18:lo\endcsname{$-$10.0}
\expandafter\def\csname r@j9:d:uu5acc:dense_small_4x-baseline_resnet18\endcsname{$-$4.7}
\expandafter\def\csname r@j9:d:uu5acc:dense_small_4x-baseline_resnet18:abs\endcsname{4.7}
\expandafter\def\csname r@j9:d:uu5acc:dense_small_4x-baseline_resnet18:hi\endcsname{+1.2}
\expandafter\def\csname r@j9:d:uu5acc:dense_small_4x-baseline_resnet18:lo\endcsname{$-$10.6}
\expandafter\def\csname r@j9:d:uu5acc:dense_small_8x-baseline_resnet18\endcsname{$-$7.6}
\expandafter\def\csname r@j9:d:uu5acc:dense_small_8x-baseline_resnet18:abs\endcsname{7.6}
\expandafter\def\csname r@j9:d:uu5acc:dense_small_8x-baseline_resnet18:hi\endcsname{$-$7.4}
\expandafter\def\csname r@j9:d:uu5acc:dense_small_8x-baseline_resnet18:lo\endcsname{$-$7.7}
\expandafter\def\csname r@j9:d:uu5acc:kd_2x-baseline_resnet18\endcsname{$-$0.8}
\expandafter\def\csname r@j9:d:uu5acc:kd_2x-baseline_resnet18:abs\endcsname{0.8}
\expandafter\def\csname r@j9:d:uu5acc:kd_2x-baseline_resnet18:hi\endcsname{+4.1}
\expandafter\def\csname r@j9:d:uu5acc:kd_2x-baseline_resnet18:lo\endcsname{$-$5.7}
\expandafter\def\csname r@j9:d:uu5acc:kd_4x-baseline_resnet18\endcsname{$-$3.8}
\expandafter\def\csname r@j9:d:uu5acc:kd_4x-baseline_resnet18:abs\endcsname{3.8}
\expandafter\def\csname r@j9:d:uu5acc:kd_4x-baseline_resnet18:hi\endcsname{+3.6}
\expandafter\def\csname r@j9:d:uu5acc:kd_4x-baseline_resnet18:lo\endcsname{$-$11.3}
\expandafter\def\csname r@j9:d:uu5acc:kd_8x-baseline_resnet18\endcsname{$-$6.4}
\expandafter\def\csname r@j9:d:uu5acc:kd_8x-baseline_resnet18:abs\endcsname{6.4}
\expandafter\def\csname r@j9:d:uu5acc:kd_8x-baseline_resnet18:hi\endcsname{+0.2}
\expandafter\def\csname r@j9:d:uu5acc:kd_8x-baseline_resnet18:lo\endcsname{$-$12.9}
\expandafter\def\csname r@j9:d:uu5acc:prune_2x-baseline_resnet18\endcsname{+2.2}
\expandafter\def\csname r@j9:d:uu5acc:prune_2x-baseline_resnet18:abs\endcsname{2.2}
\expandafter\def\csname r@j9:d:uu5acc:prune_2x-baseline_resnet18:hi\endcsname{+5.4}
\expandafter\def\csname r@j9:d:uu5acc:prune_2x-baseline_resnet18:lo\endcsname{$-$1.0}
\expandafter\def\csname r@j9:d:uu5acc:prune_2x-dense_small_2x\endcsname{+5.5}
\expandafter\def\csname r@j9:d:uu5acc:prune_2x-dense_small_2x:abs\endcsname{5.5}
\expandafter\def\csname r@j9:d:uu5acc:prune_2x-dense_small_2x:hi\endcsname{+15.2}
\expandafter\def\csname r@j9:d:uu5acc:prune_2x-dense_small_2x:lo\endcsname{$-$4.2}
\expandafter\def\csname r@j9:d:uu5acc:prune_4x-baseline_resnet18\endcsname{+1.3}
\expandafter\def\csname r@j9:d:uu5acc:prune_4x-baseline_resnet18:abs\endcsname{1.3}
\expandafter\def\csname r@j9:d:uu5acc:prune_4x-baseline_resnet18:hi\endcsname{+3.9}
\expandafter\def\csname r@j9:d:uu5acc:prune_4x-baseline_resnet18:lo\endcsname{$-$1.4}
\expandafter\def\csname r@j9:d:uu5acc:prune_4x-dense_small_4x\endcsname{+5.9}
\expandafter\def\csname r@j9:d:uu5acc:prune_4x-dense_small_4x:abs\endcsname{5.9}
\expandafter\def\csname r@j9:d:uu5acc:prune_4x-dense_small_4x:hi\endcsname{+14.0}
\expandafter\def\csname r@j9:d:uu5acc:prune_4x-dense_small_4x:lo\endcsname{$-$2.1}
\expandafter\def\csname r@j9:d:uu5acc:prune_8x-baseline_resnet18\endcsname{+1.3}
\expandafter\def\csname r@j9:d:uu5acc:prune_8x-baseline_resnet18:abs\endcsname{1.3}
\expandafter\def\csname r@j9:d:uu5acc:prune_8x-baseline_resnet18:hi\endcsname{+10.4}
\expandafter\def\csname r@j9:d:uu5acc:prune_8x-baseline_resnet18:lo\endcsname{$-$7.9}
\expandafter\def\csname r@j9:d:uu5acc:prune_8x-dense_small_8x\endcsname{+8.8}
\expandafter\def\csname r@j9:d:uu5acc:prune_8x-dense_small_8x:abs\endcsname{8.8}
\expandafter\def\csname r@j9:d:uu5acc:prune_8x-dense_small_8x:hi\endcsname{+17.8}
\expandafter\def\csname r@j9:d:uu5acc:prune_8x-dense_small_8x:lo\endcsname{$-$0.1}
\expandafter\def\csname r@j9:d:uu5acc:quant_2x_fp16-baseline_resnet18\endcsname{$-$0.2}
\expandafter\def\csname r@j9:d:uu5acc:quant_2x_fp16-baseline_resnet18:abs\endcsname{0.2}
\expandafter\def\csname r@j9:d:uu5acc:quant_2x_fp16-baseline_resnet18:hi\endcsname{+0.7}
\expandafter\def\csname r@j9:d:uu5acc:quant_2x_fp16-baseline_resnet18:lo\endcsname{$-$1.1}
\expandafter\def\csname r@j9:d:uu5acc:quant_4x_int8-baseline_resnet18\endcsname{+2.3}
\expandafter\def\csname r@j9:d:uu5acc:quant_4x_int8-baseline_resnet18:abs\endcsname{2.3}
\expandafter\def\csname r@j9:d:uu5acc:quant_4x_int8-baseline_resnet18:hi\endcsname{+8.5}
\expandafter\def\csname r@j9:d:uu5acc:quant_4x_int8-baseline_resnet18:lo\endcsname{$-$3.9}
\expandafter\def\csname r@j9:d:uu5acc:quant_8x_int4-baseline_resnet18\endcsname{+0.4}
\expandafter\def\csname r@j9:d:uu5acc:quant_8x_int4-baseline_resnet18:abs\endcsname{0.4}
\expandafter\def\csname r@j9:d:uu5acc:quant_8x_int4-baseline_resnet18:hi\endcsname{+3.9}
\expandafter\def\csname r@j9:d:uu5acc:quant_8x_int4-baseline_resnet18:lo\endcsname{$-$3.0}
\expandafter\def\csname r@j9:d:uu8acc:dense_small_2x-baseline_resnet18\endcsname{$-$4.5}
\expandafter\def\csname r@j9:d:uu8acc:dense_small_2x-baseline_resnet18:abs\endcsname{4.5}
\expandafter\def\csname r@j9:d:uu8acc:dense_small_2x-baseline_resnet18:hi\endcsname{+23.5}
\expandafter\def\csname r@j9:d:uu8acc:dense_small_2x-baseline_resnet18:lo\endcsname{$-$32.6}
\expandafter\def\csname r@j9:d:uu8acc:dense_small_4x-baseline_resnet18\endcsname{$-$18.1}
\expandafter\def\csname r@j9:d:uu8acc:dense_small_4x-baseline_resnet18:abs\endcsname{18.1}
\expandafter\def\csname r@j9:d:uu8acc:dense_small_4x-baseline_resnet18:hi\endcsname{$-$3.4}
\expandafter\def\csname r@j9:d:uu8acc:dense_small_4x-baseline_resnet18:lo\endcsname{$-$32.7}
\expandafter\def\csname r@j9:d:uu8acc:dense_small_8x-baseline_resnet18\endcsname{$-$17.2}
\expandafter\def\csname r@j9:d:uu8acc:dense_small_8x-baseline_resnet18:abs\endcsname{17.2}
\expandafter\def\csname r@j9:d:uu8acc:dense_small_8x-baseline_resnet18:hi\endcsname{$-$5.2}
\expandafter\def\csname r@j9:d:uu8acc:dense_small_8x-baseline_resnet18:lo\endcsname{$-$29.2}
\expandafter\def\csname r@j9:d:uu8acc:kd_2x-baseline_resnet18\endcsname{$-$7.1}
\expandafter\def\csname r@j9:d:uu8acc:kd_2x-baseline_resnet18:abs\endcsname{7.1}
\expandafter\def\csname r@j9:d:uu8acc:kd_2x-baseline_resnet18:hi\endcsname{+37.2}
\expandafter\def\csname r@j9:d:uu8acc:kd_2x-baseline_resnet18:lo\endcsname{$-$51.4}
\expandafter\def\csname r@j9:d:uu8acc:kd_4x-baseline_resnet18\endcsname{$-$9.7}
\expandafter\def\csname r@j9:d:uu8acc:kd_4x-baseline_resnet18:abs\endcsname{9.7}
\expandafter\def\csname r@j9:d:uu8acc:kd_4x-baseline_resnet18:hi\endcsname{+15.9}
\expandafter\def\csname r@j9:d:uu8acc:kd_4x-baseline_resnet18:lo\endcsname{$-$35.4}
\expandafter\def\csname r@j9:d:uu8acc:kd_8x-baseline_resnet18\endcsname{$-$10.7}
\expandafter\def\csname r@j9:d:uu8acc:kd_8x-baseline_resnet18:abs\endcsname{10.7}
\expandafter\def\csname r@j9:d:uu8acc:kd_8x-baseline_resnet18:hi\endcsname{+3.3}
\expandafter\def\csname r@j9:d:uu8acc:kd_8x-baseline_resnet18:lo\endcsname{$-$24.8}
\expandafter\def\csname r@j9:d:uu8acc:prune_2x-baseline_resnet18\endcsname{+5.0}
\expandafter\def\csname r@j9:d:uu8acc:prune_2x-baseline_resnet18:abs\endcsname{5.0}
\expandafter\def\csname r@j9:d:uu8acc:prune_2x-baseline_resnet18:hi\endcsname{+15.8}
\expandafter\def\csname r@j9:d:uu8acc:prune_2x-baseline_resnet18:lo\endcsname{$-$5.8}
\expandafter\def\csname r@j9:d:uu8acc:prune_2x-dense_small_2x\endcsname{+9.5}
\expandafter\def\csname r@j9:d:uu8acc:prune_2x-dense_small_2x:abs\endcsname{9.5}
\expandafter\def\csname r@j9:d:uu8acc:prune_2x-dense_small_2x:hi\endcsname{+27.4}
\expandafter\def\csname r@j9:d:uu8acc:prune_2x-dense_small_2x:lo\endcsname{$-$8.4}
\expandafter\def\csname r@j9:d:uu8acc:prune_4x-baseline_resnet18\endcsname{$-$1.8}
\expandafter\def\csname r@j9:d:uu8acc:prune_4x-baseline_resnet18:abs\endcsname{1.8}
\expandafter\def\csname r@j9:d:uu8acc:prune_4x-baseline_resnet18:hi\endcsname{+11.4}
\expandafter\def\csname r@j9:d:uu8acc:prune_4x-baseline_resnet18:lo\endcsname{$-$14.9}
\expandafter\def\csname r@j9:d:uu8acc:prune_4x-dense_small_4x\endcsname{+16.3}
\expandafter\def\csname r@j9:d:uu8acc:prune_4x-dense_small_4x:abs\endcsname{16.3}
\expandafter\def\csname r@j9:d:uu8acc:prune_4x-dense_small_4x:hi\endcsname{+43.7}
\expandafter\def\csname r@j9:d:uu8acc:prune_4x-dense_small_4x:lo\endcsname{$-$11.2}
\expandafter\def\csname r@j9:d:uu8acc:prune_8x-baseline_resnet18\endcsname{$-$2.0}
\expandafter\def\csname r@j9:d:uu8acc:prune_8x-baseline_resnet18:abs\endcsname{2.0}
\expandafter\def\csname r@j9:d:uu8acc:prune_8x-baseline_resnet18:hi\endcsname{+14.4}
\expandafter\def\csname r@j9:d:uu8acc:prune_8x-baseline_resnet18:lo\endcsname{$-$18.4}
\expandafter\def\csname r@j9:d:uu8acc:prune_8x-dense_small_8x\endcsname{+15.2}
\expandafter\def\csname r@j9:d:uu8acc:prune_8x-dense_small_8x:abs\endcsname{15.2}
\expandafter\def\csname r@j9:d:uu8acc:prune_8x-dense_small_8x:hi\endcsname{+35.8}
\expandafter\def\csname r@j9:d:uu8acc:prune_8x-dense_small_8x:lo\endcsname{$-$5.4}
\expandafter\def\csname r@j9:d:uu8acc:quant_2x_fp16-baseline_resnet18\endcsname{$-$0.1}
\expandafter\def\csname r@j9:d:uu8acc:quant_2x_fp16-baseline_resnet18:abs\endcsname{0.1}
\expandafter\def\csname r@j9:d:uu8acc:quant_2x_fp16-baseline_resnet18:hi\endcsname{+2.2}
\expandafter\def\csname r@j9:d:uu8acc:quant_2x_fp16-baseline_resnet18:lo\endcsname{$-$2.4}
\expandafter\def\csname r@j9:d:uu8acc:quant_4x_int8-baseline_resnet18\endcsname{+1.5}
\expandafter\def\csname r@j9:d:uu8acc:quant_4x_int8-baseline_resnet18:abs\endcsname{1.5}
\expandafter\def\csname r@j9:d:uu8acc:quant_4x_int8-baseline_resnet18:hi\endcsname{+8.5}
\expandafter\def\csname r@j9:d:uu8acc:quant_4x_int8-baseline_resnet18:lo\endcsname{$-$5.4}
\expandafter\def\csname r@j9:d:uu8acc:quant_8x_int4-baseline_resnet18\endcsname{$-$8.4}
\expandafter\def\csname r@j9:d:uu8acc:quant_8x_int4-baseline_resnet18:abs\endcsname{8.4}
\expandafter\def\csname r@j9:d:uu8acc:quant_8x_int4-baseline_resnet18:hi\endcsname{+17.0}
\expandafter\def\csname r@j9:d:uu8acc:quant_8x_int4-baseline_resnet18:lo\endcsname{$-$33.7}
\expandafter\def\csname r@j9:l5robust:baseline_resnet18\endcsname{8.4}
\expandafter\def\csname r@j9:l5robust:baseline_resnet18:sd\endcsname{0.4}
\expandafter\def\csname r@j9:l5robust:dense_small_2x\endcsname{6.9}
\expandafter\def\csname r@j9:l5robust:dense_small_2x:sd\endcsname{0.7}
\expandafter\def\csname r@j9:l5robust:dense_small_4x\endcsname{5.5}
\expandafter\def\csname r@j9:l5robust:dense_small_4x:sd\endcsname{1.6}
\expandafter\def\csname r@j9:l5robust:dense_small_8x\endcsname{4.8}
\expandafter\def\csname r@j9:l5robust:dense_small_8x:sd\endcsname{0.6}
\expandafter\def\csname r@j9:l5robust:kd_2x\endcsname{10.5}
\expandafter\def\csname r@j9:l5robust:kd_2x:sd\endcsname{0.1}
\expandafter\def\csname r@j9:l5robust:kd_4x\endcsname{7.9}
\expandafter\def\csname r@j9:l5robust:kd_4x:sd\endcsname{2.6}
\expandafter\def\csname r@j9:l5robust:kd_8x\endcsname{5.9}
\expandafter\def\csname r@j9:l5robust:kd_8x:sd\endcsname{1.0}
\expandafter\def\csname r@j9:l5robust:prune_2x\endcsname{9.7}
\expandafter\def\csname r@j9:l5robust:prune_2x:sd\endcsname{1.0}
\expandafter\def\csname r@j9:l5robust:prune_4x\endcsname{8.5}
\expandafter\def\csname r@j9:l5robust:prune_4x:sd\endcsname{0.2}
\expandafter\def\csname r@j9:l5robust:prune_8x\endcsname{8.9}
\expandafter\def\csname r@j9:l5robust:prune_8x:sd\endcsname{1.4}
\expandafter\def\csname r@j9:l5robust:quant_2x_fp16\endcsname{8.1}
\expandafter\def\csname r@j9:l5robust:quant_2x_fp16:sd\endcsname{1.1}
\expandafter\def\csname r@j9:l5robust:quant_4x_int8\endcsname{10.4}
\expandafter\def\csname r@j9:l5robust:quant_4x_int8:sd\endcsname{1.4}
\expandafter\def\csname r@j9:l5robust:quant_8x_int4\endcsname{8.8}
\expandafter\def\csname r@j9:l5robust:quant_8x_int4:sd\endcsname{0.2}
\expandafter\def\csname r@j9:l5tgthit:baseline_resnet18\endcsname{57.1}
\expandafter\def\csname r@j9:l5tgthit:baseline_resnet18:sd\endcsname{1.8}
\expandafter\def\csname r@j9:l5tgthit:dense_small_2x\endcsname{57.9}
\expandafter\def\csname r@j9:l5tgthit:dense_small_2x:sd\endcsname{1.9}
\expandafter\def\csname r@j9:l5tgthit:dense_small_4x\endcsname{63.2}
\expandafter\def\csname r@j9:l5tgthit:dense_small_4x:sd\endcsname{0.4}
\expandafter\def\csname r@j9:l5tgthit:dense_small_8x\endcsname{64.7}
\expandafter\def\csname r@j9:l5tgthit:dense_small_8x:sd\endcsname{2.5}
\expandafter\def\csname r@j9:l5tgthit:kd_2x\endcsname{52.9}
\expandafter\def\csname r@j9:l5tgthit:kd_2x:sd\endcsname{0.4}
\expandafter\def\csname r@j9:l5tgthit:kd_4x\endcsname{56.7}
\expandafter\def\csname r@j9:l5tgthit:kd_4x:sd\endcsname{2.3}
\expandafter\def\csname r@j9:l5tgthit:kd_8x\endcsname{56.2}
\expandafter\def\csname r@j9:l5tgthit:kd_8x:sd\endcsname{2.8}
\expandafter\def\csname r@j9:l5tgthit:prune_2x\endcsname{55.7}
\expandafter\def\csname r@j9:l5tgthit:prune_2x:sd\endcsname{1.4}
\expandafter\def\csname r@j9:l5tgthit:prune_4x\endcsname{57.2}
\expandafter\def\csname r@j9:l5tgthit:prune_4x:sd\endcsname{1.0}
\expandafter\def\csname r@j9:l5tgthit:prune_8x\endcsname{57.5}
\expandafter\def\csname r@j9:l5tgthit:prune_8x:sd\endcsname{2.1}
\expandafter\def\csname r@j9:l5tgthit:quant_2x_fp16\endcsname{57.8}
\expandafter\def\csname r@j9:l5tgthit:quant_2x_fp16:sd\endcsname{2.0}
\expandafter\def\csname r@j9:l5tgthit:quant_4x_int8\endcsname{55.9}
\expandafter\def\csname r@j9:l5tgthit:quant_4x_int8:sd\endcsname{1.7}
\expandafter\def\csname r@j9:l5tgthit:quant_8x_int4\endcsname{58.8}
\expandafter\def\csname r@j9:l5tgthit:quant_8x_int4:sd\endcsname{3.0}
\expandafter\def\csname r@j9:l8robust:baseline_resnet18\endcsname{0.0}
\expandafter\def\csname r@j9:l8robust:baseline_resnet18:sd\endcsname{0.0}
\expandafter\def\csname r@j9:l8robust:dense_small_2x\endcsname{0.0}
\expandafter\def\csname r@j9:l8robust:dense_small_2x:sd\endcsname{0.1}
\expandafter\def\csname r@j9:l8robust:dense_small_4x\endcsname{0.0}
\expandafter\def\csname r@j9:l8robust:dense_small_4x:sd\endcsname{0.0}
\expandafter\def\csname r@j9:l8robust:dense_small_8x\endcsname{0.0}
\expandafter\def\csname r@j9:l8robust:dense_small_8x:sd\endcsname{0.0}
\expandafter\def\csname r@j9:l8robust:kd_2x\endcsname{0.2}
\expandafter\def\csname r@j9:l8robust:kd_2x:sd\endcsname{0.2}
\expandafter\def\csname r@j9:l8robust:kd_4x\endcsname{0.0}
\expandafter\def\csname r@j9:l8robust:kd_4x:sd\endcsname{0.1}
\expandafter\def\csname r@j9:l8robust:kd_8x\endcsname{0.0}
\expandafter\def\csname r@j9:l8robust:kd_8x:sd\endcsname{0.0}
\expandafter\def\csname r@j9:l8robust:prune_2x\endcsname{0.1}
\expandafter\def\csname r@j9:l8robust:prune_2x:sd\endcsname{0.1}
\expandafter\def\csname r@j9:l8robust:prune_4x\endcsname{0.2}
\expandafter\def\csname r@j9:l8robust:prune_4x:sd\endcsname{0.2}
\expandafter\def\csname r@j9:l8robust:prune_8x\endcsname{0.1}
\expandafter\def\csname r@j9:l8robust:prune_8x:sd\endcsname{0.1}
\expandafter\def\csname r@j9:l8robust:quant_2x_fp16\endcsname{0.0}
\expandafter\def\csname r@j9:l8robust:quant_2x_fp16:sd\endcsname{0.0}
\expandafter\def\csname r@j9:l8robust:quant_4x_int8\endcsname{0.1}
\expandafter\def\csname r@j9:l8robust:quant_4x_int8:sd\endcsname{0.1}
\expandafter\def\csname r@j9:l8robust:quant_8x_int4\endcsname{0.1}
\expandafter\def\csname r@j9:l8robust:quant_8x_int4:sd\endcsname{0.1}
\expandafter\def\csname r@j9:lm5robust:baseline_resnet18\endcsname{7.7}
\expandafter\def\csname r@j9:lm5robust:baseline_resnet18:sd\endcsname{0.7}
\expandafter\def\csname r@j9:lm5robust:dense_small_4x\endcsname{5.9}
\expandafter\def\csname r@j9:lm5robust:dense_small_4x:sd\endcsname{1.6}
\expandafter\def\csname r@j9:lm5robust:kd_4x\endcsname{7.5}
\expandafter\def\csname r@j9:lm5robust:kd_4x:sd\endcsname{1.9}
\expandafter\def\csname r@j9:lm5robust:prune_4x\endcsname{8.7}
\expandafter\def\csname r@j9:lm5robust:prune_4x:sd\endcsname{0.1}
\expandafter\def\csname r@j9:lm5robust:quant_4x_int8\endcsname{9.9}
\expandafter\def\csname r@j9:lm5robust:quant_4x_int8:sd\endcsname{1.4}
\expandafter\def\csname r@j9:lm5tgthit:baseline_resnet18\endcsname{55.1}
\expandafter\def\csname r@j9:lm5tgthit:baseline_resnet18:sd\endcsname{1.8}
\expandafter\def\csname r@j9:lm5tgthit:dense_small_4x\endcsname{62.8}
\expandafter\def\csname r@j9:lm5tgthit:dense_small_4x:sd\endcsname{0.5}
\expandafter\def\csname r@j9:lm5tgthit:kd_4x\endcsname{53.4}
\expandafter\def\csname r@j9:lm5tgthit:kd_4x:sd\endcsname{2.9}
\expandafter\def\csname r@j9:lm5tgthit:prune_4x\endcsname{54.7}
\expandafter\def\csname r@j9:lm5tgthit:prune_4x:sd\endcsname{1.3}
\expandafter\def\csname r@j9:lm5tgthit:quant_4x_int8\endcsname{54.0}
\expandafter\def\csname r@j9:lm5tgthit:quant_4x_int8:sd\endcsname{2.0}
\expandafter\def\csname r@j9:lm8robust:baseline_resnet18\endcsname{0.0}
\expandafter\def\csname r@j9:lm8robust:baseline_resnet18:sd\endcsname{0.0}
\expandafter\def\csname r@j9:lm8robust:dense_small_4x\endcsname{0.0}
\expandafter\def\csname r@j9:lm8robust:dense_small_4x:sd\endcsname{0.1}
\expandafter\def\csname r@j9:lm8robust:kd_4x\endcsname{0.1}
\expandafter\def\csname r@j9:lm8robust:kd_4x:sd\endcsname{0.1}
\expandafter\def\csname r@j9:lm8robust:prune_4x\endcsname{0.1}
\expandafter\def\csname r@j9:lm8robust:prune_4x:sd\endcsname{0.2}
\expandafter\def\csname r@j9:lm8robust:quant_4x_int8\endcsname{0.0}
\expandafter\def\csname r@j9:lm8robust:quant_4x_int8:sd\endcsname{0.1}
\expandafter\def\csname r@j9:rank:l5robustlm5robust\endcsname{+1.00}
\expandafter\def\csname r@j9:rank:l5tgthitlm5tgthit\endcsname{+0.80}
\expandafter\def\csname r@j9:rank:u5accuu5acc\endcsname{+0.93}
\expandafter\def\csname r@j9:rank:u8accuu8acc\endcsname{+0.82}
\expandafter\def\csname r@j9:u5acc:baseline_resnet18\endcsname{81.5}
\expandafter\def\csname r@j9:u5acc:baseline_resnet18:sd\endcsname{0.4}
\expandafter\def\csname r@j9:u5acc:dense_small_2x\endcsname{77.2}
\expandafter\def\csname r@j9:u5acc:dense_small_2x:sd\endcsname{1.7}
\expandafter\def\csname r@j9:u5acc:dense_small_4x\endcsname{75.4}
\expandafter\def\csname r@j9:u5acc:dense_small_4x:sd\endcsname{2.6}
\expandafter\def\csname r@j9:u5acc:dense_small_8x\endcsname{75.3}
\expandafter\def\csname r@j9:u5acc:dense_small_8x:sd\endcsname{1.8}
\expandafter\def\csname r@j9:u5acc:kd_2x\endcsname{80.5}
\expandafter\def\csname r@j9:u5acc:kd_2x:sd\endcsname{1.4}
\expandafter\def\csname r@j9:u5acc:kd_4x\endcsname{78.2}
\expandafter\def\csname r@j9:u5acc:kd_4x:sd\endcsname{2.9}
\expandafter\def\csname r@j9:u5acc:kd_8x\endcsname{73.7}
\expandafter\def\csname r@j9:u5acc:kd_8x:sd\endcsname{3.0}
\expandafter\def\csname r@j9:u5acc:prune_2x\endcsname{82.4}
\expandafter\def\csname r@j9:u5acc:prune_2x:sd\endcsname{1.8}
\expandafter\def\csname r@j9:u5acc:prune_4x\endcsname{82.0}
\expandafter\def\csname r@j9:u5acc:prune_4x:sd\endcsname{1.2}
\expandafter\def\csname r@j9:u5acc:prune_8x\endcsname{80.6}
\expandafter\def\csname r@j9:u5acc:prune_8x:sd\endcsname{3.9}
\expandafter\def\csname r@j9:u5acc:quant_2x_fp16\endcsname{80.9}
\expandafter\def\csname r@j9:u5acc:quant_2x_fp16:sd\endcsname{0.8}
\expandafter\def\csname r@j9:u5acc:quant_4x_int8\endcsname{83.1}
\expandafter\def\csname r@j9:u5acc:quant_4x_int8:sd\endcsname{1.2}
\expandafter\def\csname r@j9:u5acc:quant_8x_int4\endcsname{81.6}
\expandafter\def\csname r@j9:u5acc:quant_8x_int4:sd\endcsname{0.4}
\expandafter\def\csname r@j9:u8acc:baseline_resnet18\endcsname{60.3}
\expandafter\def\csname r@j9:u8acc:baseline_resnet18:sd\endcsname{0.7}
\expandafter\def\csname r@j9:u8acc:dense_small_2x\endcsname{58.4}
\expandafter\def\csname r@j9:u8acc:dense_small_2x:sd\endcsname{2.8}
\expandafter\def\csname r@j9:u8acc:dense_small_4x\endcsname{55.6}
\expandafter\def\csname r@j9:u8acc:dense_small_4x:sd\endcsname{2.1}
\expandafter\def\csname r@j9:u8acc:dense_small_8x\endcsname{53.6}
\expandafter\def\csname r@j9:u8acc:dense_small_8x:sd\endcsname{2.0}
\expandafter\def\csname r@j9:u8acc:kd_2x\endcsname{61.6}
\expandafter\def\csname r@j9:u8acc:kd_2x:sd\endcsname{0.3}
\expandafter\def\csname r@j9:u8acc:kd_4x\endcsname{58.6}
\expandafter\def\csname r@j9:u8acc:kd_4x:sd\endcsname{3.0}
\expandafter\def\csname r@j9:u8acc:kd_8x\endcsname{55.7}
\expandafter\def\csname r@j9:u8acc:kd_8x:sd\endcsname{1.8}
\expandafter\def\csname r@j9:u8acc:prune_2x\endcsname{61.7}
\expandafter\def\csname r@j9:u8acc:prune_2x:sd\endcsname{3.0}
\expandafter\def\csname r@j9:u8acc:prune_4x\endcsname{63.5}
\expandafter\def\csname r@j9:u8acc:prune_4x:sd\endcsname{0.3}
\expandafter\def\csname r@j9:u8acc:prune_8x\endcsname{60.8}
\expandafter\def\csname r@j9:u8acc:prune_8x:sd\endcsname{2.7}
\expandafter\def\csname r@j9:u8acc:quant_2x_fp16\endcsname{60.1}
\expandafter\def\csname r@j9:u8acc:quant_2x_fp16:sd\endcsname{1.1}
\expandafter\def\csname r@j9:u8acc:quant_4x_int8\endcsname{61.8}
\expandafter\def\csname r@j9:u8acc:quant_4x_int8:sd\endcsname{1.4}
\expandafter\def\csname r@j9:u8acc:quant_8x_int4\endcsname{58.1}
\expandafter\def\csname r@j9:u8acc:quant_8x_int4:sd\endcsname{1.9}
\expandafter\def\csname r@j9:uu5acc:baseline_resnet18\endcsname{78.9}
\expandafter\def\csname r@j9:uu5acc:baseline_resnet18:sd\endcsname{0.9}
\expandafter\def\csname r@j9:uu5acc:dense_small_2x\endcsname{75.6}
\expandafter\def\csname r@j9:uu5acc:dense_small_2x:sd\endcsname{3.5}
\expandafter\def\csname r@j9:uu5acc:dense_small_4x\endcsname{74.2}
\expandafter\def\csname r@j9:uu5acc:dense_small_4x:sd\endcsname{1.6}
\expandafter\def\csname r@j9:uu5acc:dense_small_8x\endcsname{71.3}
\expandafter\def\csname r@j9:uu5acc:dense_small_8x:sd\endcsname{1.0}
\expandafter\def\csname r@j9:uu5acc:kd_2x\endcsname{78.0}
\expandafter\def\csname r@j9:uu5acc:kd_2x:sd\endcsname{1.3}
\expandafter\def\csname r@j9:uu5acc:kd_4x\endcsname{75.1}
\expandafter\def\csname r@j9:uu5acc:kd_4x:sd\endcsname{3.4}
\expandafter\def\csname r@j9:uu5acc:kd_8x\endcsname{72.5}
\expandafter\def\csname r@j9:uu5acc:kd_8x:sd\endcsname{2.5}
\expandafter\def\csname r@j9:uu5acc:prune_2x\endcsname{81.1}
\expandafter\def\csname r@j9:uu5acc:prune_2x:sd\endcsname{1.2}
\expandafter\def\csname r@j9:uu5acc:prune_4x\endcsname{80.1}
\expandafter\def\csname r@j9:uu5acc:prune_4x:sd\endcsname{2.0}
\expandafter\def\csname r@j9:uu5acc:prune_8x\endcsname{80.1}
\expandafter\def\csname r@j9:uu5acc:prune_8x:sd\endcsname{4.6}
\expandafter\def\csname r@j9:uu5acc:quant_2x_fp16\endcsname{78.6}
\expandafter\def\csname r@j9:uu5acc:quant_2x_fp16:sd\endcsname{0.9}
\expandafter\def\csname r@j9:uu5acc:quant_4x_int8\endcsname{81.2}
\expandafter\def\csname r@j9:uu5acc:quant_4x_int8:sd\endcsname{2.0}
\expandafter\def\csname r@j9:uu5acc:quant_8x_int4\endcsname{79.3}
\expandafter\def\csname r@j9:uu5acc:quant_8x_int4:sd\endcsname{0.5}
\expandafter\def\csname r@j9:uu8acc:baseline_resnet18\endcsname{59.4}
\expandafter\def\csname r@j9:uu8acc:baseline_resnet18:sd\endcsname{5.0}
\expandafter\def\csname r@j9:uu8acc:dense_small_2x\endcsname{54.9}
\expandafter\def\csname r@j9:uu8acc:dense_small_2x:sd\endcsname{6.3}
\expandafter\def\csname r@j9:uu8acc:dense_small_4x\endcsname{41.4}
\expandafter\def\csname r@j9:uu8acc:dense_small_4x:sd\endcsname{10.8}
\expandafter\def\csname r@j9:uu8acc:dense_small_8x\endcsname{42.2}
\expandafter\def\csname r@j9:uu8acc:dense_small_8x:sd\endcsname{7.6}
\expandafter\def\csname r@j9:uu8acc:kd_2x\endcsname{52.3}
\expandafter\def\csname r@j9:uu8acc:kd_2x:sd\endcsname{15.8}
\expandafter\def\csname r@j9:uu8acc:kd_4x\endcsname{49.7}
\expandafter\def\csname r@j9:uu8acc:kd_4x:sd\endcsname{10.2}
\expandafter\def\csname r@j9:uu8acc:kd_8x\endcsname{48.7}
\expandafter\def\csname r@j9:uu8acc:kd_8x:sd\endcsname{4.6}
\expandafter\def\csname r@j9:uu8acc:prune_2x\endcsname{64.4}
\expandafter\def\csname r@j9:uu8acc:prune_2x:sd\endcsname{1.0}
\expandafter\def\csname r@j9:uu8acc:prune_4x\endcsname{57.6}
\expandafter\def\csname r@j9:uu8acc:prune_4x:sd\endcsname{0.3}
\expandafter\def\csname r@j9:uu8acc:prune_8x\endcsname{57.4}
\expandafter\def\csname r@j9:uu8acc:prune_8x:sd\endcsname{1.8}
\expandafter\def\csname r@j9:uu8acc:quant_2x_fp16\endcsname{59.3}
\expandafter\def\csname r@j9:uu8acc:quant_2x_fp16:sd\endcsname{5.0}
\expandafter\def\csname r@j9:uu8acc:quant_4x_int8\endcsname{60.9}
\expandafter\def\csname r@j9:uu8acc:quant_4x_int8:sd\endcsname{5.8}
\expandafter\def\csname r@j9:uu8acc:quant_8x_int4\endcsname{51.1}
\expandafter\def\csname r@j9:uu8acc:quant_8x_int4:sd\endcsname{9.5}
\expandafter\def\csname r@keepbest5\endcsname{0.2}
\expandafter\def\csname r@keepbest8\endcsname{1.4}
\expandafter\def\csname r@keepworst5\endcsname{1.5}
\expandafter\def\csname r@keepworst8\endcsname{0.0}
\expandafter\def\csname r@l5robust:baseline_resnet18\endcsname{8.4}
\expandafter\def\csname r@l5robust:baseline_resnet18:sd\endcsname{0.4}
\expandafter\def\csname r@l5robust:dense_small_2x\endcsname{6.9}
\expandafter\def\csname r@l5robust:dense_small_2x:sd\endcsname{0.7}
\expandafter\def\csname r@l5robust:dense_small_4x\endcsname{5.5}
\expandafter\def\csname r@l5robust:dense_small_4x:sd\endcsname{1.6}
\expandafter\def\csname r@l5robust:dense_small_8x\endcsname{4.8}
\expandafter\def\csname r@l5robust:dense_small_8x:sd\endcsname{0.6}
\expandafter\def\csname r@l5robust:kd_2x\endcsname{10.5}
\expandafter\def\csname r@l5robust:kd_2x:sd\endcsname{0.1}
\expandafter\def\csname r@l5robust:kd_4x\endcsname{7.9}
\expandafter\def\csname r@l5robust:kd_4x:sd\endcsname{2.6}
\expandafter\def\csname r@l5robust:kd_8x\endcsname{5.9}
\expandafter\def\csname r@l5robust:kd_8x:sd\endcsname{1.0}
\expandafter\def\csname r@l5robust:prune_2x\endcsname{9.7}
\expandafter\def\csname r@l5robust:prune_2x:sd\endcsname{1.0}
\expandafter\def\csname r@l5robust:prune_4x\endcsname{8.5}
\expandafter\def\csname r@l5robust:prune_4x:sd\endcsname{0.2}
\expandafter\def\csname r@l5robust:prune_8x\endcsname{8.9}
\expandafter\def\csname r@l5robust:prune_8x:sd\endcsname{1.4}
\expandafter\def\csname r@l5robust:quant_2x_fp16\endcsname{8.1}
\expandafter\def\csname r@l5robust:quant_2x_fp16:sd\endcsname{1.1}
\expandafter\def\csname r@l5robust:quant_4x_int8\endcsname{10.4}
\expandafter\def\csname r@l5robust:quant_4x_int8:sd\endcsname{1.4}
\expandafter\def\csname r@l5robust:quant_8x_int4\endcsname{8.8}
\expandafter\def\csname r@l5robust:quant_8x_int4:sd\endcsname{0.2}
\expandafter\def\csname r@l5tgthit:baseline_resnet18\endcsname{57.1}
\expandafter\def\csname r@l5tgthit:baseline_resnet18:sd\endcsname{1.8}
\expandafter\def\csname r@l5tgthit:dense_small_2x\endcsname{57.9}
\expandafter\def\csname r@l5tgthit:dense_small_2x:sd\endcsname{1.9}
\expandafter\def\csname r@l5tgthit:dense_small_4x\endcsname{63.2}
\expandafter\def\csname r@l5tgthit:dense_small_4x:sd\endcsname{0.4}
\expandafter\def\csname r@l5tgthit:dense_small_8x\endcsname{64.7}
\expandafter\def\csname r@l5tgthit:dense_small_8x:sd\endcsname{2.5}
\expandafter\def\csname r@l5tgthit:kd_2x\endcsname{52.9}
\expandafter\def\csname r@l5tgthit:kd_2x:sd\endcsname{0.4}
\expandafter\def\csname r@l5tgthit:kd_4x\endcsname{56.7}
\expandafter\def\csname r@l5tgthit:kd_4x:sd\endcsname{2.3}
\expandafter\def\csname r@l5tgthit:kd_8x\endcsname{56.2}
\expandafter\def\csname r@l5tgthit:kd_8x:sd\endcsname{2.8}
\expandafter\def\csname r@l5tgthit:prune_2x\endcsname{55.7}
\expandafter\def\csname r@l5tgthit:prune_2x:sd\endcsname{1.4}
\expandafter\def\csname r@l5tgthit:prune_4x\endcsname{57.2}
\expandafter\def\csname r@l5tgthit:prune_4x:sd\endcsname{1.0}
\expandafter\def\csname r@l5tgthit:prune_8x\endcsname{57.5}
\expandafter\def\csname r@l5tgthit:prune_8x:sd\endcsname{2.1}
\expandafter\def\csname r@l5tgthit:quant_2x_fp16\endcsname{57.8}
\expandafter\def\csname r@l5tgthit:quant_2x_fp16:sd\endcsname{2.0}
\expandafter\def\csname r@l5tgthit:quant_4x_int8\endcsname{55.9}
\expandafter\def\csname r@l5tgthit:quant_4x_int8:sd\endcsname{1.7}
\expandafter\def\csname r@l5tgthit:quant_8x_int4\endcsname{58.8}
\expandafter\def\csname r@l5tgthit:quant_8x_int4:sd\endcsname{3.0}
\expandafter\def\csname r@l8max\endcsname{0.2}
\expandafter\def\csname r@l8robust:baseline_resnet18\endcsname{0.0}
\expandafter\def\csname r@l8robust:baseline_resnet18:sd\endcsname{0.0}
\expandafter\def\csname r@l8robust:dense_small_2x\endcsname{0.0}
\expandafter\def\csname r@l8robust:dense_small_2x:sd\endcsname{0.1}
\expandafter\def\csname r@l8robust:dense_small_4x\endcsname{0.0}
\expandafter\def\csname r@l8robust:dense_small_4x:sd\endcsname{0.0}
\expandafter\def\csname r@l8robust:dense_small_8x\endcsname{0.0}
\expandafter\def\csname r@l8robust:dense_small_8x:sd\endcsname{0.0}
\expandafter\def\csname r@l8robust:kd_2x\endcsname{0.2}
\expandafter\def\csname r@l8robust:kd_2x:sd\endcsname{0.2}
\expandafter\def\csname r@l8robust:kd_4x\endcsname{0.0}
\expandafter\def\csname r@l8robust:kd_4x:sd\endcsname{0.1}
\expandafter\def\csname r@l8robust:kd_8x\endcsname{0.0}
\expandafter\def\csname r@l8robust:kd_8x:sd\endcsname{0.0}
\expandafter\def\csname r@l8robust:prune_2x\endcsname{0.1}
\expandafter\def\csname r@l8robust:prune_2x:sd\endcsname{0.1}
\expandafter\def\csname r@l8robust:prune_4x\endcsname{0.2}
\expandafter\def\csname r@l8robust:prune_4x:sd\endcsname{0.2}
\expandafter\def\csname r@l8robust:prune_8x\endcsname{0.1}
\expandafter\def\csname r@l8robust:prune_8x:sd\endcsname{0.1}
\expandafter\def\csname r@l8robust:quant_2x_fp16\endcsname{0.0}
\expandafter\def\csname r@l8robust:quant_2x_fp16:sd\endcsname{0.0}
\expandafter\def\csname r@l8robust:quant_4x_int8\endcsname{0.1}
\expandafter\def\csname r@l8robust:quant_4x_int8:sd\endcsname{0.1}
\expandafter\def\csname r@l8robust:quant_8x_int4\endcsname{0.1}
\expandafter\def\csname r@l8robust:quant_8x_int4:sd\endcsname{0.1}
\expandafter\def\csname r@l8tgthit:baseline_resnet18\endcsname{96.8}
\expandafter\def\csname r@l8tgthit:baseline_resnet18:sd\endcsname{0.7}
\expandafter\def\csname r@l8tgthit:dense_small_2x\endcsname{96.3}
\expandafter\def\csname r@l8tgthit:dense_small_2x:sd\endcsname{0.4}
\expandafter\def\csname r@l8tgthit:dense_small_4x\endcsname{97.9}
\expandafter\def\csname r@l8tgthit:dense_small_4x:sd\endcsname{0.4}
\expandafter\def\csname r@l8tgthit:dense_small_8x\endcsname{97.8}
\expandafter\def\csname r@l8tgthit:dense_small_8x:sd\endcsname{0.5}
\expandafter\def\csname r@l8tgthit:kd_2x\endcsname{95.7}
\expandafter\def\csname r@l8tgthit:kd_2x:sd\endcsname{0.2}
\expandafter\def\csname r@l8tgthit:kd_4x\endcsname{96.5}
\expandafter\def\csname r@l8tgthit:kd_4x:sd\endcsname{0.6}
\expandafter\def\csname r@l8tgthit:kd_8x\endcsname{96.1}
\expandafter\def\csname r@l8tgthit:kd_8x:sd\endcsname{0.7}
\expandafter\def\csname r@l8tgthit:prune_2x\endcsname{96.1}
\expandafter\def\csname r@l8tgthit:prune_2x:sd\endcsname{1.4}
\expandafter\def\csname r@l8tgthit:prune_4x\endcsname{97.0}
\expandafter\def\csname r@l8tgthit:prune_4x:sd\endcsname{0.5}
\expandafter\def\csname r@l8tgthit:prune_8x\endcsname{96.8}
\expandafter\def\csname r@l8tgthit:prune_8x:sd\endcsname{1.0}
\expandafter\def\csname r@l8tgthit:quant_2x_fp16\endcsname{97.1}
\expandafter\def\csname r@l8tgthit:quant_2x_fp16:sd\endcsname{0.5}
\expandafter\def\csname r@l8tgthit:quant_4x_int8\endcsname{96.6}
\expandafter\def\csname r@l8tgthit:quant_4x_int8:sd\endcsname{0.9}
\expandafter\def\csname r@l8tgthit:quant_8x_int4\endcsname{96.7}
\expandafter\def\csname r@l8tgthit:quant_8x_int4:sd\endcsname{0.9}
\expandafter\def\csname r@mbv2:b:cert5def:dense_small_4x-baseline\endcsname{$-$4.7}
\expandafter\def\csname r@mbv2:b:cert5def:dense_small_4x-baseline:abs\endcsname{4.7}
\expandafter\def\csname r@mbv2:b:cert5def:dense_small_4x-baseline:hi\endcsname{$-$3.0}
\expandafter\def\csname r@mbv2:b:cert5def:dense_small_4x-baseline:lo\endcsname{$-$6.3}
\expandafter\def\csname r@mbv2:b:cert5def:kd_4x-baseline\endcsname{+2.1}
\expandafter\def\csname r@mbv2:b:cert5def:kd_4x-baseline:abs\endcsname{2.1}
\expandafter\def\csname r@mbv2:b:cert5def:kd_4x-baseline:hi\endcsname{+3.6}
\expandafter\def\csname r@mbv2:b:cert5def:kd_4x-baseline:lo\endcsname{+0.6}
\expandafter\def\csname r@mbv2:b:cert5def:kd_4x-dense_small_4x\endcsname{+6.7}
\expandafter\def\csname r@mbv2:b:cert5def:kd_4x-dense_small_4x:abs\endcsname{6.7}
\expandafter\def\csname r@mbv2:b:cert5def:kd_4x-dense_small_4x:hi\endcsname{+8.3}
\expandafter\def\csname r@mbv2:b:cert5def:kd_4x-dense_small_4x:lo\endcsname{+5.2}
\expandafter\def\csname r@mbv2:b:cert5def:prune_4x-baseline\endcsname{+1.4}
\expandafter\def\csname r@mbv2:b:cert5def:prune_4x-baseline:abs\endcsname{1.4}
\expandafter\def\csname r@mbv2:b:cert5def:prune_4x-baseline:hi\endcsname{+2.8}
\expandafter\def\csname r@mbv2:b:cert5def:prune_4x-baseline:lo\endcsname{+0.1}
\expandafter\def\csname r@mbv2:b:cert5def:prune_4x-dense_small_4x\endcsname{+6.1}
\expandafter\def\csname r@mbv2:b:cert5def:prune_4x-dense_small_4x:abs\endcsname{6.1}
\expandafter\def\csname r@mbv2:b:cert5def:prune_4x-dense_small_4x:hi\endcsname{+7.9}
\expandafter\def\csname r@mbv2:b:cert5def:prune_4x-dense_small_4x:lo\endcsname{+4.3}
\expandafter\def\csname r@mbv2:b:cert5def:quant_4x_int8-baseline\endcsname{$-$0.2}
\expandafter\def\csname r@mbv2:b:cert5def:quant_4x_int8-baseline:abs\endcsname{0.2}
\expandafter\def\csname r@mbv2:b:cert5def:quant_4x_int8-baseline:hi\endcsname{+0.4}
\expandafter\def\csname r@mbv2:b:cert5def:quant_4x_int8-baseline:lo\endcsname{$-$0.7}
\expandafter\def\csname r@mbv2:b:cert5vanilla:dense_small_4x-baseline\endcsname{$-$0.1}
\expandafter\def\csname r@mbv2:b:cert5vanilla:dense_small_4x-baseline:abs\endcsname{0.1}
\expandafter\def\csname r@mbv2:b:cert5vanilla:dense_small_4x-baseline:hi\endcsname{+0.8}
\expandafter\def\csname r@mbv2:b:cert5vanilla:dense_small_4x-baseline:lo\endcsname{$-$1.0}
\expandafter\def\csname r@mbv2:b:cert5vanilla:kd_4x-baseline\endcsname{+2.3}
\expandafter\def\csname r@mbv2:b:cert5vanilla:kd_4x-baseline:abs\endcsname{2.3}
\expandafter\def\csname r@mbv2:b:cert5vanilla:kd_4x-baseline:hi\endcsname{+3.4}
\expandafter\def\csname r@mbv2:b:cert5vanilla:kd_4x-baseline:lo\endcsname{+1.3}
\expandafter\def\csname r@mbv2:b:cert5vanilla:kd_4x-dense_small_4x\endcsname{+2.4}
\expandafter\def\csname r@mbv2:b:cert5vanilla:kd_4x-dense_small_4x:abs\endcsname{2.4}
\expandafter\def\csname r@mbv2:b:cert5vanilla:kd_4x-dense_small_4x:hi\endcsname{+3.5}
\expandafter\def\csname r@mbv2:b:cert5vanilla:kd_4x-dense_small_4x:lo\endcsname{+1.3}
\expandafter\def\csname r@mbv2:b:cert5vanilla:prune_4x-baseline\endcsname{$-$1.0}
\expandafter\def\csname r@mbv2:b:cert5vanilla:prune_4x-baseline:abs\endcsname{1.0}
\expandafter\def\csname r@mbv2:b:cert5vanilla:prune_4x-baseline:hi\endcsname{$-$0.2}
\expandafter\def\csname r@mbv2:b:cert5vanilla:prune_4x-baseline:lo\endcsname{$-$1.8}
\expandafter\def\csname r@mbv2:b:cert5vanilla:prune_4x-dense_small_4x\endcsname{$-$0.9}
\expandafter\def\csname r@mbv2:b:cert5vanilla:prune_4x-dense_small_4x:abs\endcsname{0.9}
\expandafter\def\csname r@mbv2:b:cert5vanilla:prune_4x-dense_small_4x:hi\endcsname{$-$0.0}
\expandafter\def\csname r@mbv2:b:cert5vanilla:prune_4x-dense_small_4x:lo\endcsname{$-$1.8}
\expandafter\def\csname r@mbv2:b:cert5vanilla:quant_4x_int8-baseline\endcsname{$-$0.0}
\expandafter\def\csname r@mbv2:b:cert5vanilla:quant_4x_int8-baseline:abs\endcsname{0.0}
\expandafter\def\csname r@mbv2:b:cert5vanilla:quant_4x_int8-baseline:hi\endcsname{+0.4}
\expandafter\def\csname r@mbv2:b:cert5vanilla:quant_4x_int8-baseline:lo\endcsname{$-$0.4}
\expandafter\def\csname r@mbv2:b:cert8def:dense_small_4x-baseline\endcsname{$-$3.0}
\expandafter\def\csname r@mbv2:b:cert8def:dense_small_4x-baseline:abs\endcsname{3.0}
\expandafter\def\csname r@mbv2:b:cert8def:dense_small_4x-baseline:hi\endcsname{$-$1.4}
\expandafter\def\csname r@mbv2:b:cert8def:dense_small_4x-baseline:lo\endcsname{$-$4.5}
\expandafter\def\csname r@mbv2:b:cert8def:kd_4x-baseline\endcsname{+2.6}
\expandafter\def\csname r@mbv2:b:cert8def:kd_4x-baseline:abs\endcsname{2.6}
\expandafter\def\csname r@mbv2:b:cert8def:kd_4x-baseline:hi\endcsname{+4.0}
\expandafter\def\csname r@mbv2:b:cert8def:kd_4x-baseline:lo\endcsname{+1.2}
\expandafter\def\csname r@mbv2:b:cert8def:kd_4x-dense_small_4x\endcsname{+5.6}
\expandafter\def\csname r@mbv2:b:cert8def:kd_4x-dense_small_4x:abs\endcsname{5.6}
\expandafter\def\csname r@mbv2:b:cert8def:kd_4x-dense_small_4x:hi\endcsname{+7.1}
\expandafter\def\csname r@mbv2:b:cert8def:kd_4x-dense_small_4x:lo\endcsname{+4.0}
\expandafter\def\csname r@mbv2:b:cert8def:prune_4x-baseline\endcsname{+1.6}
\expandafter\def\csname r@mbv2:b:cert8def:prune_4x-baseline:abs\endcsname{1.6}
\expandafter\def\csname r@mbv2:b:cert8def:prune_4x-baseline:hi\endcsname{+2.9}
\expandafter\def\csname r@mbv2:b:cert8def:prune_4x-baseline:lo\endcsname{+0.3}
\expandafter\def\csname r@mbv2:b:cert8def:prune_4x-dense_small_4x\endcsname{+4.6}
\expandafter\def\csname r@mbv2:b:cert8def:prune_4x-dense_small_4x:abs\endcsname{4.6}
\expandafter\def\csname r@mbv2:b:cert8def:prune_4x-dense_small_4x:hi\endcsname{+6.2}
\expandafter\def\csname r@mbv2:b:cert8def:prune_4x-dense_small_4x:lo\endcsname{+2.9}
\expandafter\def\csname r@mbv2:b:cert8def:quant_4x_int8-baseline\endcsname{$-$0.5}
\expandafter\def\csname r@mbv2:b:cert8def:quant_4x_int8-baseline:abs\endcsname{0.5}
\expandafter\def\csname r@mbv2:b:cert8def:quant_4x_int8-baseline:hi\endcsname{+0.1}
\expandafter\def\csname r@mbv2:b:cert8def:quant_4x_int8-baseline:lo\endcsname{$-$1.1}
\expandafter\def\csname r@mbv2:b:cert8vanilla:dense_small_4x-baseline\endcsname{+0.1}
\expandafter\def\csname r@mbv2:b:cert8vanilla:dense_small_4x-baseline:abs\endcsname{0.1}
\expandafter\def\csname r@mbv2:b:cert8vanilla:dense_small_4x-baseline:hi\endcsname{+0.5}
\expandafter\def\csname r@mbv2:b:cert8vanilla:dense_small_4x-baseline:lo\endcsname{$-$0.3}
\expandafter\def\csname r@mbv2:b:cert8vanilla:kd_4x-baseline\endcsname{+0.9}
\expandafter\def\csname r@mbv2:b:cert8vanilla:kd_4x-baseline:abs\endcsname{0.9}
\expandafter\def\csname r@mbv2:b:cert8vanilla:kd_4x-baseline:hi\endcsname{+1.4}
\expandafter\def\csname r@mbv2:b:cert8vanilla:kd_4x-baseline:lo\endcsname{+0.4}
\expandafter\def\csname r@mbv2:b:cert8vanilla:kd_4x-dense_small_4x\endcsname{+0.8}
\expandafter\def\csname r@mbv2:b:cert8vanilla:kd_4x-dense_small_4x:abs\endcsname{0.8}
\expandafter\def\csname r@mbv2:b:cert8vanilla:kd_4x-dense_small_4x:hi\endcsname{+1.4}
\expandafter\def\csname r@mbv2:b:cert8vanilla:kd_4x-dense_small_4x:lo\endcsname{+0.3}
\expandafter\def\csname r@mbv2:b:cert8vanilla:prune_4x-baseline\endcsname{$-$0.2}
\expandafter\def\csname r@mbv2:b:cert8vanilla:prune_4x-baseline:abs\endcsname{0.2}
\expandafter\def\csname r@mbv2:b:cert8vanilla:prune_4x-baseline:hi\endcsname{+0.2}
\expandafter\def\csname r@mbv2:b:cert8vanilla:prune_4x-baseline:lo\endcsname{$-$0.6}
\expandafter\def\csname r@mbv2:b:cert8vanilla:prune_4x-dense_small_4x\endcsname{$-$0.3}
\expandafter\def\csname r@mbv2:b:cert8vanilla:prune_4x-dense_small_4x:abs\endcsname{0.3}
\expandafter\def\csname r@mbv2:b:cert8vanilla:prune_4x-dense_small_4x:hi\endcsname{+0.1}
\expandafter\def\csname r@mbv2:b:cert8vanilla:prune_4x-dense_small_4x:lo\endcsname{$-$0.8}
\expandafter\def\csname r@mbv2:b:cert8vanilla:quant_4x_int8-baseline\endcsname{+0.0}
\expandafter\def\csname r@mbv2:b:cert8vanilla:quant_4x_int8-baseline:abs\endcsname{0.0}
\expandafter\def\csname r@mbv2:b:cert8vanilla:quant_4x_int8-baseline:hi\endcsname{+0.2}
\expandafter\def\csname r@mbv2:b:cert8vanilla:quant_4x_int8-baseline:lo\endcsname{$-$0.1}
\expandafter\def\csname r@mbv2:cert5def:baseline\endcsname{55.7}
\expandafter\def\csname r@mbv2:cert5def:baseline:sd\endcsname{0.6}
\expandafter\def\csname r@mbv2:cert5def:dense_small_4x\endcsname{51.1}
\expandafter\def\csname r@mbv2:cert5def:dense_small_4x:sd\endcsname{1.0}
\expandafter\def\csname r@mbv2:cert5def:kd_4x\endcsname{57.8}
\expandafter\def\csname r@mbv2:cert5def:kd_4x:sd\endcsname{1.0}
\expandafter\def\csname r@mbv2:cert5def:prune_4x\endcsname{57.2}
\expandafter\def\csname r@mbv2:cert5def:prune_4x:sd\endcsname{1.1}
\expandafter\def\csname r@mbv2:cert5def:quant_4x_int8\endcsname{55.6}
\expandafter\def\csname r@mbv2:cert5def:quant_4x_int8:sd\endcsname{0.8}
\expandafter\def\csname r@mbv2:cert5vanilla:baseline\endcsname{7.4}
\expandafter\def\csname r@mbv2:cert5vanilla:baseline:sd\endcsname{1.9}
\expandafter\def\csname r@mbv2:cert5vanilla:dense_small_4x\endcsname{7.3}
\expandafter\def\csname r@mbv2:cert5vanilla:dense_small_4x:sd\endcsname{0.4}
\expandafter\def\csname r@mbv2:cert5vanilla:kd_4x\endcsname{9.7}
\expandafter\def\csname r@mbv2:cert5vanilla:kd_4x:sd\endcsname{1.0}
\expandafter\def\csname r@mbv2:cert5vanilla:prune_4x\endcsname{6.4}
\expandafter\def\csname r@mbv2:cert5vanilla:prune_4x:sd\endcsname{1.0}
\expandafter\def\csname r@mbv2:cert5vanilla:quant_4x_int8\endcsname{7.4}
\expandafter\def\csname r@mbv2:cert5vanilla:quant_4x_int8:sd\endcsname{2.1}
\expandafter\def\csname r@mbv2:cert8def:baseline\endcsname{36.8}
\expandafter\def\csname r@mbv2:cert8def:baseline:sd\endcsname{0.6}
\expandafter\def\csname r@mbv2:cert8def:dense_small_4x\endcsname{33.8}
\expandafter\def\csname r@mbv2:cert8def:dense_small_4x:sd\endcsname{1.5}
\expandafter\def\csname r@mbv2:cert8def:kd_4x\endcsname{39.4}
\expandafter\def\csname r@mbv2:cert8def:kd_4x:sd\endcsname{0.6}
\expandafter\def\csname r@mbv2:cert8def:prune_4x\endcsname{38.4}
\expandafter\def\csname r@mbv2:cert8def:prune_4x:sd\endcsname{0.8}
\expandafter\def\csname r@mbv2:cert8def:quant_4x_int8\endcsname{36.3}
\expandafter\def\csname r@mbv2:cert8def:quant_4x_int8:sd\endcsname{1.1}
\expandafter\def\csname r@mbv2:cert8vanilla:baseline\endcsname{1.1}
\expandafter\def\csname r@mbv2:cert8vanilla:baseline:sd\endcsname{0.7}
\expandafter\def\csname r@mbv2:cert8vanilla:dense_small_4x\endcsname{1.2}
\expandafter\def\csname r@mbv2:cert8vanilla:dense_small_4x:sd\endcsname{0.1}
\expandafter\def\csname r@mbv2:cert8vanilla:kd_4x\endcsname{2.0}
\expandafter\def\csname r@mbv2:cert8vanilla:kd_4x:sd\endcsname{0.5}
\expandafter\def\csname r@mbv2:cert8vanilla:prune_4x\endcsname{0.9}
\expandafter\def\csname r@mbv2:cert8vanilla:prune_4x:sd\endcsname{0.4}
\expandafter\def\csname r@mbv2:cert8vanilla:quant_4x_int8\endcsname{1.1}
\expandafter\def\csname r@mbv2:cert8vanilla:quant_4x_int8:sd\endcsname{0.8}
\expandafter\def\csname r@mbv2:clean:baseline\endcsname{92.7}
\expandafter\def\csname r@mbv2:clean:baseline:sd\endcsname{0.1}
\expandafter\def\csname r@mbv2:clean:dense_small_4x\endcsname{91.7}
\expandafter\def\csname r@mbv2:clean:dense_small_4x:sd\endcsname{0.1}
\expandafter\def\csname r@mbv2:clean:kd_4x\endcsname{92.8}
\expandafter\def\csname r@mbv2:clean:kd_4x:sd\endcsname{0.1}
\expandafter\def\csname r@mbv2:clean:prune_4x\endcsname{93.0}
\expandafter\def\csname r@mbv2:clean:prune_4x:sd\endcsname{0.1}
\expandafter\def\csname r@mbv2:clean:quant_4x_int8\endcsname{92.7}
\expandafter\def\csname r@mbv2:clean:quant_4x_int8:sd\endcsname{0.1}
\expandafter\def\csname r@mbv2:d:cert5def:dense_small_4x-baseline\endcsname{$-$4.7}
\expandafter\def\csname r@mbv2:d:cert5def:dense_small_4x-baseline:abs\endcsname{4.7}
\expandafter\def\csname r@mbv2:d:cert5def:dense_small_4x-baseline:hi\endcsname{$-$2.3}
\expandafter\def\csname r@mbv2:d:cert5def:dense_small_4x-baseline:lo\endcsname{$-$7.1}
\expandafter\def\csname r@mbv2:d:cert5def:kd_4x-baseline\endcsname{+2.1}
\expandafter\def\csname r@mbv2:d:cert5def:kd_4x-baseline:abs\endcsname{2.1}
\expandafter\def\csname r@mbv2:d:cert5def:kd_4x-baseline:hi\endcsname{+6.0}
\expandafter\def\csname r@mbv2:d:cert5def:kd_4x-baseline:lo\endcsname{$-$1.9}
\expandafter\def\csname r@mbv2:d:cert5def:kd_4x-dense_small_4x\endcsname{+6.7}
\expandafter\def\csname r@mbv2:d:cert5def:kd_4x-dense_small_4x:abs\endcsname{6.7}
\expandafter\def\csname r@mbv2:d:cert5def:kd_4x-dense_small_4x:hi\endcsname{+10.0}
\expandafter\def\csname r@mbv2:d:cert5def:kd_4x-dense_small_4x:lo\endcsname{+3.4}
\expandafter\def\csname r@mbv2:d:cert5def:prune_4x-baseline\endcsname{+1.4}
\expandafter\def\csname r@mbv2:d:cert5def:prune_4x-baseline:abs\endcsname{1.4}
\expandafter\def\csname r@mbv2:d:cert5def:prune_4x-baseline:hi\endcsname{+5.6}
\expandafter\def\csname r@mbv2:d:cert5def:prune_4x-baseline:lo\endcsname{$-$2.7}
\expandafter\def\csname r@mbv2:d:cert5def:prune_4x-dense_small_4x\endcsname{+6.1}
\expandafter\def\csname r@mbv2:d:cert5def:prune_4x-dense_small_4x:abs\endcsname{6.1}
\expandafter\def\csname r@mbv2:d:cert5def:prune_4x-dense_small_4x:hi\endcsname{+11.1}
\expandafter\def\csname r@mbv2:d:cert5def:prune_4x-dense_small_4x:lo\endcsname{+1.1}
\expandafter\def\csname r@mbv2:d:cert5def:quant_4x_int8-baseline\endcsname{$-$0.2}
\expandafter\def\csname r@mbv2:d:cert5def:quant_4x_int8-baseline:abs\endcsname{0.2}
\expandafter\def\csname r@mbv2:d:cert5def:quant_4x_int8-baseline:hi\endcsname{+0.4}
\expandafter\def\csname r@mbv2:d:cert5def:quant_4x_int8-baseline:lo\endcsname{$-$0.7}
\expandafter\def\csname r@mbv2:d:cert5gain:baseline\endcsname{+48.3}
\expandafter\def\csname r@mbv2:d:cert5gain:baseline:abs\endcsname{48.3}
\expandafter\def\csname r@mbv2:d:cert5gain:baseline:hi\endcsname{+54.5}
\expandafter\def\csname r@mbv2:d:cert5gain:baseline:lo\endcsname{+42.1}
\expandafter\def\csname r@mbv2:d:cert5gain:dense_small_4x\endcsname{+43.8}
\expandafter\def\csname r@mbv2:d:cert5gain:dense_small_4x:abs\endcsname{43.8}
\expandafter\def\csname r@mbv2:d:cert5gain:dense_small_4x:hi\endcsname{+45.9}
\expandafter\def\csname r@mbv2:d:cert5gain:dense_small_4x:lo\endcsname{+41.7}
\expandafter\def\csname r@mbv2:d:cert5gain:kd_4x\endcsname{+48.1}
\expandafter\def\csname r@mbv2:d:cert5gain:kd_4x:abs\endcsname{48.1}
\expandafter\def\csname r@mbv2:d:cert5gain:kd_4x:hi\endcsname{+51.7}
\expandafter\def\csname r@mbv2:d:cert5gain:kd_4x:lo\endcsname{+44.4}
\expandafter\def\csname r@mbv2:d:cert5gain:prune_4x\endcsname{+50.8}
\expandafter\def\csname r@mbv2:d:cert5gain:prune_4x:abs\endcsname{50.8}
\expandafter\def\csname r@mbv2:d:cert5gain:prune_4x:hi\endcsname{+51.9}
\expandafter\def\csname r@mbv2:d:cert5gain:prune_4x:lo\endcsname{+49.6}
\expandafter\def\csname r@mbv2:d:cert5gain:quant_4x_int8\endcsname{+48.2}
\expandafter\def\csname r@mbv2:d:cert5gain:quant_4x_int8:abs\endcsname{48.2}
\expandafter\def\csname r@mbv2:d:cert5gain:quant_4x_int8:hi\endcsname{+55.1}
\expandafter\def\csname r@mbv2:d:cert5gain:quant_4x_int8:lo\endcsname{+41.2}
\expandafter\def\csname r@mbv2:d:cert5vanilla:dense_small_4x-baseline\endcsname{$-$0.1}
\expandafter\def\csname r@mbv2:d:cert5vanilla:dense_small_4x-baseline:abs\endcsname{0.1}
\expandafter\def\csname r@mbv2:d:cert5vanilla:dense_small_4x-baseline:hi\endcsname{+5.6}
\expandafter\def\csname r@mbv2:d:cert5vanilla:dense_small_4x-baseline:lo\endcsname{$-$5.8}
\expandafter\def\csname r@mbv2:d:cert5vanilla:kd_4x-baseline\endcsname{+2.3}
\expandafter\def\csname r@mbv2:d:cert5vanilla:kd_4x-baseline:abs\endcsname{2.3}
\expandafter\def\csname r@mbv2:d:cert5vanilla:kd_4x-baseline:hi\endcsname{+8.4}
\expandafter\def\csname r@mbv2:d:cert5vanilla:kd_4x-baseline:lo\endcsname{$-$3.8}
\expandafter\def\csname r@mbv2:d:cert5vanilla:kd_4x-dense_small_4x\endcsname{+2.4}
\expandafter\def\csname r@mbv2:d:cert5vanilla:kd_4x-dense_small_4x:abs\endcsname{2.4}
\expandafter\def\csname r@mbv2:d:cert5vanilla:kd_4x-dense_small_4x:hi\endcsname{+4.2}
\expandafter\def\csname r@mbv2:d:cert5vanilla:kd_4x-dense_small_4x:lo\endcsname{+0.6}
\expandafter\def\csname r@mbv2:d:cert5vanilla:prune_4x-baseline\endcsname{$-$1.0}
\expandafter\def\csname r@mbv2:d:cert5vanilla:prune_4x-baseline:abs\endcsname{1.0}
\expandafter\def\csname r@mbv2:d:cert5vanilla:prune_4x-baseline:hi\endcsname{+1.4}
\expandafter\def\csname r@mbv2:d:cert5vanilla:prune_4x-baseline:lo\endcsname{$-$3.4}
\expandafter\def\csname r@mbv2:d:cert5vanilla:prune_4x-dense_small_4x\endcsname{$-$0.9}
\expandafter\def\csname r@mbv2:d:cert5vanilla:prune_4x-dense_small_4x:abs\endcsname{0.9}
\expandafter\def\csname r@mbv2:d:cert5vanilla:prune_4x-dense_small_4x:hi\endcsname{+2.7}
\expandafter\def\csname r@mbv2:d:cert5vanilla:prune_4x-dense_small_4x:lo\endcsname{$-$4.5}
\expandafter\def\csname r@mbv2:d:cert5vanilla:quant_4x_int8-baseline\endcsname{+0.0}
\expandafter\def\csname r@mbv2:d:cert5vanilla:quant_4x_int8-baseline:abs\endcsname{0.0}
\expandafter\def\csname r@mbv2:d:cert5vanilla:quant_4x_int8-baseline:hi\endcsname{+0.9}
\expandafter\def\csname r@mbv2:d:cert5vanilla:quant_4x_int8-baseline:lo\endcsname{$-$0.9}
\expandafter\def\csname r@mbv2:d:cert8def:dense_small_4x-baseline\endcsname{$-$3.0}
\expandafter\def\csname r@mbv2:d:cert8def:dense_small_4x-baseline:abs\endcsname{3.0}
\expandafter\def\csname r@mbv2:d:cert8def:dense_small_4x-baseline:hi\endcsname{+0.3}
\expandafter\def\csname r@mbv2:d:cert8def:dense_small_4x-baseline:lo\endcsname{$-$6.3}
\expandafter\def\csname r@mbv2:d:cert8def:kd_4x-baseline\endcsname{+2.6}
\expandafter\def\csname r@mbv2:d:cert8def:kd_4x-baseline:abs\endcsname{2.6}
\expandafter\def\csname r@mbv2:d:cert8def:kd_4x-baseline:hi\endcsname{+3.3}
\expandafter\def\csname r@mbv2:d:cert8def:kd_4x-baseline:lo\endcsname{+1.8}
\expandafter\def\csname r@mbv2:d:cert8def:kd_4x-dense_small_4x\endcsname{+5.6}
\expandafter\def\csname r@mbv2:d:cert8def:kd_4x-dense_small_4x:abs\endcsname{5.6}
\expandafter\def\csname r@mbv2:d:cert8def:kd_4x-dense_small_4x:hi\endcsname{+9.6}
\expandafter\def\csname r@mbv2:d:cert8def:kd_4x-dense_small_4x:lo\endcsname{+1.6}
\expandafter\def\csname r@mbv2:d:cert8def:prune_4x-baseline\endcsname{+1.6}
\expandafter\def\csname r@mbv2:d:cert8def:prune_4x-baseline:abs\endcsname{1.6}
\expandafter\def\csname r@mbv2:d:cert8def:prune_4x-baseline:hi\endcsname{+2.7}
\expandafter\def\csname r@mbv2:d:cert8def:prune_4x-baseline:lo\endcsname{+0.4}
\expandafter\def\csname r@mbv2:d:cert8def:prune_4x-dense_small_4x\endcsname{+4.6}
\expandafter\def\csname r@mbv2:d:cert8def:prune_4x-dense_small_4x:abs\endcsname{4.6}
\expandafter\def\csname r@mbv2:d:cert8def:prune_4x-dense_small_4x:hi\endcsname{+9.0}
\expandafter\def\csname r@mbv2:d:cert8def:prune_4x-dense_small_4x:lo\endcsname{+0.1}
\expandafter\def\csname r@mbv2:d:cert8def:quant_4x_int8-baseline\endcsname{$-$0.5}
\expandafter\def\csname r@mbv2:d:cert8def:quant_4x_int8-baseline:abs\endcsname{0.5}
\expandafter\def\csname r@mbv2:d:cert8def:quant_4x_int8-baseline:hi\endcsname{+0.6}
\expandafter\def\csname r@mbv2:d:cert8def:quant_4x_int8-baseline:lo\endcsname{$-$1.7}
\expandafter\def\csname r@mbv2:d:cert8gain:baseline\endcsname{+35.7}
\expandafter\def\csname r@mbv2:d:cert8gain:baseline:abs\endcsname{35.7}
\expandafter\def\csname r@mbv2:d:cert8gain:baseline:hi\endcsname{+35.9}
\expandafter\def\csname r@mbv2:d:cert8gain:baseline:lo\endcsname{+35.6}
\expandafter\def\csname r@mbv2:d:cert8gain:dense_small_4x\endcsname{+32.7}
\expandafter\def\csname r@mbv2:d:cert8gain:dense_small_4x:abs\endcsname{32.7}
\expandafter\def\csname r@mbv2:d:cert8gain:dense_small_4x:hi\endcsname{+36.1}
\expandafter\def\csname r@mbv2:d:cert8gain:dense_small_4x:lo\endcsname{+29.2}
\expandafter\def\csname r@mbv2:d:cert8gain:kd_4x\endcsname{+37.4}
\expandafter\def\csname r@mbv2:d:cert8gain:kd_4x:abs\endcsname{37.4}
\expandafter\def\csname r@mbv2:d:cert8gain:kd_4x:hi\endcsname{+40.1}
\expandafter\def\csname r@mbv2:d:cert8gain:kd_4x:lo\endcsname{+34.8}
\expandafter\def\csname r@mbv2:d:cert8gain:prune_4x\endcsname{+37.5}
\expandafter\def\csname r@mbv2:d:cert8gain:prune_4x:abs\endcsname{37.5}
\expandafter\def\csname r@mbv2:d:cert8gain:prune_4x:hi\endcsname{+38.5}
\expandafter\def\csname r@mbv2:d:cert8gain:prune_4x:lo\endcsname{+36.5}
\expandafter\def\csname r@mbv2:d:cert8gain:quant_4x_int8\endcsname{+35.2}
\expandafter\def\csname r@mbv2:d:cert8gain:quant_4x_int8:abs\endcsname{35.2}
\expandafter\def\csname r@mbv2:d:cert8gain:quant_4x_int8:hi\endcsname{+35.9}
\expandafter\def\csname r@mbv2:d:cert8gain:quant_4x_int8:lo\endcsname{+34.4}
\expandafter\def\csname r@mbv2:d:cert8vanilla:dense_small_4x-baseline\endcsname{+0.1}
\expandafter\def\csname r@mbv2:d:cert8vanilla:dense_small_4x-baseline:abs\endcsname{0.1}
\expandafter\def\csname r@mbv2:d:cert8vanilla:dense_small_4x-baseline:hi\endcsname{+1.7}
\expandafter\def\csname r@mbv2:d:cert8vanilla:dense_small_4x-baseline:lo\endcsname{$-$1.5}
\expandafter\def\csname r@mbv2:d:cert8vanilla:kd_4x-baseline\endcsname{+0.9}
\expandafter\def\csname r@mbv2:d:cert8vanilla:kd_4x-baseline:abs\endcsname{0.9}
\expandafter\def\csname r@mbv2:d:cert8vanilla:kd_4x-baseline:hi\endcsname{+3.5}
\expandafter\def\csname r@mbv2:d:cert8vanilla:kd_4x-baseline:lo\endcsname{$-$1.8}
\expandafter\def\csname r@mbv2:d:cert8vanilla:kd_4x-dense_small_4x\endcsname{+0.8}
\expandafter\def\csname r@mbv2:d:cert8vanilla:kd_4x-dense_small_4x:abs\endcsname{0.8}
\expandafter\def\csname r@mbv2:d:cert8vanilla:kd_4x-dense_small_4x:hi\endcsname{+1.9}
\expandafter\def\csname r@mbv2:d:cert8vanilla:kd_4x-dense_small_4x:lo\endcsname{$-$0.3}
\expandafter\def\csname r@mbv2:d:cert8vanilla:prune_4x-baseline\endcsname{$-$0.2}
\expandafter\def\csname r@mbv2:d:cert8vanilla:prune_4x-baseline:abs\endcsname{0.2}
\expandafter\def\csname r@mbv2:d:cert8vanilla:prune_4x-baseline:hi\endcsname{+1.0}
\expandafter\def\csname r@mbv2:d:cert8vanilla:prune_4x-baseline:lo\endcsname{$-$1.5}
\expandafter\def\csname r@mbv2:d:cert8vanilla:prune_4x-dense_small_4x\endcsname{$-$0.3}
\expandafter\def\csname r@mbv2:d:cert8vanilla:prune_4x-dense_small_4x:abs\endcsname{0.3}
\expandafter\def\csname r@mbv2:d:cert8vanilla:prune_4x-dense_small_4x:hi\endcsname{+0.8}
\expandafter\def\csname r@mbv2:d:cert8vanilla:prune_4x-dense_small_4x:lo\endcsname{$-$1.4}
\expandafter\def\csname r@mbv2:d:cert8vanilla:quant_4x_int8-baseline\endcsname{+0.0}
\expandafter\def\csname r@mbv2:d:cert8vanilla:quant_4x_int8-baseline:abs\endcsname{0.0}
\expandafter\def\csname r@mbv2:d:cert8vanilla:quant_4x_int8-baseline:hi\endcsname{+0.4}
\expandafter\def\csname r@mbv2:d:cert8vanilla:quant_4x_int8-baseline:lo\endcsname{$-$0.3}
\expandafter\def\csname r@mbv2:d:clean:dense_small_4x-baseline\endcsname{$-$1.0}
\expandafter\def\csname r@mbv2:d:clean:dense_small_4x-baseline:abs\endcsname{1.0}
\expandafter\def\csname r@mbv2:d:clean:dense_small_4x-baseline:hi\endcsname{$-$0.6}
\expandafter\def\csname r@mbv2:d:clean:dense_small_4x-baseline:lo\endcsname{$-$1.5}
\expandafter\def\csname r@mbv2:d:clean:kd_4x-baseline\endcsname{+0.1}
\expandafter\def\csname r@mbv2:d:clean:kd_4x-baseline:abs\endcsname{0.1}
\expandafter\def\csname r@mbv2:d:clean:kd_4x-baseline:hi\endcsname{+0.4}
\expandafter\def\csname r@mbv2:d:clean:kd_4x-baseline:lo\endcsname{$-$0.2}
\expandafter\def\csname r@mbv2:d:clean:kd_4x-dense_small_4x\endcsname{+1.1}
\expandafter\def\csname r@mbv2:d:clean:kd_4x-dense_small_4x:abs\endcsname{1.1}
\expandafter\def\csname r@mbv2:d:clean:kd_4x-dense_small_4x:hi\endcsname{+1.6}
\expandafter\def\csname r@mbv2:d:clean:kd_4x-dense_small_4x:lo\endcsname{+0.7}
\expandafter\def\csname r@mbv2:d:clean:prune_4x-baseline\endcsname{+0.3}
\expandafter\def\csname r@mbv2:d:clean:prune_4x-baseline:abs\endcsname{0.3}
\expandafter\def\csname r@mbv2:d:clean:prune_4x-baseline:hi\endcsname{+0.4}
\expandafter\def\csname r@mbv2:d:clean:prune_4x-baseline:lo\endcsname{+0.1}
\expandafter\def\csname r@mbv2:d:clean:prune_4x-dense_small_4x\endcsname{+1.3}
\expandafter\def\csname r@mbv2:d:clean:prune_4x-dense_small_4x:abs\endcsname{1.3}
\expandafter\def\csname r@mbv2:d:clean:prune_4x-dense_small_4x:hi\endcsname{+1.9}
\expandafter\def\csname r@mbv2:d:clean:prune_4x-dense_small_4x:lo\endcsname{+0.7}
\expandafter\def\csname r@mbv2:d:clean:quant_4x_int8-baseline\endcsname{$-$0.0}
\expandafter\def\csname r@mbv2:d:clean:quant_4x_int8-baseline:abs\endcsname{0.0}
\expandafter\def\csname r@mbv2:d:clean:quant_4x_int8-baseline:hi\endcsname{+0.1}
\expandafter\def\csname r@mbv2:d:clean:quant_4x_int8-baseline:lo\endcsname{$-$0.2}
\expandafter\def\csname r@mbv2:d:defclean:dense_small_4x-baseline\endcsname{$-$1.7}
\expandafter\def\csname r@mbv2:d:defclean:dense_small_4x-baseline:abs\endcsname{1.7}
\expandafter\def\csname r@mbv2:d:defclean:dense_small_4x-baseline:hi\endcsname{$-$1.1}
\expandafter\def\csname r@mbv2:d:defclean:dense_small_4x-baseline:lo\endcsname{$-$2.3}
\expandafter\def\csname r@mbv2:d:defclean:kd_4x-baseline\endcsname{$-$0.0}
\expandafter\def\csname r@mbv2:d:defclean:kd_4x-baseline:abs\endcsname{0.0}
\expandafter\def\csname r@mbv2:d:defclean:kd_4x-baseline:hi\endcsname{+0.3}
\expandafter\def\csname r@mbv2:d:defclean:kd_4x-baseline:lo\endcsname{$-$0.4}
\expandafter\def\csname r@mbv2:d:defclean:kd_4x-dense_small_4x\endcsname{+1.6}
\expandafter\def\csname r@mbv2:d:defclean:kd_4x-dense_small_4x:abs\endcsname{1.6}
\expandafter\def\csname r@mbv2:d:defclean:kd_4x-dense_small_4x:hi\endcsname{+2.1}
\expandafter\def\csname r@mbv2:d:defclean:kd_4x-dense_small_4x:lo\endcsname{+1.2}
\expandafter\def\csname r@mbv2:d:defclean:prune_4x-baseline\endcsname{+0.2}
\expandafter\def\csname r@mbv2:d:defclean:prune_4x-baseline:abs\endcsname{0.2}
\expandafter\def\csname r@mbv2:d:defclean:prune_4x-baseline:hi\endcsname{+0.7}
\expandafter\def\csname r@mbv2:d:defclean:prune_4x-baseline:lo\endcsname{$-$0.3}
\expandafter\def\csname r@mbv2:d:defclean:prune_4x-dense_small_4x\endcsname{+1.9}
\expandafter\def\csname r@mbv2:d:defclean:prune_4x-dense_small_4x:abs\endcsname{1.9}
\expandafter\def\csname r@mbv2:d:defclean:prune_4x-dense_small_4x:hi\endcsname{+2.2}
\expandafter\def\csname r@mbv2:d:defclean:prune_4x-dense_small_4x:lo\endcsname{+1.6}
\expandafter\def\csname r@mbv2:d:defclean:quant_4x_int8-baseline\endcsname{$-$0.0}
\expandafter\def\csname r@mbv2:d:defclean:quant_4x_int8-baseline:abs\endcsname{0.0}
\expandafter\def\csname r@mbv2:d:defclean:quant_4x_int8-baseline:hi\endcsname{$-$0.0}
\expandafter\def\csname r@mbv2:d:defclean:quant_4x_int8-baseline:lo\endcsname{$-$0.1}
\expandafter\def\csname r@mbv2:d:l5robust:dense_small_4x-baseline\endcsname{$-$1.8}
\expandafter\def\csname r@mbv2:d:l5robust:dense_small_4x-baseline:abs\endcsname{1.8}
\expandafter\def\csname r@mbv2:d:l5robust:dense_small_4x-baseline:hi\endcsname{+3.7}
\expandafter\def\csname r@mbv2:d:l5robust:dense_small_4x-baseline:lo\endcsname{$-$7.3}
\expandafter\def\csname r@mbv2:d:l5robust:kd_4x-baseline\endcsname{+4.0}
\expandafter\def\csname r@mbv2:d:l5robust:kd_4x-baseline:abs\endcsname{4.0}
\expandafter\def\csname r@mbv2:d:l5robust:kd_4x-baseline:hi\endcsname{+8.3}
\expandafter\def\csname r@mbv2:d:l5robust:kd_4x-baseline:lo\endcsname{$-$0.3}
\expandafter\def\csname r@mbv2:d:l5robust:kd_4x-dense_small_4x\endcsname{+5.8}
\expandafter\def\csname r@mbv2:d:l5robust:kd_4x-dense_small_4x:abs\endcsname{5.8}
\expandafter\def\csname r@mbv2:d:l5robust:kd_4x-dense_small_4x:hi\endcsname{+15.3}
\expandafter\def\csname r@mbv2:d:l5robust:kd_4x-dense_small_4x:lo\endcsname{$-$3.7}
\expandafter\def\csname r@mbv2:d:l5robust:prune_4x-baseline\endcsname{$-$0.4}
\expandafter\def\csname r@mbv2:d:l5robust:prune_4x-baseline:abs\endcsname{0.4}
\expandafter\def\csname r@mbv2:d:l5robust:prune_4x-baseline:hi\endcsname{+4.0}
\expandafter\def\csname r@mbv2:d:l5robust:prune_4x-baseline:lo\endcsname{$-$4.9}
\expandafter\def\csname r@mbv2:d:l5robust:prune_4x-dense_small_4x\endcsname{+1.4}
\expandafter\def\csname r@mbv2:d:l5robust:prune_4x-dense_small_4x:abs\endcsname{1.4}
\expandafter\def\csname r@mbv2:d:l5robust:prune_4x-dense_small_4x:hi\endcsname{+2.8}
\expandafter\def\csname r@mbv2:d:l5robust:prune_4x-dense_small_4x:lo\endcsname{$-$0.1}
\expandafter\def\csname r@mbv2:d:l5robust:quant_4x_int8-baseline\endcsname{+0.0}
\expandafter\def\csname r@mbv2:d:l5robust:quant_4x_int8-baseline:abs\endcsname{0.0}
\expandafter\def\csname r@mbv2:d:l5robust:quant_4x_int8-baseline:hi\endcsname{+1.4}
\expandafter\def\csname r@mbv2:d:l5robust:quant_4x_int8-baseline:lo\endcsname{$-$1.3}
\expandafter\def\csname r@mbv2:d:l5tgthit:dense_small_4x-baseline\endcsname{+1.6}
\expandafter\def\csname r@mbv2:d:l5tgthit:dense_small_4x-baseline:abs\endcsname{1.6}
\expandafter\def\csname r@mbv2:d:l5tgthit:dense_small_4x-baseline:hi\endcsname{+16.5}
\expandafter\def\csname r@mbv2:d:l5tgthit:dense_small_4x-baseline:lo\endcsname{$-$13.2}
\expandafter\def\csname r@mbv2:d:l5tgthit:kd_4x-baseline\endcsname{$-$11.8}
\expandafter\def\csname r@mbv2:d:l5tgthit:kd_4x-baseline:abs\endcsname{11.8}
\expandafter\def\csname r@mbv2:d:l5tgthit:kd_4x-baseline:hi\endcsname{$-$3.9}
\expandafter\def\csname r@mbv2:d:l5tgthit:kd_4x-baseline:lo\endcsname{$-$19.8}
\expandafter\def\csname r@mbv2:d:l5tgthit:kd_4x-dense_small_4x\endcsname{$-$13.5}
\expandafter\def\csname r@mbv2:d:l5tgthit:kd_4x-dense_small_4x:abs\endcsname{13.5}
\expandafter\def\csname r@mbv2:d:l5tgthit:kd_4x-dense_small_4x:hi\endcsname{+6.8}
\expandafter\def\csname r@mbv2:d:l5tgthit:kd_4x-dense_small_4x:lo\endcsname{$-$33.7}
\expandafter\def\csname r@mbv2:d:l5tgthit:prune_4x-baseline\endcsname{+0.2}
\expandafter\def\csname r@mbv2:d:l5tgthit:prune_4x-baseline:abs\endcsname{0.2}
\expandafter\def\csname r@mbv2:d:l5tgthit:prune_4x-baseline:hi\endcsname{+4.8}
\expandafter\def\csname r@mbv2:d:l5tgthit:prune_4x-baseline:lo\endcsname{$-$4.4}
\expandafter\def\csname r@mbv2:d:l5tgthit:prune_4x-dense_small_4x\endcsname{$-$1.4}
\expandafter\def\csname r@mbv2:d:l5tgthit:prune_4x-dense_small_4x:abs\endcsname{1.4}
\expandafter\def\csname r@mbv2:d:l5tgthit:prune_4x-dense_small_4x:hi\endcsname{+8.8}
\expandafter\def\csname r@mbv2:d:l5tgthit:prune_4x-dense_small_4x:lo\endcsname{$-$11.7}
\expandafter\def\csname r@mbv2:d:l5tgthit:quant_4x_int8-baseline\endcsname{$-$1.8}
\expandafter\def\csname r@mbv2:d:l5tgthit:quant_4x_int8-baseline:abs\endcsname{1.8}
\expandafter\def\csname r@mbv2:d:l5tgthit:quant_4x_int8-baseline:hi\endcsname{$-$0.1}
\expandafter\def\csname r@mbv2:d:l5tgthit:quant_4x_int8-baseline:lo\endcsname{$-$3.4}
\expandafter\def\csname r@mbv2:d:l8robust:dense_small_4x-baseline\endcsname{+0.0}
\expandafter\def\csname r@mbv2:d:l8robust:dense_small_4x-baseline:abs\endcsname{0.0}
\expandafter\def\csname r@mbv2:d:l8robust:dense_small_4x-baseline:hi\endcsname{+0.0}
\expandafter\def\csname r@mbv2:d:l8robust:dense_small_4x-baseline:lo\endcsname{+0.0}
\expandafter\def\csname r@mbv2:d:l8robust:kd_4x-baseline\endcsname{+0.2}
\expandafter\def\csname r@mbv2:d:l8robust:kd_4x-baseline:abs\endcsname{0.2}
\expandafter\def\csname r@mbv2:d:l8robust:kd_4x-baseline:hi\endcsname{+0.4}
\expandafter\def\csname r@mbv2:d:l8robust:kd_4x-baseline:lo\endcsname{+0.1}
\expandafter\def\csname r@mbv2:d:l8robust:kd_4x-dense_small_4x\endcsname{+0.2}
\expandafter\def\csname r@mbv2:d:l8robust:kd_4x-dense_small_4x:abs\endcsname{0.2}
\expandafter\def\csname r@mbv2:d:l8robust:kd_4x-dense_small_4x:hi\endcsname{+0.4}
\expandafter\def\csname r@mbv2:d:l8robust:kd_4x-dense_small_4x:lo\endcsname{+0.1}
\expandafter\def\csname r@mbv2:d:l8robust:prune_4x-baseline\endcsname{+0.0}
\expandafter\def\csname r@mbv2:d:l8robust:prune_4x-baseline:abs\endcsname{0.0}
\expandafter\def\csname r@mbv2:d:l8robust:prune_4x-baseline:hi\endcsname{+0.0}
\expandafter\def\csname r@mbv2:d:l8robust:prune_4x-baseline:lo\endcsname{+0.0}
\expandafter\def\csname r@mbv2:d:l8robust:prune_4x-dense_small_4x\endcsname{+0.0}
\expandafter\def\csname r@mbv2:d:l8robust:prune_4x-dense_small_4x:abs\endcsname{0.0}
\expandafter\def\csname r@mbv2:d:l8robust:prune_4x-dense_small_4x:hi\endcsname{+0.0}
\expandafter\def\csname r@mbv2:d:l8robust:prune_4x-dense_small_4x:lo\endcsname{+0.0}
\expandafter\def\csname r@mbv2:d:l8robust:quant_4x_int8-baseline\endcsname{+0.0}
\expandafter\def\csname r@mbv2:d:l8robust:quant_4x_int8-baseline:abs\endcsname{0.0}
\expandafter\def\csname r@mbv2:d:l8robust:quant_4x_int8-baseline:hi\endcsname{+0.0}
\expandafter\def\csname r@mbv2:d:l8robust:quant_4x_int8-baseline:lo\endcsname{+0.0}
\expandafter\def\csname r@mbv2:d:l8tgthit:dense_small_4x-baseline\endcsname{+1.0}
\expandafter\def\csname r@mbv2:d:l8tgthit:dense_small_4x-baseline:abs\endcsname{1.0}
\expandafter\def\csname r@mbv2:d:l8tgthit:dense_small_4x-baseline:hi\endcsname{+5.8}
\expandafter\def\csname r@mbv2:d:l8tgthit:dense_small_4x-baseline:lo\endcsname{$-$3.9}
\expandafter\def\csname r@mbv2:d:l8tgthit:kd_4x-baseline\endcsname{$-$5.1}
\expandafter\def\csname r@mbv2:d:l8tgthit:kd_4x-baseline:abs\endcsname{5.1}
\expandafter\def\csname r@mbv2:d:l8tgthit:kd_4x-baseline:hi\endcsname{$-$1.9}
\expandafter\def\csname r@mbv2:d:l8tgthit:kd_4x-baseline:lo\endcsname{$-$8.4}
\expandafter\def\csname r@mbv2:d:l8tgthit:kd_4x-dense_small_4x\endcsname{$-$6.1}
\expandafter\def\csname r@mbv2:d:l8tgthit:kd_4x-dense_small_4x:abs\endcsname{6.1}
\expandafter\def\csname r@mbv2:d:l8tgthit:kd_4x-dense_small_4x:hi\endcsname{+1.9}
\expandafter\def\csname r@mbv2:d:l8tgthit:kd_4x-dense_small_4x:lo\endcsname{$-$14.1}
\expandafter\def\csname r@mbv2:d:l8tgthit:prune_4x-baseline\endcsname{+0.5}
\expandafter\def\csname r@mbv2:d:l8tgthit:prune_4x-baseline:abs\endcsname{0.5}
\expandafter\def\csname r@mbv2:d:l8tgthit:prune_4x-baseline:hi\endcsname{+2.4}
\expandafter\def\csname r@mbv2:d:l8tgthit:prune_4x-baseline:lo\endcsname{$-$1.4}
\expandafter\def\csname r@mbv2:d:l8tgthit:prune_4x-dense_small_4x\endcsname{$-$0.4}
\expandafter\def\csname r@mbv2:d:l8tgthit:prune_4x-dense_small_4x:abs\endcsname{0.4}
\expandafter\def\csname r@mbv2:d:l8tgthit:prune_4x-dense_small_4x:hi\endcsname{+3.7}
\expandafter\def\csname r@mbv2:d:l8tgthit:prune_4x-dense_small_4x:lo\endcsname{$-$4.6}
\expandafter\def\csname r@mbv2:d:l8tgthit:quant_4x_int8-baseline\endcsname{+0.2}
\expandafter\def\csname r@mbv2:d:l8tgthit:quant_4x_int8-baseline:abs\endcsname{0.2}
\expandafter\def\csname r@mbv2:d:l8tgthit:quant_4x_int8-baseline:hi\endcsname{+1.8}
\expandafter\def\csname r@mbv2:d:l8tgthit:quant_4x_int8-baseline:lo\endcsname{$-$1.4}
\expandafter\def\csname r@mbv2:d:noise8acc:dense_small_4x-baseline\endcsname{$-$0.2}
\expandafter\def\csname r@mbv2:d:noise8acc:dense_small_4x-baseline:abs\endcsname{0.2}
\expandafter\def\csname r@mbv2:d:noise8acc:dense_small_4x-baseline:hi\endcsname{+4.9}
\expandafter\def\csname r@mbv2:d:noise8acc:dense_small_4x-baseline:lo\endcsname{$-$5.3}
\expandafter\def\csname r@mbv2:d:noise8acc:kd_4x-baseline\endcsname{+1.9}
\expandafter\def\csname r@mbv2:d:noise8acc:kd_4x-baseline:abs\endcsname{1.9}
\expandafter\def\csname r@mbv2:d:noise8acc:kd_4x-baseline:hi\endcsname{+3.0}
\expandafter\def\csname r@mbv2:d:noise8acc:kd_4x-baseline:lo\endcsname{+0.8}
\expandafter\def\csname r@mbv2:d:noise8acc:kd_4x-dense_small_4x\endcsname{+2.1}
\expandafter\def\csname r@mbv2:d:noise8acc:kd_4x-dense_small_4x:abs\endcsname{2.1}
\expandafter\def\csname r@mbv2:d:noise8acc:kd_4x-dense_small_4x:hi\endcsname{+6.1}
\expandafter\def\csname r@mbv2:d:noise8acc:kd_4x-dense_small_4x:lo\endcsname{$-$1.9}
\expandafter\def\csname r@mbv2:d:noise8acc:prune_4x-baseline\endcsname{$-$0.1}
\expandafter\def\csname r@mbv2:d:noise8acc:prune_4x-baseline:abs\endcsname{0.1}
\expandafter\def\csname r@mbv2:d:noise8acc:prune_4x-baseline:hi\endcsname{+1.4}
\expandafter\def\csname r@mbv2:d:noise8acc:prune_4x-baseline:lo\endcsname{$-$1.7}
\expandafter\def\csname r@mbv2:d:noise8acc:prune_4x-dense_small_4x\endcsname{+0.1}
\expandafter\def\csname r@mbv2:d:noise8acc:prune_4x-dense_small_4x:abs\endcsname{0.1}
\expandafter\def\csname r@mbv2:d:noise8acc:prune_4x-dense_small_4x:hi\endcsname{+3.9}
\expandafter\def\csname r@mbv2:d:noise8acc:prune_4x-dense_small_4x:lo\endcsname{$-$3.7}
\expandafter\def\csname r@mbv2:d:noise8acc:quant_4x_int8-baseline\endcsname{$-$0.0}
\expandafter\def\csname r@mbv2:d:noise8acc:quant_4x_int8-baseline:abs\endcsname{0.0}
\expandafter\def\csname r@mbv2:d:noise8acc:quant_4x_int8-baseline:hi\endcsname{+0.3}
\expandafter\def\csname r@mbv2:d:noise8acc:quant_4x_int8-baseline:lo\endcsname{$-$0.3}
\expandafter\def\csname r@mbv2:d:tl5noisefulltocomp:kd_4x-dense_small_4x\endcsname{$-$0.9}
\expandafter\def\csname r@mbv2:d:tl5noisefulltocomp:kd_4x-dense_small_4x:abs\endcsname{0.9}
\expandafter\def\csname r@mbv2:d:tl5noisefulltocomp:kd_4x-dense_small_4x:hi\endcsname{+1.1}
\expandafter\def\csname r@mbv2:d:tl5noisefulltocomp:kd_4x-dense_small_4x:lo\endcsname{$-$2.9}
\expandafter\def\csname r@mbv2:d:tl5noisefulltocomp:prune_4x-dense_small_4x\endcsname{$-$0.3}
\expandafter\def\csname r@mbv2:d:tl5noisefulltocomp:prune_4x-dense_small_4x:abs\endcsname{0.3}
\expandafter\def\csname r@mbv2:d:tl5noisefulltocomp:prune_4x-dense_small_4x:hi\endcsname{+3.2}
\expandafter\def\csname r@mbv2:d:tl5noisefulltocomp:prune_4x-dense_small_4x:lo\endcsname{$-$3.8}
\expandafter\def\csname r@mbv2:d:tl5ratecomptofull:kd_4x-dense_small_4x\endcsname{+8.7}
\expandafter\def\csname r@mbv2:d:tl5ratecomptofull:kd_4x-dense_small_4x:abs\endcsname{8.7}
\expandafter\def\csname r@mbv2:d:tl5ratecomptofull:kd_4x-dense_small_4x:hi\endcsname{+15.8}
\expandafter\def\csname r@mbv2:d:tl5ratecomptofull:kd_4x-dense_small_4x:lo\endcsname{+1.5}
\expandafter\def\csname r@mbv2:d:tl5ratecomptofull:prune_4x-dense_small_4x\endcsname{+12.3}
\expandafter\def\csname r@mbv2:d:tl5ratecomptofull:prune_4x-dense_small_4x:abs\endcsname{12.3}
\expandafter\def\csname r@mbv2:d:tl5ratecomptofull:prune_4x-dense_small_4x:hi\endcsname{+21.8}
\expandafter\def\csname r@mbv2:d:tl5ratecomptofull:prune_4x-dense_small_4x:lo\endcsname{+2.7}
\expandafter\def\csname r@mbv2:d:tl5ratefulltocomp:kd_4x-dense_small_4x\endcsname{$-$1.3}
\expandafter\def\csname r@mbv2:d:tl5ratefulltocomp:kd_4x-dense_small_4x:abs\endcsname{1.3}
\expandafter\def\csname r@mbv2:d:tl5ratefulltocomp:kd_4x-dense_small_4x:hi\endcsname{+4.1}
\expandafter\def\csname r@mbv2:d:tl5ratefulltocomp:kd_4x-dense_small_4x:lo\endcsname{$-$6.6}
\expandafter\def\csname r@mbv2:d:tl5ratefulltocomp:prune_4x-dense_small_4x\endcsname{+10.5}
\expandafter\def\csname r@mbv2:d:tl5ratefulltocomp:prune_4x-dense_small_4x:abs\endcsname{10.5}
\expandafter\def\csname r@mbv2:d:tl5ratefulltocomp:prune_4x-dense_small_4x:hi\endcsname{+12.8}
\expandafter\def\csname r@mbv2:d:tl5ratefulltocomp:prune_4x-dense_small_4x:lo\endcsname{+8.1}
\expandafter\def\csname r@mbv2:d:tu8hitcomptofull:kd_4x-dense_small_4x\endcsname{+6.1}
\expandafter\def\csname r@mbv2:d:tu8hitcomptofull:kd_4x-dense_small_4x:abs\endcsname{6.1}
\expandafter\def\csname r@mbv2:d:tu8hitcomptofull:kd_4x-dense_small_4x:hi\endcsname{+9.9}
\expandafter\def\csname r@mbv2:d:tu8hitcomptofull:kd_4x-dense_small_4x:lo\endcsname{+2.2}
\expandafter\def\csname r@mbv2:d:tu8hitcomptofull:prune_4x-dense_small_4x\endcsname{+17.0}
\expandafter\def\csname r@mbv2:d:tu8hitcomptofull:prune_4x-dense_small_4x:abs\endcsname{17.0}
\expandafter\def\csname r@mbv2:d:tu8hitcomptofull:prune_4x-dense_small_4x:hi\endcsname{+21.5}
\expandafter\def\csname r@mbv2:d:tu8hitcomptofull:prune_4x-dense_small_4x:lo\endcsname{+12.6}
\expandafter\def\csname r@mbv2:d:tu8hitfulltocomp:kd_4x-dense_small_4x\endcsname{+2.8}
\expandafter\def\csname r@mbv2:d:tu8hitfulltocomp:kd_4x-dense_small_4x:abs\endcsname{2.8}
\expandafter\def\csname r@mbv2:d:tu8hitfulltocomp:kd_4x-dense_small_4x:hi\endcsname{+12.2}
\expandafter\def\csname r@mbv2:d:tu8hitfulltocomp:kd_4x-dense_small_4x:lo\endcsname{$-$6.7}
\expandafter\def\csname r@mbv2:d:tu8hitfulltocomp:prune_4x-dense_small_4x\endcsname{+16.1}
\expandafter\def\csname r@mbv2:d:tu8hitfulltocomp:prune_4x-dense_small_4x:abs\endcsname{16.1}
\expandafter\def\csname r@mbv2:d:tu8hitfulltocomp:prune_4x-dense_small_4x:hi\endcsname{+23.0}
\expandafter\def\csname r@mbv2:d:tu8hitfulltocomp:prune_4x-dense_small_4x:lo\endcsname{+9.2}
\expandafter\def\csname r@mbv2:d:u5acc:dense_small_4x-baseline\endcsname{$-$0.5}
\expandafter\def\csname r@mbv2:d:u5acc:dense_small_4x-baseline:abs\endcsname{0.5}
\expandafter\def\csname r@mbv2:d:u5acc:dense_small_4x-baseline:hi\endcsname{+4.5}
\expandafter\def\csname r@mbv2:d:u5acc:dense_small_4x-baseline:lo\endcsname{$-$5.5}
\expandafter\def\csname r@mbv2:d:u5acc:kd_4x-baseline\endcsname{+0.0}
\expandafter\def\csname r@mbv2:d:u5acc:kd_4x-baseline:abs\endcsname{0.0}
\expandafter\def\csname r@mbv2:d:u5acc:kd_4x-baseline:hi\endcsname{+5.2}
\expandafter\def\csname r@mbv2:d:u5acc:kd_4x-baseline:lo\endcsname{$-$5.1}
\expandafter\def\csname r@mbv2:d:u5acc:kd_4x-dense_small_4x\endcsname{+0.5}
\expandafter\def\csname r@mbv2:d:u5acc:kd_4x-dense_small_4x:abs\endcsname{0.5}
\expandafter\def\csname r@mbv2:d:u5acc:kd_4x-dense_small_4x:hi\endcsname{+10.2}
\expandafter\def\csname r@mbv2:d:u5acc:kd_4x-dense_small_4x:lo\endcsname{$-$9.1}
\expandafter\def\csname r@mbv2:d:u5acc:prune_4x-baseline\endcsname{$-$1.1}
\expandafter\def\csname r@mbv2:d:u5acc:prune_4x-baseline:abs\endcsname{1.1}
\expandafter\def\csname r@mbv2:d:u5acc:prune_4x-baseline:hi\endcsname{+4.7}
\expandafter\def\csname r@mbv2:d:u5acc:prune_4x-baseline:lo\endcsname{$-$6.8}
\expandafter\def\csname r@mbv2:d:u5acc:prune_4x-dense_small_4x\endcsname{$-$0.6}
\expandafter\def\csname r@mbv2:d:u5acc:prune_4x-dense_small_4x:abs\endcsname{0.6}
\expandafter\def\csname r@mbv2:d:u5acc:prune_4x-dense_small_4x:hi\endcsname{+7.5}
\expandafter\def\csname r@mbv2:d:u5acc:prune_4x-dense_small_4x:lo\endcsname{$-$8.6}
\expandafter\def\csname r@mbv2:d:u5acc:quant_4x_int8-baseline\endcsname{+2.1}
\expandafter\def\csname r@mbv2:d:u5acc:quant_4x_int8-baseline:abs\endcsname{2.1}
\expandafter\def\csname r@mbv2:d:u5acc:quant_4x_int8-baseline:hi\endcsname{+4.1}
\expandafter\def\csname r@mbv2:d:u5acc:quant_4x_int8-baseline:lo\endcsname{+0.2}
\expandafter\def\csname r@mbv2:d:u8acc:dense_small_4x-baseline\endcsname{$-$2.3}
\expandafter\def\csname r@mbv2:d:u8acc:dense_small_4x-baseline:abs\endcsname{2.3}
\expandafter\def\csname r@mbv2:d:u8acc:dense_small_4x-baseline:hi\endcsname{+15.2}
\expandafter\def\csname r@mbv2:d:u8acc:dense_small_4x-baseline:lo\endcsname{$-$19.8}
\expandafter\def\csname r@mbv2:d:u8acc:kd_4x-baseline\endcsname{+3.0}
\expandafter\def\csname r@mbv2:d:u8acc:kd_4x-baseline:abs\endcsname{3.0}
\expandafter\def\csname r@mbv2:d:u8acc:kd_4x-baseline:hi\endcsname{+8.8}
\expandafter\def\csname r@mbv2:d:u8acc:kd_4x-baseline:lo\endcsname{$-$2.8}
\expandafter\def\csname r@mbv2:d:u8acc:kd_4x-dense_small_4x\endcsname{+5.3}
\expandafter\def\csname r@mbv2:d:u8acc:kd_4x-dense_small_4x:abs\endcsname{5.3}
\expandafter\def\csname r@mbv2:d:u8acc:kd_4x-dense_small_4x:hi\endcsname{+28.6}
\expandafter\def\csname r@mbv2:d:u8acc:kd_4x-dense_small_4x:lo\endcsname{$-$18.0}
\expandafter\def\csname r@mbv2:d:u8acc:prune_4x-baseline\endcsname{$-$0.6}
\expandafter\def\csname r@mbv2:d:u8acc:prune_4x-baseline:abs\endcsname{0.6}
\expandafter\def\csname r@mbv2:d:u8acc:prune_4x-baseline:hi\endcsname{+2.4}
\expandafter\def\csname r@mbv2:d:u8acc:prune_4x-baseline:lo\endcsname{$-$3.6}
\expandafter\def\csname r@mbv2:d:u8acc:prune_4x-dense_small_4x\endcsname{+1.7}
\expandafter\def\csname r@mbv2:d:u8acc:prune_4x-dense_small_4x:abs\endcsname{1.7}
\expandafter\def\csname r@mbv2:d:u8acc:prune_4x-dense_small_4x:hi\endcsname{+17.3}
\expandafter\def\csname r@mbv2:d:u8acc:prune_4x-dense_small_4x:lo\endcsname{$-$13.9}
\expandafter\def\csname r@mbv2:d:u8acc:quant_4x_int8-baseline\endcsname{+3.3}
\expandafter\def\csname r@mbv2:d:u8acc:quant_4x_int8-baseline:abs\endcsname{3.3}
\expandafter\def\csname r@mbv2:d:u8acc:quant_4x_int8-baseline:hi\endcsname{+5.7}
\expandafter\def\csname r@mbv2:d:u8acc:quant_4x_int8-baseline:lo\endcsname{+0.8}
\expandafter\def\csname r@mbv2:d:u8hit:dense_small_4x-baseline\endcsname{+2.3}
\expandafter\def\csname r@mbv2:d:u8hit:dense_small_4x-baseline:abs\endcsname{2.3}
\expandafter\def\csname r@mbv2:d:u8hit:dense_small_4x-baseline:hi\endcsname{+20.0}
\expandafter\def\csname r@mbv2:d:u8hit:dense_small_4x-baseline:lo\endcsname{$-$15.5}
\expandafter\def\csname r@mbv2:d:u8hit:kd_4x-baseline\endcsname{$-$2.8}
\expandafter\def\csname r@mbv2:d:u8hit:kd_4x-baseline:abs\endcsname{2.8}
\expandafter\def\csname r@mbv2:d:u8hit:kd_4x-baseline:hi\endcsname{+3.3}
\expandafter\def\csname r@mbv2:d:u8hit:kd_4x-baseline:lo\endcsname{$-$8.9}
\expandafter\def\csname r@mbv2:d:u8hit:kd_4x-dense_small_4x\endcsname{$-$5.1}
\expandafter\def\csname r@mbv2:d:u8hit:kd_4x-dense_small_4x:abs\endcsname{5.1}
\expandafter\def\csname r@mbv2:d:u8hit:kd_4x-dense_small_4x:hi\endcsname{+18.8}
\expandafter\def\csname r@mbv2:d:u8hit:kd_4x-dense_small_4x:lo\endcsname{$-$28.9}
\expandafter\def\csname r@mbv2:d:u8hit:prune_4x-baseline\endcsname{+0.2}
\expandafter\def\csname r@mbv2:d:u8hit:prune_4x-baseline:abs\endcsname{0.2}
\expandafter\def\csname r@mbv2:d:u8hit:prune_4x-baseline:hi\endcsname{+5.3}
\expandafter\def\csname r@mbv2:d:u8hit:prune_4x-baseline:lo\endcsname{$-$4.8}
\expandafter\def\csname r@mbv2:d:u8hit:prune_4x-dense_small_4x\endcsname{$-$2.0}
\expandafter\def\csname r@mbv2:d:u8hit:prune_4x-dense_small_4x:abs\endcsname{2.0}
\expandafter\def\csname r@mbv2:d:u8hit:prune_4x-dense_small_4x:hi\endcsname{+10.9}
\expandafter\def\csname r@mbv2:d:u8hit:prune_4x-dense_small_4x:lo\endcsname{$-$14.9}
\expandafter\def\csname r@mbv2:d:u8hit:quant_4x_int8-baseline\endcsname{$-$2.7}
\expandafter\def\csname r@mbv2:d:u8hit:quant_4x_int8-baseline:abs\endcsname{2.7}
\expandafter\def\csname r@mbv2:d:u8hit:quant_4x_int8-baseline:hi\endcsname{$-$0.3}
\expandafter\def\csname r@mbv2:d:u8hit:quant_4x_int8-baseline:lo\endcsname{$-$5.0}
\expandafter\def\csname r@mbv2:defclean:baseline\endcsname{93.3}
\expandafter\def\csname r@mbv2:defclean:baseline:sd\endcsname{0.1}
\expandafter\def\csname r@mbv2:defclean:dense_small_4x\endcsname{91.7}
\expandafter\def\csname r@mbv2:defclean:dense_small_4x:sd\endcsname{0.2}
\expandafter\def\csname r@mbv2:defclean:kd_4x\endcsname{93.3}
\expandafter\def\csname r@mbv2:defclean:kd_4x:sd\endcsname{0.1}
\expandafter\def\csname r@mbv2:defclean:prune_4x\endcsname{93.5}
\expandafter\def\csname r@mbv2:defclean:prune_4x:sd\endcsname{0.2}
\expandafter\def\csname r@mbv2:defclean:quant_4x_int8\endcsname{93.3}
\expandafter\def\csname r@mbv2:defclean:quant_4x_int8:sd\endcsname{0.1}
\expandafter\def\csname r@mbv2:l5robust:baseline\endcsname{7.4}
\expandafter\def\csname r@mbv2:l5robust:baseline:sd\endcsname{1.5}
\expandafter\def\csname r@mbv2:l5robust:dense_small_4x\endcsname{5.6}
\expandafter\def\csname r@mbv2:l5robust:dense_small_4x:sd\endcsname{1.0}
\expandafter\def\csname r@mbv2:l5robust:kd_4x\endcsname{11.4}
\expandafter\def\csname r@mbv2:l5robust:kd_4x:sd\endcsname{3.0}
\expandafter\def\csname r@mbv2:l5robust:prune_4x\endcsname{7.0}
\expandafter\def\csname r@mbv2:l5robust:prune_4x:sd\endcsname{1.0}
\expandafter\def\csname r@mbv2:l5robust:quant_4x_int8\endcsname{7.5}
\expandafter\def\csname r@mbv2:l5robust:quant_4x_int8:sd\endcsname{1.0}
\expandafter\def\csname r@mbv2:l5tgthit:baseline\endcsname{56.3}
\expandafter\def\csname r@mbv2:l5tgthit:baseline:sd\endcsname{1.8}
\expandafter\def\csname r@mbv2:l5tgthit:dense_small_4x\endcsname{57.9}
\expandafter\def\csname r@mbv2:l5tgthit:dense_small_4x:sd\endcsname{5.3}
\expandafter\def\csname r@mbv2:l5tgthit:kd_4x\endcsname{44.5}
\expandafter\def\csname r@mbv2:l5tgthit:kd_4x:sd\endcsname{5.0}
\expandafter\def\csname r@mbv2:l5tgthit:prune_4x\endcsname{56.5}
\expandafter\def\csname r@mbv2:l5tgthit:prune_4x:sd\endcsname{1.8}
\expandafter\def\csname r@mbv2:l5tgthit:quant_4x_int8\endcsname{54.5}
\expandafter\def\csname r@mbv2:l5tgthit:quant_4x_int8:sd\endcsname{1.2}
\expandafter\def\csname r@mbv2:l8robust:baseline\endcsname{0.0}
\expandafter\def\csname r@mbv2:l8robust:baseline:sd\endcsname{0.0}
\expandafter\def\csname r@mbv2:l8robust:dense_small_4x\endcsname{0.0}
\expandafter\def\csname r@mbv2:l8robust:dense_small_4x:sd\endcsname{0.0}
\expandafter\def\csname r@mbv2:l8robust:kd_4x\endcsname{0.2}
\expandafter\def\csname r@mbv2:l8robust:kd_4x:sd\endcsname{0.1}
\expandafter\def\csname r@mbv2:l8robust:prune_4x\endcsname{0.0}
\expandafter\def\csname r@mbv2:l8robust:prune_4x:sd\endcsname{0.0}
\expandafter\def\csname r@mbv2:l8robust:quant_4x_int8\endcsname{0.0}
\expandafter\def\csname r@mbv2:l8robust:quant_4x_int8:sd\endcsname{0.0}
\expandafter\def\csname r@mbv2:l8tgthit:baseline\endcsname{96.1}
\expandafter\def\csname r@mbv2:l8tgthit:baseline:sd\endcsname{0.5}
\expandafter\def\csname r@mbv2:l8tgthit:dense_small_4x\endcsname{97.1}
\expandafter\def\csname r@mbv2:l8tgthit:dense_small_4x:sd\endcsname{1.6}
\expandafter\def\csname r@mbv2:l8tgthit:kd_4x\endcsname{91.0}
\expandafter\def\csname r@mbv2:l8tgthit:kd_4x:sd\endcsname{1.6}
\expandafter\def\csname r@mbv2:l8tgthit:prune_4x\endcsname{96.7}
\expandafter\def\csname r@mbv2:l8tgthit:prune_4x:sd\endcsname{0.3}
\expandafter\def\csname r@mbv2:l8tgthit:quant_4x_int8\endcsname{96.3}
\expandafter\def\csname r@mbv2:l8tgthit:quant_4x_int8:sd\endcsname{0.4}
\expandafter\def\csname r@mbv2:noise8acc:baseline\endcsname{81.4}
\expandafter\def\csname r@mbv2:noise8acc:baseline:sd\endcsname{1.6}
\expandafter\def\csname r@mbv2:noise8acc:dense_small_4x\endcsname{81.2}
\expandafter\def\csname r@mbv2:noise8acc:dense_small_4x:sd\endcsname{0.5}
\expandafter\def\csname r@mbv2:noise8acc:kd_4x\endcsname{83.4}
\expandafter\def\csname r@mbv2:noise8acc:kd_4x:sd\endcsname{1.1}
\expandafter\def\csname r@mbv2:noise8acc:prune_4x\endcsname{81.3}
\expandafter\def\csname r@mbv2:noise8acc:prune_4x:sd\endcsname{1.0}
\expandafter\def\csname r@mbv2:noise8acc:quant_4x_int8\endcsname{81.4}
\expandafter\def\csname r@mbv2:noise8acc:quant_4x_int8:sd\endcsname{1.6}
\expandafter\def\csname r@mbv2:nseeds\endcsname{3}
\expandafter\def\csname r@mbv2:prop:defended:cleanaccsubset:baseline\endcsname{0.939}
\expandafter\def\csname r@mbv2:prop:defended:cleanaccsubset:dense_small_4x\endcsname{0.922}
\expandafter\def\csname r@mbv2:prop:defended:cleanaccsubset:kd_4x\endcsname{0.940}
\expandafter\def\csname r@mbv2:prop:defended:cleanaccsubset:prune_4x\endcsname{0.939}
\expandafter\def\csname r@mbv2:prop:defended:cleanaccsubset:quant_4x_int8\endcsname{0.936}
\expandafter\def\csname r@mbv2:prop:defended:occgrey8allpos:baseline\endcsname{0.777}
\expandafter\def\csname r@mbv2:prop:defended:occgrey8allpos:dense_small_4x\endcsname{0.750}
\expandafter\def\csname r@mbv2:prop:defended:occgrey8allpos:kd_4x\endcsname{0.793}
\expandafter\def\csname r@mbv2:prop:defended:occgrey8allpos:prune_4x\endcsname{0.783}
\expandafter\def\csname r@mbv2:prop:defended:occgrey8allpos:quant_4x_int8\endcsname{0.778}
\expandafter\def\csname r@mbv2:prop:defended:occnoise8mean:baseline\endcsname{0.831}
\expandafter\def\csname r@mbv2:prop:defended:occnoise8mean:dense_small_4x\endcsname{0.834}
\expandafter\def\csname r@mbv2:prop:defended:occnoise8mean:kd_4x\endcsname{0.855}
\expandafter\def\csname r@mbv2:prop:defended:occnoise8mean:prune_4x\endcsname{0.837}
\expandafter\def\csname r@mbv2:prop:defended:occnoise8mean:quant_4x_int8\endcsname{0.835}
\expandafter\def\csname r@mbv2:prop:vanilla:cleanaccsubset:baseline\endcsname{0.933}
\expandafter\def\csname r@mbv2:prop:vanilla:cleanaccsubset:dense_small_4x\endcsname{0.922}
\expandafter\def\csname r@mbv2:prop:vanilla:cleanaccsubset:kd_4x\endcsname{0.936}
\expandafter\def\csname r@mbv2:prop:vanilla:cleanaccsubset:prune_4x\endcsname{0.939}
\expandafter\def\csname r@mbv2:prop:vanilla:cleanaccsubset:quant_4x_int8\endcsname{0.934}
\expandafter\def\csname r@mbv2:prop:vanilla:occgrey8allpos:baseline\endcsname{0.449}
\expandafter\def\csname r@mbv2:prop:vanilla:occgrey8allpos:dense_small_4x\endcsname{0.415}
\expandafter\def\csname r@mbv2:prop:vanilla:occgrey8allpos:kd_4x\endcsname{0.502}
\expandafter\def\csname r@mbv2:prop:vanilla:occgrey8allpos:prune_4x\endcsname{0.459}
\expandafter\def\csname r@mbv2:prop:vanilla:occgrey8allpos:quant_4x_int8\endcsname{0.451}
\expandafter\def\csname r@mbv2:prop:vanilla:occnoise8mean:baseline\endcsname{0.837}
\expandafter\def\csname r@mbv2:prop:vanilla:occnoise8mean:dense_small_4x\endcsname{0.827}
\expandafter\def\csname r@mbv2:prop:vanilla:occnoise8mean:kd_4x\endcsname{0.850}
\expandafter\def\csname r@mbv2:prop:vanilla:occnoise8mean:prune_4x\endcsname{0.837}
\expandafter\def\csname r@mbv2:prop:vanilla:occnoise8mean:quant_4x_int8\endcsname{0.837}
\expandafter\def\csname r@mbv2:tl5noisefulltocomp:dense_small_4x\endcsname{8.2}
\expandafter\def\csname r@mbv2:tl5noisefulltocomp:dense_small_4x:sd\endcsname{0.5}
\expandafter\def\csname r@mbv2:tl5noisefulltocomp:kd_4x\endcsname{7.3}
\expandafter\def\csname r@mbv2:tl5noisefulltocomp:kd_4x:sd\endcsname{0.9}
\expandafter\def\csname r@mbv2:tl5noisefulltocomp:prune_4x\endcsname{7.9}
\expandafter\def\csname r@mbv2:tl5noisefulltocomp:prune_4x:sd\endcsname{1.4}
\expandafter\def\csname r@mbv2:tl5noisefulltocomp:quant_4x_int8\endcsname{8.2}
\expandafter\def\csname r@mbv2:tl5noisefulltocomp:quant_4x_int8:sd\endcsname{0.8}
\expandafter\def\csname r@mbv2:tl5ratecomptofull:dense_small_4x\endcsname{9.8}
\expandafter\def\csname r@mbv2:tl5ratecomptofull:dense_small_4x:sd\endcsname{1.7}
\expandafter\def\csname r@mbv2:tl5ratecomptofull:kd_4x\endcsname{18.4}
\expandafter\def\csname r@mbv2:tl5ratecomptofull:kd_4x:sd\endcsname{2.1}
\expandafter\def\csname r@mbv2:tl5ratecomptofull:prune_4x\endcsname{22.0}
\expandafter\def\csname r@mbv2:tl5ratecomptofull:prune_4x:sd\endcsname{3.8}
\expandafter\def\csname r@mbv2:tl5ratecomptofull:quant_4x_int8\endcsname{78.0}
\expandafter\def\csname r@mbv2:tl5ratecomptofull:quant_4x_int8:sd\endcsname{6.3}
\expandafter\def\csname r@mbv2:tl5ratefulltocomp:dense_small_4x\endcsname{12.9}
\expandafter\def\csname r@mbv2:tl5ratefulltocomp:dense_small_4x:sd\endcsname{1.5}
\expandafter\def\csname r@mbv2:tl5ratefulltocomp:kd_4x\endcsname{11.6}
\expandafter\def\csname r@mbv2:tl5ratefulltocomp:kd_4x:sd\endcsname{2.3}
\expandafter\def\csname r@mbv2:tl5ratefulltocomp:prune_4x\endcsname{23.3}
\expandafter\def\csname r@mbv2:tl5ratefulltocomp:prune_4x:sd\endcsname{2.5}
\expandafter\def\csname r@mbv2:tl5ratefulltocomp:quant_4x_int8\endcsname{51.9}
\expandafter\def\csname r@mbv2:tl5ratefulltocomp:quant_4x_int8:sd\endcsname{4.5}
\expandafter\def\csname r@mbv2:tu8hitcomptofull:dense_small_4x\endcsname{9.3}
\expandafter\def\csname r@mbv2:tu8hitcomptofull:dense_small_4x:sd\endcsname{1.2}
\expandafter\def\csname r@mbv2:tu8hitcomptofull:kd_4x\endcsname{15.4}
\expandafter\def\csname r@mbv2:tu8hitcomptofull:kd_4x:sd\endcsname{0.4}
\expandafter\def\csname r@mbv2:tu8hitcomptofull:prune_4x\endcsname{26.4}
\expandafter\def\csname r@mbv2:tu8hitcomptofull:prune_4x:sd\endcsname{0.6}
\expandafter\def\csname r@mbv2:tu8hitcomptofull:quant_4x_int8\endcsname{32.4}
\expandafter\def\csname r@mbv2:tu8hitcomptofull:quant_4x_int8:sd\endcsname{1.3}
\expandafter\def\csname r@mbv2:tu8hitfulltocomp:dense_small_4x\endcsname{10.6}
\expandafter\def\csname r@mbv2:tu8hitfulltocomp:dense_small_4x:sd\endcsname{2.6}
\expandafter\def\csname r@mbv2:tu8hitfulltocomp:kd_4x\endcsname{13.3}
\expandafter\def\csname r@mbv2:tu8hitfulltocomp:kd_4x:sd\endcsname{1.4}
\expandafter\def\csname r@mbv2:tu8hitfulltocomp:prune_4x\endcsname{26.7}
\expandafter\def\csname r@mbv2:tu8hitfulltocomp:prune_4x:sd\endcsname{2.4}
\expandafter\def\csname r@mbv2:tu8hitfulltocomp:quant_4x_int8\endcsname{27.6}
\expandafter\def\csname r@mbv2:tu8hitfulltocomp:quant_4x_int8:sd\endcsname{1.8}
\expandafter\def\csname r@mbv2:u5acc:baseline\endcsname{78.2}
\expandafter\def\csname r@mbv2:u5acc:baseline:sd\endcsname{1.4}
\expandafter\def\csname r@mbv2:u5acc:dense_small_4x\endcsname{77.7}
\expandafter\def\csname r@mbv2:u5acc:dense_small_4x:sd\endcsname{0.6}
\expandafter\def\csname r@mbv2:u5acc:kd_4x\endcsname{78.3}
\expandafter\def\csname r@mbv2:u5acc:kd_4x:sd\endcsname{3.4}
\expandafter\def\csname r@mbv2:u5acc:prune_4x\endcsname{77.2}
\expandafter\def\csname r@mbv2:u5acc:prune_4x:sd\endcsname{3.0}
\expandafter\def\csname r@mbv2:u5acc:quant_4x_int8\endcsname{80.4}
\expandafter\def\csname r@mbv2:u5acc:quant_4x_int8:sd\endcsname{0.8}
\expandafter\def\csname r@mbv2:u8acc:baseline\endcsname{59.3}
\expandafter\def\csname r@mbv2:u8acc:baseline:sd\endcsname{2.3}
\expandafter\def\csname r@mbv2:u8acc:dense_small_4x\endcsname{57.0}
\expandafter\def\csname r@mbv2:u8acc:dense_small_4x:sd\endcsname{5.4}
\expandafter\def\csname r@mbv2:u8acc:kd_4x\endcsname{62.3}
\expandafter\def\csname r@mbv2:u8acc:kd_4x:sd\endcsname{4.4}
\expandafter\def\csname r@mbv2:u8acc:prune_4x\endcsname{58.7}
\expandafter\def\csname r@mbv2:u8acc:prune_4x:sd\endcsname{2.5}
\expandafter\def\csname r@mbv2:u8acc:quant_4x_int8\endcsname{62.6}
\expandafter\def\csname r@mbv2:u8acc:quant_4x_int8:sd\endcsname{1.6}
\expandafter\def\csname r@mbv2:u8hit:baseline\endcsname{33.0}
\expandafter\def\csname r@mbv2:u8hit:baseline:sd\endcsname{1.1}
\expandafter\def\csname r@mbv2:u8hit:dense_small_4x\endcsname{35.3}
\expandafter\def\csname r@mbv2:u8hit:dense_small_4x:sd\endcsname{7.2}
\expandafter\def\csname r@mbv2:u8hit:kd_4x\endcsname{30.2}
\expandafter\def\csname r@mbv2:u8hit:kd_4x:sd\endcsname{2.8}
\expandafter\def\csname r@mbv2:u8hit:prune_4x\endcsname{33.2}
\expandafter\def\csname r@mbv2:u8hit:prune_4x:sd\endcsname{2.5}
\expandafter\def\csname r@mbv2:u8hit:quant_4x_int8\endcsname{30.3}
\expandafter\def\csname r@mbv2:u8hit:quant_4x_int8:sd\endcsname{1.3}
\expandafter\def\csname r@mbv2:why:defended:cleanaccsubset:cert5def\endcsname{+0.56}
\expandafter\def\csname r@mbv2:why:defended:cleanaccsubset:cert5def:hi\endcsname{+0.73}
\expandafter\def\csname r@mbv2:why:defended:cleanaccsubset:cert5def:lo\endcsname{$-$0.11}
\expandafter\def\csname r@mbv2:why:defended:cleanaccsubset:cert8def\endcsname{+0.59}
\expandafter\def\csname r@mbv2:why:defended:cleanaccsubset:cert8def:hi\endcsname{+0.77}
\expandafter\def\csname r@mbv2:why:defended:cleanaccsubset:cert8def:lo\endcsname{+0.01}
\expandafter\def\csname r@mbv2:why:defended:gradconc8:cert5def\endcsname{+0.06}
\expandafter\def\csname r@mbv2:why:defended:gradconc8:cert5def:hi\endcsname{+0.82}
\expandafter\def\csname r@mbv2:why:defended:gradconc8:cert5def:lo\endcsname{$-$0.75}
\expandafter\def\csname r@mbv2:why:defended:gradconc8:cert5def:p\endcsname{+0.01}
\expandafter\def\csname r@mbv2:why:defended:gradconc8:cert8def\endcsname{$-$0.04}
\expandafter\def\csname r@mbv2:why:defended:gradconc8:cert8def:hi\endcsname{+0.62}
\expandafter\def\csname r@mbv2:why:defended:gradconc8:cert8def:lo\endcsname{$-$0.96}
\expandafter\def\csname r@mbv2:why:defended:gradconc8:cert8def:p\endcsname{$-$0.13}
\expandafter\def\csname r@mbv2:why:defended:gradl2mean:cert5def\endcsname{$-$0.43}
\expandafter\def\csname r@mbv2:why:defended:gradl2mean:cert5def:hi\endcsname{+0.30}
\expandafter\def\csname r@mbv2:why:defended:gradl2mean:cert5def:lo\endcsname{$-$0.65}
\expandafter\def\csname r@mbv2:why:defended:gradl2mean:cert5def:p\endcsname{$-$0.11}
\expandafter\def\csname r@mbv2:why:defended:gradl2mean:cert8def\endcsname{$-$0.59}
\expandafter\def\csname r@mbv2:why:defended:gradl2mean:cert8def:hi\endcsname{$-$0.03}
\expandafter\def\csname r@mbv2:why:defended:gradl2mean:cert8def:lo\endcsname{$-$0.77}
\expandafter\def\csname r@mbv2:why:defended:gradl2mean:cert8def:p\endcsname{$-$0.35}
\expandafter\def\csname r@mbv2:why:defended:marginmedian:cert5def\endcsname{+0.77}
\expandafter\def\csname r@mbv2:why:defended:marginmedian:cert5def:hi\endcsname{+0.99}
\expandafter\def\csname r@mbv2:why:defended:marginmedian:cert5def:lo\endcsname{$-$0.11}
\expandafter\def\csname r@mbv2:why:defended:marginmedian:cert5def:p\endcsname{+0.68}
\expandafter\def\csname r@mbv2:why:defended:marginmedian:cert8def\endcsname{+0.57}
\expandafter\def\csname r@mbv2:why:defended:marginmedian:cert8def:hi\endcsname{+0.94}
\expandafter\def\csname r@mbv2:why:defended:marginmedian:cert8def:lo\endcsname{$-$0.34}
\expandafter\def\csname r@mbv2:why:defended:marginmedian:cert8def:p\endcsname{+0.39}
\expandafter\def\csname r@mbv2:why:defended:occgrey8allpos:cert5def\endcsname{+0.79}
\expandafter\def\csname r@mbv2:why:defended:occgrey8allpos:cert5def:hi\endcsname{+0.99}
\expandafter\def\csname r@mbv2:why:defended:occgrey8allpos:cert5def:lo\endcsname{$-$0.22}
\expandafter\def\csname r@mbv2:why:defended:occgrey8allpos:cert5def:p\endcsname{+0.68}
\expandafter\def\csname r@mbv2:why:defended:occgrey8allpos:cert8def\endcsname{+0.94}
\expandafter\def\csname r@mbv2:why:defended:occgrey8allpos:cert8def:hi\endcsname{+1.00}
\expandafter\def\csname r@mbv2:why:defended:occgrey8allpos:cert8def:lo\endcsname{+0.70}
\expandafter\def\csname r@mbv2:why:defended:occgrey8allpos:cert8def:p\endcsname{+0.90}
\expandafter\def\csname r@mbv2:why:defended:occnoise8mean:cert5def\endcsname{+0.41}
\expandafter\def\csname r@mbv2:why:defended:occnoise8mean:cert5def:hi\endcsname{+0.72}
\expandafter\def\csname r@mbv2:why:defended:occnoise8mean:cert5def:lo\endcsname{$-$0.48}
\expandafter\def\csname r@mbv2:why:defended:occnoise8mean:cert5def:p\endcsname{+0.29}
\expandafter\def\csname r@mbv2:why:defended:occnoise8mean:cert8def\endcsname{+0.61}
\expandafter\def\csname r@mbv2:why:defended:occnoise8mean:cert8def:hi\endcsname{+0.87}
\expandafter\def\csname r@mbv2:why:defended:occnoise8mean:cert8def:lo\endcsname{$-$0.00}
\expandafter\def\csname r@mbv2:why:defended:occnoise8mean:cert8def:p\endcsname{+0.54}
\expandafter\def\csname r@mbv2:why:vanilla:cleanaccsubset:l5robust\endcsname{+0.31}
\expandafter\def\csname r@mbv2:why:vanilla:cleanaccsubset:l5robust:hi\endcsname{+0.70}
\expandafter\def\csname r@mbv2:why:vanilla:cleanaccsubset:l5robust:lo\endcsname{$-$0.36}
\expandafter\def\csname r@mbv2:why:vanilla:cleanaccsubset:u8acc\endcsname{+0.14}
\expandafter\def\csname r@mbv2:why:vanilla:cleanaccsubset:u8acc:hi\endcsname{+0.70}
\expandafter\def\csname r@mbv2:why:vanilla:cleanaccsubset:u8acc:lo\endcsname{$-$0.45}
\expandafter\def\csname r@mbv2:why:vanilla:gradconc8:l5robust\endcsname{+0.21}
\expandafter\def\csname r@mbv2:why:vanilla:gradconc8:l5robust:hi\endcsname{+0.85}
\expandafter\def\csname r@mbv2:why:vanilla:gradconc8:l5robust:lo\endcsname{$-$0.78}
\expandafter\def\csname r@mbv2:why:vanilla:gradconc8:l5robust:p\endcsname{+0.25}
\expandafter\def\csname r@mbv2:why:vanilla:gradconc8:u8acc\endcsname{+0.18}
\expandafter\def\csname r@mbv2:why:vanilla:gradconc8:u8acc:hi\endcsname{+0.76}
\expandafter\def\csname r@mbv2:why:vanilla:gradconc8:u8acc:lo\endcsname{$-$0.46}
\expandafter\def\csname r@mbv2:why:vanilla:gradconc8:u8acc:p\endcsname{+0.19}
\expandafter\def\csname r@mbv2:why:vanilla:gradl2mean:l5robust\endcsname{$-$0.54}
\expandafter\def\csname r@mbv2:why:vanilla:gradl2mean:l5robust:hi\endcsname{+0.34}
\expandafter\def\csname r@mbv2:why:vanilla:gradl2mean:l5robust:lo\endcsname{$-$0.80}
\expandafter\def\csname r@mbv2:why:vanilla:gradl2mean:l5robust:p\endcsname{$-$0.52}
\expandafter\def\csname r@mbv2:why:vanilla:gradl2mean:u8acc\endcsname{$-$0.29}
\expandafter\def\csname r@mbv2:why:vanilla:gradl2mean:u8acc:hi\endcsname{+0.28}
\expandafter\def\csname r@mbv2:why:vanilla:gradl2mean:u8acc:lo\endcsname{$-$0.76}
\expandafter\def\csname r@mbv2:why:vanilla:gradl2mean:u8acc:p\endcsname{$-$0.30}
\expandafter\def\csname r@mbv2:why:vanilla:marginmedian:l5robust\endcsname{+0.82}
\expandafter\def\csname r@mbv2:why:vanilla:marginmedian:l5robust:hi\endcsname{+0.95}
\expandafter\def\csname r@mbv2:why:vanilla:marginmedian:l5robust:lo\endcsname{+0.46}
\expandafter\def\csname r@mbv2:why:vanilla:marginmedian:l5robust:p\endcsname{+0.80}
\expandafter\def\csname r@mbv2:why:vanilla:marginmedian:u8acc\endcsname{+0.41}
\expandafter\def\csname r@mbv2:why:vanilla:marginmedian:u8acc:hi\endcsname{+0.80}
\expandafter\def\csname r@mbv2:why:vanilla:marginmedian:u8acc:lo\endcsname{$-$0.10}
\expandafter\def\csname r@mbv2:why:vanilla:marginmedian:u8acc:p\endcsname{+0.39}
\expandafter\def\csname r@mbv2:why:vanilla:occgrey8allpos:l5robust\endcsname{+0.87}
\expandafter\def\csname r@mbv2:why:vanilla:occgrey8allpos:l5robust:hi\endcsname{+0.95}
\expandafter\def\csname r@mbv2:why:vanilla:occgrey8allpos:l5robust:lo\endcsname{+0.48}
\expandafter\def\csname r@mbv2:why:vanilla:occgrey8allpos:l5robust:p\endcsname{+0.86}
\expandafter\def\csname r@mbv2:why:vanilla:occgrey8allpos:u8acc\endcsname{+0.42}
\expandafter\def\csname r@mbv2:why:vanilla:occgrey8allpos:u8acc:hi\endcsname{+0.65}
\expandafter\def\csname r@mbv2:why:vanilla:occgrey8allpos:u8acc:lo\endcsname{$-$0.15}
\expandafter\def\csname r@mbv2:why:vanilla:occgrey8allpos:u8acc:p\endcsname{+0.40}
\expandafter\def\csname r@mbv2:why:vanilla:occnoise8mean:l5robust\endcsname{+0.77}
\expandafter\def\csname r@mbv2:why:vanilla:occnoise8mean:l5robust:hi\endcsname{+0.84}
\expandafter\def\csname r@mbv2:why:vanilla:occnoise8mean:l5robust:lo\endcsname{+0.42}
\expandafter\def\csname r@mbv2:why:vanilla:occnoise8mean:l5robust:p\endcsname{+0.75}
\expandafter\def\csname r@mbv2:why:vanilla:occnoise8mean:u8acc\endcsname{+0.82}
\expandafter\def\csname r@mbv2:why:vanilla:occnoise8mean:u8acc:hi\endcsname{+1.00}
\expandafter\def\csname r@mbv2:why:vanilla:occnoise8mean:u8acc:lo\endcsname{+0.69}
\expandafter\def\csname r@mbv2:why:vanilla:occnoise8mean:u8acc:p\endcsname{+0.82}
\expandafter\def\csname r@noise8acc:baseline_resnet18\endcsname{88.2}
\expandafter\def\csname r@noise8acc:baseline_resnet18:sd\endcsname{0.6}
\expandafter\def\csname r@noise8acc:dense_small_2x\endcsname{87.6}
\expandafter\def\csname r@noise8acc:dense_small_2x:sd\endcsname{0.3}
\expandafter\def\csname r@noise8acc:dense_small_4x\endcsname{85.3}
\expandafter\def\csname r@noise8acc:dense_small_4x:sd\endcsname{0.3}
\expandafter\def\csname r@noise8acc:dense_small_8x\endcsname{84.4}
\expandafter\def\csname r@noise8acc:dense_small_8x:sd\endcsname{0.8}
\expandafter\def\csname r@noise8acc:kd_2x\endcsname{87.1}
\expandafter\def\csname r@noise8acc:kd_2x:sd\endcsname{0.9}
\expandafter\def\csname r@noise8acc:kd_4x\endcsname{86.7}
\expandafter\def\csname r@noise8acc:kd_4x:sd\endcsname{0.5}
\expandafter\def\csname r@noise8acc:kd_8x\endcsname{85.3}
\expandafter\def\csname r@noise8acc:kd_8x:sd\endcsname{0.7}
\expandafter\def\csname r@noise8acc:prune_2x\endcsname{88.2}
\expandafter\def\csname r@noise8acc:prune_2x:sd\endcsname{0.5}
\expandafter\def\csname r@noise8acc:prune_4x\endcsname{88.3}
\expandafter\def\csname r@noise8acc:prune_4x:sd\endcsname{0.6}
\expandafter\def\csname r@noise8acc:prune_8x\endcsname{88.0}
\expandafter\def\csname r@noise8acc:prune_8x:sd\endcsname{1.0}
\expandafter\def\csname r@noise8acc:quant_2x_fp16\endcsname{88.2}
\expandafter\def\csname r@noise8acc:quant_2x_fp16:sd\endcsname{0.6}
\expandafter\def\csname r@noise8acc:quant_4x_int8\endcsname{88.1}
\expandafter\def\csname r@noise8acc:quant_4x_int8:sd\endcsname{0.5}
\expandafter\def\csname r@noise8acc:quant_8x_int4\endcsname{86.6}
\expandafter\def\csname r@noise8acc:quant_8x_int4:sd\endcsname{0.5}
\expandafter\def\csname r@nonzero:baseline_resnet18\endcsname{11.17}
\expandafter\def\csname r@nonzero:dense_small_2x\endcsname{5.53}
\expandafter\def\csname r@nonzero:dense_small_4x\endcsname{2.80}
\expandafter\def\csname r@nonzero:dense_small_8x\endcsname{1.45}
\expandafter\def\csname r@nonzero:kd_2x\endcsname{5.53}
\expandafter\def\csname r@nonzero:kd_4x\endcsname{2.80}
\expandafter\def\csname r@nonzero:kd_8x\endcsname{1.45}
\expandafter\def\csname r@nonzero:prune_2x\endcsname{5.59}
\expandafter\def\csname r@nonzero:prune_4x\endcsname{2.80}
\expandafter\def\csname r@nonzero:prune_8x\endcsname{1.41}
\expandafter\def\csname r@nonzero:quant_2x_fp16\endcsname{11.17}
\expandafter\def\csname r@nonzero:quant_4x_int8\endcsname{11.17}
\expandafter\def\csname r@nonzero:quant_8x_int4\endcsname{11.17}
\expandafter\def\csname r@nseeds\endcsname{3}
\expandafter\def\csname r@physlocacc:baseline_resnet18\endcsname{61.2}
\expandafter\def\csname r@physlocacc:dense_small_4x\endcsname{56.8}
\expandafter\def\csname r@physlocacc:kd_4x\endcsname{61.5}
\expandafter\def\csname r@physlocacc:prune_4x\endcsname{63.2}
\expandafter\def\csname r@physlocacc:quant_4x_int8\endcsname{63.3}
\expandafter\def\csname r@physlochit:baseline_resnet18\endcsname{35.3}
\expandafter\def\csname r@physlochit:dense_small_4x\endcsname{37.5}
\expandafter\def\csname r@physlochit:kd_4x\endcsname{35.2}
\expandafter\def\csname r@physlochit:prune_4x\endcsname{34.3}
\expandafter\def\csname r@physlochit:quant_4x_int8\endcsname{33.7}
\expandafter\def\csname r@physphysacc:baseline_resnet18\endcsname{71.6}
\expandafter\def\csname r@physphysacc:dense_small_4x\endcsname{69.1}
\expandafter\def\csname r@physphysacc:kd_4x\endcsname{70.1}
\expandafter\def\csname r@physphysacc:prune_4x\endcsname{70.8}
\expandafter\def\csname r@physphysacc:quant_4x_int8\endcsname{72.8}
\expandafter\def\csname r@physphyshit:baseline_resnet18\endcsname{21.2}
\expandafter\def\csname r@physphyshit:dense_small_4x\endcsname{21.9}
\expandafter\def\csname r@physphyshit:kd_4x\endcsname{22.1}
\expandafter\def\csname r@physphyshit:prune_4x\endcsname{24.6}
\expandafter\def\csname r@physphyshit:quant_4x_int8\endcsname{21.8}
\expandafter\def\csname r@prop:defended:agreetest:dense_small_2x\endcsname{0.965}
\expandafter\def\csname r@prop:defended:agreetest:dense_small_4x\endcsname{0.959}
\expandafter\def\csname r@prop:defended:agreetest:dense_small_8x\endcsname{0.954}
\expandafter\def\csname r@prop:defended:agreetest:kd_2x\endcsname{0.972}
\expandafter\def\csname r@prop:defended:agreetest:kd_4x\endcsname{0.967}
\expandafter\def\csname r@prop:defended:agreetest:kd_8x\endcsname{0.960}
\expandafter\def\csname r@prop:defended:agreetest:prune_2x\endcsname{0.977}
\expandafter\def\csname r@prop:defended:agreetest:prune_4x\endcsname{0.977}
\expandafter\def\csname r@prop:defended:agreetest:prune_8x\endcsname{0.975}
\expandafter\def\csname r@prop:defended:agreetest:quant_2x_fp16\endcsname{1.000}
\expandafter\def\csname r@prop:defended:agreetest:quant_4x_int8\endcsname{0.998}
\expandafter\def\csname r@prop:defended:agreetest:quant_8x_int4\endcsname{0.983}
\expandafter\def\csname r@prop:defended:ckapenult:dense_small_2x\endcsname{0.935}
\expandafter\def\csname r@prop:defended:ckapenult:dense_small_4x\endcsname{0.918}
\expandafter\def\csname r@prop:defended:ckapenult:dense_small_8x\endcsname{0.889}
\expandafter\def\csname r@prop:defended:ckapenult:kd_2x\endcsname{0.955}
\expandafter\def\csname r@prop:defended:ckapenult:kd_4x\endcsname{0.944}
\expandafter\def\csname r@prop:defended:ckapenult:kd_8x\endcsname{0.930}
\expandafter\def\csname r@prop:defended:ckapenult:prune_2x\endcsname{0.970}
\expandafter\def\csname r@prop:defended:ckapenult:prune_4x\endcsname{0.965}
\expandafter\def\csname r@prop:defended:ckapenult:prune_8x\endcsname{0.942}
\expandafter\def\csname r@prop:defended:ckapenult:quant_2x_fp16\endcsname{1.000}
\expandafter\def\csname r@prop:defended:ckapenult:quant_4x_int8\endcsname{1.000}
\expandafter\def\csname r@prop:defended:ckapenult:quant_8x_int4\endcsname{0.971}
\expandafter\def\csname r@prop:defended:cleanaccsubset:baseline_resnet18\endcsname{0.965}
\expandafter\def\csname r@prop:defended:cleanaccsubset:dense_small_2x\endcsname{0.961}
\expandafter\def\csname r@prop:defended:cleanaccsubset:dense_small_4x\endcsname{0.956}
\expandafter\def\csname r@prop:defended:cleanaccsubset:dense_small_8x\endcsname{0.952}
\expandafter\def\csname r@prop:defended:cleanaccsubset:kd_2x\endcsname{0.969}
\expandafter\def\csname r@prop:defended:cleanaccsubset:kd_4x\endcsname{0.966}
\expandafter\def\csname r@prop:defended:cleanaccsubset:kd_8x\endcsname{0.956}
\expandafter\def\csname r@prop:defended:cleanaccsubset:prune_2x\endcsname{0.964}
\expandafter\def\csname r@prop:defended:cleanaccsubset:prune_4x\endcsname{0.967}
\expandafter\def\csname r@prop:defended:cleanaccsubset:prune_8x\endcsname{0.964}
\expandafter\def\csname r@prop:defended:cleanaccsubset:quant_2x_fp16\endcsname{0.965}
\expandafter\def\csname r@prop:defended:cleanaccsubset:quant_4x_int8\endcsname{0.965}
\expandafter\def\csname r@prop:defended:cleanaccsubset:quant_8x_int4\endcsname{0.962}
\expandafter\def\csname r@prop:defended:gradconc5:baseline_resnet18\endcsname{0.073}
\expandafter\def\csname r@prop:defended:gradconc5:dense_small_2x\endcsname{0.073}
\expandafter\def\csname r@prop:defended:gradconc5:dense_small_4x\endcsname{0.072}
\expandafter\def\csname r@prop:defended:gradconc5:dense_small_8x\endcsname{0.072}
\expandafter\def\csname r@prop:defended:gradconc5:kd_2x\endcsname{0.073}
\expandafter\def\csname r@prop:defended:gradconc5:kd_4x\endcsname{0.074}
\expandafter\def\csname r@prop:defended:gradconc5:kd_8x\endcsname{0.073}
\expandafter\def\csname r@prop:defended:gradconc5:prune_2x\endcsname{0.073}
\expandafter\def\csname r@prop:defended:gradconc5:prune_4x\endcsname{0.073}
\expandafter\def\csname r@prop:defended:gradconc5:prune_8x\endcsname{0.073}
\expandafter\def\csname r@prop:defended:gradconc5:quant_2x_fp16\endcsname{0.073}
\expandafter\def\csname r@prop:defended:gradconc5:quant_4x_int8\endcsname{0.074}
\expandafter\def\csname r@prop:defended:gradconc5:quant_8x_int4\endcsname{0.076}
\expandafter\def\csname r@prop:defended:gradconc8:baseline_resnet18\endcsname{0.142}
\expandafter\def\csname r@prop:defended:gradconc8:dense_small_2x\endcsname{0.141}
\expandafter\def\csname r@prop:defended:gradconc8:dense_small_4x\endcsname{0.140}
\expandafter\def\csname r@prop:defended:gradconc8:dense_small_8x\endcsname{0.140}
\expandafter\def\csname r@prop:defended:gradconc8:kd_2x\endcsname{0.143}
\expandafter\def\csname r@prop:defended:gradconc8:kd_4x\endcsname{0.143}
\expandafter\def\csname r@prop:defended:gradconc8:kd_8x\endcsname{0.142}
\expandafter\def\csname r@prop:defended:gradconc8:prune_2x\endcsname{0.141}
\expandafter\def\csname r@prop:defended:gradconc8:prune_4x\endcsname{0.140}
\expandafter\def\csname r@prop:defended:gradconc8:prune_8x\endcsname{0.141}
\expandafter\def\csname r@prop:defended:gradconc8:quant_2x_fp16\endcsname{0.142}
\expandafter\def\csname r@prop:defended:gradconc8:quant_4x_int8\endcsname{0.142}
\expandafter\def\csname r@prop:defended:gradconc8:quant_8x_int4\endcsname{0.146}
\expandafter\def\csname r@prop:defended:gradcosmean:dense_small_2x\endcsname{0.235}
\expandafter\def\csname r@prop:defended:gradcosmean:dense_small_4x\endcsname{0.208}
\expandafter\def\csname r@prop:defended:gradcosmean:dense_small_8x\endcsname{0.169}
\expandafter\def\csname r@prop:defended:gradcosmean:kd_2x\endcsname{0.359}
\expandafter\def\csname r@prop:defended:gradcosmean:kd_4x\endcsname{0.292}
\expandafter\def\csname r@prop:defended:gradcosmean:kd_8x\endcsname{0.222}
\expandafter\def\csname r@prop:defended:gradcosmean:prune_2x\endcsname{0.498}
\expandafter\def\csname r@prop:defended:gradcosmean:prune_4x\endcsname{0.497}
\expandafter\def\csname r@prop:defended:gradcosmean:prune_8x\endcsname{0.441}
\expandafter\def\csname r@prop:defended:gradcosmean:quant_2x_fp16\endcsname{0.998}
\expandafter\def\csname r@prop:defended:gradcosmean:quant_4x_int8\endcsname{0.951}
\expandafter\def\csname r@prop:defended:gradcosmean:quant_8x_int4\endcsname{0.615}
\expandafter\def\csname r@prop:defended:gradl2mean:baseline_resnet18\endcsname{4.908}
\expandafter\def\csname r@prop:defended:gradl2mean:dense_small_2x\endcsname{5.331}
\expandafter\def\csname r@prop:defended:gradl2mean:dense_small_4x\endcsname{5.905}
\expandafter\def\csname r@prop:defended:gradl2mean:dense_small_8x\endcsname{6.219}
\expandafter\def\csname r@prop:defended:gradl2mean:kd_2x\endcsname{4.221}
\expandafter\def\csname r@prop:defended:gradl2mean:kd_4x\endcsname{5.956}
\expandafter\def\csname r@prop:defended:gradl2mean:kd_8x\endcsname{7.562}
\expandafter\def\csname r@prop:defended:gradl2mean:prune_2x\endcsname{4.980}
\expandafter\def\csname r@prop:defended:gradl2mean:prune_4x\endcsname{4.588}
\expandafter\def\csname r@prop:defended:gradl2mean:prune_8x\endcsname{5.384}
\expandafter\def\csname r@prop:defended:gradl2mean:quant_2x_fp16\endcsname{4.908}
\expandafter\def\csname r@prop:defended:gradl2mean:quant_4x_int8\endcsname{4.874}
\expandafter\def\csname r@prop:defended:gradl2mean:quant_8x_int4\endcsname{5.291}
\expandafter\def\csname r@prop:defended:marginmedian:baseline_resnet18\endcsname{8.497}
\expandafter\def\csname r@prop:defended:marginmedian:dense_small_2x\endcsname{8.526}
\expandafter\def\csname r@prop:defended:marginmedian:dense_small_4x\endcsname{8.443}
\expandafter\def\csname r@prop:defended:marginmedian:dense_small_8x\endcsname{8.476}
\expandafter\def\csname r@prop:defended:marginmedian:kd_2x\endcsname{8.731}
\expandafter\def\csname r@prop:defended:marginmedian:kd_4x\endcsname{8.720}
\expandafter\def\csname r@prop:defended:marginmedian:kd_8x\endcsname{8.722}
\expandafter\def\csname r@prop:defended:marginmedian:prune_2x\endcsname{8.537}
\expandafter\def\csname r@prop:defended:marginmedian:prune_4x\endcsname{8.525}
\expandafter\def\csname r@prop:defended:marginmedian:prune_8x\endcsname{8.712}
\expandafter\def\csname r@prop:defended:marginmedian:quant_2x_fp16\endcsname{8.499}
\expandafter\def\csname r@prop:defended:marginmedian:quant_4x_int8\endcsname{8.499}
\expandafter\def\csname r@prop:defended:marginmedian:quant_8x_int4\endcsname{11.471}
\expandafter\def\csname r@prop:defended:occgrey5allpos:baseline_resnet18\endcsname{0.912}
\expandafter\def\csname r@prop:defended:occgrey5allpos:dense_small_2x\endcsname{0.901}
\expandafter\def\csname r@prop:defended:occgrey5allpos:dense_small_4x\endcsname{0.889}
\expandafter\def\csname r@prop:defended:occgrey5allpos:dense_small_8x\endcsname{0.871}
\expandafter\def\csname r@prop:defended:occgrey5allpos:kd_2x\endcsname{0.916}
\expandafter\def\csname r@prop:defended:occgrey5allpos:kd_4x\endcsname{0.893}
\expandafter\def\csname r@prop:defended:occgrey5allpos:kd_8x\endcsname{0.882}
\expandafter\def\csname r@prop:defended:occgrey5allpos:prune_2x\endcsname{0.914}
\expandafter\def\csname r@prop:defended:occgrey5allpos:prune_4x\endcsname{0.915}
\expandafter\def\csname r@prop:defended:occgrey5allpos:prune_8x\endcsname{0.910}
\expandafter\def\csname r@prop:defended:occgrey5allpos:quant_2x_fp16\endcsname{0.912}
\expandafter\def\csname r@prop:defended:occgrey5allpos:quant_4x_int8\endcsname{0.913}
\expandafter\def\csname r@prop:defended:occgrey5allpos:quant_8x_int4\endcsname{0.915}
\expandafter\def\csname r@prop:defended:occgrey5mean:baseline_resnet18\endcsname{0.963}
\expandafter\def\csname r@prop:defended:occgrey5mean:dense_small_2x\endcsname{0.960}
\expandafter\def\csname r@prop:defended:occgrey5mean:dense_small_4x\endcsname{0.954}
\expandafter\def\csname r@prop:defended:occgrey5mean:dense_small_8x\endcsname{0.950}
\expandafter\def\csname r@prop:defended:occgrey5mean:kd_2x\endcsname{0.967}
\expandafter\def\csname r@prop:defended:occgrey5mean:kd_4x\endcsname{0.962}
\expandafter\def\csname r@prop:defended:occgrey5mean:kd_8x\endcsname{0.954}
\expandafter\def\csname r@prop:defended:occgrey5mean:prune_2x\endcsname{0.963}
\expandafter\def\csname r@prop:defended:occgrey5mean:prune_4x\endcsname{0.965}
\expandafter\def\csname r@prop:defended:occgrey5mean:prune_8x\endcsname{0.962}
\expandafter\def\csname r@prop:defended:occgrey5mean:quant_2x_fp16\endcsname{0.963}
\expandafter\def\csname r@prop:defended:occgrey5mean:quant_4x_int8\endcsname{0.963}
\expandafter\def\csname r@prop:defended:occgrey5mean:quant_8x_int4\endcsname{0.962}
\expandafter\def\csname r@prop:defended:occgrey8allpos:baseline_resnet18\endcsname{0.873}
\expandafter\def\csname r@prop:defended:occgrey8allpos:dense_small_2x\endcsname{0.862}
\expandafter\def\csname r@prop:defended:occgrey8allpos:dense_small_4x\endcsname{0.842}
\expandafter\def\csname r@prop:defended:occgrey8allpos:dense_small_8x\endcsname{0.819}
\expandafter\def\csname r@prop:defended:occgrey8allpos:kd_2x\endcsname{0.873}
\expandafter\def\csname r@prop:defended:occgrey8allpos:kd_4x\endcsname{0.845}
\expandafter\def\csname r@prop:defended:occgrey8allpos:kd_8x\endcsname{0.830}
\expandafter\def\csname r@prop:defended:occgrey8allpos:prune_2x\endcsname{0.870}
\expandafter\def\csname r@prop:defended:occgrey8allpos:prune_4x\endcsname{0.876}
\expandafter\def\csname r@prop:defended:occgrey8allpos:prune_8x\endcsname{0.866}
\expandafter\def\csname r@prop:defended:occgrey8allpos:quant_2x_fp16\endcsname{0.873}
\expandafter\def\csname r@prop:defended:occgrey8allpos:quant_4x_int8\endcsname{0.873}
\expandafter\def\csname r@prop:defended:occgrey8allpos:quant_8x_int4\endcsname{0.874}
\expandafter\def\csname r@prop:defended:occgrey8mean:baseline_resnet18\endcsname{0.960}
\expandafter\def\csname r@prop:defended:occgrey8mean:dense_small_2x\endcsname{0.957}
\expandafter\def\csname r@prop:defended:occgrey8mean:dense_small_4x\endcsname{0.951}
\expandafter\def\csname r@prop:defended:occgrey8mean:dense_small_8x\endcsname{0.946}
\expandafter\def\csname r@prop:defended:occgrey8mean:kd_2x\endcsname{0.963}
\expandafter\def\csname r@prop:defended:occgrey8mean:kd_4x\endcsname{0.956}
\expandafter\def\csname r@prop:defended:occgrey8mean:kd_8x\endcsname{0.950}
\expandafter\def\csname r@prop:defended:occgrey8mean:prune_2x\endcsname{0.959}
\expandafter\def\csname r@prop:defended:occgrey8mean:prune_4x\endcsname{0.962}
\expandafter\def\csname r@prop:defended:occgrey8mean:prune_8x\endcsname{0.959}
\expandafter\def\csname r@prop:defended:occgrey8mean:quant_2x_fp16\endcsname{0.960}
\expandafter\def\csname r@prop:defended:occgrey8mean:quant_4x_int8\endcsname{0.960}
\expandafter\def\csname r@prop:defended:occgrey8mean:quant_8x_int4\endcsname{0.959}
\expandafter\def\csname r@prop:defended:occnoise8mean:baseline_resnet18\endcsname{0.918}
\expandafter\def\csname r@prop:defended:occnoise8mean:dense_small_2x\endcsname{0.907}
\expandafter\def\csname r@prop:defended:occnoise8mean:dense_small_4x\endcsname{0.893}
\expandafter\def\csname r@prop:defended:occnoise8mean:dense_small_8x\endcsname{0.873}
\expandafter\def\csname r@prop:defended:occnoise8mean:kd_2x\endcsname{0.918}
\expandafter\def\csname r@prop:defended:occnoise8mean:kd_4x\endcsname{0.903}
\expandafter\def\csname r@prop:defended:occnoise8mean:kd_8x\endcsname{0.889}
\expandafter\def\csname r@prop:defended:occnoise8mean:prune_2x\endcsname{0.911}
\expandafter\def\csname r@prop:defended:occnoise8mean:prune_4x\endcsname{0.914}
\expandafter\def\csname r@prop:defended:occnoise8mean:prune_8x\endcsname{0.912}
\expandafter\def\csname r@prop:defended:occnoise8mean:quant_2x_fp16\endcsname{0.918}
\expandafter\def\csname r@prop:defended:occnoise8mean:quant_4x_int8\endcsname{0.918}
\expandafter\def\csname r@prop:defended:occnoise8mean:quant_8x_int4\endcsname{0.907}
\expandafter\def\csname r@prop:defended:occnoise8worst:baseline_resnet18\endcsname{0.803}
\expandafter\def\csname r@prop:defended:occnoise8worst:dense_small_2x\endcsname{0.792}
\expandafter\def\csname r@prop:defended:occnoise8worst:dense_small_4x\endcsname{0.772}
\expandafter\def\csname r@prop:defended:occnoise8worst:dense_small_8x\endcsname{0.752}
\expandafter\def\csname r@prop:defended:occnoise8worst:kd_2x\endcsname{0.806}
\expandafter\def\csname r@prop:defended:occnoise8worst:kd_4x\endcsname{0.783}
\expandafter\def\csname r@prop:defended:occnoise8worst:kd_8x\endcsname{0.759}
\expandafter\def\csname r@prop:defended:occnoise8worst:prune_2x\endcsname{0.797}
\expandafter\def\csname r@prop:defended:occnoise8worst:prune_4x\endcsname{0.800}
\expandafter\def\csname r@prop:defended:occnoise8worst:prune_8x\endcsname{0.795}
\expandafter\def\csname r@prop:defended:occnoise8worst:quant_2x_fp16\endcsname{0.803}
\expandafter\def\csname r@prop:defended:occnoise8worst:quant_4x_int8\endcsname{0.805}
\expandafter\def\csname r@prop:defended:occnoise8worst:quant_8x_int4\endcsname{0.778}
\expandafter\def\csname r@prop:vanilla:agreetest:dense_small_2x\endcsname{0.959}
\expandafter\def\csname r@prop:vanilla:agreetest:dense_small_4x\endcsname{0.955}
\expandafter\def\csname r@prop:vanilla:agreetest:dense_small_8x\endcsname{0.949}
\expandafter\def\csname r@prop:vanilla:agreetest:kd_2x\endcsname{0.961}
\expandafter\def\csname r@prop:vanilla:agreetest:kd_4x\endcsname{0.959}
\expandafter\def\csname r@prop:vanilla:agreetest:kd_8x\endcsname{0.951}
\expandafter\def\csname r@prop:vanilla:agreetest:prune_2x\endcsname{0.971}
\expandafter\def\csname r@prop:vanilla:agreetest:prune_4x\endcsname{0.971}
\expandafter\def\csname r@prop:vanilla:agreetest:prune_8x\endcsname{0.971}
\expandafter\def\csname r@prop:vanilla:agreetest:quant_2x_fp16\endcsname{1.000}
\expandafter\def\csname r@prop:vanilla:agreetest:quant_4x_int8\endcsname{0.998}
\expandafter\def\csname r@prop:vanilla:agreetest:quant_8x_int4\endcsname{0.979}
\expandafter\def\csname r@prop:vanilla:ckapenult:dense_small_2x\endcsname{0.957}
\expandafter\def\csname r@prop:vanilla:ckapenult:dense_small_4x\endcsname{0.945}
\expandafter\def\csname r@prop:vanilla:ckapenult:dense_small_8x\endcsname{0.913}
\expandafter\def\csname r@prop:vanilla:ckapenult:kd_2x\endcsname{0.958}
\expandafter\def\csname r@prop:vanilla:ckapenult:kd_4x\endcsname{0.953}
\expandafter\def\csname r@prop:vanilla:ckapenult:kd_8x\endcsname{0.941}
\expandafter\def\csname r@prop:vanilla:ckapenult:prune_2x\endcsname{0.980}
\expandafter\def\csname r@prop:vanilla:ckapenult:prune_4x\endcsname{0.976}
\expandafter\def\csname r@prop:vanilla:ckapenult:prune_8x\endcsname{0.957}
\expandafter\def\csname r@prop:vanilla:ckapenult:quant_2x_fp16\endcsname{1.000}
\expandafter\def\csname r@prop:vanilla:ckapenult:quant_4x_int8\endcsname{1.000}
\expandafter\def\csname r@prop:vanilla:ckapenult:quant_8x_int4\endcsname{0.986}
\expandafter\def\csname r@prop:vanilla:cleanaccsubset:baseline_resnet18\endcsname{0.956}
\expandafter\def\csname r@prop:vanilla:cleanaccsubset:dense_small_2x\endcsname{0.962}
\expandafter\def\csname r@prop:vanilla:cleanaccsubset:dense_small_4x\endcsname{0.955}
\expandafter\def\csname r@prop:vanilla:cleanaccsubset:dense_small_8x\endcsname{0.945}
\expandafter\def\csname r@prop:vanilla:cleanaccsubset:kd_2x\endcsname{0.958}
\expandafter\def\csname r@prop:vanilla:cleanaccsubset:kd_4x\endcsname{0.950}
\expandafter\def\csname r@prop:vanilla:cleanaccsubset:kd_8x\endcsname{0.947}
\expandafter\def\csname r@prop:vanilla:cleanaccsubset:prune_2x\endcsname{0.961}
\expandafter\def\csname r@prop:vanilla:cleanaccsubset:prune_4x\endcsname{0.957}
\expandafter\def\csname r@prop:vanilla:cleanaccsubset:prune_8x\endcsname{0.957}
\expandafter\def\csname r@prop:vanilla:cleanaccsubset:quant_2x_fp16\endcsname{0.956}
\expandafter\def\csname r@prop:vanilla:cleanaccsubset:quant_4x_int8\endcsname{0.956}
\expandafter\def\csname r@prop:vanilla:cleanaccsubset:quant_8x_int4\endcsname{0.955}
\expandafter\def\csname r@prop:vanilla:gradconc5:baseline_resnet18\endcsname{0.077}
\expandafter\def\csname r@prop:vanilla:gradconc5:dense_small_2x\endcsname{0.078}
\expandafter\def\csname r@prop:vanilla:gradconc5:dense_small_4x\endcsname{0.076}
\expandafter\def\csname r@prop:vanilla:gradconc5:dense_small_8x\endcsname{0.076}
\expandafter\def\csname r@prop:vanilla:gradconc5:kd_2x\endcsname{0.077}
\expandafter\def\csname r@prop:vanilla:gradconc5:kd_4x\endcsname{0.075}
\expandafter\def\csname r@prop:vanilla:gradconc5:kd_8x\endcsname{0.074}
\expandafter\def\csname r@prop:vanilla:gradconc5:prune_2x\endcsname{0.077}
\expandafter\def\csname r@prop:vanilla:gradconc5:prune_4x\endcsname{0.077}
\expandafter\def\csname r@prop:vanilla:gradconc5:prune_8x\endcsname{0.076}
\expandafter\def\csname r@prop:vanilla:gradconc5:quant_2x_fp16\endcsname{0.077}
\expandafter\def\csname r@prop:vanilla:gradconc5:quant_4x_int8\endcsname{0.077}
\expandafter\def\csname r@prop:vanilla:gradconc5:quant_8x_int4\endcsname{0.079}
\expandafter\def\csname r@prop:vanilla:gradconc8:baseline_resnet18\endcsname{0.150}
\expandafter\def\csname r@prop:vanilla:gradconc8:dense_small_2x\endcsname{0.151}
\expandafter\def\csname r@prop:vanilla:gradconc8:dense_small_4x\endcsname{0.149}
\expandafter\def\csname r@prop:vanilla:gradconc8:dense_small_8x\endcsname{0.147}
\expandafter\def\csname r@prop:vanilla:gradconc8:kd_2x\endcsname{0.150}
\expandafter\def\csname r@prop:vanilla:gradconc8:kd_4x\endcsname{0.147}
\expandafter\def\csname r@prop:vanilla:gradconc8:kd_8x\endcsname{0.144}
\expandafter\def\csname r@prop:vanilla:gradconc8:prune_2x\endcsname{0.149}
\expandafter\def\csname r@prop:vanilla:gradconc8:prune_4x\endcsname{0.150}
\expandafter\def\csname r@prop:vanilla:gradconc8:prune_8x\endcsname{0.149}
\expandafter\def\csname r@prop:vanilla:gradconc8:quant_2x_fp16\endcsname{0.150}
\expandafter\def\csname r@prop:vanilla:gradconc8:quant_4x_int8\endcsname{0.150}
\expandafter\def\csname r@prop:vanilla:gradconc8:quant_8x_int4\endcsname{0.154}
\expandafter\def\csname r@prop:vanilla:gradcosmean:dense_small_2x\endcsname{0.244}
\expandafter\def\csname r@prop:vanilla:gradcosmean:dense_small_4x\endcsname{0.220}
\expandafter\def\csname r@prop:vanilla:gradcosmean:dense_small_8x\endcsname{0.188}
\expandafter\def\csname r@prop:vanilla:gradcosmean:kd_2x\endcsname{0.305}
\expandafter\def\csname r@prop:vanilla:gradcosmean:kd_4x\endcsname{0.261}
\expandafter\def\csname r@prop:vanilla:gradcosmean:kd_8x\endcsname{0.192}
\expandafter\def\csname r@prop:vanilla:gradcosmean:prune_2x\endcsname{0.502}
\expandafter\def\csname r@prop:vanilla:gradcosmean:prune_4x\endcsname{0.499}
\expandafter\def\csname r@prop:vanilla:gradcosmean:prune_8x\endcsname{0.439}
\expandafter\def\csname r@prop:vanilla:gradcosmean:quant_2x_fp16\endcsname{0.999}
\expandafter\def\csname r@prop:vanilla:gradcosmean:quant_4x_int8\endcsname{0.966}
\expandafter\def\csname r@prop:vanilla:gradcosmean:quant_8x_int4\endcsname{0.670}
\expandafter\def\csname r@prop:vanilla:gradl2mean:baseline_resnet18\endcsname{5.711}
\expandafter\def\csname r@prop:vanilla:gradl2mean:dense_small_2x\endcsname{5.427}
\expandafter\def\csname r@prop:vanilla:gradl2mean:dense_small_4x\endcsname{6.880}
\expandafter\def\csname r@prop:vanilla:gradl2mean:dense_small_8x\endcsname{8.237}
\expandafter\def\csname r@prop:vanilla:gradl2mean:kd_2x\endcsname{7.173}
\expandafter\def\csname r@prop:vanilla:gradl2mean:kd_4x\endcsname{8.753}
\expandafter\def\csname r@prop:vanilla:gradl2mean:kd_8x\endcsname{10.200}
\expandafter\def\csname r@prop:vanilla:gradl2mean:prune_2x\endcsname{5.430}
\expandafter\def\csname r@prop:vanilla:gradl2mean:prune_4x\endcsname{5.679}
\expandafter\def\csname r@prop:vanilla:gradl2mean:prune_8x\endcsname{5.979}
\expandafter\def\csname r@prop:vanilla:gradl2mean:quant_2x_fp16\endcsname{5.703}
\expandafter\def\csname r@prop:vanilla:gradl2mean:quant_4x_int8\endcsname{5.724}
\expandafter\def\csname r@prop:vanilla:gradl2mean:quant_8x_int4\endcsname{6.550}
\expandafter\def\csname r@prop:vanilla:marginmedian:baseline_resnet18\endcsname{8.592}
\expandafter\def\csname r@prop:vanilla:marginmedian:dense_small_2x\endcsname{8.645}
\expandafter\def\csname r@prop:vanilla:marginmedian:dense_small_4x\endcsname{8.763}
\expandafter\def\csname r@prop:vanilla:marginmedian:dense_small_8x\endcsname{8.827}
\expandafter\def\csname r@prop:vanilla:marginmedian:kd_2x\endcsname{8.650}
\expandafter\def\csname r@prop:vanilla:marginmedian:kd_4x\endcsname{8.676}
\expandafter\def\csname r@prop:vanilla:marginmedian:kd_8x\endcsname{8.717}
\expandafter\def\csname r@prop:vanilla:marginmedian:prune_2x\endcsname{8.695}
\expandafter\def\csname r@prop:vanilla:marginmedian:prune_4x\endcsname{8.710}
\expandafter\def\csname r@prop:vanilla:marginmedian:prune_8x\endcsname{8.799}
\expandafter\def\csname r@prop:vanilla:marginmedian:quant_2x_fp16\endcsname{8.593}
\expandafter\def\csname r@prop:vanilla:marginmedian:quant_4x_int8\endcsname{8.595}
\expandafter\def\csname r@prop:vanilla:marginmedian:quant_8x_int4\endcsname{12.276}
\expandafter\def\csname r@prop:vanilla:occgrey5allpos:baseline_resnet18\endcsname{0.776}
\expandafter\def\csname r@prop:vanilla:occgrey5allpos:dense_small_2x\endcsname{0.765}
\expandafter\def\csname r@prop:vanilla:occgrey5allpos:dense_small_4x\endcsname{0.755}
\expandafter\def\csname r@prop:vanilla:occgrey5allpos:dense_small_8x\endcsname{0.734}
\expandafter\def\csname r@prop:vanilla:occgrey5allpos:kd_2x\endcsname{0.775}
\expandafter\def\csname r@prop:vanilla:occgrey5allpos:kd_4x\endcsname{0.766}
\expandafter\def\csname r@prop:vanilla:occgrey5allpos:kd_8x\endcsname{0.745}
\expandafter\def\csname r@prop:vanilla:occgrey5allpos:prune_2x\endcsname{0.776}
\expandafter\def\csname r@prop:vanilla:occgrey5allpos:prune_4x\endcsname{0.778}
\expandafter\def\csname r@prop:vanilla:occgrey5allpos:prune_8x\endcsname{0.767}
\expandafter\def\csname r@prop:vanilla:occgrey5allpos:quant_2x_fp16\endcsname{0.776}
\expandafter\def\csname r@prop:vanilla:occgrey5allpos:quant_4x_int8\endcsname{0.772}
\expandafter\def\csname r@prop:vanilla:occgrey5allpos:quant_8x_int4\endcsname{0.771}
\expandafter\def\csname r@prop:vanilla:occgrey5mean:baseline_resnet18\endcsname{0.947}
\expandafter\def\csname r@prop:vanilla:occgrey5mean:dense_small_2x\endcsname{0.948}
\expandafter\def\csname r@prop:vanilla:occgrey5mean:dense_small_4x\endcsname{0.941}
\expandafter\def\csname r@prop:vanilla:occgrey5mean:dense_small_8x\endcsname{0.933}
\expandafter\def\csname r@prop:vanilla:occgrey5mean:kd_2x\endcsname{0.946}
\expandafter\def\csname r@prop:vanilla:occgrey5mean:kd_4x\endcsname{0.940}
\expandafter\def\csname r@prop:vanilla:occgrey5mean:kd_8x\endcsname{0.936}
\expandafter\def\csname r@prop:vanilla:occgrey5mean:prune_2x\endcsname{0.949}
\expandafter\def\csname r@prop:vanilla:occgrey5mean:prune_4x\endcsname{0.947}
\expandafter\def\csname r@prop:vanilla:occgrey5mean:prune_8x\endcsname{0.947}
\expandafter\def\csname r@prop:vanilla:occgrey5mean:quant_2x_fp16\endcsname{0.947}
\expandafter\def\csname r@prop:vanilla:occgrey5mean:quant_4x_int8\endcsname{0.947}
\expandafter\def\csname r@prop:vanilla:occgrey5mean:quant_8x_int4\endcsname{0.944}
\expandafter\def\csname r@prop:vanilla:occgrey8allpos:baseline_resnet18\endcsname{0.537}
\expandafter\def\csname r@prop:vanilla:occgrey8allpos:dense_small_2x\endcsname{0.525}
\expandafter\def\csname r@prop:vanilla:occgrey8allpos:dense_small_4x\endcsname{0.510}
\expandafter\def\csname r@prop:vanilla:occgrey8allpos:dense_small_8x\endcsname{0.497}
\expandafter\def\csname r@prop:vanilla:occgrey8allpos:kd_2x\endcsname{0.539}
\expandafter\def\csname r@prop:vanilla:occgrey8allpos:kd_4x\endcsname{0.521}
\expandafter\def\csname r@prop:vanilla:occgrey8allpos:kd_8x\endcsname{0.491}
\expandafter\def\csname r@prop:vanilla:occgrey8allpos:prune_2x\endcsname{0.544}
\expandafter\def\csname r@prop:vanilla:occgrey8allpos:prune_4x\endcsname{0.542}
\expandafter\def\csname r@prop:vanilla:occgrey8allpos:prune_8x\endcsname{0.539}
\expandafter\def\csname r@prop:vanilla:occgrey8allpos:quant_2x_fp16\endcsname{0.537}
\expandafter\def\csname r@prop:vanilla:occgrey8allpos:quant_4x_int8\endcsname{0.537}
\expandafter\def\csname r@prop:vanilla:occgrey8allpos:quant_8x_int4\endcsname{0.535}
\expandafter\def\csname r@prop:vanilla:occgrey8mean:baseline_resnet18\endcsname{0.919}
\expandafter\def\csname r@prop:vanilla:occgrey8mean:dense_small_2x\endcsname{0.917}
\expandafter\def\csname r@prop:vanilla:occgrey8mean:dense_small_4x\endcsname{0.908}
\expandafter\def\csname r@prop:vanilla:occgrey8mean:dense_small_8x\endcsname{0.899}
\expandafter\def\csname r@prop:vanilla:occgrey8mean:kd_2x\endcsname{0.916}
\expandafter\def\csname r@prop:vanilla:occgrey8mean:kd_4x\endcsname{0.909}
\expandafter\def\csname r@prop:vanilla:occgrey8mean:kd_8x\endcsname{0.903}
\expandafter\def\csname r@prop:vanilla:occgrey8mean:prune_2x\endcsname{0.920}
\expandafter\def\csname r@prop:vanilla:occgrey8mean:prune_4x\endcsname{0.920}
\expandafter\def\csname r@prop:vanilla:occgrey8mean:prune_8x\endcsname{0.918}
\expandafter\def\csname r@prop:vanilla:occgrey8mean:quant_2x_fp16\endcsname{0.919}
\expandafter\def\csname r@prop:vanilla:occgrey8mean:quant_4x_int8\endcsname{0.919}
\expandafter\def\csname r@prop:vanilla:occgrey8mean:quant_8x_int4\endcsname{0.914}
\expandafter\def\csname r@prop:vanilla:occnoise8mean:baseline_resnet18\endcsname{0.894}
\expandafter\def\csname r@prop:vanilla:occnoise8mean:dense_small_2x\endcsname{0.883}
\expandafter\def\csname r@prop:vanilla:occnoise8mean:dense_small_4x\endcsname{0.867}
\expandafter\def\csname r@prop:vanilla:occnoise8mean:dense_small_8x\endcsname{0.858}
\expandafter\def\csname r@prop:vanilla:occnoise8mean:kd_2x\endcsname{0.883}
\expandafter\def\csname r@prop:vanilla:occnoise8mean:kd_4x\endcsname{0.875}
\expandafter\def\csname r@prop:vanilla:occnoise8mean:kd_8x\endcsname{0.864}
\expandafter\def\csname r@prop:vanilla:occnoise8mean:prune_2x\endcsname{0.895}
\expandafter\def\csname r@prop:vanilla:occnoise8mean:prune_4x\endcsname{0.895}
\expandafter\def\csname r@prop:vanilla:occnoise8mean:prune_8x\endcsname{0.892}
\expandafter\def\csname r@prop:vanilla:occnoise8mean:quant_2x_fp16\endcsname{0.894}
\expandafter\def\csname r@prop:vanilla:occnoise8mean:quant_4x_int8\endcsname{0.895}
\expandafter\def\csname r@prop:vanilla:occnoise8mean:quant_8x_int4\endcsname{0.882}
\expandafter\def\csname r@prop:vanilla:occnoise8worst:baseline_resnet18\endcsname{0.753}
\expandafter\def\csname r@prop:vanilla:occnoise8worst:dense_small_2x\endcsname{0.720}
\expandafter\def\csname r@prop:vanilla:occnoise8worst:dense_small_4x\endcsname{0.715}
\expandafter\def\csname r@prop:vanilla:occnoise8worst:dense_small_8x\endcsname{0.712}
\expandafter\def\csname r@prop:vanilla:occnoise8worst:kd_2x\endcsname{0.725}
\expandafter\def\csname r@prop:vanilla:occnoise8worst:kd_4x\endcsname{0.728}
\expandafter\def\csname r@prop:vanilla:occnoise8worst:kd_8x\endcsname{0.702}
\expandafter\def\csname r@prop:vanilla:occnoise8worst:prune_2x\endcsname{0.744}
\expandafter\def\csname r@prop:vanilla:occnoise8worst:prune_4x\endcsname{0.756}
\expandafter\def\csname r@prop:vanilla:occnoise8worst:prune_8x\endcsname{0.754}
\expandafter\def\csname r@prop:vanilla:occnoise8worst:quant_2x_fp16\endcsname{0.753}
\expandafter\def\csname r@prop:vanilla:occnoise8worst:quant_4x_int8\endcsname{0.754}
\expandafter\def\csname r@prop:vanilla:occnoise8worst:quant_8x_int4\endcsname{0.729}
\expandafter\def\csname r@ratio:baseline_resnet18\endcsname{1.00}
\expandafter\def\csname r@ratio:dense_small_2x\endcsname{2.02}
\expandafter\def\csname r@ratio:dense_small_4x\endcsname{3.99}
\expandafter\def\csname r@ratio:dense_small_8x\endcsname{7.72}
\expandafter\def\csname r@ratio:kd_2x\endcsname{2.02}
\expandafter\def\csname r@ratio:kd_4x\endcsname{3.99}
\expandafter\def\csname r@ratio:kd_8x\endcsname{7.72}
\expandafter\def\csname r@ratio:prune_2x\endcsname{1.88}
\expandafter\def\csname r@ratio:prune_4x\endcsname{3.55}
\expandafter\def\csname r@ratio:prune_8x\endcsname{6.37}
\expandafter\def\csname r@ratio:quant_2x_fp16\endcsname{2.00}
\expandafter\def\csname r@ratio:quant_4x_int8\endcsname{4.00}
\expandafter\def\csname r@ratio:quant_8x_int4\endcsname{7.98}
\expandafter\def\csname r@tl5noise:dense_small_2x\endcsname{8.0}
\expandafter\def\csname r@tl5noise:dense_small_2x:sd\endcsname{0.6}
\expandafter\def\csname r@tl5noise:dense_small_4x\endcsname{7.6}
\expandafter\def\csname r@tl5noise:dense_small_4x:sd\endcsname{1.6}
\expandafter\def\csname r@tl5noise:dense_small_8x\endcsname{8.1}
\expandafter\def\csname r@tl5noise:dense_small_8x:sd\endcsname{1.1}
\expandafter\def\csname r@tl5noise:kd_2x\endcsname{6.7}
\expandafter\def\csname r@tl5noise:kd_2x:sd\endcsname{1.0}
\expandafter\def\csname r@tl5noise:kd_4x\endcsname{7.1}
\expandafter\def\csname r@tl5noise:kd_4x:sd\endcsname{0.2}
\expandafter\def\csname r@tl5noise:kd_8x\endcsname{9.1}
\expandafter\def\csname r@tl5noise:kd_8x:sd\endcsname{1.2}
\expandafter\def\csname r@tl5noise:prune_2x\endcsname{5.5}
\expandafter\def\csname r@tl5noise:prune_2x:sd\endcsname{0.9}
\expandafter\def\csname r@tl5noise:prune_4x\endcsname{5.6}
\expandafter\def\csname r@tl5noise:prune_4x:sd\endcsname{1.1}
\expandafter\def\csname r@tl5noise:prune_8x\endcsname{5.8}
\expandafter\def\csname r@tl5noise:prune_8x:sd\endcsname{0.9}
\expandafter\def\csname r@tl5noise:quant_2x_fp16\endcsname{6.2}
\expandafter\def\csname r@tl5noise:quant_2x_fp16:sd\endcsname{0.9}
\expandafter\def\csname r@tl5noise:quant_4x_int8\endcsname{5.9}
\expandafter\def\csname r@tl5noise:quant_4x_int8:sd\endcsname{0.7}
\expandafter\def\csname r@tl5noise:quant_8x_int4\endcsname{7.1}
\expandafter\def\csname r@tl5noise:quant_8x_int4:sd\endcsname{1.1}
\expandafter\def\csname r@tl5ratecomptofull:dense_small_2x\endcsname{11.5}
\expandafter\def\csname r@tl5ratecomptofull:dense_small_2x:sd\endcsname{0.9}
\expandafter\def\csname r@tl5ratecomptofull:dense_small_4x\endcsname{9.4}
\expandafter\def\csname r@tl5ratecomptofull:dense_small_4x:sd\endcsname{1.2}
\expandafter\def\csname r@tl5ratecomptofull:dense_small_8x\endcsname{8.5}
\expandafter\def\csname r@tl5ratecomptofull:dense_small_8x:sd\endcsname{1.2}
\expandafter\def\csname r@tl5ratecomptofull:kd_2x\endcsname{14.5}
\expandafter\def\csname r@tl5ratecomptofull:kd_2x:sd\endcsname{2.4}
\expandafter\def\csname r@tl5ratecomptofull:kd_4x\endcsname{11.1}
\expandafter\def\csname r@tl5ratecomptofull:kd_4x:sd\endcsname{1.6}
\expandafter\def\csname r@tl5ratecomptofull:kd_8x\endcsname{9.7}
\expandafter\def\csname r@tl5ratecomptofull:kd_8x:sd\endcsname{1.2}
\expandafter\def\csname r@tl5ratecomptofull:prune_2x\endcsname{29.8}
\expandafter\def\csname r@tl5ratecomptofull:prune_2x:sd\endcsname{1.5}
\expandafter\def\csname r@tl5ratecomptofull:prune_4x\endcsname{28.7}
\expandafter\def\csname r@tl5ratecomptofull:prune_4x:sd\endcsname{2.6}
\expandafter\def\csname r@tl5ratecomptofull:prune_8x\endcsname{26.1}
\expandafter\def\csname r@tl5ratecomptofull:prune_8x:sd\endcsname{4.7}
\expandafter\def\csname r@tl5ratecomptofull:quant_2x_fp16\endcsname{99.1}
\expandafter\def\csname r@tl5ratecomptofull:quant_2x_fp16:sd\endcsname{0.5}
\expandafter\def\csname r@tl5ratecomptofull:quant_4x_int8\endcsname{89.5}
\expandafter\def\csname r@tl5ratecomptofull:quant_4x_int8:sd\endcsname{1.4}
\expandafter\def\csname r@tl5ratecomptofull:quant_8x_int4\endcsname{32.5}
\expandafter\def\csname r@tl5ratecomptofull:quant_8x_int4:sd\endcsname{1.2}
\expandafter\def\csname r@tl5ratefulltocomp:dense_small_2x\endcsname{17.9}
\expandafter\def\csname r@tl5ratefulltocomp:dense_small_2x:sd\endcsname{0.8}
\expandafter\def\csname r@tl5ratefulltocomp:dense_small_4x\endcsname{21.2}
\expandafter\def\csname r@tl5ratefulltocomp:dense_small_4x:sd\endcsname{2.5}
\expandafter\def\csname r@tl5ratefulltocomp:dense_small_8x\endcsname{19.5}
\expandafter\def\csname r@tl5ratefulltocomp:dense_small_8x:sd\endcsname{1.6}
\expandafter\def\csname r@tl5ratefulltocomp:kd_2x\endcsname{18.3}
\expandafter\def\csname r@tl5ratefulltocomp:kd_2x:sd\endcsname{1.0}
\expandafter\def\csname r@tl5ratefulltocomp:kd_4x\endcsname{20.6}
\expandafter\def\csname r@tl5ratefulltocomp:kd_4x:sd\endcsname{0.8}
\expandafter\def\csname r@tl5ratefulltocomp:kd_8x\endcsname{22.7}
\expandafter\def\csname r@tl5ratefulltocomp:kd_8x:sd\endcsname{1.6}
\expandafter\def\csname r@tl5ratefulltocomp:prune_2x\endcsname{23.7}
\expandafter\def\csname r@tl5ratefulltocomp:prune_2x:sd\endcsname{2.4}
\expandafter\def\csname r@tl5ratefulltocomp:prune_4x\endcsname{28.0}
\expandafter\def\csname r@tl5ratefulltocomp:prune_4x:sd\endcsname{2.9}
\expandafter\def\csname r@tl5ratefulltocomp:prune_8x\endcsname{29.8}
\expandafter\def\csname r@tl5ratefulltocomp:prune_8x:sd\endcsname{2.7}
\expandafter\def\csname r@tl5ratefulltocomp:quant_2x_fp16\endcsname{99.0}
\expandafter\def\csname r@tl5ratefulltocomp:quant_2x_fp16:sd\endcsname{0.2}
\expandafter\def\csname r@tl5ratefulltocomp:quant_4x_int8\endcsname{53.3}
\expandafter\def\csname r@tl5ratefulltocomp:quant_4x_int8:sd\endcsname{2.4}
\expandafter\def\csname r@tl5ratefulltocomp:quant_8x_int4\endcsname{45.4}
\expandafter\def\csname r@tl5ratefulltocomp:quant_8x_int4:sd\endcsname{1.9}
\expandafter\def\csname r@tu8hitcomptofull:dense_small_2x\endcsname{15.3}
\expandafter\def\csname r@tu8hitcomptofull:dense_small_2x:sd\endcsname{3.8}
\expandafter\def\csname r@tu8hitcomptofull:dense_small_4x\endcsname{13.4}
\expandafter\def\csname r@tu8hitcomptofull:dense_small_4x:sd\endcsname{3.0}
\expandafter\def\csname r@tu8hitcomptofull:dense_small_8x\endcsname{13.2}
\expandafter\def\csname r@tu8hitcomptofull:dense_small_8x:sd\endcsname{2.2}
\expandafter\def\csname r@tu8hitcomptofull:kd_2x\endcsname{18.8}
\expandafter\def\csname r@tu8hitcomptofull:kd_2x:sd\endcsname{1.9}
\expandafter\def\csname r@tu8hitcomptofull:kd_4x\endcsname{15.5}
\expandafter\def\csname r@tu8hitcomptofull:kd_4x:sd\endcsname{2.3}
\expandafter\def\csname r@tu8hitcomptofull:kd_8x\endcsname{12.7}
\expandafter\def\csname r@tu8hitcomptofull:kd_8x:sd\endcsname{1.1}
\expandafter\def\csname r@tu8hitcomptofull:prune_2x\endcsname{31.4}
\expandafter\def\csname r@tu8hitcomptofull:prune_2x:sd\endcsname{3.8}
\expandafter\def\csname r@tu8hitcomptofull:prune_4x\endcsname{31.0}
\expandafter\def\csname r@tu8hitcomptofull:prune_4x:sd\endcsname{1.8}
\expandafter\def\csname r@tu8hitcomptofull:prune_8x\endcsname{32.6}
\expandafter\def\csname r@tu8hitcomptofull:prune_8x:sd\endcsname{3.6}
\expandafter\def\csname r@tu8hitcomptofull:quant_2x_fp16\endcsname{39.1}
\expandafter\def\csname r@tu8hitcomptofull:quant_2x_fp16:sd\endcsname{3.1}
\expandafter\def\csname r@tu8hitcomptofull:quant_4x_int8\endcsname{38.1}
\expandafter\def\csname r@tu8hitcomptofull:quant_4x_int8:sd\endcsname{2.7}
\expandafter\def\csname r@tu8hitcomptofull:quant_8x_int4\endcsname{36.1}
\expandafter\def\csname r@tu8hitcomptofull:quant_8x_int4:sd\endcsname{1.7}
\expandafter\def\csname r@tu8hitfulltocomp:dense_small_2x\endcsname{19.4}
\expandafter\def\csname r@tu8hitfulltocomp:dense_small_2x:sd\endcsname{0.2}
\expandafter\def\csname r@tu8hitfulltocomp:dense_small_4x\endcsname{21.3}
\expandafter\def\csname r@tu8hitfulltocomp:dense_small_4x:sd\endcsname{3.0}
\expandafter\def\csname r@tu8hitfulltocomp:dense_small_8x\endcsname{17.8}
\expandafter\def\csname r@tu8hitfulltocomp:dense_small_8x:sd\endcsname{1.9}
\expandafter\def\csname r@tu8hitfulltocomp:kd_2x\endcsname{19.5}
\expandafter\def\csname r@tu8hitfulltocomp:kd_2x:sd\endcsname{2.2}
\expandafter\def\csname r@tu8hitfulltocomp:kd_4x\endcsname{19.8}
\expandafter\def\csname r@tu8hitfulltocomp:kd_4x:sd\endcsname{1.6}
\expandafter\def\csname r@tu8hitfulltocomp:kd_8x\endcsname{16.8}
\expandafter\def\csname r@tu8hitfulltocomp:kd_8x:sd\endcsname{1.8}
\expandafter\def\csname r@tu8hitfulltocomp:prune_2x\endcsname{29.2}
\expandafter\def\csname r@tu8hitfulltocomp:prune_2x:sd\endcsname{2.7}
\expandafter\def\csname r@tu8hitfulltocomp:prune_4x\endcsname{29.4}
\expandafter\def\csname r@tu8hitfulltocomp:prune_4x:sd\endcsname{2.5}
\expandafter\def\csname r@tu8hitfulltocomp:prune_8x\endcsname{30.9}
\expandafter\def\csname r@tu8hitfulltocomp:prune_8x:sd\endcsname{2.2}
\expandafter\def\csname r@tu8hitfulltocomp:quant_2x_fp16\endcsname{38.6}
\expandafter\def\csname r@tu8hitfulltocomp:quant_2x_fp16:sd\endcsname{2.8}
\expandafter\def\csname r@tu8hitfulltocomp:quant_4x_int8\endcsname{35.4}
\expandafter\def\csname r@tu8hitfulltocomp:quant_4x_int8:sd\endcsname{3.6}
\expandafter\def\csname r@tu8hitfulltocomp:quant_8x_int4\endcsname{34.6}
\expandafter\def\csname r@tu8hitfulltocomp:quant_8x_int4:sd\endcsname{3.9}
\expandafter\def\csname r@u5acc:baseline_resnet18\endcsname{81.5}
\expandafter\def\csname r@u5acc:baseline_resnet18:sd\endcsname{0.4}
\expandafter\def\csname r@u5acc:dense_small_2x\endcsname{77.2}
\expandafter\def\csname r@u5acc:dense_small_2x:sd\endcsname{1.7}
\expandafter\def\csname r@u5acc:dense_small_4x\endcsname{75.4}
\expandafter\def\csname r@u5acc:dense_small_4x:sd\endcsname{2.6}
\expandafter\def\csname r@u5acc:dense_small_8x\endcsname{75.3}
\expandafter\def\csname r@u5acc:dense_small_8x:sd\endcsname{1.8}
\expandafter\def\csname r@u5acc:kd_2x\endcsname{80.5}
\expandafter\def\csname r@u5acc:kd_2x:sd\endcsname{1.4}
\expandafter\def\csname r@u5acc:kd_4x\endcsname{78.2}
\expandafter\def\csname r@u5acc:kd_4x:sd\endcsname{2.9}
\expandafter\def\csname r@u5acc:kd_8x\endcsname{73.7}
\expandafter\def\csname r@u5acc:kd_8x:sd\endcsname{3.0}
\expandafter\def\csname r@u5acc:prune_2x\endcsname{82.4}
\expandafter\def\csname r@u5acc:prune_2x:sd\endcsname{1.8}
\expandafter\def\csname r@u5acc:prune_4x\endcsname{82.0}
\expandafter\def\csname r@u5acc:prune_4x:sd\endcsname{1.2}
\expandafter\def\csname r@u5acc:prune_8x\endcsname{80.6}
\expandafter\def\csname r@u5acc:prune_8x:sd\endcsname{3.9}
\expandafter\def\csname r@u5acc:quant_2x_fp16\endcsname{80.9}
\expandafter\def\csname r@u5acc:quant_2x_fp16:sd\endcsname{0.8}
\expandafter\def\csname r@u5acc:quant_4x_int8\endcsname{83.1}
\expandafter\def\csname r@u5acc:quant_4x_int8:sd\endcsname{1.2}
\expandafter\def\csname r@u5acc:quant_8x_int4\endcsname{81.6}
\expandafter\def\csname r@u5acc:quant_8x_int4:sd\endcsname{0.4}
\expandafter\def\csname r@u5hit:baseline_resnet18\endcsname{7.4}
\expandafter\def\csname r@u5hit:baseline_resnet18:sd\endcsname{0.8}
\expandafter\def\csname r@u5hit:dense_small_2x\endcsname{8.6}
\expandafter\def\csname r@u5hit:dense_small_2x:sd\endcsname{0.4}
\expandafter\def\csname r@u5hit:dense_small_4x\endcsname{9.6}
\expandafter\def\csname r@u5hit:dense_small_4x:sd\endcsname{1.8}
\expandafter\def\csname r@u5hit:dense_small_8x\endcsname{8.4}
\expandafter\def\csname r@u5hit:dense_small_8x:sd\endcsname{0.6}
\expandafter\def\csname r@u5hit:kd_2x\endcsname{7.5}
\expandafter\def\csname r@u5hit:kd_2x:sd\endcsname{1.3}
\expandafter\def\csname r@u5hit:kd_4x\endcsname{9.5}
\expandafter\def\csname r@u5hit:kd_4x:sd\endcsname{1.7}
\expandafter\def\csname r@u5hit:kd_8x\endcsname{8.2}
\expandafter\def\csname r@u5hit:kd_8x:sd\endcsname{0.9}
\expandafter\def\csname r@u5hit:prune_2x\endcsname{6.7}
\expandafter\def\csname r@u5hit:prune_2x:sd\endcsname{0.5}
\expandafter\def\csname r@u5hit:prune_4x\endcsname{7.7}
\expandafter\def\csname r@u5hit:prune_4x:sd\endcsname{0.9}
\expandafter\def\csname r@u5hit:prune_8x\endcsname{6.4}
\expandafter\def\csname r@u5hit:prune_8x:sd\endcsname{1.6}
\expandafter\def\csname r@u5hit:quant_2x_fp16\endcsname{7.7}
\expandafter\def\csname r@u5hit:quant_2x_fp16:sd\endcsname{1.3}
\expandafter\def\csname r@u5hit:quant_4x_int8\endcsname{7.1}
\expandafter\def\csname r@u5hit:quant_4x_int8:sd\endcsname{0.6}
\expandafter\def\csname r@u5hit:quant_8x_int4\endcsname{8.4}
\expandafter\def\csname r@u5hit:quant_8x_int4:sd\endcsname{0.7}
\expandafter\def\csname r@u8acc:baseline_resnet18\endcsname{60.3}
\expandafter\def\csname r@u8acc:baseline_resnet18:sd\endcsname{0.7}
\expandafter\def\csname r@u8acc:dense_small_2x\endcsname{58.4}
\expandafter\def\csname r@u8acc:dense_small_2x:sd\endcsname{2.8}
\expandafter\def\csname r@u8acc:dense_small_4x\endcsname{55.6}
\expandafter\def\csname r@u8acc:dense_small_4x:sd\endcsname{2.1}
\expandafter\def\csname r@u8acc:dense_small_8x\endcsname{53.6}
\expandafter\def\csname r@u8acc:dense_small_8x:sd\endcsname{2.0}
\expandafter\def\csname r@u8acc:kd_2x\endcsname{61.6}
\expandafter\def\csname r@u8acc:kd_2x:sd\endcsname{0.3}
\expandafter\def\csname r@u8acc:kd_4x\endcsname{58.6}
\expandafter\def\csname r@u8acc:kd_4x:sd\endcsname{3.0}
\expandafter\def\csname r@u8acc:kd_8x\endcsname{55.7}
\expandafter\def\csname r@u8acc:kd_8x:sd\endcsname{1.8}
\expandafter\def\csname r@u8acc:prune_2x\endcsname{61.7}
\expandafter\def\csname r@u8acc:prune_2x:sd\endcsname{3.0}
\expandafter\def\csname r@u8acc:prune_4x\endcsname{63.5}
\expandafter\def\csname r@u8acc:prune_4x:sd\endcsname{0.3}
\expandafter\def\csname r@u8acc:prune_8x\endcsname{60.8}
\expandafter\def\csname r@u8acc:prune_8x:sd\endcsname{2.7}
\expandafter\def\csname r@u8acc:quant_2x_fp16\endcsname{60.1}
\expandafter\def\csname r@u8acc:quant_2x_fp16:sd\endcsname{1.1}
\expandafter\def\csname r@u8acc:quant_4x_int8\endcsname{61.8}
\expandafter\def\csname r@u8acc:quant_4x_int8:sd\endcsname{1.4}
\expandafter\def\csname r@u8acc:quant_8x_int4\endcsname{58.1}
\expandafter\def\csname r@u8acc:quant_8x_int4:sd\endcsname{1.9}
\expandafter\def\csname r@u8hit:baseline_resnet18\endcsname{38.6}
\expandafter\def\csname r@u8hit:baseline_resnet18:sd\endcsname{2.8}
\expandafter\def\csname r@u8hit:dense_small_2x\endcsname{32.2}
\expandafter\def\csname r@u8hit:dense_small_2x:sd\endcsname{6.6}
\expandafter\def\csname r@u8hit:dense_small_4x\endcsname{38.5}
\expandafter\def\csname r@u8hit:dense_small_4x:sd\endcsname{0.9}
\expandafter\def\csname r@u8hit:dense_small_8x\endcsname{38.0}
\expandafter\def\csname r@u8hit:dense_small_8x:sd\endcsname{4.9}
\expandafter\def\csname r@u8hit:kd_2x\endcsname{33.4}
\expandafter\def\csname r@u8hit:kd_2x:sd\endcsname{2.0}
\expandafter\def\csname r@u8hit:kd_4x\endcsname{38.0}
\expandafter\def\csname r@u8hit:kd_4x:sd\endcsname{2.4}
\expandafter\def\csname r@u8hit:kd_8x\endcsname{37.0}
\expandafter\def\csname r@u8hit:kd_8x:sd\endcsname{1.5}
\expandafter\def\csname r@u8hit:prune_2x\endcsname{36.7}
\expandafter\def\csname r@u8hit:prune_2x:sd\endcsname{2.7}
\expandafter\def\csname r@u8hit:prune_4x\endcsname{34.7}
\expandafter\def\csname r@u8hit:prune_4x:sd\endcsname{0.5}
\expandafter\def\csname r@u8hit:prune_8x\endcsname{37.8}
\expandafter\def\csname r@u8hit:prune_8x:sd\endcsname{3.6}
\expandafter\def\csname r@u8hit:quant_2x_fp16\endcsname{39.1}
\expandafter\def\csname r@u8hit:quant_2x_fp16:sd\endcsname{3.1}
\expandafter\def\csname r@u8hit:quant_4x_int8\endcsname{37.1}
\expandafter\def\csname r@u8hit:quant_4x_int8:sd\endcsname{3.0}
\expandafter\def\csname r@u8hit:quant_8x_int4\endcsname{41.8}
\expandafter\def\csname r@u8hit:quant_8x_int4:sd\endcsname{3.4}
\expandafter\def\csname r@why:defended:cleanaccsubset:cert5def\endcsname{+0.50}
\expandafter\def\csname r@why:defended:cleanaccsubset:cert5def:hi\endcsname{+0.76}
\expandafter\def\csname r@why:defended:cleanaccsubset:cert5def:lo\endcsname{$-$0.03}
\expandafter\def\csname r@why:defended:cleanaccsubset:cert8def\endcsname{+0.41}
\expandafter\def\csname r@why:defended:cleanaccsubset:cert8def:hi\endcsname{+0.75}
\expandafter\def\csname r@why:defended:cleanaccsubset:cert8def:lo\endcsname{$-$0.25}
\expandafter\def\csname r@why:defended:gradconc5:cert5def\endcsname{+0.51}
\expandafter\def\csname r@why:defended:gradconc5:cert5def:hi\endcsname{+0.79}
\expandafter\def\csname r@why:defended:gradconc5:cert5def:lo\endcsname{+0.13}
\expandafter\def\csname r@why:defended:gradconc5:cert5def:p\endcsname{+0.58}
\expandafter\def\csname r@why:defended:gradconc5:cert5def:phi\endcsname{+0.80}
\expandafter\def\csname r@why:defended:gradconc5:cert5def:plo\endcsname{+0.22}
\expandafter\def\csname r@why:defended:gradconc5:cert8def\endcsname{+0.47}
\expandafter\def\csname r@why:defended:gradconc5:cert8def:hi\endcsname{+0.77}
\expandafter\def\csname r@why:defended:gradconc5:cert8def:lo\endcsname{+0.12}
\expandafter\def\csname r@why:defended:gradconc5:cert8def:p\endcsname{+0.51}
\expandafter\def\csname r@why:defended:gradconc5:cert8def:phi\endcsname{+0.76}
\expandafter\def\csname r@why:defended:gradconc5:cert8def:plo\endcsname{+0.10}
\expandafter\def\csname r@why:defended:gradconc8:cert5def\endcsname{+0.38}
\expandafter\def\csname r@why:defended:gradconc8:cert5def:hi\endcsname{+0.73}
\expandafter\def\csname r@why:defended:gradconc8:cert5def:lo\endcsname{$-$0.07}
\expandafter\def\csname r@why:defended:gradconc8:cert5def:p\endcsname{+0.40}
\expandafter\def\csname r@why:defended:gradconc8:cert5def:phi\endcsname{+0.74}
\expandafter\def\csname r@why:defended:gradconc8:cert5def:plo\endcsname{$-$0.06}
\expandafter\def\csname r@why:defended:gradconc8:cert8def\endcsname{+0.33}
\expandafter\def\csname r@why:defended:gradconc8:cert8def:hi\endcsname{+0.71}
\expandafter\def\csname r@why:defended:gradconc8:cert8def:lo\endcsname{$-$0.15}
\expandafter\def\csname r@why:defended:gradconc8:cert8def:p\endcsname{+0.32}
\expandafter\def\csname r@why:defended:gradconc8:cert8def:phi\endcsname{+0.68}
\expandafter\def\csname r@why:defended:gradconc8:cert8def:plo\endcsname{$-$0.18}
\expandafter\def\csname r@why:defended:gradl2mean:cert5def\endcsname{$-$0.56}
\expandafter\def\csname r@why:defended:gradl2mean:cert5def:hi\endcsname{$-$0.03}
\expandafter\def\csname r@why:defended:gradl2mean:cert5def:lo\endcsname{$-$0.75}
\expandafter\def\csname r@why:defended:gradl2mean:cert5def:p\endcsname{$-$0.29}
\expandafter\def\csname r@why:defended:gradl2mean:cert5def:phi\endcsname{+0.18}
\expandafter\def\csname r@why:defended:gradl2mean:cert5def:plo\endcsname{$-$0.55}
\expandafter\def\csname r@why:defended:gradl2mean:cert8def\endcsname{$-$0.46}
\expandafter\def\csname r@why:defended:gradl2mean:cert8def:hi\endcsname{+0.15}
\expandafter\def\csname r@why:defended:gradl2mean:cert8def:lo\endcsname{$-$0.72}
\expandafter\def\csname r@why:defended:gradl2mean:cert8def:p\endcsname{$-$0.24}
\expandafter\def\csname r@why:defended:gradl2mean:cert8def:phi\endcsname{+0.18}
\expandafter\def\csname r@why:defended:gradl2mean:cert8def:plo\endcsname{$-$0.52}
\expandafter\def\csname r@why:defended:marginmedian:cert5def\endcsname{+0.03}
\expandafter\def\csname r@why:defended:marginmedian:cert5def:hi\endcsname{+0.45}
\expandafter\def\csname r@why:defended:marginmedian:cert5def:lo\endcsname{$-$0.40}
\expandafter\def\csname r@why:defended:marginmedian:cert5def:p\endcsname{+0.04}
\expandafter\def\csname r@why:defended:marginmedian:cert5def:phi\endcsname{+0.43}
\expandafter\def\csname r@why:defended:marginmedian:cert5def:plo\endcsname{$-$0.39}
\expandafter\def\csname r@why:defended:marginmedian:cert8def\endcsname{+0.19}
\expandafter\def\csname r@why:defended:marginmedian:cert8def:hi\endcsname{+0.57}
\expandafter\def\csname r@why:defended:marginmedian:cert8def:lo\endcsname{$-$0.23}
\expandafter\def\csname r@why:defended:marginmedian:cert8def:p\endcsname{+0.21}
\expandafter\def\csname r@why:defended:marginmedian:cert8def:phi\endcsname{+0.56}
\expandafter\def\csname r@why:defended:marginmedian:cert8def:plo\endcsname{$-$0.23}
\expandafter\def\csname r@why:defended:occgrey5allpos:cert5def\endcsname{+0.81}
\expandafter\def\csname r@why:defended:occgrey5allpos:cert5def:hi\endcsname{+0.93}
\expandafter\def\csname r@why:defended:occgrey5allpos:cert5def:lo\endcsname{+0.47}
\expandafter\def\csname r@why:defended:occgrey5allpos:cert5def:p\endcsname{+0.73}
\expandafter\def\csname r@why:defended:occgrey5allpos:cert5def:phi\endcsname{+0.88}
\expandafter\def\csname r@why:defended:occgrey5allpos:cert5def:plo\endcsname{+0.42}
\expandafter\def\csname r@why:defended:occgrey5allpos:cert8def\endcsname{+0.77}
\expandafter\def\csname r@why:defended:occgrey5allpos:cert8def:hi\endcsname{+0.92}
\expandafter\def\csname r@why:defended:occgrey5allpos:cert8def:lo\endcsname{+0.35}
\expandafter\def\csname r@why:defended:occgrey5allpos:cert8def:p\endcsname{+0.71}
\expandafter\def\csname r@why:defended:occgrey5allpos:cert8def:phi\endcsname{+0.87}
\expandafter\def\csname r@why:defended:occgrey5allpos:cert8def:plo\endcsname{+0.41}
\expandafter\def\csname r@why:defended:occgrey5mean:cert5def\endcsname{+0.58}
\expandafter\def\csname r@why:defended:occgrey5mean:cert5def:hi\endcsname{+0.81}
\expandafter\def\csname r@why:defended:occgrey5mean:cert5def:lo\endcsname{+0.06}
\expandafter\def\csname r@why:defended:occgrey5mean:cert5def:p\endcsname{+0.40}
\expandafter\def\csname r@why:defended:occgrey5mean:cert5def:phi\endcsname{+0.64}
\expandafter\def\csname r@why:defended:occgrey5mean:cert5def:plo\endcsname{+0.00}
\expandafter\def\csname r@why:defended:occgrey5mean:cert8def\endcsname{+0.46}
\expandafter\def\csname r@why:defended:occgrey5mean:cert8def:hi\endcsname{+0.80}
\expandafter\def\csname r@why:defended:occgrey5mean:cert8def:lo\endcsname{$-$0.18}
\expandafter\def\csname r@why:defended:occgrey5mean:cert8def:p\endcsname{+0.30}
\expandafter\def\csname r@why:defended:occgrey5mean:cert8def:phi\endcsname{+0.56}
\expandafter\def\csname r@why:defended:occgrey5mean:cert8def:plo\endcsname{$-$0.08}
\expandafter\def\csname r@why:defended:occgrey8allpos:cert5def\endcsname{+0.82}
\expandafter\def\csname r@why:defended:occgrey8allpos:cert5def:hi\endcsname{+0.94}
\expandafter\def\csname r@why:defended:occgrey8allpos:cert5def:lo\endcsname{+0.49}
\expandafter\def\csname r@why:defended:occgrey8allpos:cert5def:p\endcsname{+0.76}
\expandafter\def\csname r@why:defended:occgrey8allpos:cert5def:phi\endcsname{+0.88}
\expandafter\def\csname r@why:defended:occgrey8allpos:cert5def:plo\endcsname{+0.44}
\expandafter\def\csname r@why:defended:occgrey8allpos:cert8def\endcsname{+0.74}
\expandafter\def\csname r@why:defended:occgrey8allpos:cert8def:hi\endcsname{+0.91}
\expandafter\def\csname r@why:defended:occgrey8allpos:cert8def:lo\endcsname{+0.32}
\expandafter\def\csname r@why:defended:occgrey8allpos:cert8def:p\endcsname{+0.68}
\expandafter\def\csname r@why:defended:occgrey8allpos:cert8def:phi\endcsname{+0.84}
\expandafter\def\csname r@why:defended:occgrey8allpos:cert8def:plo\endcsname{+0.34}
\expandafter\def\csname r@why:defended:occgrey8mean:cert5def\endcsname{+0.66}
\expandafter\def\csname r@why:defended:occgrey8mean:cert5def:hi\endcsname{+0.86}
\expandafter\def\csname r@why:defended:occgrey8mean:cert5def:lo\endcsname{+0.17}
\expandafter\def\csname r@why:defended:occgrey8mean:cert5def:p\endcsname{+0.57}
\expandafter\def\csname r@why:defended:occgrey8mean:cert5def:phi\endcsname{+0.80}
\expandafter\def\csname r@why:defended:occgrey8mean:cert5def:plo\endcsname{+0.11}
\expandafter\def\csname r@why:defended:occgrey8mean:cert8def\endcsname{+0.51}
\expandafter\def\csname r@why:defended:occgrey8mean:cert8def:hi\endcsname{+0.83}
\expandafter\def\csname r@why:defended:occgrey8mean:cert8def:lo\endcsname{$-$0.13}
\expandafter\def\csname r@why:defended:occgrey8mean:cert8def:p\endcsname{+0.37}
\expandafter\def\csname r@why:defended:occgrey8mean:cert8def:phi\endcsname{+0.65}
\expandafter\def\csname r@why:defended:occgrey8mean:cert8def:plo\endcsname{$-$0.08}
\expandafter\def\csname r@why:defended:occnoise8mean:cert5def\endcsname{+0.84}
\expandafter\def\csname r@why:defended:occnoise8mean:cert5def:hi\endcsname{+0.94}
\expandafter\def\csname r@why:defended:occnoise8mean:cert5def:lo\endcsname{+0.58}
\expandafter\def\csname r@why:defended:occnoise8mean:cert5def:p\endcsname{+0.80}
\expandafter\def\csname r@why:defended:occnoise8mean:cert5def:phi\endcsname{+0.91}
\expandafter\def\csname r@why:defended:occnoise8mean:cert5def:plo\endcsname{+0.49}
\expandafter\def\csname r@why:defended:occnoise8mean:cert8def\endcsname{+0.66}
\expandafter\def\csname r@why:defended:occnoise8mean:cert8def:hi\endcsname{+0.90}
\expandafter\def\csname r@why:defended:occnoise8mean:cert8def:lo\endcsname{+0.16}
\expandafter\def\csname r@why:defended:occnoise8mean:cert8def:p\endcsname{+0.57}
\expandafter\def\csname r@why:defended:occnoise8mean:cert8def:phi\endcsname{+0.82}
\expandafter\def\csname r@why:defended:occnoise8mean:cert8def:plo\endcsname{+0.23}
\expandafter\def\csname r@why:defended:occnoise8worst:cert5def\endcsname{+0.73}
\expandafter\def\csname r@why:defended:occnoise8worst:cert5def:hi\endcsname{+0.89}
\expandafter\def\csname r@why:defended:occnoise8worst:cert5def:lo\endcsname{+0.41}
\expandafter\def\csname r@why:defended:occnoise8worst:cert5def:p\endcsname{+0.66}
\expandafter\def\csname r@why:defended:occnoise8worst:cert5def:phi\endcsname{+0.87}
\expandafter\def\csname r@why:defended:occnoise8worst:cert5def:plo\endcsname{+0.31}
\expandafter\def\csname r@why:defended:occnoise8worst:cert8def\endcsname{+0.59}
\expandafter\def\csname r@why:defended:occnoise8worst:cert8def:hi\endcsname{+0.85}
\expandafter\def\csname r@why:defended:occnoise8worst:cert8def:lo\endcsname{+0.17}
\expandafter\def\csname r@why:defended:occnoise8worst:cert8def:p\endcsname{+0.51}
\expandafter\def\csname r@why:defended:occnoise8worst:cert8def:phi\endcsname{+0.82}
\expandafter\def\csname r@why:defended:occnoise8worst:cert8def:plo\endcsname{+0.11}
\expandafter\def\csname r@why:transfer:agreetest:tl5ratecomptofull\endcsname{+0.97}
\expandafter\def\csname r@why:transfer:agreetest:tl5ratecomptofull:hi\endcsname{+0.99}
\expandafter\def\csname r@why:transfer:agreetest:tl5ratecomptofull:lo\endcsname{+0.85}
\expandafter\def\csname r@why:transfer:agreetest:tl5ratecomptofull:p\endcsname{+0.96}
\expandafter\def\csname r@why:transfer:agreetest:tl5ratecomptofull:phi\endcsname{+0.99}
\expandafter\def\csname r@why:transfer:agreetest:tl5ratecomptofull:plo\endcsname{+0.78}
\expandafter\def\csname r@why:transfer:agreetest:tl5ratefulltocomp\endcsname{+0.76}
\expandafter\def\csname r@why:transfer:agreetest:tl5ratefulltocomp:hi\endcsname{+0.91}
\expandafter\def\csname r@why:transfer:agreetest:tl5ratefulltocomp:lo\endcsname{+0.26}
\expandafter\def\csname r@why:transfer:agreetest:tl5ratefulltocomp:p\endcsname{+0.83}
\expandafter\def\csname r@why:transfer:agreetest:tl5ratefulltocomp:phi\endcsname{+0.93}
\expandafter\def\csname r@why:transfer:agreetest:tl5ratefulltocomp:plo\endcsname{+0.39}
\expandafter\def\csname r@why:transfer:agreetest:tu8hitcomptofull\endcsname{+0.89}
\expandafter\def\csname r@why:transfer:agreetest:tu8hitcomptofull:hi\endcsname{+0.92}
\expandafter\def\csname r@why:transfer:agreetest:tu8hitcomptofull:lo\endcsname{+0.59}
\expandafter\def\csname r@why:transfer:agreetest:tu8hitcomptofull:p\endcsname{+0.88}
\expandafter\def\csname r@why:transfer:agreetest:tu8hitcomptofull:phi\endcsname{+0.91}
\expandafter\def\csname r@why:transfer:agreetest:tu8hitcomptofull:plo\endcsname{+0.54}
\expandafter\def\csname r@why:transfer:agreetest:tu8hitfulltocomp\endcsname{+0.89}
\expandafter\def\csname r@why:transfer:agreetest:tu8hitfulltocomp:hi\endcsname{+0.92}
\expandafter\def\csname r@why:transfer:agreetest:tu8hitfulltocomp:lo\endcsname{+0.68}
\expandafter\def\csname r@why:transfer:agreetest:tu8hitfulltocomp:p\endcsname{+0.87}
\expandafter\def\csname r@why:transfer:agreetest:tu8hitfulltocomp:phi\endcsname{+0.90}
\expandafter\def\csname r@why:transfer:agreetest:tu8hitfulltocomp:plo\endcsname{+0.56}
\expandafter\def\csname r@why:transfer:ckapenult:tl5ratecomptofull\endcsname{+0.94}
\expandafter\def\csname r@why:transfer:ckapenult:tl5ratecomptofull:hi\endcsname{+0.96}
\expandafter\def\csname r@why:transfer:ckapenult:tl5ratecomptofull:lo\endcsname{+0.76}
\expandafter\def\csname r@why:transfer:ckapenult:tl5ratecomptofull:p\endcsname{+0.92}
\expandafter\def\csname r@why:transfer:ckapenult:tl5ratecomptofull:phi\endcsname{+0.96}
\expandafter\def\csname r@why:transfer:ckapenult:tl5ratecomptofull:plo\endcsname{+0.68}
\expandafter\def\csname r@why:transfer:ckapenult:tl5ratefulltocomp\endcsname{+0.72}
\expandafter\def\csname r@why:transfer:ckapenult:tl5ratefulltocomp:hi\endcsname{+0.92}
\expandafter\def\csname r@why:transfer:ckapenult:tl5ratefulltocomp:lo\endcsname{+0.21}
\expandafter\def\csname r@why:transfer:ckapenult:tl5ratefulltocomp:p\endcsname{+0.79}
\expandafter\def\csname r@why:transfer:ckapenult:tl5ratefulltocomp:phi\endcsname{+0.93}
\expandafter\def\csname r@why:transfer:ckapenult:tl5ratefulltocomp:plo\endcsname{+0.37}
\expandafter\def\csname r@why:transfer:ckapenult:tu8hitcomptofull\endcsname{+0.91}
\expandafter\def\csname r@why:transfer:ckapenult:tu8hitcomptofull:hi\endcsname{+0.96}
\expandafter\def\csname r@why:transfer:ckapenult:tu8hitcomptofull:lo\endcsname{+0.72}
\expandafter\def\csname r@why:transfer:ckapenult:tu8hitcomptofull:p\endcsname{+0.91}
\expandafter\def\csname r@why:transfer:ckapenult:tu8hitcomptofull:phi\endcsname{+0.96}
\expandafter\def\csname r@why:transfer:ckapenult:tu8hitcomptofull:plo\endcsname{+0.69}
\expandafter\def\csname r@why:transfer:ckapenult:tu8hitfulltocomp\endcsname{+0.86}
\expandafter\def\csname r@why:transfer:ckapenult:tu8hitfulltocomp:hi\endcsname{+0.94}
\expandafter\def\csname r@why:transfer:ckapenult:tu8hitfulltocomp:lo\endcsname{+0.61}
\expandafter\def\csname r@why:transfer:ckapenult:tu8hitfulltocomp:p\endcsname{+0.84}
\expandafter\def\csname r@why:transfer:ckapenult:tu8hitfulltocomp:phi\endcsname{+0.94}
\expandafter\def\csname r@why:transfer:ckapenult:tu8hitfulltocomp:plo\endcsname{+0.44}
\expandafter\def\csname r@why:transfer:cleanaccsubset:tl5ratecomptofull\endcsname{+0.40}
\expandafter\def\csname r@why:transfer:cleanaccsubset:tl5ratecomptofull:hi\endcsname{+0.72}
\expandafter\def\csname r@why:transfer:cleanaccsubset:tl5ratecomptofull:lo\endcsname{$-$0.14}
\expandafter\def\csname r@why:transfer:cleanaccsubset:tl5ratefulltocomp\endcsname{+0.05}
\expandafter\def\csname r@why:transfer:cleanaccsubset:tl5ratefulltocomp:hi\endcsname{+0.48}
\expandafter\def\csname r@why:transfer:cleanaccsubset:tl5ratefulltocomp:lo\endcsname{$-$0.42}
\expandafter\def\csname r@why:transfer:cleanaccsubset:tu8hitcomptofull\endcsname{+0.32}
\expandafter\def\csname r@why:transfer:cleanaccsubset:tu8hitcomptofull:hi\endcsname{+0.62}
\expandafter\def\csname r@why:transfer:cleanaccsubset:tu8hitcomptofull:lo\endcsname{$-$0.15}
\expandafter\def\csname r@why:transfer:cleanaccsubset:tu8hitfulltocomp\endcsname{+0.40}
\expandafter\def\csname r@why:transfer:cleanaccsubset:tu8hitfulltocomp:hi\endcsname{+0.69}
\expandafter\def\csname r@why:transfer:cleanaccsubset:tu8hitfulltocomp:lo\endcsname{$-$0.18}
\expandafter\def\csname r@why:transfer:gradcosmean:tl5ratecomptofull\endcsname{+0.96}
\expandafter\def\csname r@why:transfer:gradcosmean:tl5ratecomptofull:hi\endcsname{+0.98}
\expandafter\def\csname r@why:transfer:gradcosmean:tl5ratecomptofull:lo\endcsname{+0.82}
\expandafter\def\csname r@why:transfer:gradcosmean:tl5ratecomptofull:p\endcsname{+0.95}
\expandafter\def\csname r@why:transfer:gradcosmean:tl5ratecomptofull:phi\endcsname{+0.98}
\expandafter\def\csname r@why:transfer:gradcosmean:tl5ratecomptofull:plo\endcsname{+0.77}
\expandafter\def\csname r@why:transfer:gradcosmean:tl5ratefulltocomp\endcsname{+0.77}
\expandafter\def\csname r@why:transfer:gradcosmean:tl5ratefulltocomp:hi\endcsname{+0.92}
\expandafter\def\csname r@why:transfer:gradcosmean:tl5ratefulltocomp:lo\endcsname{+0.30}
\expandafter\def\csname r@why:transfer:gradcosmean:tl5ratefulltocomp:p\endcsname{+0.83}
\expandafter\def\csname r@why:transfer:gradcosmean:tl5ratefulltocomp:phi\endcsname{+0.94}
\expandafter\def\csname r@why:transfer:gradcosmean:tl5ratefulltocomp:plo\endcsname{+0.44}
\expandafter\def\csname r@why:transfer:gradcosmean:tu8hitcomptofull\endcsname{+0.92}
\expandafter\def\csname r@why:transfer:gradcosmean:tu8hitcomptofull:hi\endcsname{+0.94}
\expandafter\def\csname r@why:transfer:gradcosmean:tu8hitcomptofull:lo\endcsname{+0.70}
\expandafter\def\csname r@why:transfer:gradcosmean:tu8hitcomptofull:p\endcsname{+0.91}
\expandafter\def\csname r@why:transfer:gradcosmean:tu8hitcomptofull:phi\endcsname{+0.94}
\expandafter\def\csname r@why:transfer:gradcosmean:tu8hitcomptofull:plo\endcsname{+0.66}
\expandafter\def\csname r@why:transfer:gradcosmean:tu8hitfulltocomp\endcsname{+0.88}
\expandafter\def\csname r@why:transfer:gradcosmean:tu8hitfulltocomp:hi\endcsname{+0.92}
\expandafter\def\csname r@why:transfer:gradcosmean:tu8hitfulltocomp:lo\endcsname{+0.64}
\expandafter\def\csname r@why:transfer:gradcosmean:tu8hitfulltocomp:p\endcsname{+0.85}
\expandafter\def\csname r@why:transfer:gradcosmean:tu8hitfulltocomp:phi\endcsname{+0.90}
\expandafter\def\csname r@why:transfer:gradcosmean:tu8hitfulltocomp:plo\endcsname{+0.53}
\expandafter\def\csname r@why:vanilla:cleanaccsubset:l5robust\endcsname{+0.42}
\expandafter\def\csname r@why:vanilla:cleanaccsubset:l5robust:hi\endcsname{+0.74}
\expandafter\def\csname r@why:vanilla:cleanaccsubset:l5robust:lo\endcsname{$-$0.05}
\expandafter\def\csname r@why:vanilla:cleanaccsubset:l5tgthit\endcsname{$-$0.16}
\expandafter\def\csname r@why:vanilla:cleanaccsubset:l5tgthit:hi\endcsname{+0.23}
\expandafter\def\csname r@why:vanilla:cleanaccsubset:l5tgthit:lo\endcsname{$-$0.54}
\expandafter\def\csname r@why:vanilla:cleanaccsubset:u5acc\endcsname{+0.42}
\expandafter\def\csname r@why:vanilla:cleanaccsubset:u5acc:hi\endcsname{+0.75}
\expandafter\def\csname r@why:vanilla:cleanaccsubset:u5acc:lo\endcsname{$-$0.06}
\expandafter\def\csname r@why:vanilla:cleanaccsubset:u8acc\endcsname{+0.37}
\expandafter\def\csname r@why:vanilla:cleanaccsubset:u8acc:hi\endcsname{+0.69}
\expandafter\def\csname r@why:vanilla:cleanaccsubset:u8acc:lo\endcsname{$-$0.08}
\expandafter\def\csname r@why:vanilla:cleanaccsubset:u8hit\endcsname{$-$0.17}
\expandafter\def\csname r@why:vanilla:cleanaccsubset:u8hit:hi\endcsname{+0.04}
\expandafter\def\csname r@why:vanilla:cleanaccsubset:u8hit:lo\endcsname{$-$0.35}
\expandafter\def\csname r@why:vanilla:gradconc5:l5robust\endcsname{+0.32}
\expandafter\def\csname r@why:vanilla:gradconc5:l5robust:hi\endcsname{+0.58}
\expandafter\def\csname r@why:vanilla:gradconc5:l5robust:lo\endcsname{$-$0.08}
\expandafter\def\csname r@why:vanilla:gradconc5:l5robust:p\endcsname{+0.23}
\expandafter\def\csname r@why:vanilla:gradconc5:l5robust:phi\endcsname{+0.52}
\expandafter\def\csname r@why:vanilla:gradconc5:l5robust:plo\endcsname{$-$0.13}
\expandafter\def\csname r@why:vanilla:gradconc5:l5tgthit\endcsname{$-$0.19}
\expandafter\def\csname r@why:vanilla:gradconc5:l5tgthit:hi\endcsname{+0.12}
\expandafter\def\csname r@why:vanilla:gradconc5:l5tgthit:lo\endcsname{$-$0.50}
\expandafter\def\csname r@why:vanilla:gradconc5:l5tgthit:p\endcsname{$-$0.15}
\expandafter\def\csname r@why:vanilla:gradconc5:l5tgthit:phi\endcsname{+0.14}
\expandafter\def\csname r@why:vanilla:gradconc5:l5tgthit:plo\endcsname{$-$0.49}
\expandafter\def\csname r@why:vanilla:gradconc5:u5acc\endcsname{+0.35}
\expandafter\def\csname r@why:vanilla:gradconc5:u5acc:hi\endcsname{+0.63}
\expandafter\def\csname r@why:vanilla:gradconc5:u5acc:lo\endcsname{$-$0.08}
\expandafter\def\csname r@why:vanilla:gradconc5:u5acc:p\endcsname{+0.27}
\expandafter\def\csname r@why:vanilla:gradconc5:u5acc:phi\endcsname{+0.57}
\expandafter\def\csname r@why:vanilla:gradconc5:u5acc:plo\endcsname{$-$0.12}
\expandafter\def\csname r@why:vanilla:gradconc5:u8acc\endcsname{+0.25}
\expandafter\def\csname r@why:vanilla:gradconc5:u8acc:hi\endcsname{+0.59}
\expandafter\def\csname r@why:vanilla:gradconc5:u8acc:lo\endcsname{$-$0.23}
\expandafter\def\csname r@why:vanilla:gradconc5:u8acc:p\endcsname{+0.15}
\expandafter\def\csname r@why:vanilla:gradconc5:u8acc:phi\endcsname{+0.52}
\expandafter\def\csname r@why:vanilla:gradconc5:u8acc:plo\endcsname{$-$0.24}
\expandafter\def\csname r@why:vanilla:gradconc5:u8hit\endcsname{$-$0.07}
\expandafter\def\csname r@why:vanilla:gradconc5:u8hit:hi\endcsname{+0.28}
\expandafter\def\csname r@why:vanilla:gradconc5:u8hit:lo\endcsname{$-$0.44}
\expandafter\def\csname r@why:vanilla:gradconc5:u8hit:p\endcsname{$-$0.02}
\expandafter\def\csname r@why:vanilla:gradconc5:u8hit:phi\endcsname{+0.33}
\expandafter\def\csname r@why:vanilla:gradconc5:u8hit:plo\endcsname{$-$0.42}
\expandafter\def\csname r@why:vanilla:gradconc8:l5robust\endcsname{+0.29}
\expandafter\def\csname r@why:vanilla:gradconc8:l5robust:hi\endcsname{+0.59}
\expandafter\def\csname r@why:vanilla:gradconc8:l5robust:lo\endcsname{$-$0.18}
\expandafter\def\csname r@why:vanilla:gradconc8:l5robust:p\endcsname{+0.19}
\expandafter\def\csname r@why:vanilla:gradconc8:l5robust:phi\endcsname{+0.47}
\expandafter\def\csname r@why:vanilla:gradconc8:l5robust:plo\endcsname{$-$0.20}
\expandafter\def\csname r@why:vanilla:gradconc8:l5tgthit\endcsname{$-$0.15}
\expandafter\def\csname r@why:vanilla:gradconc8:l5tgthit:hi\endcsname{+0.18}
\expandafter\def\csname r@why:vanilla:gradconc8:l5tgthit:lo\endcsname{$-$0.48}
\expandafter\def\csname r@why:vanilla:gradconc8:l5tgthit:p\endcsname{$-$0.11}
\expandafter\def\csname r@why:vanilla:gradconc8:l5tgthit:phi\endcsname{+0.20}
\expandafter\def\csname r@why:vanilla:gradconc8:l5tgthit:plo\endcsname{$-$0.44}
\expandafter\def\csname r@why:vanilla:gradconc8:u5acc\endcsname{+0.36}
\expandafter\def\csname r@why:vanilla:gradconc8:u5acc:hi\endcsname{+0.66}
\expandafter\def\csname r@why:vanilla:gradconc8:u5acc:lo\endcsname{$-$0.13}
\expandafter\def\csname r@why:vanilla:gradconc8:u5acc:p\endcsname{+0.27}
\expandafter\def\csname r@why:vanilla:gradconc8:u5acc:phi\endcsname{+0.57}
\expandafter\def\csname r@why:vanilla:gradconc8:u5acc:plo\endcsname{$-$0.15}
\expandafter\def\csname r@why:vanilla:gradconc8:u8acc\endcsname{+0.25}
\expandafter\def\csname r@why:vanilla:gradconc8:u8acc:hi\endcsname{+0.59}
\expandafter\def\csname r@why:vanilla:gradconc8:u8acc:lo\endcsname{$-$0.27}
\expandafter\def\csname r@why:vanilla:gradconc8:u8acc:p\endcsname{+0.16}
\expandafter\def\csname r@why:vanilla:gradconc8:u8acc:phi\endcsname{+0.50}
\expandafter\def\csname r@why:vanilla:gradconc8:u8acc:plo\endcsname{$-$0.27}
\expandafter\def\csname r@why:vanilla:gradconc8:u8hit\endcsname{$-$0.02}
\expandafter\def\csname r@why:vanilla:gradconc8:u8hit:hi\endcsname{+0.34}
\expandafter\def\csname r@why:vanilla:gradconc8:u8hit:lo\endcsname{$-$0.36}
\expandafter\def\csname r@why:vanilla:gradconc8:u8hit:p\endcsname{+0.03}
\expandafter\def\csname r@why:vanilla:gradconc8:u8hit:phi\endcsname{+0.41}
\expandafter\def\csname r@why:vanilla:gradconc8:u8hit:plo\endcsname{$-$0.35}
\expandafter\def\csname r@why:vanilla:gradl2mean:l5robust\endcsname{$-$0.42}
\expandafter\def\csname r@why:vanilla:gradl2mean:l5robust:hi\endcsname{+0.02}
\expandafter\def\csname r@why:vanilla:gradl2mean:l5robust:lo\endcsname{$-$0.72}
\expandafter\def\csname r@why:vanilla:gradl2mean:l5robust:p\endcsname{$-$0.12}
\expandafter\def\csname r@why:vanilla:gradl2mean:l5robust:phi\endcsname{+0.34}
\expandafter\def\csname r@why:vanilla:gradl2mean:l5robust:plo\endcsname{$-$0.45}
\expandafter\def\csname r@why:vanilla:gradl2mean:l5tgthit\endcsname{+0.12}
\expandafter\def\csname r@why:vanilla:gradl2mean:l5tgthit:hi\endcsname{+0.55}
\expandafter\def\csname r@why:vanilla:gradl2mean:l5tgthit:lo\endcsname{$-$0.25}
\expandafter\def\csname r@why:vanilla:gradl2mean:l5tgthit:p\endcsname{$-$0.02}
\expandafter\def\csname r@why:vanilla:gradl2mean:l5tgthit:phi\endcsname{+0.40}
\expandafter\def\csname r@why:vanilla:gradl2mean:l5tgthit:plo\endcsname{$-$0.48}
\expandafter\def\csname r@why:vanilla:gradl2mean:u5acc\endcsname{$-$0.50}
\expandafter\def\csname r@why:vanilla:gradl2mean:u5acc:hi\endcsname{$-$0.07}
\expandafter\def\csname r@why:vanilla:gradl2mean:u5acc:lo\endcsname{$-$0.76}
\expandafter\def\csname r@why:vanilla:gradl2mean:u5acc:p\endcsname{$-$0.30}
\expandafter\def\csname r@why:vanilla:gradl2mean:u5acc:phi\endcsname{+0.04}
\expandafter\def\csname r@why:vanilla:gradl2mean:u5acc:plo\endcsname{$-$0.53}
\expandafter\def\csname r@why:vanilla:gradl2mean:u8acc\endcsname{$-$0.44}
\expandafter\def\csname r@why:vanilla:gradl2mean:u8acc:hi\endcsname{+0.02}
\expandafter\def\csname r@why:vanilla:gradl2mean:u8acc:lo\endcsname{$-$0.73}
\expandafter\def\csname r@why:vanilla:gradl2mean:u8acc:p\endcsname{$-$0.25}
\expandafter\def\csname r@why:vanilla:gradl2mean:u8acc:phi\endcsname{+0.20}
\expandafter\def\csname r@why:vanilla:gradl2mean:u8acc:plo\endcsname{$-$0.56}
\expandafter\def\csname r@why:vanilla:gradl2mean:u8hit\endcsname{+0.01}
\expandafter\def\csname r@why:vanilla:gradl2mean:u8hit:hi\endcsname{+0.25}
\expandafter\def\csname r@why:vanilla:gradl2mean:u8hit:lo\endcsname{$-$0.29}
\expandafter\def\csname r@why:vanilla:gradl2mean:u8hit:p\endcsname{$-$0.27}
\expandafter\def\csname r@why:vanilla:gradl2mean:u8hit:phi\endcsname{+0.01}
\expandafter\def\csname r@why:vanilla:gradl2mean:u8hit:plo\endcsname{$-$0.54}
\expandafter\def\csname r@why:vanilla:marginmedian:l5robust\endcsname{$-$0.30}
\expandafter\def\csname r@why:vanilla:marginmedian:l5robust:hi\endcsname{+0.16}
\expandafter\def\csname r@why:vanilla:marginmedian:l5robust:lo\endcsname{$-$0.66}
\expandafter\def\csname r@why:vanilla:marginmedian:l5robust:p\endcsname{$-$0.23}
\expandafter\def\csname r@why:vanilla:marginmedian:l5robust:phi\endcsname{+0.21}
\expandafter\def\csname r@why:vanilla:marginmedian:l5robust:plo\endcsname{$-$0.57}
\expandafter\def\csname r@why:vanilla:marginmedian:l5tgthit\endcsname{+0.44}
\expandafter\def\csname r@why:vanilla:marginmedian:l5tgthit:hi\endcsname{+0.67}
\expandafter\def\csname r@why:vanilla:marginmedian:l5tgthit:lo\endcsname{+0.03}
\expandafter\def\csname r@why:vanilla:marginmedian:l5tgthit:p\endcsname{+0.42}
\expandafter\def\csname r@why:vanilla:marginmedian:l5tgthit:phi\endcsname{+0.63}
\expandafter\def\csname r@why:vanilla:marginmedian:l5tgthit:plo\endcsname{+0.03}
\expandafter\def\csname r@why:vanilla:marginmedian:u5acc\endcsname{$-$0.23}
\expandafter\def\csname r@why:vanilla:marginmedian:u5acc:hi\endcsname{+0.24}
\expandafter\def\csname r@why:vanilla:marginmedian:u5acc:lo\endcsname{$-$0.61}
\expandafter\def\csname r@why:vanilla:marginmedian:u5acc:p\endcsname{$-$0.15}
\expandafter\def\csname r@why:vanilla:marginmedian:u5acc:phi\endcsname{+0.30}
\expandafter\def\csname r@why:vanilla:marginmedian:u5acc:plo\endcsname{$-$0.53}
\expandafter\def\csname r@why:vanilla:marginmedian:u8acc\endcsname{$-$0.38}
\expandafter\def\csname r@why:vanilla:marginmedian:u8acc:hi\endcsname{+0.07}
\expandafter\def\csname r@why:vanilla:marginmedian:u8acc:lo\endcsname{$-$0.66}
\expandafter\def\csname r@why:vanilla:marginmedian:u8acc:p\endcsname{$-$0.33}
\expandafter\def\csname r@why:vanilla:marginmedian:u8acc:phi\endcsname{+0.06}
\expandafter\def\csname r@why:vanilla:marginmedian:u8acc:plo\endcsname{$-$0.60}
\expandafter\def\csname r@why:vanilla:marginmedian:u8hit\endcsname{+0.16}
\expandafter\def\csname r@why:vanilla:marginmedian:u8hit:hi\endcsname{+0.56}
\expandafter\def\csname r@why:vanilla:marginmedian:u8hit:lo\endcsname{$-$0.25}
\expandafter\def\csname r@why:vanilla:marginmedian:u8hit:p\endcsname{+0.13}
\expandafter\def\csname r@why:vanilla:marginmedian:u8hit:phi\endcsname{+0.54}
\expandafter\def\csname r@why:vanilla:marginmedian:u8hit:plo\endcsname{$-$0.25}
\expandafter\def\csname r@why:vanilla:occgrey5allpos:l5robust\endcsname{+0.66}
\expandafter\def\csname r@why:vanilla:occgrey5allpos:l5robust:hi\endcsname{+0.83}
\expandafter\def\csname r@why:vanilla:occgrey5allpos:l5robust:lo\endcsname{+0.28}
\expandafter\def\csname r@why:vanilla:occgrey5allpos:l5robust:p\endcsname{+0.57}
\expandafter\def\csname r@why:vanilla:occgrey5allpos:l5robust:phi\endcsname{+0.76}
\expandafter\def\csname r@why:vanilla:occgrey5allpos:l5robust:plo\endcsname{+0.13}
\expandafter\def\csname r@why:vanilla:occgrey5allpos:l5tgthit\endcsname{$-$0.38}
\expandafter\def\csname r@why:vanilla:occgrey5allpos:l5tgthit:hi\endcsname{+0.07}
\expandafter\def\csname r@why:vanilla:occgrey5allpos:l5tgthit:lo\endcsname{$-$0.70}
\expandafter\def\csname r@why:vanilla:occgrey5allpos:l5tgthit:p\endcsname{$-$0.36}
\expandafter\def\csname r@why:vanilla:occgrey5allpos:l5tgthit:phi\endcsname{+0.02}
\expandafter\def\csname r@why:vanilla:occgrey5allpos:l5tgthit:plo\endcsname{$-$0.62}
\expandafter\def\csname r@why:vanilla:occgrey5allpos:u5acc\endcsname{+0.66}
\expandafter\def\csname r@why:vanilla:occgrey5allpos:u5acc:hi\endcsname{+0.82}
\expandafter\def\csname r@why:vanilla:occgrey5allpos:u5acc:lo\endcsname{+0.22}
\expandafter\def\csname r@why:vanilla:occgrey5allpos:u5acc:p\endcsname{+0.56}
\expandafter\def\csname r@why:vanilla:occgrey5allpos:u5acc:phi\endcsname{+0.77}
\expandafter\def\csname r@why:vanilla:occgrey5allpos:u5acc:plo\endcsname{+0.05}
\expandafter\def\csname r@why:vanilla:occgrey5allpos:u8acc\endcsname{+0.66}
\expandafter\def\csname r@why:vanilla:occgrey5allpos:u8acc:hi\endcsname{+0.80}
\expandafter\def\csname r@why:vanilla:occgrey5allpos:u8acc:lo\endcsname{+0.29}
\expandafter\def\csname r@why:vanilla:occgrey5allpos:u8acc:p\endcsname{+0.58}
\expandafter\def\csname r@why:vanilla:occgrey5allpos:u8acc:phi\endcsname{+0.72}
\expandafter\def\csname r@why:vanilla:occgrey5allpos:u8acc:plo\endcsname{+0.21}
\expandafter\def\csname r@why:vanilla:occgrey5allpos:u8hit\endcsname{$-$0.02}
\expandafter\def\csname r@why:vanilla:occgrey5allpos:u8hit:hi\endcsname{+0.27}
\expandafter\def\csname r@why:vanilla:occgrey5allpos:u8hit:lo\endcsname{$-$0.30}
\expandafter\def\csname r@why:vanilla:occgrey5allpos:u8hit:p\endcsname{+0.10}
\expandafter\def\csname r@why:vanilla:occgrey5allpos:u8hit:phi\endcsname{+0.36}
\expandafter\def\csname r@why:vanilla:occgrey5allpos:u8hit:plo\endcsname{$-$0.22}
\expandafter\def\csname r@why:vanilla:occgrey5mean:l5robust\endcsname{+0.54}
\expandafter\def\csname r@why:vanilla:occgrey5mean:l5robust:hi\endcsname{+0.78}
\expandafter\def\csname r@why:vanilla:occgrey5mean:l5robust:lo\endcsname{+0.10}
\expandafter\def\csname r@why:vanilla:occgrey5mean:l5robust:p\endcsname{+0.39}
\expandafter\def\csname r@why:vanilla:occgrey5mean:l5robust:phi\endcsname{+0.53}
\expandafter\def\csname r@why:vanilla:occgrey5mean:l5robust:plo\endcsname{$-$0.00}
\expandafter\def\csname r@why:vanilla:occgrey5mean:l5tgthit\endcsname{$-$0.33}
\expandafter\def\csname r@why:vanilla:occgrey5mean:l5tgthit:hi\endcsname{+0.09}
\expandafter\def\csname r@why:vanilla:occgrey5mean:l5tgthit:lo\endcsname{$-$0.68}
\expandafter\def\csname r@why:vanilla:occgrey5mean:l5tgthit:p\endcsname{$-$0.39}
\expandafter\def\csname r@why:vanilla:occgrey5mean:l5tgthit:phi\endcsname{$-$0.06}
\expandafter\def\csname r@why:vanilla:occgrey5mean:l5tgthit:plo\endcsname{$-$0.60}
\expandafter\def\csname r@why:vanilla:occgrey5mean:u5acc\endcsname{+0.54}
\expandafter\def\csname r@why:vanilla:occgrey5mean:u5acc:hi\endcsname{+0.77}
\expandafter\def\csname r@why:vanilla:occgrey5mean:u5acc:lo\endcsname{+0.11}
\expandafter\def\csname r@why:vanilla:occgrey5mean:u5acc:p\endcsname{+0.39}
\expandafter\def\csname r@why:vanilla:occgrey5mean:u5acc:phi\endcsname{+0.57}
\expandafter\def\csname r@why:vanilla:occgrey5mean:u5acc:plo\endcsname{$-$0.02}
\expandafter\def\csname r@why:vanilla:occgrey5mean:u8acc\endcsname{+0.54}
\expandafter\def\csname r@why:vanilla:occgrey5mean:u8acc:hi\endcsname{+0.78}
\expandafter\def\csname r@why:vanilla:occgrey5mean:u8acc:lo\endcsname{+0.09}
\expandafter\def\csname r@why:vanilla:occgrey5mean:u8acc:p\endcsname{+0.46}
\expandafter\def\csname r@why:vanilla:occgrey5mean:u8acc:phi\endcsname{+0.65}
\expandafter\def\csname r@why:vanilla:occgrey5mean:u8acc:plo\endcsname{+0.05}
\expandafter\def\csname r@why:vanilla:occgrey5mean:u8hit\endcsname{$-$0.11}
\expandafter\def\csname r@why:vanilla:occgrey5mean:u8hit:hi\endcsname{+0.12}
\expandafter\def\csname r@why:vanilla:occgrey5mean:u8hit:lo\endcsname{$-$0.30}
\expandafter\def\csname r@why:vanilla:occgrey5mean:u8hit:p\endcsname{+0.08}
\expandafter\def\csname r@why:vanilla:occgrey5mean:u8hit:phi\endcsname{+0.45}
\expandafter\def\csname r@why:vanilla:occgrey5mean:u8hit:plo\endcsname{$-$0.21}
\expandafter\def\csname r@why:vanilla:occgrey8allpos:l5robust\endcsname{+0.57}
\expandafter\def\csname r@why:vanilla:occgrey8allpos:l5robust:hi\endcsname{+0.79}
\expandafter\def\csname r@why:vanilla:occgrey8allpos:l5robust:lo\endcsname{+0.14}
\expandafter\def\csname r@why:vanilla:occgrey8allpos:l5robust:p\endcsname{+0.44}
\expandafter\def\csname r@why:vanilla:occgrey8allpos:l5robust:phi\endcsname{+0.62}
\expandafter\def\csname r@why:vanilla:occgrey8allpos:l5robust:plo\endcsname{+0.05}
\expandafter\def\csname r@why:vanilla:occgrey8allpos:l5tgthit\endcsname{$-$0.45}
\expandafter\def\csname r@why:vanilla:occgrey8allpos:l5tgthit:hi\endcsname{$-$0.07}
\expandafter\def\csname r@why:vanilla:occgrey8allpos:l5tgthit:lo\endcsname{$-$0.76}
\expandafter\def\csname r@why:vanilla:occgrey8allpos:l5tgthit:p\endcsname{$-$0.44}
\expandafter\def\csname r@why:vanilla:occgrey8allpos:l5tgthit:phi\endcsname{$-$0.12}
\expandafter\def\csname r@why:vanilla:occgrey8allpos:l5tgthit:plo\endcsname{$-$0.69}
\expandafter\def\csname r@why:vanilla:occgrey8allpos:u5acc\endcsname{+0.59}
\expandafter\def\csname r@why:vanilla:occgrey8allpos:u5acc:hi\endcsname{+0.77}
\expandafter\def\csname r@why:vanilla:occgrey8allpos:u5acc:lo\endcsname{+0.18}
\expandafter\def\csname r@why:vanilla:occgrey8allpos:u5acc:p\endcsname{+0.47}
\expandafter\def\csname r@why:vanilla:occgrey8allpos:u5acc:phi\endcsname{+0.65}
\expandafter\def\csname r@why:vanilla:occgrey8allpos:u5acc:plo\endcsname{+0.09}
\expandafter\def\csname r@why:vanilla:occgrey8allpos:u8acc\endcsname{+0.59}
\expandafter\def\csname r@why:vanilla:occgrey8allpos:u8acc:hi\endcsname{+0.80}
\expandafter\def\csname r@why:vanilla:occgrey8allpos:u8acc:lo\endcsname{+0.19}
\expandafter\def\csname r@why:vanilla:occgrey8allpos:u8acc:p\endcsname{+0.50}
\expandafter\def\csname r@why:vanilla:occgrey8allpos:u8acc:phi\endcsname{+0.70}
\expandafter\def\csname r@why:vanilla:occgrey8allpos:u8acc:plo\endcsname{+0.13}
\expandafter\def\csname r@why:vanilla:occgrey8allpos:u8hit\endcsname{$-$0.13}
\expandafter\def\csname r@why:vanilla:occgrey8allpos:u8hit:hi\endcsname{+0.14}
\expandafter\def\csname r@why:vanilla:occgrey8allpos:u8hit:lo\endcsname{$-$0.39}
\expandafter\def\csname r@why:vanilla:occgrey8allpos:u8hit:p\endcsname{$-$0.04}
\expandafter\def\csname r@why:vanilla:occgrey8allpos:u8hit:phi\endcsname{+0.31}
\expandafter\def\csname r@why:vanilla:occgrey8allpos:u8hit:plo\endcsname{$-$0.38}
\expandafter\def\csname r@why:vanilla:occgrey8mean:l5robust\endcsname{+0.58}
\expandafter\def\csname r@why:vanilla:occgrey8mean:l5robust:hi\endcsname{+0.82}
\expandafter\def\csname r@why:vanilla:occgrey8mean:l5robust:lo\endcsname{+0.16}
\expandafter\def\csname r@why:vanilla:occgrey8mean:l5robust:p\endcsname{+0.45}
\expandafter\def\csname r@why:vanilla:occgrey8mean:l5robust:phi\endcsname{+0.66}
\expandafter\def\csname r@why:vanilla:occgrey8mean:l5robust:plo\endcsname{+0.08}
\expandafter\def\csname r@why:vanilla:occgrey8mean:l5tgthit\endcsname{$-$0.41}
\expandafter\def\csname r@why:vanilla:occgrey8mean:l5tgthit:hi\endcsname{$-$0.05}
\expandafter\def\csname r@why:vanilla:occgrey8mean:l5tgthit:lo\endcsname{$-$0.73}
\expandafter\def\csname r@why:vanilla:occgrey8mean:l5tgthit:p\endcsname{$-$0.42}
\expandafter\def\csname r@why:vanilla:occgrey8mean:l5tgthit:phi\endcsname{$-$0.14}
\expandafter\def\csname r@why:vanilla:occgrey8mean:l5tgthit:plo\endcsname{$-$0.65}
\expandafter\def\csname r@why:vanilla:occgrey8mean:u5acc\endcsname{+0.62}
\expandafter\def\csname r@why:vanilla:occgrey8mean:u5acc:hi\endcsname{+0.80}
\expandafter\def\csname r@why:vanilla:occgrey8mean:u5acc:lo\endcsname{+0.24}
\expandafter\def\csname r@why:vanilla:occgrey8mean:u5acc:p\endcsname{+0.50}
\expandafter\def\csname r@why:vanilla:occgrey8mean:u5acc:phi\endcsname{+0.67}
\expandafter\def\csname r@why:vanilla:occgrey8mean:u5acc:plo\endcsname{+0.20}
\expandafter\def\csname r@why:vanilla:occgrey8mean:u8acc\endcsname{+0.64}
\expandafter\def\csname r@why:vanilla:occgrey8mean:u8acc:hi\endcsname{+0.85}
\expandafter\def\csname r@why:vanilla:occgrey8mean:u8acc:lo\endcsname{+0.25}
\expandafter\def\csname r@why:vanilla:occgrey8mean:u8acc:p\endcsname{+0.56}
\expandafter\def\csname r@why:vanilla:occgrey8mean:u8acc:phi\endcsname{+0.78}
\expandafter\def\csname r@why:vanilla:occgrey8mean:u8acc:plo\endcsname{+0.25}
\expandafter\def\csname r@why:vanilla:occgrey8mean:u8hit\endcsname{$-$0.19}
\expandafter\def\csname r@why:vanilla:occgrey8mean:u8hit:hi\endcsname{+0.03}
\expandafter\def\csname r@why:vanilla:occgrey8mean:u8hit:lo\endcsname{$-$0.44}
\expandafter\def\csname r@why:vanilla:occgrey8mean:u8hit:p\endcsname{$-$0.10}
\expandafter\def\csname r@why:vanilla:occgrey8mean:u8hit:phi\endcsname{+0.25}
\expandafter\def\csname r@why:vanilla:occgrey8mean:u8hit:plo\endcsname{$-$0.43}
\expandafter\def\csname r@why:vanilla:occnoise8mean:l5robust\endcsname{+0.64}
\expandafter\def\csname r@why:vanilla:occnoise8mean:l5robust:hi\endcsname{+0.82}
\expandafter\def\csname r@why:vanilla:occnoise8mean:l5robust:lo\endcsname{+0.20}
\expandafter\def\csname r@why:vanilla:occnoise8mean:l5robust:p\endcsname{+0.53}
\expandafter\def\csname r@why:vanilla:occnoise8mean:l5robust:phi\endcsname{+0.76}
\expandafter\def\csname r@why:vanilla:occnoise8mean:l5robust:plo\endcsname{$-$0.03}
\expandafter\def\csname r@why:vanilla:occnoise8mean:l5tgthit\endcsname{$-$0.33}
\expandafter\def\csname r@why:vanilla:occnoise8mean:l5tgthit:hi\endcsname{+0.16}
\expandafter\def\csname r@why:vanilla:occnoise8mean:l5tgthit:lo\endcsname{$-$0.71}
\expandafter\def\csname r@why:vanilla:occnoise8mean:l5tgthit:p\endcsname{$-$0.31}
\expandafter\def\csname r@why:vanilla:occnoise8mean:l5tgthit:phi\endcsname{+0.18}
\expandafter\def\csname r@why:vanilla:occnoise8mean:l5tgthit:plo\endcsname{$-$0.64}
\expandafter\def\csname r@why:vanilla:occnoise8mean:u5acc\endcsname{+0.67}
\expandafter\def\csname r@why:vanilla:occnoise8mean:u5acc:hi\endcsname{+0.82}
\expandafter\def\csname r@why:vanilla:occnoise8mean:u5acc:lo\endcsname{+0.28}
\expandafter\def\csname r@why:vanilla:occnoise8mean:u5acc:p\endcsname{+0.58}
\expandafter\def\csname r@why:vanilla:occnoise8mean:u5acc:phi\endcsname{+0.77}
\expandafter\def\csname r@why:vanilla:occnoise8mean:u5acc:plo\endcsname{+0.11}
\expandafter\def\csname r@why:vanilla:occnoise8mean:u8acc\endcsname{+0.67}
\expandafter\def\csname r@why:vanilla:occnoise8mean:u8acc:hi\endcsname{+0.82}
\expandafter\def\csname r@why:vanilla:occnoise8mean:u8acc:lo\endcsname{+0.25}
\expandafter\def\csname r@why:vanilla:occnoise8mean:u8acc:p\endcsname{+0.60}
\expandafter\def\csname r@why:vanilla:occnoise8mean:u8acc:phi\endcsname{+0.78}
\expandafter\def\csname r@why:vanilla:occnoise8mean:u8acc:plo\endcsname{+0.14}
\expandafter\def\csname r@why:vanilla:occnoise8mean:u8hit\endcsname{+0.02}
\expandafter\def\csname r@why:vanilla:occnoise8mean:u8hit:hi\endcsname{+0.34}
\expandafter\def\csname r@why:vanilla:occnoise8mean:u8hit:lo\endcsname{$-$0.25}
\expandafter\def\csname r@why:vanilla:occnoise8mean:u8hit:p\endcsname{+0.17}
\expandafter\def\csname r@why:vanilla:occnoise8mean:u8hit:phi\endcsname{+0.48}
\expandafter\def\csname r@why:vanilla:occnoise8mean:u8hit:plo\endcsname{$-$0.13}
\expandafter\def\csname r@why:vanilla:occnoise8worst:l5robust\endcsname{+0.44}
\expandafter\def\csname r@why:vanilla:occnoise8worst:l5robust:hi\endcsname{+0.70}
\expandafter\def\csname r@why:vanilla:occnoise8worst:l5robust:lo\endcsname{$-$0.03}
\expandafter\def\csname r@why:vanilla:occnoise8worst:l5robust:p\endcsname{+0.34}
\expandafter\def\csname r@why:vanilla:occnoise8worst:l5robust:phi\endcsname{+0.66}
\expandafter\def\csname r@why:vanilla:occnoise8worst:l5robust:plo\endcsname{$-$0.27}
\expandafter\def\csname r@why:vanilla:occnoise8worst:l5tgthit\endcsname{$-$0.10}
\expandafter\def\csname r@why:vanilla:occnoise8worst:l5tgthit:hi\endcsname{+0.33}
\expandafter\def\csname r@why:vanilla:occnoise8worst:l5tgthit:lo\endcsname{$-$0.45}
\expandafter\def\csname r@why:vanilla:occnoise8worst:l5tgthit:p\endcsname{$-$0.05}
\expandafter\def\csname r@why:vanilla:occnoise8worst:l5tgthit:phi\endcsname{+0.39}
\expandafter\def\csname r@why:vanilla:occnoise8worst:l5tgthit:plo\endcsname{$-$0.41}
\expandafter\def\csname r@why:vanilla:occnoise8worst:u5acc\endcsname{+0.44}
\expandafter\def\csname r@why:vanilla:occnoise8worst:u5acc:hi\endcsname{+0.70}
\expandafter\def\csname r@why:vanilla:occnoise8worst:u5acc:lo\endcsname{$-$0.02}
\expandafter\def\csname r@why:vanilla:occnoise8worst:u5acc:p\endcsname{+0.34}
\expandafter\def\csname r@why:vanilla:occnoise8worst:u5acc:phi\endcsname{+0.66}
\expandafter\def\csname r@why:vanilla:occnoise8worst:u5acc:plo\endcsname{$-$0.21}
\expandafter\def\csname r@why:vanilla:occnoise8worst:u8acc\endcsname{+0.47}
\expandafter\def\csname r@why:vanilla:occnoise8worst:u8acc:hi\endcsname{+0.72}
\expandafter\def\csname r@why:vanilla:occnoise8worst:u8acc:lo\endcsname{+0.01}
\expandafter\def\csname r@why:vanilla:occnoise8worst:u8acc:p\endcsname{+0.39}
\expandafter\def\csname r@why:vanilla:occnoise8worst:u8acc:phi\endcsname{+0.69}
\expandafter\def\csname r@why:vanilla:occnoise8worst:u8acc:plo\endcsname{$-$0.15}
\expandafter\def\csname r@why:vanilla:occnoise8worst:u8hit\endcsname{+0.26}
\expandafter\def\csname r@why:vanilla:occnoise8worst:u8hit:hi\endcsname{+0.55}
\expandafter\def\csname r@why:vanilla:occnoise8worst:u8hit:lo\endcsname{$-$0.04}
\expandafter\def\csname r@why:vanilla:occnoise8worst:u8hit:p\endcsname{+0.35}
\expandafter\def\csname r@why:vanilla:occnoise8worst:u8hit:phi\endcsname{+0.60}
\expandafter\def\csname r@why:vanilla:occnoise8worst:u8hit:plo\endcsname{+0.05}

\expandafter\def\csname r@ret5:seedref\endcsname{91.9}
\expandafter\def\csname r@ret5:seedref:sd\endcsname{1.8}
\expandafter\def\csname r@ret5:fp16\endcsname{100.0}
\expandafter\def\csname r@ret5:fp16:sd\endcsname{0.0}
\expandafter\def\csname r@lost5:fp16\endcsname{0.0}
\expandafter\def\csname r@gain5:fp16\endcsname{0.0}
\expandafter\def\csname r@ret5:int8\endcsname{99.3}
\expandafter\def\csname r@ret5:int8:sd\endcsname{0.1}
\expandafter\def\csname r@lost5:int8\endcsname{0.5}
\expandafter\def\csname r@gain5:int8\endcsname{0.7}
\expandafter\def\csname r@ret5:int4\endcsname{94.0}
\expandafter\def\csname r@ret5:int4:sd\endcsname{0.6}
\expandafter\def\csname r@lost5:int4\endcsname{4.3}
\expandafter\def\csname r@gain5:int4\endcsname{3.8}
\expandafter\def\csname r@ret5:pr50\endcsname{92.5}
\expandafter\def\csname r@ret5:pr50:sd\endcsname{0.3}
\expandafter\def\csname r@lost5:pr50\endcsname{5.4}
\expandafter\def\csname r@gain5:pr50\endcsname{5.2}
\expandafter\def\csname r@ret5:pr75\endcsname{92.9}
\expandafter\def\csname r@ret5:pr75:sd\endcsname{0.9}
\expandafter\def\csname r@lost5:pr75\endcsname{5.1}
\expandafter\def\csname r@gain5:pr75\endcsname{4.7}
\expandafter\def\csname r@ret5:pr875\endcsname{92.1}
\expandafter\def\csname r@ret5:pr875:sd\endcsname{1.2}
\expandafter\def\csname r@lost5:pr875\endcsname{5.6}
\expandafter\def\csname r@gain5:pr875\endcsname{4.2}
\expandafter\def\csname r@ret5:dw45\endcsname{87.1}
\expandafter\def\csname r@ret5:dw45:sd\endcsname{1.1}
\expandafter\def\csname r@lost5:dw45\endcsname{9.3}
\expandafter\def\csname r@gain5:dw45\endcsname{5.4}
\expandafter\def\csname r@ret5:dw32\endcsname{84.7}
\expandafter\def\csname r@ret5:dw32:sd\endcsname{1.2}
\expandafter\def\csname r@lost5:dw32\endcsname{10.9}
\expandafter\def\csname r@gain5:dw32\endcsname{4.5}
\expandafter\def\csname r@ret5:dw23\endcsname{79.7}
\expandafter\def\csname r@ret5:dw23:sd\endcsname{1.2}
\expandafter\def\csname r@lost5:dw23\endcsname{14.6}
\expandafter\def\csname r@gain5:dw23\endcsname{4.1}
\expandafter\def\csname r@ret5:kd45\endcsname{90.9}
\expandafter\def\csname r@ret5:kd45:sd\endcsname{0.8}
\expandafter\def\csname r@lost5:kd45\endcsname{6.5}
\expandafter\def\csname r@gain5:kd45\endcsname{5.6}
\expandafter\def\csname r@ret5:kd32\endcsname{88.4}
\expandafter\def\csname r@ret5:kd32:sd\endcsname{1.9}
\expandafter\def\csname r@lost5:kd32\endcsname{8.3}
\expandafter\def\csname r@gain5:kd32\endcsname{4.6}
\expandafter\def\csname r@ret5:kd23\endcsname{83.1}
\expandafter\def\csname r@ret5:kd23:sd\endcsname{0.8}
\expandafter\def\csname r@lost5:kd23\endcsname{12.1}
\expandafter\def\csname r@gain5:kd23\endcsname{4.4}
\expandafter\def\csname r@ret8:seedref\endcsname{84.7}
\expandafter\def\csname r@ret8:seedref:sd\endcsname{1.8}
\expandafter\def\csname r@ret8:fp16\endcsname{100.0}
\expandafter\def\csname r@ret8:fp16:sd\endcsname{0.0}
\expandafter\def\csname r@lost8:fp16\endcsname{0.0}
\expandafter\def\csname r@gain8:fp16\endcsname{0.0}
\expandafter\def\csname r@ret8:int8\endcsname{98.7}
\expandafter\def\csname r@ret8:int8:sd\endcsname{0.4}
\expandafter\def\csname r@lost8:int8\endcsname{0.7}
\expandafter\def\csname r@gain8:int8\endcsname{0.9}
\expandafter\def\csname r@ret8:int4\endcsname{90.7}
\expandafter\def\csname r@ret8:int4:sd\endcsname{0.3}
\expandafter\def\csname r@lost8:int4\endcsname{5.0}
\expandafter\def\csname r@gain8:int4\endcsname{5.1}
\expandafter\def\csname r@ret8:pr50\endcsname{88.8}
\expandafter\def\csname r@ret8:pr50:sd\endcsname{1.2}
\expandafter\def\csname r@lost8:pr50\endcsname{6.0}
\expandafter\def\csname r@gain8:pr50\endcsname{7.4}
\expandafter\def\csname r@ret8:pr75\endcsname{88.9}
\expandafter\def\csname r@ret8:pr75:sd\endcsname{0.6}
\expandafter\def\csname r@lost8:pr75\endcsname{5.9}
\expandafter\def\csname r@gain8:pr75\endcsname{6.5}
\expandafter\def\csname r@ret8:pr875\endcsname{87.9}
\expandafter\def\csname r@ret8:pr875:sd\endcsname{1.9}
\expandafter\def\csname r@lost8:pr875\endcsname{6.5}
\expandafter\def\csname r@gain8:pr875\endcsname{6.7}
\expandafter\def\csname r@ret8:dw45\endcsname{82.3}
\expandafter\def\csname r@ret8:dw45:sd\endcsname{0.5}
\expandafter\def\csname r@lost8:dw45\endcsname{9.5}
\expandafter\def\csname r@gain8:dw45\endcsname{6.4}
\expandafter\def\csname r@ret8:dw32\endcsname{77.4}
\expandafter\def\csname r@ret8:dw32:sd\endcsname{1.2}
\expandafter\def\csname r@lost8:dw32\endcsname{12.1}
\expandafter\def\csname r@gain8:dw32\endcsname{6.0}
\expandafter\def\csname r@ret8:dw23\endcsname{72.2}
\expandafter\def\csname r@ret8:dw23:sd\endcsname{1.4}
\expandafter\def\csname r@lost8:dw23\endcsname{14.9}
\expandafter\def\csname r@gain8:dw23\endcsname{5.3}
\expandafter\def\csname r@ret8:kd45\endcsname{86.6}
\expandafter\def\csname r@ret8:kd45:sd\endcsname{1.5}
\expandafter\def\csname r@lost8:kd45\endcsname{7.2}
\expandafter\def\csname r@gain8:kd45\endcsname{7.3}
\expandafter\def\csname r@ret8:kd32\endcsname{81.1}
\expandafter\def\csname r@ret8:kd32:sd\endcsname{2.4}
\expandafter\def\csname r@lost8:kd32\endcsname{10.1}
\expandafter\def\csname r@gain8:kd32\endcsname{6.9}
\expandafter\def\csname r@ret8:kd23\endcsname{76.8}
\expandafter\def\csname r@ret8:kd23:sd\endcsname{1.9}
\expandafter\def\csname r@lost8:kd23\endcsname{12.4}
\expandafter\def\csname r@gain8:kd23\endcsname{5.4}
\expandafter\def\csname r@ampslope5\endcsname{6.4}
\expandafter\def\csname r@ampslope8\endcsname{6.5}

\newcommand{\pp}{\,pp}
\newcommand{\ci}[1]{{\footnotesize[\R{#1:lo}, \R{#1:hi}]}}
\newcommand{\x}{$\times$}
\newcommand{\px}[1]{$#1{\times}#1$}
\newcommand{\RQ}[1]{\textbf{RQ#1}}

\title{Certified Adversarial Patch Robustness under Model \mbox{Compression}: A Controlled Study of Quantization, Pruning and Knowledge Distillation}

\author{\name Muhammad Abdullah Haroon \email l230734@lhr.nu.edu.pk \\
       \addr FAST School of Computing, National University of Computer and Emerging Sciences, Lahore, Pakistan
       \AND
       \name Abdul Rehman Antall \email l230605@lhr.nu.edu.pk \\
       \addr FAST School of Computing, National University of Computer and Emerging Sciences, Lahore, Pakistan
       \AND
       \name Muhammad Ali Hadi \email l230940@lhr.nu.edu.pk \\
       \addr FAST School of Computing, National University of Computer and Emerging Sciences, Lahore, Pakistan
       \AND
       \name Danyal Farhat \email danyal.farhat@lhr.nu.edu.pk \\
       \addr FAST School of Computing, National University of Computer and Emerging Sciences, Lahore, Pakistan}

\def\month{12}
\def\year{2026}
\def\openreview{\url{https://openreview.net/forum?id=XXXX}}

\begin{document}
\maketitle

\begin{abstract}
Image classifiers on cameras, drones and other edge devices are almost always compressed before deployment, and the
most practical physical attack on them is an adversarial patch. Certified defenses such as PatchCleanser can guarantee
that no patch of a given size changes a prediction, but no study has checked whether that guarantee survives
compression of the classifier underneath it. We answer this with a controlled study of 148 trained models
(over 150 GPU-hours). We train a certifiable ResNet-18 on CIFAR-10 and compress it at 2\x, 4\x\ and 8\x\ with
quantization (FP16, post-training INT8, quantization-aware INT4), unstructured magnitude pruning and knowledge
distillation. A dense network of the same size trained from scratch serves as a capacity control. Every
configuration is trained with three seeds and compared with paired confidence intervals, and the 4\x\ configurations
are repeated on GTSRB, on MobileNetV2 and on ImageNette with ResNet-50. Compression that keeps the trained weights
keeps the certificate: every quantized and pruned model stays within \R{keepworst5}\pp\ of the baseline's
\R{cert5def:baseline_resnet18}\% certified accuracy against a patch covering 2.4\% of the image, even at 8\x.
Retraining a smaller network does not: the matched dense model loses \R{d:cert5def:dense_small_8x-baseline_resnet18:abs}\pp\
at 8\x, about six points of certified accuracy for every point of clean accuracy, while a pruned model with the same
number of non-zero weights certifies \R{d:cert5def:prune_8x-dense_small_8x:abs}\pp\ more. The loss comes from capacity, not
sparsity. Weight-preserving compression also keeps the full model's attack surface, so quantization offers no protection
against patches made on the public full-precision model. Finally, accuracy under a single random occluder predicts
certified accuracy far better than clean accuracy (Spearman $\rho=$ \R{why:defended:occnoise8mean:cert5def} vs.\
\R{why:defended:cleanaccsubset:cert5def}), giving practitioners an attack-free check before deployment. ImageNette, where
the full ResNet-50 is over-parameterized for its data, is the one setting in which smaller models certify more.
\end{abstract}

\section{Introduction}
\label{sec:intro}

An adversarial patch is a small region of an image whose pixels an attacker controls completely
\citep{brown2017adversarial,karmon2018lavan}. Because it can be printed and placed in a scene, it is the threat model
that carries over most directly from the digital setting to the physical one. Certified defenses address it with a
guarantee rather than an empirical hope: for a certified image, PatchCleanser \citep{xiang2022patchcleanser} proves
that no patch of a given size, at any position, can change the prediction.

The systems that most need this guarantee are cameras, drones, vehicles and embedded sensors, and on these devices the
classifier is compressed before it is shipped, by quantization, by pruning or by distillation into a smaller network
\citep{han2016deep,jacob2018quantization,hinton2015distilling}. PatchCleanser, however, was evaluated only on full-size
classifiers. Work on compression and adversarial robustness has studied $\ell_p$ and universal perturbations
\citep{ye2019adversarial,sehwag2020hydra,matachana2021robustness} or empirical patch attacks on quantized models
\citep{guesmi2024exploring}, never certification. A practitioner who compresses a defended model therefore cannot tell
from the literature whether the certificate survives, how much of it survives, or which compression method to use.

\begin{figure}[t]
\centering
\begin{tikzpicture}[
  font=\footnotesize, >={Stealth[length=2mm]},
  box/.style={draw=black!55, rounded corners=2pt, align=center, inner sep=4pt, fill=white},
  fam/.style={box, text width=3.95cm, minimum height=0.9cm},
  ev/.style={box, text width=3.75cm, minimum height=0.78cm, fill=black!3},
  grp/.style={draw=black!35, dashed, rounded corners=4pt, inner sep=4pt}]
\node[box, minimum width=2.6cm, minimum height=2.2cm, fill=black!4] (base) {\textbf{Baseline}\\[2pt]
  ResNet-18, FP32\\trained with\\PatchCleanser\\mask augmentation};
\node[fam, right=1.15cm of base, yshift=1.45cm, draw=blue!70!black] (q) {\textbf{Quantization}\\FP16 / PTQ-INT8 / QAT-INT4};
\node[fam, below=0.22cm of q, draw=orange!85!black] (p) {\textbf{Unstructured pruning}\\50\,/\,75\,/\,87.5\% sparsity};
\node[fam, below=0.42cm of p, draw=teal!80!black] (d) {\textbf{Dense-$w$ (scratch)}\\widths 45\,/\,32\,/\,23};
\node[fam, below=0.22cm of d, draw=yellow!60!black] (k) {\textbf{KD-$w$ (distilled)}\\same widths, teacher = baseline};
\node[grp, fit=(q)(p), label={[font=\scriptsize\itshape, text=black!65]above:keep the trained weights}] (g1) {};
\node[grp, fit=(d)(k), label={[font=\scriptsize\itshape, text=black!65]below:retrain a smaller network}] (g2) {};
\foreach \t in {q,p,d,k} \draw[->, black!60] (base.east) -- (\t.west);
\node[ev, right=1.25cm of q, yshift=0.1cm] (e1) {\textbf{Certification} (RQ1, RQ4)\\PatchCleanser, \px{5} and \px{8}};
\node[ev, below=0.18cm of e1] (e2) {\textbf{White-box attacks} (RQ2)\\universal patch, LaVAN};
\node[ev, below=0.18cm of e2] (e3) {\textbf{Transfer} (RQ3)\\$13\times13$ source--target matrix};
\node[ev, below=0.18cm of e3] (e4) {\textbf{Attack-free predictors}\\occlusion, agreement, CKA};
\node[grp, fit=(e1)(e4)] (g3) {};
\draw[->, black!60] (g1.east) -- (g3.west |- g1.east);
\draw[->, black!60] (g2.east) -- (g3.west |- g2.east);
\node[below=0.55cm of base, align=center, font=\scriptsize, text=black!70] (sc)
  {each configuration: 3 seeds,\\vanilla and defended zoo};
\node[below=0.15cm of g3, align=center, font=\scriptsize, text=black!70]
  {CIFAR-10 / ResNet-18 at 2\x, 4\x, 8\x;\\4\x\ repeated on GTSRB, MobileNetV2, ImageNette};
\end{tikzpicture}
\caption{Study design. A certifiable baseline is compressed by four families at matched nominal ratios. Quantization
and pruning keep the trained weights; the dense and distilled networks are retrained at reduced width and serve as
the capacity control. All models are evaluated with the same certification, attack and transfer protocol.}
\label{fig:design}
\end{figure}
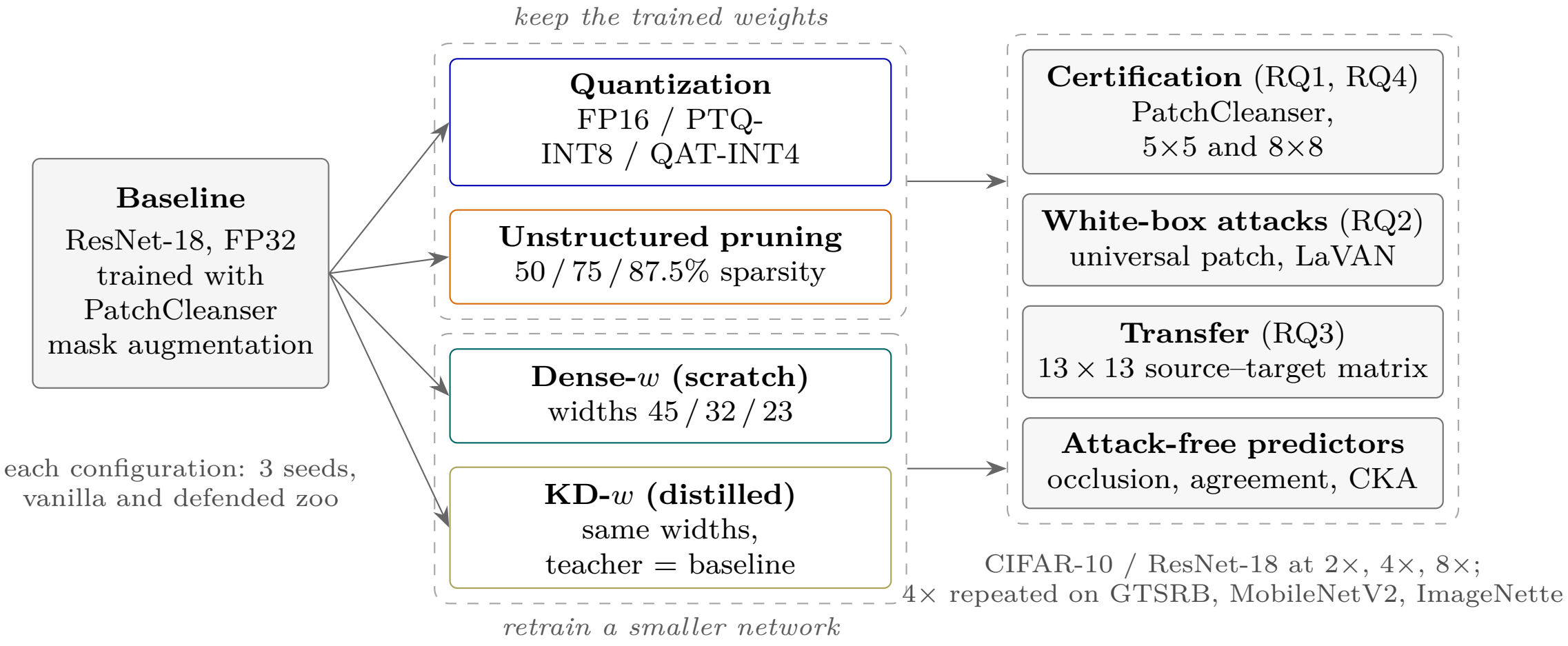

We close this gap with a study designed so that every difference between two models can be attributed to the
compression method (Figure~\ref{fig:design}). Four choices make this possible. First, all methods are compared at
matched nominal compression ratios of 2\x, 4\x\ and 8\x. Second, we add a \emph{capacity control}: for every pruned
network, a dense network with the same number of non-zero parameters trained from scratch. Pruned versus dense then
isolates sparsity from capacity, and distilled versus dense isolates what the teacher contributes. Third, we certify a
\emph{defended} zoo, built the way a deployed model would be built: the baseline is first trained to be certifiable and
only then compressed. Fourth, every configuration is trained with three seeds, and we claim an effect only when its
paired 95\% interval excludes zero.

We ask four research questions:
\begin{itemize}
\item[\RQ{1}] \emph{Does certified patch robustness survive compression?} Yes for quantization and pruning in every
setting we tested; no for networks retrained at reduced capacity, whose certified accuracy falls about six times faster
than their clean accuracy (Section~\ref{sec:cert}).
\item[\RQ{2}] \emph{How does compression change empirical patch vulnerability?} The compression families rank in the
same order as for certification, with smaller and noisier effects (Section~\ref{sec:attacks}).
\item[\RQ{3}] \emph{Do patches transfer between the full and the compressed model?} Almost completely to quantized
models, partly to pruned models and weakly to and from retrained models (Section~\ref{sec:transfer}).
\item[\RQ{4}] \emph{Is the cost caused by sparsity or by lost capacity?} By lost capacity (Section~\ref{sec:rq4}).
\end{itemize}
Section~\ref{sec:why} then asks which model properties, measurable without running an attack, predict these outcomes.

\paragraph{Contributions.}
(i) The first measurement of certified patch robustness under compression, covering four compression families, three
ratios, three seeds and four dataset--architecture settings. (ii) A capacity-controlled design that shows the loss of
certification comes from reduced capacity, not from sparsity. (iii) A per-image analysis showing that weight-preserving
compression changes \emph{which} images are certified no more than retraining the same network with another seed does.
(iv) Two attack-free predictors with practical value: occlusion accuracy for certification and prediction agreement for
transfer. (v) Code, configurations and per-run results for all 148 models.

\section{Related work}
\label{sec:related}

\paragraph{Patch attacks and certified defenses.} \citet{brown2017adversarial} introduced universal, printable patches;
LaVAN \citep{karmon2018lavan} optimizes a small patch per image. Certified defenses bound the effect of any patch of a
given size through interval bound propagation \citep{chiang2020certified}, (de)randomized smoothing over bands or blocks
\citep{levine2020randomized,salman2022certified}, small receptive fields with secure aggregation
\citep{xiang2021patchguard}, or double masking \citep{xiang2022patchcleanser}. We use PatchCleanser because it treats
the classifier as a black box and can therefore sit unchanged on top of any compressed model. PatchCURE
\citep{xiang2024patchcure} trades certified robustness against the inference cost of the defense itself; we instead
keep the defense fixed and compress the classifier beneath it.

\paragraph{Compression and adversarial robustness.} Most prior work concerns $\ell_p$ robustness and adversarial
training: pruning robust networks \citep{ye2019adversarial,sehwag2020hydra}, sparsity as a source of robustness
\citep{liao2022achieving}, and evidence that conclusions depend heavily on attack strength \citep{piras2024adversarial}.
Distillation can carry robustness from teacher to student \citep{goldblum2020adversarially}, and compression changes
\emph{which} inputs a model gets wrong even when average accuracy is unchanged \citep{hooker2019compressed}. Three
studies are closest to ours. \citet{matachana2021robustness} examine universal perturbations (not patches) on pruned and
quantized models and report weak transfer between pruned and full models. \citet{guesmi2024exploring} show that patch
attacks remain effective, and transfer, across quantization bit-widths. \citet{gritsch2024preserving} find that data
augmentation during pruning preserves robustness to universal patches. None of these measures certified robustness,
includes distillation, controls for capacity at matched size or reports variation across training seeds.

\paragraph{Transferability.} \citet{demontis2019adversarial} explain transfer of evasion attacks through the alignment
of input gradients between source and target. We test this account across compression families, alongside prediction
agreement and representation similarity \citep{kornblith2019similarity}.

\section{Experimental design}
\label{sec:setup}

\paragraph{Main setting.} We use CIFAR-10 \citep{krizhevsky2009learning} with a ResNet-18 \citep{he2016deep} adapted
to $32\times32$ inputs (3\x3 stem, no max-pooling), trained for 200 epochs with SGD, Nesterov momentum and a cosine
schedule. Input normalization is a layer inside every model, so patches and masks act on raw pixels in $[0,1]$. The
baseline reaches \R{clean:baseline_resnet18}\% clean accuracy. LaVAN and certification use a fixed subset of 1{,}000
test images, and universal patches the full test set.

\paragraph{Compression methods} (Table~\ref{tab:models}).
\emph{Quantization.} Batch normalization is folded into convolutions; weights are quantized symmetrically per channel
and activations asymmetrically per tensor. FP16 gives 2\x; INT8 post-training quantization with 20 calibration batches
(PTQ-INT8) gives 4\x; 4-bit weights with 8-bit activations after 15 epochs of quantization-aware training (QAT-INT4)
give 8\x. Quantization is simulated with a straight-through estimator \citep{bengio2013estimating} so that attacks can
differentiate through it.
\emph{Pruning.} Global unstructured magnitude pruning of all convolutional and linear weights at 50\%, 75\% and 87.5\%
sparsity in one shot, followed by 40 epochs of fine-tuning with fixed masks (Prune-50/75/87.5\%).
\emph{Dense-$w$ (capacity control).} ResNet-18 with channel widths $w=45, 32, 23$ (instead of 64), trained from scratch
with the baseline recipe. At each ratio it has the same number of non-zero parameters as the pruned model.
\emph{Knowledge distillation (KD-$w$).} The same three widths, trained from the baseline teacher with temperature 4 and
weight 0.9 on the soft loss \citep{hinton2015distilling}.
Methods are matched on the nominal ratio, and we also report the true storage ratio: weights at their bit-width, other
parameters at 32 bits and, for pruned models, a one-bit mask per weight. Hence 87.5\% sparsity stores at
\R{ratio:prune_8x}\x, not 8\x. Quantization and pruning keep the trained weights; Dense-$w$ and KD-$w$ train a new,
narrower network. We refer to the two groups as \emph{weight-preserving} and \emph{capacity-reducing} compression.

\begin{table}[t]
\centering
\caption{The 13 CIFAR-10 models: storage reduction relative to the FP32 baseline, non-zero parameters, and clean
accuracy of the vanilla and the defended (mask-augmented) zoo; mean {\scriptsize$\pm$ std} over \R{nseeds} seeds (\%).}
\label{tab:models}
\small
\begin{tabular}{lrrrr}
\toprule
Model & Storage & Nonzero & Clean (vanilla) & Clean (defended) \\
\midrule
Baseline & 1.00$\times$ & 11.17M & 95.2{\scriptsize$\pm$0.1} & 96.1{\scriptsize$\pm$0.1} \\
\midrule
FP16 & 2.00$\times$ & 11.17M & 95.2{\scriptsize$\pm$0.1} & 96.1{\scriptsize$\pm$0.1} \\
PTQ-INT8 & 4.00$\times$ & 11.17M & 95.2{\scriptsize$\pm$0.0} & 96.1{\scriptsize$\pm$0.1} \\
QAT-INT4 & 7.98$\times$ & 11.17M & 95.0{\scriptsize$\pm$0.1} & 95.8{\scriptsize$\pm$0.1} \\
\midrule
Prune-50\% & 1.88$\times$ & 5.59M & 95.3{\scriptsize$\pm$0.1} & 95.9{\scriptsize$\pm$0.2} \\
Prune-75\% & 3.55$\times$ & 2.80M & 95.4{\scriptsize$\pm$0.1} & 96.1{\scriptsize$\pm$0.1} \\
Prune-87.5\% & 6.37$\times$ & 1.41M & 95.4{\scriptsize$\pm$0.1} & 95.9{\scriptsize$\pm$0.2} \\
\midrule
Dense-w45 & 2.02$\times$ & 5.53M & 95.2{\scriptsize$\pm$0.0} & 95.7{\scriptsize$\pm$0.1} \\
Dense-w32 & 3.99$\times$ & 2.80M & 94.6{\scriptsize$\pm$0.2} & 95.1{\scriptsize$\pm$0.3} \\
Dense-w23 & 7.72$\times$ & 1.45M & 94.0{\scriptsize$\pm$0.1} & 94.5{\scriptsize$\pm$0.1} \\
\midrule
KD-w45 & 2.02$\times$ & 5.53M & 95.3{\scriptsize$\pm$0.2} & 96.1{\scriptsize$\pm$0.1} \\
KD-w32 & 3.99$\times$ & 2.80M & 94.9{\scriptsize$\pm$0.2} & 95.7{\scriptsize$\pm$0.1} \\
KD-w23 & 7.72$\times$ & 1.45M & 94.4{\scriptsize$\pm$0.2} & 94.9{\scriptsize$\pm$0.0} \\
\bottomrule
\end{tabular}

\end{table}

\paragraph{Certification and the defended zoo.} We use PatchCleanser \citep{xiang2022patchcleanser} against square
patches of side 5\,px (2.4\% of the image) and 8\,px (6.25\%). Following the authors' construction with $k=6$ target
positions per axis, the stride is $s=\lceil(32-p+1)/6\rceil=5$ and the mask side is $p+s-1$, which yields $6\times6$
masks of 9\,px for $p=5$ and $5\times5$ masks of 12\,px for $p=8$. Masks are filled with the dataset mean, and we
verified exhaustively that they cover every patch position. A vanilla classifier is nearly uncertifiable under this
protocol: the baseline certifies \R{cert5vanilla:baseline_resnet18}\% of images against the 5\,px patch and
\R{cert8vanilla:baseline_resnet18}\% against the 8\,px patch, because a single 9--12\,px mask removes too much of a
32\,px image for a network never trained on masked inputs. We therefore also build a \emph{defended zoo}. The baseline
is retrained with mask augmentation (each training image receives zero, one or two masks drawn from both mask sets with
equal probability), every compression method is then applied to this model, and augmentation stays on in all
fine-tuning, quantization-aware training and distillation runs. The order is \emph{defend, then compress}, as it would be
for a deployed model. All certification results below refer to the defended zoo unless stated otherwise.

\paragraph{Patch attacks.} \emph{Universal patches} \citep{brown2017adversarial}: one targeted patch per class (all ten,
so no target is selected), optimized with Adam (learning rate 0.02, 1{,}000 steps, batch 128) with expectation over
location on the training set. We report accuracy with the patch (Univ-5, Univ-8) and the target hit rate averaged over
targets. A random-noise patch of the same size (Noise-8) measures the effect of occlusion alone.
\emph{LaVAN} \citep{karmon2018lavan}: per image, 100 signed-gradient steps of size 0.05 with up to 10 restarts at new
locations, untargeted (robust accuracy, LaVAN-5) and targeted to a fixed random wrong class.
\emph{Adaptive attacks on quantized models.} Each quantized model is attacked through the straight-through estimator
and with BPDA through its FP32 copy \citep{athalye2018obfuscated}; we report the stronger attack per model, patch size
and mode (not a per-image union, which would double the attack budget). Attack hyper-parameters were tuned on the
baseline (Appendix~\ref{app:impl}).
\emph{Transfer.} Every model's patches are pasted on every other model at the same locations, giving a $13\times13$
matrix. LaVAN transfer is the share of the source's successful patches that also fool the target, over images both
models classify correctly, next to a random-noise patch at the same locations as an occlusion control.

\paragraph{Generalization settings.} The baseline and the four 4\x\ methods (PTQ-INT8, Prune-75\%, Dense, KD) are
repeated, in vanilla and defended versions and with every attack, transfer and certification experiment, in three
further settings. \textbf{GTSRB} \citep{stallkamp2012man}: ResNet-18 at 32\,px, 43 classes, 100 epochs, no horizontal
flips; three seeds. \textbf{MobileNetV2} \citep{sandler2018mobilenetv2} on CIFAR-10: a second architecture designed
for edge devices, 120 epochs; three seeds. \textbf{ImageNette} \citep{howard2019imagenette} at 224\,px with ResNet-50
trained from scratch (ImageNet pretraining would leak the classes and could not be shared by the narrow models); patch
sides of 35 and 56\,px cover the same image fractions as 5 and 8\,px at 32\,px; LaVAN and certification on 500 images;
one seed. In each setting the narrow widths are chosen to store about 4\x\ fewer bits.

\paragraph{Statistical protocol.} Every CIFAR-10, GTSRB and MobileNetV2 configuration is trained with seeds 42, 43
and 44. Attack and mask randomness is fixed across training seeds, so comparisons are paired: we report the mean of the
per-seed differences with a 95\% $t$-interval ($n=3$, two degrees of freedom) and call a difference significant only
when this interval excludes zero. For certification we additionally report a paired bootstrap over the 1{,}000
evaluation images (10{,}000 resamples), which captures image sampling but not training noise. With $n=3$ the seed
intervals are wide, so a non-significant difference is not evidence of equivalence; where it matters we state the
largest loss the interval allows. We make no correction for multiple comparisons. In total the study trains 148 models
(Appendix~\ref{app:compute}).

\section{RQ1: Certified robustness under compression}
\label{sec:cert}

\begin{figure}[t]
\centering
\includegraphics[width=\linewidth]{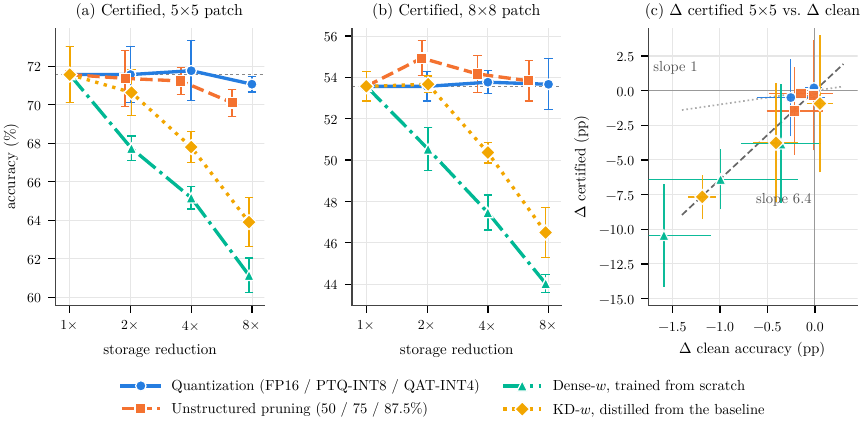}
\caption{Defended zoo on CIFAR-10. (a, b) PatchCleanser certified accuracy against true storage reduction; the dotted
line is the defended baseline (mean $\pm$ std over three seeds). Weight-preserving compression stays on the baseline;
capacity reduction falls steadily. (c) Paired change in certified accuracy against paired change in clean accuracy for
the 12 compressed models (bars: 95\% $t$-intervals over seeds). The dashed least-squares line has slope
\R{ampslope5}; the dotted line marks slope 1.}
\label{fig:cert}
\end{figure}

Mask augmentation raises the baseline's certified accuracy from \R{cert5vanilla:baseline_resnet18}\% to
\R{cert5def:baseline_resnet18}\% for the 5\,px patch and from \R{cert8vanilla:baseline_resnet18}\% to
\R{cert8def:baseline_resnet18}\% for the 8\,px patch, at a clean accuracy of \R{defclean:baseline_resnet18}\%. This
defended baseline is the reference for every comparison in this section.

\paragraph{Weight-preserving compression keeps the certificate.} Across FP16, PTQ-INT8, QAT-INT4 and all three pruning
levels, certified accuracy stays within \R{keepworst5}\pp\ of the baseline for the 5\,px patch and is never lower for
the 8\,px patch (Figure~\ref{fig:cert}a,b; Table~\ref{tab:diffs}). FP16 certifies exactly the same images as the
baseline in every seed. QAT-INT4, the most aggressive quantization, changes 5\,px certified accuracy by
\R{d:cert5def:quant_8x_int4-baseline_resnet18}\pp\ \ci{d:cert5def:quant_8x_int4-baseline_resnet18}. The only change
the image bootstrap can resolve is a small loss for Prune-87.5\%, \R{b:cert5def:prune_8x-baseline_resnet18}\pp\
\ci{b:cert5def:prune_8x-baseline_resnet18}. Because three seeds give wide intervals, the most conservative reading is
that no weight-preserving model loses more than 4.6\pp\ (the lowest seed-interval bound); the capacity-reducing models
at the same ratios lose far more.

\paragraph{Capacity reduction loses the certificate, faster than it loses accuracy.} Dense-$w$ models lose
\R{d:cert5def:dense_small_2x-baseline_resnet18:abs}, \R{d:cert5def:dense_small_4x-baseline_resnet18:abs} and
\R{d:cert5def:dense_small_8x-baseline_resnet18:abs}\pp\ of 5\,px certified accuracy at 2\x, 4\x\ and 8\x; the 4\x\
and 8\x\ intervals exclude zero, as do all three intervals for the 8\,px patch. Distillation recovers part of the loss
but not all of it (KD-w23: \R{d:cert5def:kd_8x-baseline_resnet18}\pp\ \ci{d:cert5def:kd_8x-baseline_resnet18}).
The losses in clean accuracy are small by comparison: \R{d:defclean:dense_small_8x-baseline_resnet18}\pp\ for Dense-w23
and \R{d:defclean:kd_8x-baseline_resnet18}\pp\ for KD-w23. Across all compressed models, certified accuracy falls by
about \R{ampslope5} points per point of clean accuracy (Figure~\ref{fig:cert}c). The reason lies in what a certificate
demands. PatchCleanser certifies an image only if the label is correct under \emph{every} pair of masks, so a small drop
in accuracy on occluded inputs is compounded over the whole mask set. Certification is the first property a smaller
model gives up.

\begin{table}[t]
\centering
\caption{Paired differences on CIFAR-10 (pp): mean over three seeds {\scriptsize[95\% $t$-interval]}. Bold marks an
interval that excludes zero. Clean, Univ-8 and LaVAN-5 use the vanilla zoo; certification columns use the defended zoo.
Zero-width intervals (FP16; Prune-50\% Cert-5) arise when all three seeds give the same difference and should not be
read as strong evidence.}
\label{tab:diffs}
\small
\resizebox{\linewidth}{!}{\begin{tabular}{lrrrrr}
\toprule
Comparison & Clean & Univ-8 & LaVAN-5 & Cert-5 (def) & Cert-8 (def) \\
\midrule
FP16 $-$ Baseline & +0.0 {\scriptsize[$-$0.0, +0.0]} & $-$0.2 {\scriptsize[$-$1.9, +1.5]} & $-$0.3 {\scriptsize[$-$2.2, +1.6]} & +0.0 {\scriptsize[+0.0, +0.0]} & +0.0 {\scriptsize[+0.0, +0.0]} \\
PTQ-INT8 $-$ Baseline & +0.0 {\scriptsize[$-$0.1, +0.2]} & +1.5 {\scriptsize[$-$0.5, +3.5]} & +1.9 {\scriptsize[$-$0.7, +4.6]} & +0.2 {\scriptsize[$-$0.0, +0.4]} & +0.2 {\scriptsize[$-$0.2, +0.6]} \\
QAT-INT4 $-$ Baseline & $-$0.2 {\scriptsize[$-$0.5, +0.0]} & $-$2.2 {\scriptsize[$-$5.1, +0.7]} & +0.3 {\scriptsize[$-$0.5, +1.2]} & $-$0.5 {\scriptsize[$-$3.3, +2.3]} & +0.1 {\scriptsize[$-$1.4, +1.6]} \\
\midrule
Prune-50\% $-$ Baseline & +0.1 {\scriptsize[$-$0.2, +0.4]} & +1.4 {\scriptsize[$-$5.2, +7.9]} & +1.3 {\scriptsize[$-$0.6, +3.1]} & \textbf{$-$0.2 {\scriptsize[$-$0.2, $-$0.2]}} & \textbf{+1.4 {\scriptsize[+0.6, +2.1]}} \\
Prune-75\% $-$ Baseline & +0.2 {\scriptsize[$-$0.3, +0.7]} & \textbf{+3.2 {\scriptsize[+0.8, +5.6]}} & +0.1 {\scriptsize[$-$0.6, +0.8]} & $-$0.3 {\scriptsize[$-$4.3, +3.7]} & +0.6 {\scriptsize[$-$0.7, +1.9]} \\
Prune-87.5\% $-$ Baseline & +0.2 {\scriptsize[$-$0.2, +0.5]} & +0.5 {\scriptsize[$-$4.4, +5.3]} & +0.5 {\scriptsize[$-$3.0, +3.9]} & $-$1.5 {\scriptsize[$-$4.6, +1.7]} & +0.3 {\scriptsize[$-$2.4, +2.9]} \\
\midrule
Dense-w45 $-$ Baseline & $-$0.0 {\scriptsize[$-$0.3, +0.3]} & $-$1.9 {\scriptsize[$-$8.2, +4.3]} & $-$1.5 {\scriptsize[$-$3.3, +0.2]} & $-$3.8 {\scriptsize[$-$8.1, +0.4]} & \textbf{$-$3.0 {\scriptsize[$-$4.0, $-$2.1]}} \\
Dense-w32 $-$ Baseline & \textbf{$-$0.6 {\scriptsize[$-$0.9, $-$0.3]}} & \textbf{$-$4.7 {\scriptsize[$-$9.3, $-$0.2]}} & $-$2.9 {\scriptsize[$-$6.1, +0.2]} & \textbf{$-$6.4 {\scriptsize[$-$8.6, $-$4.2]}} & \textbf{$-$6.1 {\scriptsize[$-$7.6, $-$4.6]}} \\
Dense-w23 $-$ Baseline & \textbf{$-$1.2 {\scriptsize[$-$1.6, $-$0.8]}} & \textbf{$-$6.7 {\scriptsize[$-$12.3, $-$1.0]}} & \textbf{$-$3.6 {\scriptsize[$-$4.5, $-$2.7]}} & \textbf{$-$10.4 {\scriptsize[$-$14.2, $-$6.7]}} & \textbf{$-$9.5 {\scriptsize[$-$10.2, $-$8.9]}} \\
\midrule
KD-w45 $-$ Baseline & +0.1 {\scriptsize[$-$0.2, +0.5]} & +1.3 {\scriptsize[$-$1.2, +3.8]} & \textbf{+2.1 {\scriptsize[+1.0, +3.2]}} & $-$0.9 {\scriptsize[$-$5.9, +4.0]} & +0.1 {\scriptsize[$-$1.0, +1.2]} \\
KD-w32 $-$ Baseline & $-$0.3 {\scriptsize[$-$0.7, +0.1]} & $-$1.7 {\scriptsize[$-$7.8, +4.4]} & $-$0.6 {\scriptsize[$-$6.3, +5.2]} & $-$3.8 {\scriptsize[$-$8.1, +0.5]} & \textbf{$-$3.2 {\scriptsize[$-$5.8, $-$0.6]}} \\
KD-w23 $-$ Baseline & \textbf{$-$0.8 {\scriptsize[$-$1.5, $-$0.2]}} & \textbf{$-$4.6 {\scriptsize[$-$8.1, $-$1.2]}} & \textbf{$-$2.5 {\scriptsize[$-$4.0, $-$1.0]}} & \textbf{$-$7.7 {\scriptsize[$-$9.3, $-$6.1]}} & \textbf{$-$7.1 {\scriptsize[$-$8.3, $-$5.8]}} \\
\midrule
Prune-50\% $-$ Dense-w45 & +0.1 {\scriptsize[$-$0.2, +0.5]} & +3.3 {\scriptsize[$-$9.0, +15.6]} & \textbf{+2.8 {\scriptsize[+1.2, +4.4]}} & +3.6 {\scriptsize[$-$0.6, +7.9]} & \textbf{+4.4 {\scriptsize[+3.0, +5.8]}} \\
Prune-75\% $-$ Dense-w32 & \textbf{+0.8 {\scriptsize[+0.1, +1.5]}} & \textbf{+7.9 {\scriptsize[+2.9, +13.0]}} & +3.0 {\scriptsize[$-$0.8, +6.9]} & \textbf{+6.1 {\scriptsize[+3.8, +8.4]}} & \textbf{+6.7 {\scriptsize[+3.9, +9.5]}} \\
Prune-87.5\% $-$ Dense-w23 & \textbf{+1.4 {\scriptsize[+0.8, +1.9]}} & +7.1 {\scriptsize[$-$2.8, +17.1]} & \textbf{+4.1 {\scriptsize[+1.3, +6.8]}} & \textbf{+9.0 {\scriptsize[+8.2, +9.7]}} & \textbf{+9.8 {\scriptsize[+7.4, +12.2]}} \\
\midrule
KD-w45 $-$ Dense-w45 & +0.1 {\scriptsize[$-$0.5, +0.8]} & +3.2 {\scriptsize[$-$3.6, +10.1]} & \textbf{+3.6 {\scriptsize[+2.1, +5.2]}} & \textbf{+2.9 {\scriptsize[+1.5, +4.3]}} & \textbf{+3.1 {\scriptsize[+1.1, +5.2]}} \\
KD-w32 $-$ Dense-w32 & +0.3 {\scriptsize[$-$0.2, +0.8]} & +3.0 {\scriptsize[$-$6.3, +12.4]} & +2.4 {\scriptsize[$-$1.5, +6.2]} & \textbf{+2.6 {\scriptsize[+0.1, +5.2]}} & +2.9 {\scriptsize[$-$0.4, +6.2]} \\
KD-w23 $-$ Dense-w23 & \textbf{+0.4 {\scriptsize[+0.1, +0.6]}} & +2.0 {\scriptsize[$-$2.3, +6.4]} & +1.1 {\scriptsize[$-$0.6, +2.8]} & +2.8 {\scriptsize[$-$1.5, +7.0]} & \textbf{+2.5 {\scriptsize[+0.6, +4.4]}} \\
\bottomrule
\end{tabular}
}
\end{table}

\begin{figure}[t]
\centering
\includegraphics[width=0.92\linewidth]{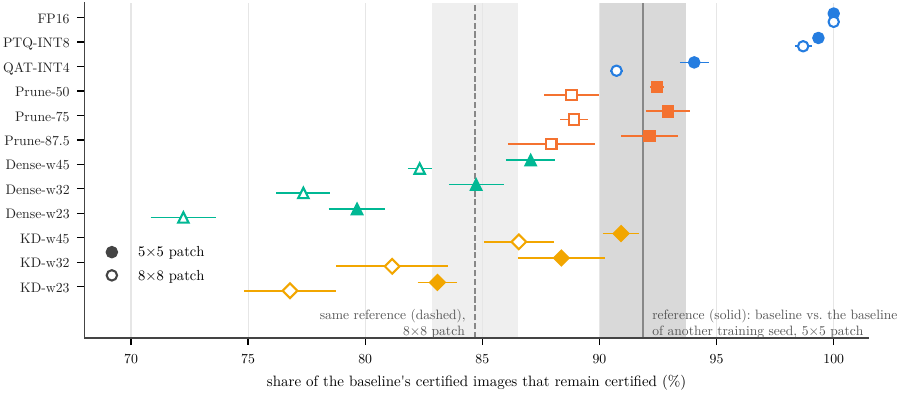}
\caption{Per-image certificate retention on CIFAR-10 (defended zoo, mean $\pm$ std over seeds). Each marker is the
share of images certified by the same-seed baseline that the compressed model also certifies. Grey bands: the same
quantity for the baseline against a baseline trained from another seed (mean $\pm$ std), a reference for ordinary
training noise.}
\label{fig:retention}
\end{figure}

\paragraph{Which images keep their certificate?} Equal certified accuracy does not imply that the same images are
certified. Figure~\ref{fig:retention} measures, for each compressed model, the share of the baseline's certified images
that remain certified. As a yardstick we compare the baseline with itself trained from a different seed: only
\R{ret5:seedref}\% of its 5\,px certificates carry over, so certificates are partly a property of the training run.
PTQ-INT8 keeps \R{ret5:int8}\% of the baseline's certificates, close to the identity. Pruning keeps
\R{ret5:pr875}--\R{ret5:pr75}\%, about as many as a reseeded baseline, and gains almost as many new certificates as it
loses (Appendix Table~\ref{tab:retention}), which is why its certified accuracy does not move. Capacity reduction falls
below the yardstick and the gap widens with compression: Dense-w23 keeps \R{ret5:dw23}\% and KD-w23
\R{ret5:kd23}\%, losing \R{lost5:dw23} and \R{lost5:kd23} points of certificates while gaining only
\R{gain5:dw23}--\R{gain5:kd23}. Weight-preserving compression thus perturbs the certificate set within the range of
ordinary training noise, whereas capacity reduction removes certificates systematically.

\begin{figure}[t]
\centering
\includegraphics[width=\linewidth]{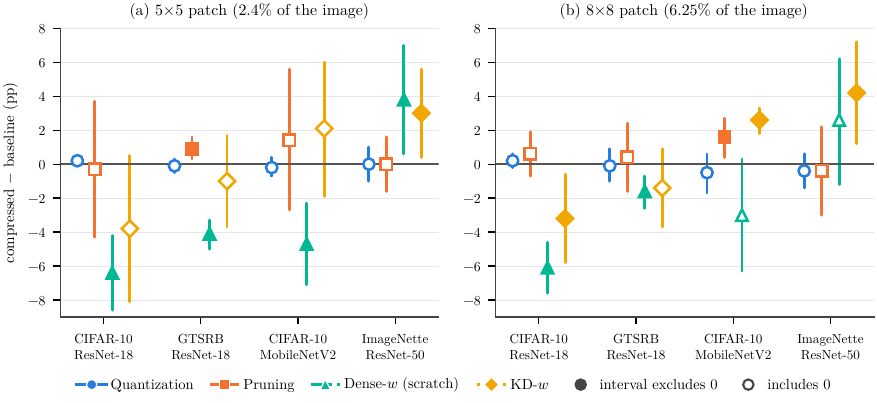}
\caption{Change in defended certified accuracy of each 4\x\ method relative to its own baseline, in four settings.
Bars are 95\% $t$-intervals over three seeds (ImageNette: one seed, paired image bootstrap). Filled markers: the
interval excludes zero.}
\label{fig:settings}
\end{figure}

\paragraph{The pattern holds across datasets and architectures, with one instructive exception}
(Figure~\ref{fig:settings}). On GTSRB, PTQ-INT8 and pruning stay within a point of the baseline
(\R{gtsrb:cert5def:baseline}\% certified, 5\,px), while the dense model loses
\R{gtsrb:d:cert5def:dense_small_4x-baseline:abs}\pp\ \ci{gtsrb:d:cert5def:dense_small_4x-baseline} even though its
clean accuracy does not drop (\R{gtsrb:d:defclean:dense_small_4x-baseline}\pp). Clean accuracy alone would have hidden
this loss. On MobileNetV2 the dense model loses \R{mbv2:d:cert5def:dense_small_4x-baseline:abs}\pp\
\ci{mbv2:d:cert5def:dense_small_4x-baseline}, while KD \emph{gains} \R{mbv2:d:cert8def:kd_4x-baseline}\pp\
\ci{mbv2:d:cert8def:kd_4x-baseline} for the large patch. On ImageNette (one seed, image-bootstrap intervals),
quantization and pruning are again neutral, but the dense and KD models certify \emph{more} images than the baseline
(\R{inette:b:cert5def:dense_small_4x-baseline}\pp\ \ci{inette:b:cert5def:dense_small_4x-baseline} and
\R{inette:b:cert5def:kd_4x-baseline}\pp\ \ci{inette:b:cert5def:kd_4x-baseline}). They are also more accurate
(\R{inette:defclean:dense_small_4x}\% and \R{inette:defclean:kd_4x}\% defended clean accuracy against
\R{inette:defclean:baseline}\%): a ResNet-50 trained from scratch on 9{,}469 images is over-parameterized, and a narrower
network generalizes better. A smaller model therefore does not lose certification because it is smaller. It loses
certification when it becomes less robust to occlusion, which Section~\ref{sec:why} measures directly.

\section{RQ2: Empirical patch attacks}
\label{sec:attacks}

Certification is a worst-case guarantee; attacks show how models behave against a concrete adversary. The compression
families rank in the same order, although the effects are smaller relative to seed variation
(Figure~\ref{fig:attacks}; full results in Appendix Table~\ref{tab:attacks}).

\begin{figure}[t]
\centering
\includegraphics[width=\linewidth]{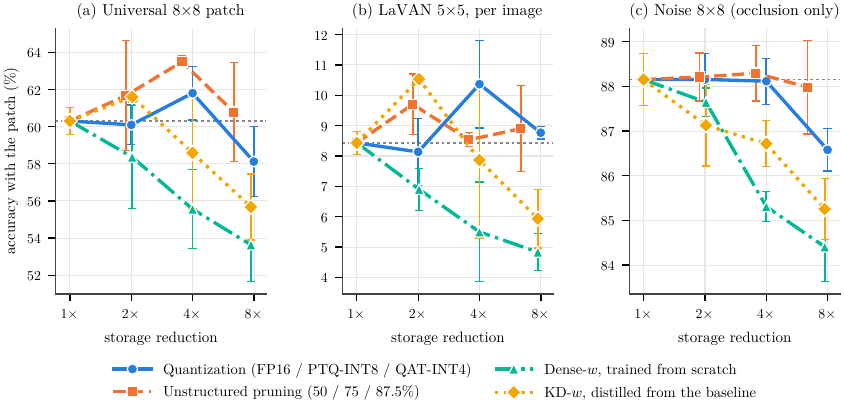}
\caption{Vanilla zoo on CIFAR-10: accuracy under (a) the universal 8\,px patch, (b) the per-image LaVAN 5\,px patch
and (c) a random-noise 8\,px patch that only occludes, against true storage reduction (mean $\pm$ std over three seeds;
dotted line: baseline).}
\label{fig:attacks}
\end{figure}

\paragraph{Weight-preserving compression is neutral or slightly beneficial.} The universal 8\,px patch leaves the
baseline at \R{u8acc:baseline_resnet18}\% accuracy. No quantized or pruned model is significantly worse, and
Prune-75\% is significantly better (\R{d:u8acc:prune_4x-baseline_resnet18}\pp\
\ci{d:u8acc:prune_4x-baseline_resnet18}). The one significant cost is that QAT-INT4 raises the 8\,px target hit rate by
\R{d:u8hit:quant_8x_int4-baseline_resnet18}\pp\ \ci{d:u8hit:quant_8x_int4-baseline_resnet18}. BPDA through the FP32
copy never beat the straight-through attack by enough to change any conclusion, and on QAT-INT4 the straight-through
attack was the stronger of the two, so we see no sign of gradient masking.

\paragraph{Capacity reduction increases vulnerability.} Under the universal 8\,px patch, Dense-w32 and Dense-w23 lose
\R{d:u8acc:dense_small_4x-baseline_resnet18:abs} and \R{d:u8acc:dense_small_8x-baseline_resnet18:abs}\pp\ of accuracy,
and KD-w23 loses \R{d:u8acc:kd_8x-baseline_resnet18:abs}\pp. Part of this is occlusion alone: the same models lose
\R{d:noise8acc:dense_small_8x-baseline_resnet18:abs} and \R{d:noise8acc:kd_8x-baseline_resnet18:abs}\pp\ under a
random-noise patch (Figure~\ref{fig:attacks}c). Per-image LaVAN patches are far stronger. At 8\,px no model keeps more
than \R{l8max}\% robust accuracy, so only the 5\,px patch separates models. There, Dense-w23 is the most vulnerable
model (\R{l5robust:dense_small_8x}\% robust accuracy against \R{l5robust:baseline_resnet18}\% for the baseline), and
dense models are the easiest to steer to a chosen class (Dense-w32 targeted hit rate
\R{d:l5tgthit:dense_small_4x-baseline_resnet18}\pp\ \ci{d:l5tgthit:dense_small_4x-baseline_resnet18}).

\paragraph{Robustness of the conclusions.} An untargeted universal patch ranks the 13 models in the same order as the
targeted one (Spearman $\rho=$ \R{j9:rank:u8accuu8acc} at 8\,px, \R{j9:rank:u5accuu5acc} at 5\,px) and widens the gap
for capacity reduction (Dense-w32: \R{j9:d:uu8acc:dense_small_4x-baseline_resnet18}\pp\
\ci{j9:d:uu8acc:dense_small_4x-baseline_resnet18}). LaVAN with the Carlini--Wagner margin loss
\citep{carlini2017towards} ranks the 4\x\ models exactly as the cross-entropy version does
($\rho=$ \R{j9:rank:l5robustlm5robust}; Appendix~\ref{app:variants}). In the generalization settings the differences
are smaller: on GTSRB only pruning differs significantly from the baseline, and it is more robust
(\R{gtsrb:d:u8acc:prune_4x-baseline}\pp\ \ci{gtsrb:d:u8acc:prune_4x-baseline}), and on ImageNette the narrower models
are more robust, consistent with their certification results (Appendix~\ref{app:settings}).

\section{RQ3: Transfer between full and compressed models}
\label{sec:transfer}

\begin{figure}[t]
\centering
\includegraphics[width=\linewidth]{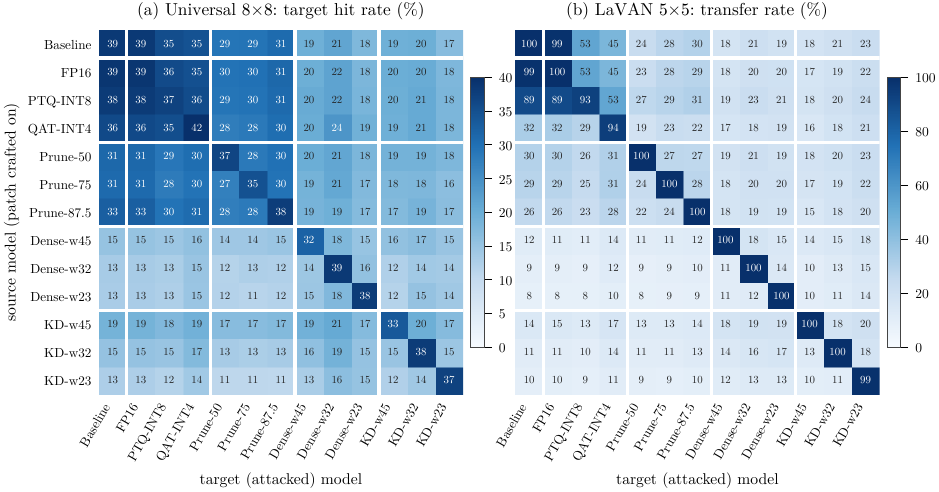}
\caption{Transfer of patches between all 13 CIFAR-10 models (mean over three seeds). Rows: model the patch was crafted
on; columns: model it is pasted on; the diagonal is white-box. (a) Universal 8\,px target hit rate. (b) LaVAN 5\,px
untargeted transfer rate; a random-noise patch at the same locations transfers at
\R{tl5noise:quant_4x_int8}--\R{tl5noise:dense_small_4x}\%. White lines separate the compression families.}
\label{fig:transfer}
\end{figure}

The realistic attacker on a deployed device does not hold the compressed model, but often holds the public
full-precision model it came from. Figure~\ref{fig:transfer} shows the complete transfer matrix.

\paragraph{Quantized deployments inherit the full model's patches.} The top-left block of Figure~\ref{fig:transfer} is
nearly uniform. A universal patch crafted on the FP32 model hits PTQ-INT8 \R{tu8hitfulltocomp:quant_4x_int8}\% of the
time, against \R{u8hit:quant_4x_int8}\% for a patch crafted on PTQ-INT8 itself. Per-image patches transfer less
completely, because LaVAN stops at the first success and leaves each patch just across the source's decision boundary,
where quantization error can push it back. Even so, they transfer at \R{tl5ratefulltocomp:quant_4x_int8}\% to PTQ-INT8
and \R{tl5ratefulltocomp:quant_8x_int4}\% to QAT-INT4, against \R{tl5noise:quant_4x_int8}\% for a noise patch. In the
other direction, PTQ-INT8 patches fool the FP32 model \R{tl5ratecomptofull:quant_4x_int8}\% of the time. Quantization
therefore offers no protection against an attacker who holds the public weights.

\paragraph{Pruning lies in between; retrained networks share little.} Universal patches transfer at about
\R{tu8hitfulltocomp:prune_4x}\% between the FP32 and the Prune-75\% model in both directions. Dense and KD models are
reached less often (\R{tu8hitfulltocomp:dense_small_4x}\% and \R{tu8hitfulltocomp:kd_4x}\% at 4\x), and their own patches
reach the FP32 model less often still (\R{tu8hitcomptofull:dense_small_4x}\% and \R{tu8hitcomptofull:kd_4x}\%). LaVAN
patches from Dense-w32 transfer to the FP32 model at \R{tl5ratecomptofull:dense_small_4x}\%, barely above the
\R{tl5noise:dense_small_4x}\% noise control. At equal size, a pruned model shares far more of the full model's attack
surface than a dense one (\R{d:tl5ratecomptofull:prune_4x-dense_small_4x}\pp\
\ci{d:tl5ratecomptofull:prune_4x-dense_small_4x}, LaVAN, compressed $\to$ full), while distillation adds only a little
(\R{d:tl5ratecomptofull:kd_4x-dense_small_4x}\pp\ \ci{d:tl5ratecomptofull:kd_4x-dense_small_4x} over Dense-w32).

\paragraph{The ordering holds in every setting.} For LaVAN patches from the full model, the order is quantized $>$
pruned $>$ KD $\approx$ dense in all four settings: on GTSRB \R{gtsrb:tl5ratefulltocomp:quant_4x_int8}\%,
\R{gtsrb:tl5ratefulltocomp:prune_4x}\%, \R{gtsrb:tl5ratefulltocomp:kd_4x}\% and
\R{gtsrb:tl5ratefulltocomp:dense_small_4x}\%; on ImageNette \R{inette:tl5ratefulltocomp:quant_4x_int8}\%,
\R{inette:tl5ratefulltocomp:prune_4x}\%, \R{inette:tl5ratefulltocomp:kd_4x}\% and
\R{inette:tl5ratefulltocomp:dense_small_4x}\% (Appendix Table~\ref{tab:settings}). Universal patches are a weaker
test outside CIFAR-10: on GTSRB the white-box hit rate is only \R{gtsrb:u8hit:baseline}\%, and on ImageNette pruning
and quantization receive universal patches equally often.

\section{RQ4: Sparsity or capacity?}
\label{sec:rq4}

At each ratio, the pruned and the dense model have the same number of non-zero parameters. The only difference is
whether those parameters are a sparse subset of the trained network or a smaller network trained from scratch. The
pruned model certifies more images at every ratio (Table~\ref{tab:diffs}): by
\R{d:cert5def:prune_2x-dense_small_2x}, \R{d:cert5def:prune_4x-dense_small_4x} and
\R{d:cert5def:prune_8x-dense_small_8x}\pp\ for the 5\,px patch and by \R{d:cert8def:prune_2x-dense_small_2x},
\R{d:cert8def:prune_4x-dense_small_4x} and \R{d:cert8def:prune_8x-dense_small_8x}\pp\ for the 8\,px patch at 2\x, 4\x\
and 8\x, with every 8\,px interval excluding zero. Pruned models are also more robust to the universal patch at 4\x\
(\R{d:u8acc:prune_4x-dense_small_4x}\pp\ \ci{d:u8acc:prune_4x-dense_small_4x}). The gap replicates on GTSRB
(\R{gtsrb:d:cert5def:prune_4x-dense_small_4x}\pp\ \ci{gtsrb:d:cert5def:prune_4x-dense_small_4x}) and on MobileNetV2
(\R{mbv2:d:cert5def:prune_4x-dense_small_4x}\pp\ \ci{mbv2:d:cert5def:prune_4x-dense_small_4x}).

Sparsity is therefore not what costs certification; lost capacity is. Pruning retains most of the trained network's
capacity in its surviving weights, consistent with lottery-ticket findings that a sparse subnetwork does not behave
like a small dense network \citep{frankle2019lottery,liao2022achieving}. ImageNette is again the exception: the pruned
model matches the baseline and the dense model exceeds both, because there the full model has more capacity than the
data supports.

\section{What predicts certification and transfer?}
\label{sec:why}

A practitioner choosing a compressed model would like to know whether its certificate can be trusted without running a
full certification or an attack. For each of the 39 vanilla and 39 defended CIFAR-10 (model, seed) pairs we measured
properties that need no attack: accuracy with a grey or random-noise square at every position of a stride-3 grid (mean,
worst position, and the share of images correct at \emph{every} position), the logit margin, the norm and spatial
concentration of the input gradient, and similarity to the same-seed baseline (top-1 agreement on the test set, linear
CKA of penultimate features \citep{kornblith2019similarity} and input-gradient cosine
\citep{demontis2019adversarial}). We report Spearman $\rho$ with a 95\% cluster bootstrap that resamples whole models,
and the partial $\rho$ given clean accuracy, which asks whether a property adds information beyond accuracy.

\begin{figure}[t]
\centering
\includegraphics[width=\linewidth]{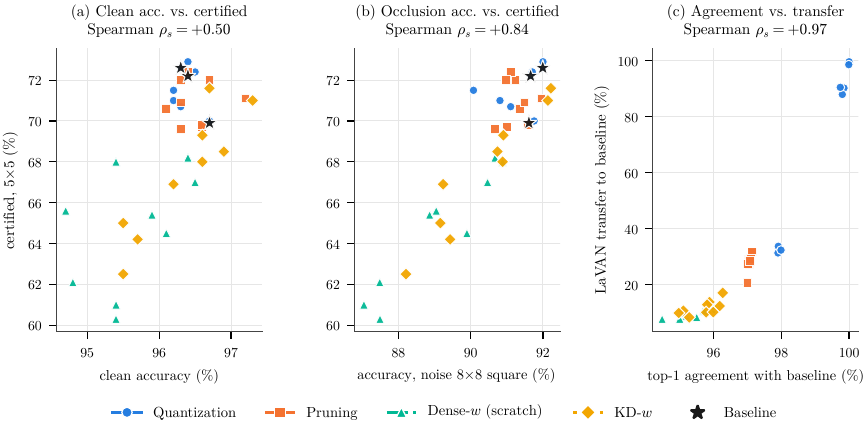}
\caption{Attack-free predictors on CIFAR-10; each point is one (model, seed) pair. (a, b) Defended zoo: 5\,px
certified accuracy against clean accuracy and against accuracy with a random-noise 8\,px square (39 points). (c)
Vanilla zoo: LaVAN 5\,px transfer from the compressed to the FP32 model against top-1 agreement with the FP32 model
(36 points).}
\label{fig:predictors}
\end{figure}

\begin{table}[t]
\centering
\caption{Attack-free model properties against outcomes on CIFAR-10. Entries are Spearman $\rho$ / partial $\rho$ given
clean accuracy; bold marks a 95\% cluster-bootstrap interval that excludes zero. Top: properties against vulnerability
(vanilla zoo, 39 points) and certification (defended zoo, 39 points). Bottom: similarity to the FP32 baseline against
transfer (36 compressed points).}
\label{tab:why}
\small
\begin{tabular}{lrrrr}
\toprule
Property & Univ-8 & LaVAN-5 & Cert-5 (def) & Cert-8 (def) \\
\midrule
Clean accuracy & +0.37 & +0.42 & +0.50 & +0.41 \\
Logit margin & $-$0.38 / $-$0.33 & $-$0.30 / $-$0.23 & +0.03 / +0.04 & +0.19 / +0.21 \\
Input-grad.\ $L_2$ & $-$0.44 / $-$0.25 & $-$0.42 / $-$0.12 & \textbf{$-$0.56} / $-$0.29 & $-$0.46 / $-$0.24 \\
Grad.\ concentration (8) & +0.25 / +0.16 & +0.29 / +0.19 & +0.38 / +0.40 & +0.33 / +0.32 \\
Noise-8 occlusion acc. & \textbf{+0.67} / \textbf{+0.60} & \textbf{+0.64} / +0.53 & \textbf{+0.84} / \textbf{+0.80} & \textbf{+0.66} / \textbf{+0.57} \\
Grey-8 all-positions acc. & \textbf{+0.59} / \textbf{+0.50} & \textbf{+0.57} / \textbf{+0.44} & \textbf{+0.82} / \textbf{+0.76} & \textbf{+0.74} / \textbf{+0.68} \\
\bottomrule
\end{tabular}

\vspace{4pt}
\begin{tabular}{lrrrr}
\toprule
Similarity to baseline & U8 F$\to$C & U8 C$\to$F & L5 F$\to$C & L5 C$\to$F \\
\midrule
Top-1 agreement & \textbf{+0.89} / \textbf{+0.87} & \textbf{+0.89} / \textbf{+0.88} & \textbf{+0.76} / \textbf{+0.83} & \textbf{+0.97} / \textbf{+0.96} \\
Penultimate CKA & \textbf{+0.86} / \textbf{+0.84} & \textbf{+0.91} / \textbf{+0.91} & \textbf{+0.72} / \textbf{+0.79} & \textbf{+0.94} / \textbf{+0.92} \\
Input-grad.\ cosine & \textbf{+0.88} / \textbf{+0.85} & \textbf{+0.92} / \textbf{+0.91} & \textbf{+0.77} / \textbf{+0.83} & \textbf{+0.96} / \textbf{+0.95} \\
Clean accuracy & +0.40 & +0.32 & +0.05 & +0.40 \\
\bottomrule
\end{tabular}

\end{table}

\paragraph{Occlusion accuracy predicts certification better than clean accuracy} (Figure~\ref{fig:predictors}a,b;
Table~\ref{tab:why}). Accuracy under a random 8\,px noise square correlates with 5\,px certified accuracy at
$\rho=$ \R{why:defended:occnoise8mean:cert5def}, and the partial correlation after controlling for clean accuracy is
still \R{why:defended:occnoise8mean:cert5def:p}. The share of images that survive a grey square at every position does
nearly as well (\R{why:defended:occgrey8allpos:cert5def}); clean accuracy alone reaches only
\R{why:defended:cleanaccsubset:cert5def}. Margin, gradient norm and gradient concentration add nothing once accuracy is
controlled. The same occlusion measures are also the best predictors of empirical robustness
($\rho=$ \R{why:vanilla:occnoise8mean:u8acc} for accuracy under the universal patch).

The relation holds in two of the three generalization settings. On MobileNetV2, the defended dense models survive a
grey square at every position less often than the baseline and the KD models more often, matching their loss and gain
in certification; across the 15 defended MobileNetV2 models this measure correlates with 8\,px certified accuracy at
$\rho=$ \R{mbv2:why:defended:occgrey8allpos:cert8def}. On ImageNette, the narrower defended models are more robust to
occlusion than the baseline and also certify more. GTSRB is the exception: the dense model is as robust to a single
occluder as the baseline, yet certifies \R{gtsrb:d:cert5def:dense_small_4x-baseline:abs}\pp\ fewer images, and the
correlation falls to \R{gtsrb:why:defended:occnoise8mean:cert5def}. Single-occluder accuracy is therefore a useful but
incomplete proxy: a certificate requires a correct label under every \emph{pair} of masks, which one occluder does not
test.

\paragraph{Similarity to the full model predicts transfer} (Figure~\ref{fig:predictors}c). Top-1 agreement with the
FP32 baseline predicts LaVAN transfer from the compressed model to the full model at $\rho=$
\R{why:transfer:agreetest:tl5ratecomptofull}; CKA (\R{why:transfer:ckapenult:tl5ratecomptofull}) and input-gradient
cosine do nearly as well, which supports the gradient-alignment account of transfer \citep{demontis2019adversarial}
across compression families. Clean accuracy does not (\R{why:transfer:cleanaccsubset:tl5ratecomptofull}). The
explanation is simple: weight-preserving compression keeps the function of the full model and with it the attack
surface, while retraining produces a different function with a different attack surface.

\section{Discussion}
\label{sec:discussion}

\paragraph{Practical guidance.} (1) To deploy a certified patch defense on a constrained device, compress a defended
model by quantization or pruning: up to 8\x\ in our experiments this cost almost no certified accuracy. (2) Defend first.
Vanilla models are nearly uncertifiable whether or not they are compressed, and mask augmentation must stay on during
every fine-tuning, quantization-aware training or distillation step. (3) Do not count on compression to hide the model.
Universal patches crafted on the public FP32 weights hit a quantized deployment almost as often as white-box
patches, and per-image patches still transfer to it at several times the rate of a noise patch; a pruned deployment is
also reached substantially. Only retraining breaks transfer, and in our 32\,px settings the retrained network is more
vulnerable to white-box attack. (4) If a smaller architecture is unavoidable, measure its accuracy under occlusion
before trusting its certificate, and recertify; clean accuracy is not a reliable signal, as GTSRB shows.

\paragraph{Limitations.} First, the relation between occlusion and certification is correlational, rests on 15 to 39
models per zoo and fails on GTSRB. Second, quantization is simulated in floating point; integer kernels on real hardware
may round differently, which we did not measure. Third, pruning is unstructured. Structured channel pruning produces a
narrower dense network, close to our Dense-$w$ control, so we expect it to behave like that control, but we did not
test it. Fourth, ImageNette has one seed and 500 evaluation images, so its intervals reflect image sampling only.
Fifth, we study one certified defense. PatchCleanser is architecture-agnostic, but defenses built into the architecture
\citep{xiang2021patchguard,salman2022certified} may interact differently with compression. Sixth, no model is
adversarially trained, and capacity is known to matter more for adversarially trained networks \citep{sehwag2020hydra}.
Finally, three seeds give wide intervals, and we do not correct for multiple comparisons; Appendix~\ref{app:impl} lists
two minor protocol deviations for seed 42.

\paragraph{Broader impact.} This work evaluates defenses and documents how existing, published attacks behave on
compressed models. It introduces no new attack. Its main practical message, that quantization does not shield a
deployed model from patches crafted on its public weights, is a caution for defenders rather than a new capability for
attackers.

\section{Conclusion}
\label{sec:conclusion}

Compression that keeps the trained weights preserves both the certified patch robustness of a defended model and the
attack surface of the full model. Compression that retrains a smaller network changes both: in our three 32\,px
settings, the narrower networks lost certified accuracy roughly six times faster than clean accuracy, and on GTSRB they
lost it with no loss in clean accuracy at all. At an equal number of non-zero parameters, a pruned network is the
better certified model, so the cost lies in capacity rather than in sparsity. Two cheap, attack-free measurements,
accuracy under occlusion and agreement with the full model, track certification and transfer and can be run before
deployment. ImageNette reminds us that the direction of the effect depends on whether the full model is well matched to
its data: when it is over-parameterized, the smaller model can be the more robust one.

\paragraph{Reproducibility statement.} All code, configurations, per-run result files and trained-model
configurations are released at \url{https://github.com/AbdullahPatti/CNN-Adversarial-Patch}. Every number in this
paper is a macro generated from the result files, so none was typed by hand.

\section*{Acknowledgments}
The computing resources for this work, a workstation with an NVIDIA RTX A4000 GPU, were provided by FAST School of
Computing, National University of Computer and Emerging Sciences, Lahore.

\bibliography{refs}
\bibliographystyle{tmlr}

\appendix

\section{Implementation details}
\label{app:impl}

\paragraph{Attack tuning.} Universal-patch hyper-parameters were tuned on the baseline: learning rates from 0.005 to
0.2 reach the same hit rate by step 250, and convergence curves for every universal patch confirm a plateau well before
1{,}000 steps. For LaVAN, restarts at new locations raise success substantially (one location: about 50\% success with
200 or 500 steps; five locations of 100 steps: 82\%), whereas additional steps at one location do not; we therefore use
100 steps with up to 10 restarts.

\paragraph{Quantized models.} On PTQ-INT8, straight-through input gradients have cosine similarity 0.97 with the FP32
gradients, no zeroed pixels and fewer than 0.01\% saturated activations. The FP16 cast uses an FP32 identity in the
backward pass, because a plain half-precision cast zeroed 12.75\% of input-pixel gradients through underflow.

\paragraph{Protocol deviations for seed 42.} (i) Seed 42 used the checkpoint with the best test accuracy; seeds 43 and
44 and all generalization settings use the final epoch, so the test set plays no part in training. The two checkpoints
differ by at most 0.13\pp\ in every seed-42 run. (ii) Seed-42 LaVAN patches were stored in half precision. Because
LaVAN patches sit just across the decision boundary, this rounding lets a quantized model's own patches fool it on
replay 87.6\% of the time (FP32 models: 99.8\%). Seeds 43 and 44 store patches in full precision. The effect only
lowers seed-42 LaVAN transfer to and from quantized models, so the reported rates are conservative.

\section{Compute and model count}
\label{app:compute}

All experiments ran on a single NVIDIA RTX A4000 (16\,GB). The CIFAR-10 study (13 configurations $\times$ 3 seeds
$\times$ vanilla and defended = 78 models, with attacks, transfer and certification) took roughly 82 GPU-hours, the
generalization settings and attack variants (GTSRB and MobileNetV2: 30 models each; ImageNette: 10) roughly 70
GPU-hours, and the property analysis about 1 GPU-hour: over 150 GPU-hours and 148 trained models in total.

\section{Full CIFAR-10 results}
\label{app:full}

\begin{table}[h]
\centering
\caption{PatchCleanser on CIFAR-10 (\%). Columns 2--3: certified accuracy of the vanilla zoo. Columns 4--8: defended
zoo, clean accuracy under double masking, mean two-mask accuracy and certified accuracy for 5\,px and 8\,px patches.
Mean {\scriptsize$\pm$ std} over \R{nseeds} seeds.}
\label{tab:cert}
\small
\setlength{\tabcolsep}{4pt}
\begin{tabular}{lrrrrrrr}
\toprule
Model & Cert-5 & Cert-8 & Clean (PC) & 2-mask-5 & Cert-5 & 2-mask-8 & Cert-8 \\
\midrule
Baseline & 11.0{\scriptsize$\pm$0.3} & 1.9{\scriptsize$\pm$0.2} & 95.9{\scriptsize$\pm$0.3} & 95.3{\scriptsize$\pm$0.1} & 71.6{\scriptsize$\pm$1.5} & 93.1{\scriptsize$\pm$0.2} & 53.6{\scriptsize$\pm$0.7} \\
\midrule
FP16 & 11.0{\scriptsize$\pm$0.3} & 1.9{\scriptsize$\pm$0.2} & 95.9{\scriptsize$\pm$0.3} & 95.3{\scriptsize$\pm$0.1} & 71.6{\scriptsize$\pm$1.5} & 93.1{\scriptsize$\pm$0.1} & 53.6{\scriptsize$\pm$0.7} \\
PTQ-INT8 & 11.0{\scriptsize$\pm$0.3} & 1.9{\scriptsize$\pm$0.1} & 96.0{\scriptsize$\pm$0.4} & 95.3{\scriptsize$\pm$0.1} & 71.8{\scriptsize$\pm$1.6} & 93.1{\scriptsize$\pm$0.2} & 53.8{\scriptsize$\pm$0.6} \\
QAT-INT4 & 10.9{\scriptsize$\pm$0.4} & 1.7{\scriptsize$\pm$0.3} & 95.8{\scriptsize$\pm$0.2} & 95.1{\scriptsize$\pm$0.2} & 71.1{\scriptsize$\pm$0.4} & 92.9{\scriptsize$\pm$0.1} & 53.7{\scriptsize$\pm$1.2} \\
\midrule
Prune-50\% & 10.9{\scriptsize$\pm$0.7} & 2.0{\scriptsize$\pm$0.4} & 95.6{\scriptsize$\pm$0.3} & 95.1{\scriptsize$\pm$0.2} & 71.4{\scriptsize$\pm$1.5} & 93.0{\scriptsize$\pm$0.2} & 54.9{\scriptsize$\pm$0.8} \\
Prune-75\% & 11.3{\scriptsize$\pm$0.8} & 2.0{\scriptsize$\pm$0.3} & 95.8{\scriptsize$\pm$0.5} & 95.2{\scriptsize$\pm$0.4} & 71.2{\scriptsize$\pm$0.7} & 93.1{\scriptsize$\pm$0.2} & 54.2{\scriptsize$\pm$0.9} \\
Prune-87.5\% & 10.9{\scriptsize$\pm$0.8} & 1.9{\scriptsize$\pm$0.6} & 95.7{\scriptsize$\pm$0.4} & 95.0{\scriptsize$\pm$0.2} & 70.1{\scriptsize$\pm$0.7} & 92.8{\scriptsize$\pm$0.1} & 53.8{\scriptsize$\pm$1.0} \\
\midrule
Dense-w45 & 10.2{\scriptsize$\pm$0.8} & 1.7{\scriptsize$\pm$0.2} & 95.4{\scriptsize$\pm$0.3} & 94.8{\scriptsize$\pm$0.2} & 67.7{\scriptsize$\pm$0.6} & 92.5{\scriptsize$\pm$0.0} & 50.5{\scriptsize$\pm$1.0} \\
Dense-w32 & 10.6{\scriptsize$\pm$0.3} & 1.3{\scriptsize$\pm$0.4} & 95.1{\scriptsize$\pm$0.6} & 94.2{\scriptsize$\pm$0.3} & 65.2{\scriptsize$\pm$0.6} & 91.8{\scriptsize$\pm$0.1} & 47.5{\scriptsize$\pm$0.9} \\
Dense-w23 & 8.9{\scriptsize$\pm$1.0} & 1.1{\scriptsize$\pm$0.3} & 94.5{\scriptsize$\pm$0.6} & 93.4{\scriptsize$\pm$0.2} & 61.1{\scriptsize$\pm$0.9} & 90.5{\scriptsize$\pm$0.2} & 44.0{\scriptsize$\pm$0.5} \\
\midrule
KD-w45 & 11.1{\scriptsize$\pm$1.0} & 2.0{\scriptsize$\pm$0.2} & 96.1{\scriptsize$\pm$0.4} & 95.4{\scriptsize$\pm$0.2} & 70.6{\scriptsize$\pm$1.2} & 93.1{\scriptsize$\pm$0.1} & 53.7{\scriptsize$\pm$0.4} \\
KD-w32 & 10.3{\scriptsize$\pm$0.4} & 1.7{\scriptsize$\pm$0.1} & 95.1{\scriptsize$\pm$0.2} & 94.6{\scriptsize$\pm$0.3} & 67.8{\scriptsize$\pm$0.8} & 92.1{\scriptsize$\pm$0.3} & 50.4{\scriptsize$\pm$0.5} \\
KD-w23 & 8.1{\scriptsize$\pm$0.7} & 1.0{\scriptsize$\pm$0.2} & 94.8{\scriptsize$\pm$0.2} & 94.0{\scriptsize$\pm$0.2} & 63.9{\scriptsize$\pm$1.3} & 91.4{\scriptsize$\pm$0.2} & 46.5{\scriptsize$\pm$1.2} \\
\bottomrule
\end{tabular}

\end{table}

\begin{table}[h]
\centering
\caption{Per-image certificate retention on CIFAR-10 (defended zoo, \%). Retained: share of the same-seed baseline's
certified images that the model also certifies. Lost and Gained: certificates removed and added, as a percentage of the
1{,}000 evaluation images. The last row compares the baseline with the baseline of another seed.}
\label{tab:retention}
\small
\begin{tabular}{lrrrrrr}
\toprule
 & \multicolumn{3}{c}{$5{\times}5$ patch} & \multicolumn{3}{c}{$8{\times}8$ patch} \\
\cmidrule(lr){2-4}\cmidrule(lr){5-7}
Model & Retained & Lost & Gained & Retained & Lost & Gained \\
\midrule
FP16 & 100.0{\scriptsize$\pm$0.0} & 0.0 & 0.0 & 100.0{\scriptsize$\pm$0.0} & 0.0 & 0.0 \\
PTQ-INT8 & 99.3{\scriptsize$\pm$0.1} & 0.5 & 0.7 & 98.7{\scriptsize$\pm$0.4} & 0.7 & 0.9 \\
QAT-INT4 & 94.0{\scriptsize$\pm$0.6} & 4.3 & 3.8 & 90.7{\scriptsize$\pm$0.3} & 5.0 & 5.1 \\
\midrule
Prune-50\% & 92.5{\scriptsize$\pm$0.3} & 5.4 & 5.2 & 88.8{\scriptsize$\pm$1.2} & 6.0 & 7.4 \\
Prune-75\% & 92.9{\scriptsize$\pm$0.9} & 5.1 & 4.7 & 88.9{\scriptsize$\pm$0.6} & 5.9 & 6.5 \\
Prune-87.5\% & 92.1{\scriptsize$\pm$1.2} & 5.6 & 4.2 & 87.9{\scriptsize$\pm$1.9} & 6.5 & 6.7 \\
\midrule
Dense-w45 & 87.1{\scriptsize$\pm$1.1} & 9.3 & 5.4 & 82.3{\scriptsize$\pm$0.5} & 9.5 & 6.4 \\
Dense-w32 & 84.7{\scriptsize$\pm$1.2} & 10.9 & 4.5 & 77.4{\scriptsize$\pm$1.2} & 12.1 & 6.0 \\
Dense-w23 & 79.7{\scriptsize$\pm$1.2} & 14.6 & 4.1 & 72.2{\scriptsize$\pm$1.4} & 14.9 & 5.3 \\
\midrule
KD-w45 & 90.9{\scriptsize$\pm$0.8} & 6.5 & 5.6 & 86.6{\scriptsize$\pm$1.5} & 7.2 & 7.3 \\
KD-w32 & 88.4{\scriptsize$\pm$1.9} & 8.3 & 4.6 & 81.1{\scriptsize$\pm$2.4} & 10.1 & 6.9 \\
KD-w23 & 83.1{\scriptsize$\pm$0.8} & 12.1 & 4.4 & 76.8{\scriptsize$\pm$1.9} & 12.4 & 5.4 \\
\midrule
Baseline, other seed & 91.9{\scriptsize$\pm$1.8} & -- & -- & 84.7{\scriptsize$\pm$1.8} & -- & -- \\
\bottomrule
\end{tabular}

\end{table}

\begin{table}[h]
\centering
\caption{Empirical attacks on the vanilla CIFAR-10 zoo (\%): accuracy under the universal patch (5 and 8\,px), 8\,px
target hit rate, accuracy with a random-noise 8\,px patch, LaVAN 5\,px robust accuracy and LaVAN targeted hit rates.
Mean {\scriptsize$\pm$ std} over \R{nseeds} seeds.}
\label{tab:attacks}
\small
\setlength{\tabcolsep}{3pt}
\begin{tabular}{lrrrrrrr}
\toprule
Model & Univ-5 & Univ-8 & Univ-8 hit & Noise-8 & LaVAN-5 & LaVAN-5 hit & LaVAN-8 hit \\
\midrule
Baseline & 81.5{\scriptsize$\pm$0.4} & 60.3{\scriptsize$\pm$0.7} & 38.6{\scriptsize$\pm$2.8} & 88.2{\scriptsize$\pm$0.6} & 8.4{\scriptsize$\pm$0.4} & 57.1{\scriptsize$\pm$1.8} & 96.8{\scriptsize$\pm$0.7} \\
\midrule
FP16 & 80.9{\scriptsize$\pm$0.8} & 60.1{\scriptsize$\pm$1.1} & 39.1{\scriptsize$\pm$3.1} & 88.2{\scriptsize$\pm$0.6} & 8.1{\scriptsize$\pm$1.1} & 57.8{\scriptsize$\pm$2.0} & 97.1{\scriptsize$\pm$0.5} \\
PTQ-INT8 & 83.1{\scriptsize$\pm$1.2} & 61.8{\scriptsize$\pm$1.4} & 37.1{\scriptsize$\pm$3.0} & 88.1{\scriptsize$\pm$0.5} & 10.4{\scriptsize$\pm$1.4} & 55.9{\scriptsize$\pm$1.7} & 96.6{\scriptsize$\pm$0.9} \\
QAT-INT4 & 81.6{\scriptsize$\pm$0.4} & 58.1{\scriptsize$\pm$1.9} & 41.8{\scriptsize$\pm$3.4} & 86.6{\scriptsize$\pm$0.5} & 8.8{\scriptsize$\pm$0.2} & 58.8{\scriptsize$\pm$3.0} & 96.7{\scriptsize$\pm$0.9} \\
\midrule
Prune-50\% & 82.4{\scriptsize$\pm$1.8} & 61.7{\scriptsize$\pm$3.0} & 36.7{\scriptsize$\pm$2.7} & 88.2{\scriptsize$\pm$0.5} & 9.7{\scriptsize$\pm$1.0} & 55.7{\scriptsize$\pm$1.4} & 96.1{\scriptsize$\pm$1.4} \\
Prune-75\% & 82.0{\scriptsize$\pm$1.2} & 63.5{\scriptsize$\pm$0.3} & 34.7{\scriptsize$\pm$0.5} & 88.3{\scriptsize$\pm$0.6} & 8.5{\scriptsize$\pm$0.2} & 57.2{\scriptsize$\pm$1.0} & 97.0{\scriptsize$\pm$0.5} \\
Prune-87.5\% & 80.6{\scriptsize$\pm$3.9} & 60.8{\scriptsize$\pm$2.7} & 37.8{\scriptsize$\pm$3.6} & 88.0{\scriptsize$\pm$1.0} & 8.9{\scriptsize$\pm$1.4} & 57.5{\scriptsize$\pm$2.1} & 96.8{\scriptsize$\pm$1.0} \\
\midrule
Dense-w45 & 77.2{\scriptsize$\pm$1.7} & 58.4{\scriptsize$\pm$2.8} & 32.2{\scriptsize$\pm$6.6} & 87.6{\scriptsize$\pm$0.3} & 6.9{\scriptsize$\pm$0.7} & 57.9{\scriptsize$\pm$1.9} & 96.3{\scriptsize$\pm$0.4} \\
Dense-w32 & 75.4{\scriptsize$\pm$2.6} & 55.6{\scriptsize$\pm$2.1} & 38.5{\scriptsize$\pm$0.9} & 85.3{\scriptsize$\pm$0.3} & 5.5{\scriptsize$\pm$1.6} & 63.2{\scriptsize$\pm$0.4} & 97.9{\scriptsize$\pm$0.4} \\
Dense-w23 & 75.3{\scriptsize$\pm$1.8} & 53.6{\scriptsize$\pm$2.0} & 38.0{\scriptsize$\pm$4.9} & 84.4{\scriptsize$\pm$0.8} & 4.8{\scriptsize$\pm$0.6} & 64.7{\scriptsize$\pm$2.5} & 97.8{\scriptsize$\pm$0.5} \\
\midrule
KD-w45 & 80.5{\scriptsize$\pm$1.4} & 61.6{\scriptsize$\pm$0.3} & 33.4{\scriptsize$\pm$2.0} & 87.1{\scriptsize$\pm$0.9} & 10.5{\scriptsize$\pm$0.1} & 52.9{\scriptsize$\pm$0.4} & 95.7{\scriptsize$\pm$0.2} \\
KD-w32 & 78.2{\scriptsize$\pm$2.9} & 58.6{\scriptsize$\pm$3.0} & 38.0{\scriptsize$\pm$2.4} & 86.7{\scriptsize$\pm$0.5} & 7.9{\scriptsize$\pm$2.6} & 56.7{\scriptsize$\pm$2.3} & 96.5{\scriptsize$\pm$0.6} \\
KD-w23 & 73.7{\scriptsize$\pm$3.0} & 55.7{\scriptsize$\pm$1.8} & 37.0{\scriptsize$\pm$1.5} & 85.3{\scriptsize$\pm$0.7} & 5.9{\scriptsize$\pm$1.0} & 56.2{\scriptsize$\pm$2.8} & 96.1{\scriptsize$\pm$0.7} \\
\bottomrule
\end{tabular}

\end{table}

\begin{table}[h]
\centering
\caption{Transfer on CIFAR-10 (\%) between the FP32 baseline (F) and each compressed model (C): universal 8\,px target
hit rate and LaVAN 5\,px untargeted transfer rate; the last column is a random-noise patch at the LaVAN locations.}
\label{tab:transfer}
\small
\begin{tabular}{lrrrrr}
\toprule
Model & U8 F$\to$C & U8 C$\to$F & L5 F$\to$C & L5 C$\to$F & L5 noise \\
\midrule
FP16 & 38.6{\scriptsize$\pm$2.8} & 39.1{\scriptsize$\pm$3.1} & 99.0{\scriptsize$\pm$0.2} & 99.1{\scriptsize$\pm$0.5} & 6.2{\scriptsize$\pm$0.9} \\
PTQ-INT8 & 35.4{\scriptsize$\pm$3.6} & 38.1{\scriptsize$\pm$2.7} & 53.3{\scriptsize$\pm$2.4} & 89.5{\scriptsize$\pm$1.4} & 5.9{\scriptsize$\pm$0.7} \\
QAT-INT4 & 34.6{\scriptsize$\pm$3.9} & 36.1{\scriptsize$\pm$1.7} & 45.4{\scriptsize$\pm$1.9} & 32.5{\scriptsize$\pm$1.2} & 7.1{\scriptsize$\pm$1.1} \\
\midrule
Prune-50\% & 29.2{\scriptsize$\pm$2.7} & 31.4{\scriptsize$\pm$3.8} & 23.7{\scriptsize$\pm$2.4} & 29.8{\scriptsize$\pm$1.5} & 5.5{\scriptsize$\pm$0.9} \\
Prune-75\% & 29.4{\scriptsize$\pm$2.5} & 31.0{\scriptsize$\pm$1.8} & 28.0{\scriptsize$\pm$2.9} & 28.7{\scriptsize$\pm$2.6} & 5.6{\scriptsize$\pm$1.1} \\
Prune-87.5\% & 30.9{\scriptsize$\pm$2.2} & 32.6{\scriptsize$\pm$3.6} & 29.8{\scriptsize$\pm$2.7} & 26.1{\scriptsize$\pm$4.7} & 5.8{\scriptsize$\pm$0.9} \\
\midrule
Dense-w45 & 19.4{\scriptsize$\pm$0.2} & 15.3{\scriptsize$\pm$3.8} & 17.9{\scriptsize$\pm$0.8} & 11.5{\scriptsize$\pm$0.9} & 8.0{\scriptsize$\pm$0.6} \\
Dense-w32 & 21.3{\scriptsize$\pm$3.0} & 13.4{\scriptsize$\pm$3.0} & 21.2{\scriptsize$\pm$2.5} & 9.4{\scriptsize$\pm$1.2} & 7.6{\scriptsize$\pm$1.6} \\
Dense-w23 & 17.8{\scriptsize$\pm$1.9} & 13.2{\scriptsize$\pm$2.2} & 19.5{\scriptsize$\pm$1.6} & 8.5{\scriptsize$\pm$1.2} & 8.1{\scriptsize$\pm$1.1} \\
\midrule
KD-w45 & 19.5{\scriptsize$\pm$2.2} & 18.8{\scriptsize$\pm$1.9} & 18.3{\scriptsize$\pm$1.0} & 14.5{\scriptsize$\pm$2.4} & 6.7{\scriptsize$\pm$1.0} \\
KD-w32 & 19.8{\scriptsize$\pm$1.6} & 15.5{\scriptsize$\pm$2.3} & 20.6{\scriptsize$\pm$0.8} & 11.1{\scriptsize$\pm$1.6} & 7.1{\scriptsize$\pm$0.2} \\
KD-w23 & 16.8{\scriptsize$\pm$1.8} & 12.7{\scriptsize$\pm$1.1} & 22.7{\scriptsize$\pm$1.6} & 9.7{\scriptsize$\pm$1.2} & 9.1{\scriptsize$\pm$1.2} \\
\bottomrule
\end{tabular}

\end{table}

\section{Generalization settings}
\label{app:settings}

\begin{table}[h]
\centering
\caption{Generalization settings (\%): clean accuracy, accuracy under the universal 8\,px patch (56\,px on ImageNette),
LaVAN 5\,px (35\,px) robust accuracy, defended clean and certified accuracy, and transfer from the FP32 model. Mean
{\scriptsize$\pm$ std} over seeds.}
\label{tab:settings}
\small
\setlength{\tabcolsep}{3pt}
\begin{tabular}{lrrrrrrrr}
\toprule
Model & Clean & Univ-8 & LaVAN-5 & Clean (def) & Cert-5 & Cert-8 & U8 F$\to$C & L5 F$\to$C \\
\midrule
\multicolumn{9}{l}{\textit{GTSRB, ResNet-18, 3 seeds}} \\
Baseline & 99.0{\scriptsize$\pm$0.2} & 83.8{\scriptsize$\pm$1.0} & 30.8{\scriptsize$\pm$2.1} & 98.3{\scriptsize$\pm$0.2} & 58.3{\scriptsize$\pm$0.3} & 31.1{\scriptsize$\pm$0.7} & -- & -- \\
PTQ-INT8 & 99.0{\scriptsize$\pm$0.2} & 84.1{\scriptsize$\pm$1.2} & 29.3{\scriptsize$\pm$2.7} & 98.4{\scriptsize$\pm$0.2} & 58.2{\scriptsize$\pm$0.2} & 31.0{\scriptsize$\pm$0.8} & 6.9{\scriptsize$\pm$1.1} & 90.7{\scriptsize$\pm$1.1} \\
Prune-75\% & 99.1{\scriptsize$\pm$0.2} & 84.5{\scriptsize$\pm$1.2} & 30.8{\scriptsize$\pm$2.7} & 98.4{\scriptsize$\pm$0.1} & 59.2{\scriptsize$\pm$0.0} & 31.4{\scriptsize$\pm$0.5} & 6.7{\scriptsize$\pm$0.9} & 70.9{\scriptsize$\pm$1.5} \\
Dense (scratch) & 99.0{\scriptsize$\pm$0.1} & 83.1{\scriptsize$\pm$1.8} & 26.8{\scriptsize$\pm$2.2} & 98.5{\scriptsize$\pm$0.1} & 54.1{\scriptsize$\pm$0.5} & 29.4{\scriptsize$\pm$0.5} & 2.7{\scriptsize$\pm$0.6} & 32.9{\scriptsize$\pm$5.4} \\
KD & 98.9{\scriptsize$\pm$0.3} & 81.9{\scriptsize$\pm$2.6} & 37.1{\scriptsize$\pm$1.7} & 98.6{\scriptsize$\pm$0.1} & 57.3{\scriptsize$\pm$1.0} & 29.7{\scriptsize$\pm$0.9} & 4.1{\scriptsize$\pm$0.5} & 35.6{\scriptsize$\pm$3.0} \\
\midrule
\multicolumn{9}{l}{\textit{CIFAR-10, MobileNetV2, 3 seeds}} \\
Baseline & 92.7{\scriptsize$\pm$0.1} & 59.3{\scriptsize$\pm$2.3} & 7.4{\scriptsize$\pm$1.5} & 93.3{\scriptsize$\pm$0.1} & 55.7{\scriptsize$\pm$0.6} & 36.8{\scriptsize$\pm$0.6} & -- & -- \\
PTQ-INT8 & 92.7{\scriptsize$\pm$0.1} & 62.6{\scriptsize$\pm$1.6} & 7.5{\scriptsize$\pm$1.0} & 93.3{\scriptsize$\pm$0.1} & 55.6{\scriptsize$\pm$0.8} & 36.3{\scriptsize$\pm$1.1} & 27.6{\scriptsize$\pm$1.8} & 51.9{\scriptsize$\pm$4.5} \\
Prune-75\% & 93.0{\scriptsize$\pm$0.1} & 58.7{\scriptsize$\pm$2.5} & 7.0{\scriptsize$\pm$1.0} & 93.5{\scriptsize$\pm$0.2} & 57.2{\scriptsize$\pm$1.1} & 38.4{\scriptsize$\pm$0.8} & 26.7{\scriptsize$\pm$2.4} & 23.3{\scriptsize$\pm$2.5} \\
Dense (scratch) & 91.7{\scriptsize$\pm$0.1} & 57.0{\scriptsize$\pm$5.4} & 5.6{\scriptsize$\pm$1.0} & 91.7{\scriptsize$\pm$0.2} & 51.1{\scriptsize$\pm$1.0} & 33.8{\scriptsize$\pm$1.5} & 10.6{\scriptsize$\pm$2.6} & 12.9{\scriptsize$\pm$1.5} \\
KD & 92.8{\scriptsize$\pm$0.1} & 62.3{\scriptsize$\pm$4.4} & 11.4{\scriptsize$\pm$3.0} & 93.3{\scriptsize$\pm$0.1} & 57.8{\scriptsize$\pm$1.0} & 39.4{\scriptsize$\pm$0.6} & 13.3{\scriptsize$\pm$1.4} & 11.6{\scriptsize$\pm$2.3} \\
\midrule
\multicolumn{9}{l}{\textit{ImageNette 224 px, ResNet-50, 1 seed}} \\
Baseline & 90.3 & 52.3 & 10.4 & 88.5 & 65.6 & 53.4 & -- & -- \\
PTQ-INT8 & 90.3 & 53.6 & 11.0 & 88.5 & 65.6 & 53.0 & 48.1 & 63.5 \\
Prune-75\% & 90.2 & 51.8 & 9.8 & 88.6 & 65.6 & 53.0 & 49.3 & 42.9 \\
Dense (scratch) & 90.1 & 61.7 & 12.2 & 91.0 & 69.4 & 56.0 & 16.3 & 7.4 \\
KD & 91.4 & 60.0 & 16.6 & 90.3 & 68.6 & 57.6 & 29.1 & 5.3 \\
\bottomrule
\end{tabular}

\end{table}

\begin{table}[h]
\centering
\caption{Generalization settings: paired differences (pp) {\scriptsize[95\% $t$-interval over seeds]}; bold marks an
interval that excludes zero. ImageNette has one seed, so only its certification columns have intervals (paired image
bootstrap).}
\label{tab:settings_diffs}
\small
\resizebox{\linewidth}{!}{\begin{tabular}{lrrrrr}
\toprule
Comparison & Clean & Univ-8 & Cert-5 (def) & Cert-8 (def) & L5 C$\to$F \\
\midrule
\multicolumn{6}{l}{\textit{GTSRB, ResNet-18}} \\
PTQ-INT8 $-$ Baseline & $-$0.0 {\scriptsize[$-$0.0, +0.0]} & +0.3 {\scriptsize[$-$0.4, +1.0]} & $-$0.1 {\scriptsize[$-$0.5, +0.3]} & $-$0.1 {\scriptsize[$-$1.0, +0.9]} & -- \\
Prune-75\% $-$ Baseline & +0.1 {\scriptsize[$-$0.1, +0.2]} & \textbf{+0.7 {\scriptsize[+0.2, +1.2]}} & \textbf{+0.9 {\scriptsize[+0.3, +1.6]}} & +0.4 {\scriptsize[$-$1.6, +2.4]} & -- \\
Dense (scratch) $-$ Baseline & $-$0.0 {\scriptsize[$-$0.8, +0.8]} & $-$0.7 {\scriptsize[$-$7.8, +6.4]} & \textbf{$-$4.1 {\scriptsize[$-$5.0, $-$3.3]}} & \textbf{$-$1.6 {\scriptsize[$-$2.6, $-$0.7]}} & -- \\
KD $-$ Baseline & $-$0.1 {\scriptsize[$-$1.1, +0.8]} & $-$1.9 {\scriptsize[$-$10.8, +7.0]} & $-$1.0 {\scriptsize[$-$3.7, +1.7]} & $-$1.4 {\scriptsize[$-$3.7, +0.9]} & -- \\
Prune-75\% $-$ Dense (scratch) & +0.1 {\scriptsize[$-$0.9, +1.0]} & +1.4 {\scriptsize[$-$6.2, +8.9]} & \textbf{+5.1 {\scriptsize[+3.8, +6.3]}} & \textbf{+2.0 {\scriptsize[+0.9, +3.1]}} & \textbf{+48.8 {\scriptsize[+34.6, +63.0]}} \\
KD $-$ Dense (scratch) & $-$0.1 {\scriptsize[$-$1.0, +0.8]} & $-$1.2 {\scriptsize[$-$5.3, +2.9]} & +3.1 {\scriptsize[$-$0.5, +6.7]} & +0.2 {\scriptsize[$-$2.5, +3.0]} & \textbf{+8.2 {\scriptsize[+1.1, +15.3]}} \\
\midrule
\multicolumn{6}{l}{\textit{CIFAR-10, MobileNetV2}} \\
PTQ-INT8 $-$ Baseline & $-$0.0 {\scriptsize[$-$0.2, +0.1]} & \textbf{+3.3 {\scriptsize[+0.8, +5.7]}} & $-$0.2 {\scriptsize[$-$0.7, +0.4]} & $-$0.5 {\scriptsize[$-$1.7, +0.6]} & -- \\
Prune-75\% $-$ Baseline & \textbf{+0.3 {\scriptsize[+0.1, +0.4]}} & $-$0.6 {\scriptsize[$-$3.6, +2.4]} & +1.4 {\scriptsize[$-$2.7, +5.6]} & \textbf{+1.6 {\scriptsize[+0.4, +2.7]}} & -- \\
Dense (scratch) $-$ Baseline & \textbf{$-$1.0 {\scriptsize[$-$1.5, $-$0.6]}} & $-$2.3 {\scriptsize[$-$19.8, +15.2]} & \textbf{$-$4.7 {\scriptsize[$-$7.1, $-$2.3]}} & $-$3.0 {\scriptsize[$-$6.3, +0.3]} & -- \\
KD $-$ Baseline & +0.1 {\scriptsize[$-$0.2, +0.4]} & +3.0 {\scriptsize[$-$2.8, +8.8]} & +2.1 {\scriptsize[$-$1.9, +6.0]} & \textbf{+2.6 {\scriptsize[+1.8, +3.3]}} & -- \\
Prune-75\% $-$ Dense (scratch) & \textbf{+1.3 {\scriptsize[+0.7, +1.9]}} & +1.7 {\scriptsize[$-$13.9, +17.3]} & \textbf{+6.1 {\scriptsize[+1.1, +11.1]}} & \textbf{+4.6 {\scriptsize[+0.1, +9.0]}} & \textbf{+12.3 {\scriptsize[+2.7, +21.8]}} \\
KD $-$ Dense (scratch) & \textbf{+1.1 {\scriptsize[+0.7, +1.6]}} & +5.3 {\scriptsize[$-$18.0, +28.6]} & \textbf{+6.7 {\scriptsize[+3.4, +10.0]}} & \textbf{+5.6 {\scriptsize[+1.6, +9.6]}} & \textbf{+8.7 {\scriptsize[+1.5, +15.8]}} \\
\midrule
\multicolumn{6}{l}{\textit{ImageNette 224 px, ResNet-50 (one seed: certification intervals are image bootstraps)}} \\
PTQ-INT8 $-$ Baseline & $-$0.0 & +1.3 & +0.0 {\scriptsize[$-$1.0, +1.0]} & $-$0.4 {\scriptsize[$-$1.4, +0.6]} & -- \\
Prune-75\% $-$ Baseline & $-$0.1 & $-$0.5 & +0.0 {\scriptsize[$-$1.6, +1.6]} & $-$0.4 {\scriptsize[$-$3.0, +2.2]} & -- \\
Dense (scratch) $-$ Baseline & $-$0.2 & +9.3 & \textbf{+3.8 {\scriptsize[+0.6, +7.0]}} & +2.6 {\scriptsize[$-$1.2, +6.2]} & -- \\
KD $-$ Baseline & +1.1 & +7.7 & \textbf{+3.0 {\scriptsize[+0.4, +5.6]}} & \textbf{+4.2 {\scriptsize[+1.2, +7.2]}} & -- \\
Prune-75\% $-$ Dense (scratch) & +0.1 & $-$9.9 & \textbf{$-$3.8 {\scriptsize[$-$7.0, $-$0.6]}} & $-$3.0 {\scriptsize[$-$6.6, +0.8]} & +41.2 \\
KD $-$ Dense (scratch) & +1.3 & $-$1.7 & $-$0.8 {\scriptsize[$-$4.0, +2.2]} & +1.6 {\scriptsize[$-$2.0, +5.2]} & +8.4 \\
\bottomrule
\end{tabular}
}
\end{table}

\section{Attack variants}
\label{app:variants}

\begin{table}[h]
\centering
\caption{CIFAR-10: targeted against untargeted universal patches (accuracy with the patch), and LaVAN with cross-entropy
against the Carlini--Wagner margin loss (5\,px robust accuracy and targeted hit rate; the margin loss was run on the
baseline and the 4\x\ models). Mean {\scriptsize$\pm$ std} over \R{nseeds} seeds (\%).}
\label{tab:j9}
\small
\setlength{\tabcolsep}{2.5pt}
\begin{tabular}{lrrrrrrrr}
\toprule
Model & U8 tgt & U8 untgt & U5 tgt & U5 untgt & L5 CE & L5 margin & LaVAN-5 hit CE & LaVAN-5 hit margin \\
\midrule
Baseline & 60.3{\scriptsize$\pm$0.7} & 59.4{\scriptsize$\pm$5.0} & 81.5{\scriptsize$\pm$0.4} & 78.9{\scriptsize$\pm$0.9} & 8.4{\scriptsize$\pm$0.4} & 7.7{\scriptsize$\pm$0.7} & 57.1{\scriptsize$\pm$1.8} & 55.1{\scriptsize$\pm$1.8} \\
\midrule
FP16 & 60.1{\scriptsize$\pm$1.1} & 59.3{\scriptsize$\pm$5.0} & 80.9{\scriptsize$\pm$0.8} & 78.6{\scriptsize$\pm$0.9} & 8.1{\scriptsize$\pm$1.1} & -- & 57.8{\scriptsize$\pm$2.0} & -- \\
PTQ-INT8 & 61.8{\scriptsize$\pm$1.4} & 60.9{\scriptsize$\pm$5.8} & 83.1{\scriptsize$\pm$1.2} & 81.2{\scriptsize$\pm$2.0} & 10.4{\scriptsize$\pm$1.4} & 9.9{\scriptsize$\pm$1.4} & 55.9{\scriptsize$\pm$1.7} & 54.0{\scriptsize$\pm$2.0} \\
QAT-INT4 & 58.1{\scriptsize$\pm$1.9} & 51.1{\scriptsize$\pm$9.5} & 81.6{\scriptsize$\pm$0.4} & 79.3{\scriptsize$\pm$0.5} & 8.8{\scriptsize$\pm$0.2} & -- & 58.8{\scriptsize$\pm$3.0} & -- \\
\midrule
Prune-50\% & 61.7{\scriptsize$\pm$3.0} & 64.4{\scriptsize$\pm$1.0} & 82.4{\scriptsize$\pm$1.8} & 81.1{\scriptsize$\pm$1.2} & 9.7{\scriptsize$\pm$1.0} & -- & 55.7{\scriptsize$\pm$1.4} & -- \\
Prune-75\% & 63.5{\scriptsize$\pm$0.3} & 57.6{\scriptsize$\pm$0.3} & 82.0{\scriptsize$\pm$1.2} & 80.1{\scriptsize$\pm$2.0} & 8.5{\scriptsize$\pm$0.2} & 8.7{\scriptsize$\pm$0.1} & 57.2{\scriptsize$\pm$1.0} & 54.7{\scriptsize$\pm$1.3} \\
Prune-87.5\% & 60.8{\scriptsize$\pm$2.7} & 57.4{\scriptsize$\pm$1.8} & 80.6{\scriptsize$\pm$3.9} & 80.1{\scriptsize$\pm$4.6} & 8.9{\scriptsize$\pm$1.4} & -- & 57.5{\scriptsize$\pm$2.1} & -- \\
\midrule
Dense-w45 & 58.4{\scriptsize$\pm$2.8} & 54.9{\scriptsize$\pm$6.3} & 77.2{\scriptsize$\pm$1.7} & 75.6{\scriptsize$\pm$3.5} & 6.9{\scriptsize$\pm$0.7} & -- & 57.9{\scriptsize$\pm$1.9} & -- \\
Dense-w32 & 55.6{\scriptsize$\pm$2.1} & 41.4{\scriptsize$\pm$10.8} & 75.4{\scriptsize$\pm$2.6} & 74.2{\scriptsize$\pm$1.6} & 5.5{\scriptsize$\pm$1.6} & 5.9{\scriptsize$\pm$1.6} & 63.2{\scriptsize$\pm$0.4} & 62.8{\scriptsize$\pm$0.5} \\
Dense-w23 & 53.6{\scriptsize$\pm$2.0} & 42.2{\scriptsize$\pm$7.6} & 75.3{\scriptsize$\pm$1.8} & 71.3{\scriptsize$\pm$1.0} & 4.8{\scriptsize$\pm$0.6} & -- & 64.7{\scriptsize$\pm$2.5} & -- \\
\midrule
KD-w45 & 61.6{\scriptsize$\pm$0.3} & 52.3{\scriptsize$\pm$15.8} & 80.5{\scriptsize$\pm$1.4} & 78.0{\scriptsize$\pm$1.3} & 10.5{\scriptsize$\pm$0.1} & -- & 52.9{\scriptsize$\pm$0.4} & -- \\
KD-w32 & 58.6{\scriptsize$\pm$3.0} & 49.7{\scriptsize$\pm$10.2} & 78.2{\scriptsize$\pm$2.9} & 75.1{\scriptsize$\pm$3.4} & 7.9{\scriptsize$\pm$2.6} & 7.5{\scriptsize$\pm$1.9} & 56.7{\scriptsize$\pm$2.3} & 53.4{\scriptsize$\pm$2.9} \\
KD-w23 & 55.7{\scriptsize$\pm$1.8} & 48.7{\scriptsize$\pm$4.6} & 73.7{\scriptsize$\pm$3.0} & 72.5{\scriptsize$\pm$2.5} & 5.9{\scriptsize$\pm$1.0} & -- & 56.2{\scriptsize$\pm$2.8} & -- \\
\bottomrule
\end{tabular}

\end{table}

\section{Physical-transformation ablation}
\label{app:physical}

Patches optimized under rotation ($\pm20^\circ$) and brightness and contrast changes (0.8--1.2) are more robust
physically but weaker digitally: on the baseline the 8\,px target hit rate falls from
\R{physlochit:baseline_resnet18}\% (location only) to \R{physphyshit:baseline_resnet18}\%. Under this variant all 4\x\
models lie within a few points of each other (Table~\ref{tab:physical}), so the location-only attack used in the main
text is the stronger digital test.

\begin{table}[h]
\centering
\caption{Universal 8\,px patch, seed 42: location-only against physical transformations; accuracy and target hit rate
(\%).}
\label{tab:physical}
\small
\begin{tabular}{lrrrr}
\toprule
Model & Loc.\ acc & Loc.\ hit & Phys.\ acc & Phys.\ hit \\
\midrule
Baseline & 61.2 & 35.3 & 71.6 & 21.2 \\
PTQ-INT8 & 63.3 & 33.7 & 72.8 & 21.8 \\
Prune-75\% & 63.2 & 34.3 & 70.8 & 24.6 \\
Dense-w32 & 56.8 & 37.5 & 69.1 & 21.9 \\
KD-w32 & 61.5 & 35.2 & 70.1 & 22.1 \\
\bottomrule
\end{tabular}

\end{table}

\end{document}